%% file: main.tex
\documentclass{article}
\usepackage{iclr2027_conference,times}

\usepackage{amsmath}
\usepackage{amssymb}
\usepackage{amsthm}
\usepackage{graphicx}
\usepackage{booktabs}
\usepackage[T1]{fontenc}
\usepackage{longtable}
\usepackage{array}
\usepackage{enumitem}
\usepackage{float}
\usepackage[hidelinks]{hyperref}
\usepackage{url}

\setlist[itemize]{leftmargin=1.5em,nosep}

\theoremstyle{plain}
\newtheorem{proposition}{Proposition}
\theoremstyle{definition}
\newtheorem{definition}{Definition}
\newtheorem{remark}{Remark}

\floatstyle{plain}
\newfloat{boxfloat}{tbp}{lob}
\floatname{boxfloat}{Box}

\title{Order, Exposure, or Support?\\ Disentangling Curriculum Effects on Grokking}

\author{Varun Kotte \\
Independent Researcher \\
\texttt{kottevarun@gmail.com}}

\iclrfinalcopy

\begin{document}

\maketitle
\lhead{Preprint}

\begin{abstract}
Grokking is when a network generalizes abruptly, long after it has fit its training set, and curricula can delay it by orders of magnitude. A curriculum changes, at once, the \emph{order} of examples, how often each is seen (\emph{exposure}), and which examples the optimizer has seen recently (\emph{support}). We define each as a function of the training step and vary them separately on six algorithmic tasks. With every example's exposure fixed, sorting the data by difficulty still prevents the transition within the step budget on most of them (on fewer at lower accuracy thresholds), while sorting within each epoch costs at most 1.9$\times$ with our main difficulty keys (sorting GCD by its label is an exception). At fixed exposure the delay grows with the length of the sorted stretches: on modular addition it sets in at stretches of about 22 steps, a length that Adam's momentum timescale does not move and stronger weight decay shortens. Small random subsets of the data also delay the transition when each is held long enough, and difficulty-selected subsets of the same size, dwell time and repetition count delay it more. On every task where the global sort blocks the transition, replaying examples drawn from the whole training set restores it, the sooner the larger the replayed fraction, while replaying only examples already seen restores it only late. The difficulty bias of the recent data stream ranks the transition times of held-out schemes: Harrell's $C = 0.65$ over the weight-decay window we named in advance, and 0.72 over an epoch, a window we chose after the block-length runs. These results are consistent with curricula acting on grokking through the support they create. We release every run with per-step logs.
\end{abstract}

\input{sections/01_intro}
\input{sections/02_formal}
\input{sections/03_related}
\input{sections/04_setup}
\input{sections/05_results}
\input{sections/06_discussion}
\input{sections/07_conclusion}
\input{sections/08_statements}

\bibliography{references}
\bibliographystyle{iclr2027_conference}

\appendix
\input{sections/app_A}
\input{sections/app_B}
\input{sections/app_C}

\input{sections/app_D}
\input{sections/app_E}

\input{sections/app_F}

\input{sections/app_G}

\input{sections/app_H}
\input{sections/app_I}
\input{sections/app_J}
\input{sections/app_K}
\input{sections/app_L}
\input{sections/app_M}
\input{sections/app_N}
\input{sections/app_O}
\input{sections/app_P}
\input{sections/app_Q}
\input{sections/app_R}

\end{document}

%% file: sections/01_intro.tex
\section{Introduction}\label{sec:1}

Grokking \citep{power2022grokking} is the phenomenon where a model fits its training set long before held-out accuracy abruptly improves. It has become a controlled probe for memorization, feature learning, weight decay and capacity \citep{nanda2023progress,liu2023omnigrok,barak2022hidden}, and it is known to depend on how data are presented. Curriculum learning presents examples from easy to hard \citep{bengio2009curriculum}. The growing-pool curricula common in practice start from the easiest (or hardest) tenth of the data and widen to the full set; on mod-97 addition they delay the transition 71$\times$ (hard-first) and 84$\times$ (easy-first) relative to uniform sampling (Appendix~\ref{app:C}). Such a schedule changes three things at once: the \textbf{order} in which examples appear; their \textbf{exposure}, since under a fixed step budget examples admitted early are seen far more often; and the \textbf{support}, since for a stretch of training the optimizer only sees a narrow, unrepresentative slice of the data. A growing-pool experiment cannot tell these apart. We define the three as functions of the training step (\S\ref{sec:2}) and test each directly at fixed exposure on six algorithmic tasks. Exposure counts are not the cause: when every example is seen equally often, a global difficulty sort still blocks the transition on four of the six tasks (\S\ref{sec:5.1}). Fine-grained order is not the cause either: sorting within each epoch costs at most 1.9$\times$ with our main difficulty keys (\S\ref{sec:5.2}; GCD sorted by its label is the exception, \S\ref{sec:5.8}). We then vary the support itself: the length of sorted stretches (\S\ref{sec:5.3}), the size, bias and dwell of a slice (\S\ref{sec:5.4}), replay (\S\ref{sec:5.5}) and the budget (\S\ref{sec:5.6}); we compare a statistic of the stream with gradient statistics (\S\ref{sec:5.7}) and test growing pools (\S\ref{sec:5.8}).

\begin{figure}[t]
\centering
\includegraphics[width=0.5\textwidth]{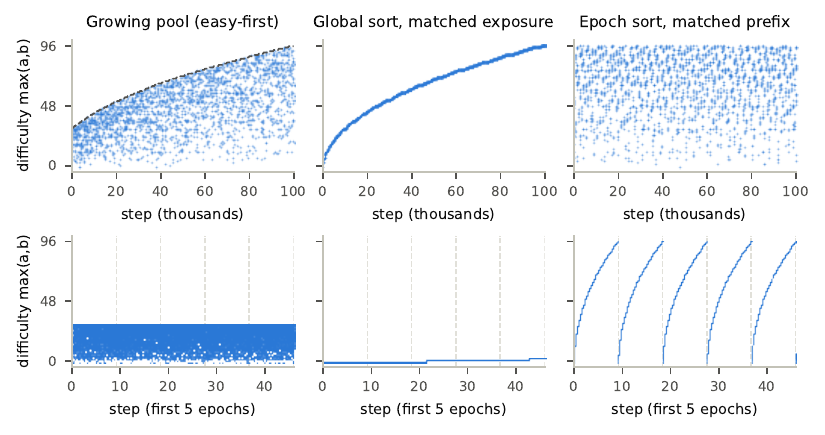}
\vspace{0pt}
\caption{The three original presentation schemes, drawn from the sampler streams (mod-97 addition, batch 512, seed 42, easy-first; difficulty $\max(a, b)$). Top: 6 random batch slots at each of 400 evenly spaced steps of the 100K-step run (dashed: the growing pool's admission boundary); the epoch sort looks scattered only because these steps fall at different points of its 9.2-step epoch. Bottom: every slot of the first 46 steps (5 epochs), in which the global sort shows 6 distinct examples, the growing pool 486 and the epoch sort all 4,704.}
\label{fig:1}
\end{figure}

\textbf{Why support matters for grokking.} Grokking time rises steeply as the fraction of the data used for training shrinks, and below a task-dependent fraction a model memorizes without generalizing within a practical budget \citep{power2022grokking,liu2023omnigrok}. A curriculum that confines the optimizer to a slice of the data lowers this effective training fraction for as long as the confinement lasts. For a growing pool, Proposition~\ref{prop:2} states this in a limited form: each stage trains on its pool from the state the earlier stages left. That is not a fresh run on a random subset of the same size: the pool is a biased slice with a history, and both matter beyond its size (\S\ref{sec:5.4}, \S\ref{sec:5.8}).

\textbf{Contributions.} Step-wise definitions of exposure, order and windowed support (\S\ref{sec:2}); the controlled experiments above on six tasks, with survival analysis of censored runs (\S\ref{sec:5}); a stream statistic that ranks held-out schemes (\S\ref{sec:5.7}); and every run, with per-step logs and samplers.

%% file: sections/02_formal.tex
\section{What We Vary, Formally}\label{sec:2}

A presentation scheme decides which examples fill each batch. Box~\ref{box:1} defines what a scheme can change, as functions of the training step, and Box~\ref{box:2} what each experiment holds fixed and varies. Appendix~\ref{app:Q} proves that order enters the window-summed gradient only at second order (Proposition~\ref{prop:1}), that each stage of a growing pool is, in law, training on its pool from the state the earlier stages left (Proposition~\ref{prop:2}), and that under AdamW parameter directions that receive no update decay on the timescale $\tau_{\mathrm{wd}} = 1/(\eta\lambda)$ (Proposition~\ref{prop:3}).

\begin{boxfloat}[t]
\fbox{\begin{minipage}{0.975\linewidth}
\small
\textbf{Streams.} Training set $S = \{z_1, \dots, z_N\}$, batch size $B$, step budget $T$, epoch length $E = N/B$ steps. A scheme is a slot stream $\sigma : \{1, \dots, TB\} \to \{1, \dots, N\}$; batch $t$ holds slots $(t-1)B+1, \dots, tB$, and $c_i(t)$ counts the copies of example $i$ in batch $t$. Progress is $f = t/T$; $f$ is not the data fraction, which we write $\alpha = N/|\mathcal{X}|$ for the set $\mathcal{X}$ of all task inputs.

\textbf{Exposure} of example $i$ after $t$ steps: $n_i(t) = \sum_{s \leq t} c_i(s)$. Two schemes are \emph{exposure-matched on a grid} $G \subseteq \{1, \dots, T\}$ if $n_i(t)$ agrees for every $i$ and every $t \in G$: $G = \{T\}$ for the global-sort control, every epoch boundary for the epoch sort, every block boundary for a block sort with blocks of $K$ epochs.

\textbf{Order at resolution} $G$: exposure on $G$ fixes the multiset of examples between consecutive grid points, and the order is how each multiset is arranged (a sort or a shuffle within each cell). At full resolution exposure determines every batch, so ``only the order varies'' always refers to a stated grid.

\textbf{Windowed support} with timescale $\tau$: $p^{(\tau)}_t(i) \propto \sum_{s \leq t} (1 - 1/\tau)^{t-s} c_i(s)$, the distribution of recently seen examples (a boxcar window $W$ uses $n_i(t) - n_i(t-W)$ instead). $q^{(\tau)}_t$ is its distribution over the deciles of $d$ (ties kept together), and $\bar{q}$ is that of $S$.

\textbf{Support statistics.} \emph{Support bias} $\Gamma^{(\tau)}(t) = \mathrm{TV}(q^{(\tau)}_t, \bar{q})$: how unrepresentative the recent difficulty mix is ($\Gamma_{\mathrm{act}}$: the same on the key that orders the stream, where that is not $d$). \emph{Relative effective support} $\phi^{(\tau)}(t) = \exp H(p^{(\tau)}_t)/N$ and \emph{coverage} $\operatorname{cov}^W(t)$, the fraction of $S$ seen in the last $W$ steps, measure how much of $S$ the recent support spans. Windows shorter than an epoch cap both, so we compare them with a shuffled stream: \emph{support deficit} $1 - \phi/\phi_{\mathrm{shuf}}$, \emph{coverage deficit} $1 - \operatorname{cov} / \operatorname{cov}_{\mathrm{shuf}}$, and \emph{effective training fraction} $\alpha\phi/\phi_{\mathrm{shuf}}$. A random subset and a difficulty slice that each hold a fraction $m$ of $S$ have, within a visit, the same $\phi \approx m$ but very different $\Gamma$. \emph{Confinement duration} $T_\theta = |\{t \leq T : \Gamma(t) > \theta\}|$; since $\Gamma \in [0, 1)$, $\frac{1}{T}\sum_{t \leq T} \Gamma(t) = \frac{1}{T}\int_0^1 T_\theta \, d\theta$, so the mean bias of a run (\S\ref{sec:5.7}) is its confinement duration averaged over thresholds. Training on a subset $A$ for $D$ consecutive steps has \emph{dwell} $D$ and \emph{repetition count} $r = DB/|A|$.

\textbf{Timescales.} AdamW with learning rate $\eta$ and decoupled weight decay $\lambda$ weights an update made $\Delta t$ steps ago by $(1 - \eta\lambda)^{\Delta t} \leq e^{-\Delta t/\tau_{\mathrm{wd}}}$, $\tau_{\mathrm{wd}} = 1/(\eta\lambda)$ (1,000 steps in Group A, 33,333 in Group B); Adam's moments average over $\tau_m = 1/(1 - \beta_1) = 10$ and $\tau_v = 1/(1 - \beta_2) = 50$ steps. Statistics use windows of $\tau_v$, one epoch, and $\tau_{\mathrm{wd}}$.

\textbf{Transition time.} $t^*$ is the first evaluation step with validation accuracy $\geq 0.9$. A run without a crossing is right-censored at $T$ (``never'' means not within the budget), and a crossing is known only to lie in $(t^* - \Delta_{\mathrm{ev}}, t^*]$ for evaluation interval $\Delta_{\mathrm{ev}}$. The \emph{onset} of a sweep over the length of sorted stretches is the shortest stretch (smallest $K$) with $t^* \geq 2\, t^*_{\mathrm{shuf}}$, where $t^*_{\mathrm{shuf}}$ belongs to the block-shuffled stream with the same $K$ and the same optimizer settings; lower bounds from censored runs count. We use this one rule throughout (the optimizer sweeps take each setting's block-shuffled run at $K = 4$ as the reference for every $K$; a finer chunk sweep interpolates the crossing in steps; Appendix~\ref{app:E}).
\end{minipage}}

\caption{Definitions. All quantities are functions of the training step $t$, computed from the sampler's index stream and the difficulty partition $d$; none uses a model.}
\label{box:1}\label{box:defs}
\end{boxfloat}

\begin{boxfloat}[t]
\resizebox{\textwidth}{!}{\small\setlength{\tabcolsep}{3pt}\begin{tabular}{lllllll}
\toprule
Experiment & exposure & exposure grid & order & bias $\Gamma$ & size $\phi$ & $r$, $D$ \\
\midrule
Global sort vs.\ shuffle (\S\ref{sec:5.1}) & F$^a$ & end of run & \textbf{V} (global) & V & V & V \\
Epoch sort vs.\ shuffle (\S\ref{sec:5.2}) & F & every epoch & \textbf{V} (within epoch) & F$^c$ & F$^c$ & F (once per epoch) \\
Block sort, $K$ epochs per block (\S\ref{sec:5.3}) & F$^a$ & every block & sorted & \textbf{V} ($K$) & V ($K$) & V ($K$) \\
Random level order, $K$ epochs per block (\S\ref{sec:5.3}) & F$^a$ & every block & levels shuffled & \textbf{V} ($K$) & V ($K$) & V ($K$) \\
Chunk sort, $s$ steps per chunk (\S\ref{sec:5.3}) & F & every chunk$^b$ & sorted within chunks & \textbf{V} ($s$) & V ($s$) & V ($s$) \\
Optimizer $\times$ stretch length (\S\ref{sec:5.3}) & \multicolumn{6}{l}{sorted streams as above; only $\beta_1$, $\beta_2$, $\lambda$ or $\eta$ (at fixed $\eta\lambda$) varies} \\
Subsets of size $m$, dwell $D$ (\S\ref{sec:5.4}) & F$^b$ & every cycle & random visit order & V & \textbf{V} ($m$) & \textbf{V} ($m$, $D$) \\
Random vs.\ difficulty subsets, same $m$, $D$ (\S\ref{sec:5.4}) & F$^b$ & every cycle & same visit rule & \textbf{V} & F & F \\
Each batch repeated $k$ times (\S\ref{sec:5.4}) & F$^a$ & end of run & shuffled & F ($\approx 0$) & F$^e$ & \textbf{V} ($r = D = k$) \\
Random 5\% subsets, batch size $B$ (\S\ref{sec:5.4}) & F$^b$ & every cycle & random visit order & F ($\approx 0$) & F & \textbf{V} ($r$ vs.\ $D$) \\
Replay fraction $\rho$, from all or seen (\S\ref{sec:5.5}) & F$^{a,d}$ & end of run & sorted part fixed & \textbf{V} ($\rho$) & V ($\rho$) & sorted part fixed \\
Budget $3T$; switch to shuffled after $T$ (\S\ref{sec:5.6}) & V & -- & sorted, then shuffled & \textbf{V} (duration) & V & V \\
Difficulty metric (\S\ref{sec:5.8}) & as scheme & as scheme & \textbf{V} (grouping) & V & as scheme & V \\
Pacing law of a growing pool (\S\ref{sec:5.8}) & V & -- & random in pool & \textbf{V} & V & V \\
Random-admission pool; random fraction (\S\ref{sec:5.8}) & V & -- & random in pool & F ($\approx 0$) & \textbf{V} & V \\
\bottomrule
\end{tabular}}

\caption{What each experiment holds fixed (F) and varies (V); bold: the variable under test. Exposure grid: the steps at which every example's exposure $n_i$ is equal. Bias $\Gamma$ and size $\phi$: Box~\ref{box:1}. $r$: repetitions of each example per visit; $D$: dwell, the steps spent on one subset per visit. Data and model are fixed throughout, the optimizer except in its own row. $^a$Exact in Group B, up to a truncated tail in Group A. $^b$Within one copy at every cycle (or chunk) boundary. $^c$For windows longer than one epoch ($^ek$ epochs). $^d$Approximate for seen-only replay.}
\label{box:2}
\end{boxfloat}

%% file: sections/03_related.tex
\section{Related Work}\label{sec:3}

\textbf{Grokking and training-set size.} Work since \citet{power2022grokking} has studied circuits and progress measures \citep{nanda2023progress,varma2023explaining}, weight norms and loss geometry \citep{liu2023omnigrok,thilak2022slingshot}, hidden progress \citep{barak2022hidden}, the lazy-to-rich transition \citep{kumar2024grokking}, implicit bias \citep{lyu2024dichotomy}, numerical stability \citep{prieto2025grokking} and multi-hop QA \citep{abramov2025grokking}; we vary only how a fixed dataset is presented. Grokking time diverges as the training set shrinks toward a critical size \citep{power2022grokking,liu2022towards}, partial coverage of the input distribution has been argued to drive delayed generalization \citep{carvalho2025grokking}, and a multi-seed study finds the transition gated by training-set coverage \citep{ootani2026grokking}. Our size effect has a precedent in \citet{varma2023explaining}: below a critical dataset size memorization is the more efficient solution, and a network that has grokked ``ungrokks'' when trained further on a much smaller subset. \citet{liu2022towards} also map grokking onto phases over learning rate and weight decay, among them a confusion phase in which even the training set is not fit.

\textbf{Curricula, pacing and ordering.} Curriculum learning \citep{bengio2009curriculum,soviany2022curriculum} is usually studied as a speed or accuracy heuristic. On standard benchmarks most of its benefit comes from the growing dataset size rather than from the ordering \citep{wu2021curricula}, and for LLM mathematical reasoning no direction is universally best \citep{jia2026curriculum}. \citet{wang2022survey} describe a curriculum as a difficulty measurer plus a training scheduler, continuous (linear, root or geometric pacing; \citealp{platanios2019competence}) or discrete, such as Baby Step \citep{spitkovsky2010baby} and One-Pass; \citet{hacohen2019power} find staircase pacing functions comparable. Our growing pool is linear pacing, staged on tasks with few difficulty levels, and the global sort is a One-Pass schedule at matched exposure. At much sparser data than ours, a fixed, structured ordering repeated every epoch can make modular addition generalize where shuffled training does not \citep{ledoux2026order}; in the regime where grokking is usually studied, order acts through the support it creates, and both effects can hold at once.

\textbf{Order within epochs, repetition and support.} Random reshuffling converges faster than sampling with replacement \citep{gurbuzbalaban2021why,mishchenko2020random}, permutations chosen by online gradient balancing improve on it \citep{lu2022grab}, and a block-level partial shuffle keeps a comparable rate \citep{xu2022corgipile}; These schemes visit every example in each epoch, the regime of our epoch-sort control, where order has small effects; our global and block sorts withhold most of the data for long stretches. Order chosen against the model can slow or reset training without changing any data \citep{shumailov2021manipulating}. Repeating a small fraction of the data many times can hurt language models \citep{hernandez2022scaling}, while on GCD and modular multiplication small sets of repeated examples beat larger sets of single-use ones at a fixed budget \citep{charton2024emergent}. For two-layer networks, a second gradient step on the same batch, or on the same sample, breaks the barriers of single-pass SGD \citep{dandi2024benefits,arnaboldi2024repetita}. In all of these every new batch comes from the full distribution; our variable is which examples enter the gradient within a window, and \S\ref{sec:5.4} varies immediate reuse at full support and repetition at a fixed subset size.

\textbf{Non-stationary training.} A sorted stream is non-stationary, and continual learning shows that such streams cause forgetting \citep{mccloskey1989catastrophic,kirkpatrick2017overcoming}. Our question is whether a generalizing solution forms at all while the support is narrow. \S\ref{sec:5.5} separates the two by replaying either examples from the whole training set or only those already seen.

%% file: sections/04_setup.tex
\section{Setup}\label{sec:4}

\textbf{Tasks and models.} Six algorithmic tasks at two scales. Group A (2-layer transformer, $d = 128$): addition and multiplication modulo 97, and $S_5$ permutation composition; 9,409--14,400 pairs, 50/50 train/validation. Group B (4-layer transformer, $d = 256$): 4-digit addition, length-8 sorting, and GCD over $[1, 1000]$; 50,000 examples, 80/20. Both use AdamW (learning rate $10^{-3}$ / $3 \times 10^{-4}$, weight decay 1.0 / 0.1, batch 512 / 256) for 100K / 50K steps. Difficulty is task-specific: $\max(a, b)$ for modular arithmetic, the number of non-fixed points of the composed permutation for $S_5$ (a function of the label; \S\ref{sec:5.8} adds input-side metrics), carries for addition, inversions for sorting, and Euclidean steps for GCD (Appendix~\ref{app:B}).

\textbf{Transition time.} $t^*$ is the first evaluation step at which a run's validation accuracy reaches 0.9, the same threshold for every scheme and task in Groups A and B; Appendix~\ref{app:I} repeats the main tables at 0.5, 0.7 and 0.99. ``Never'' means not within the step budget; such runs are right-censored (Box~\ref{box:1}). New runs evaluate every 25 steps (exceptions in Appendix~\ref{app:A}), runs carried over from the submitted version every 250 steps. Tables report geometric means over seeds and ratios to the matched shuffled control. All 2,513 new runs are complete (Appendix~\ref{app:A}).

\textbf{Grokking and fast learning.} We call $t^*$ the transition time and reserve ``grokking'' for runs that fit the training set first. Group A shuffled runs do, though mildly: on the modular tasks they fit it by step 500, and $t^*$ follows only 2.0--2.4 times later. \emph{Group B is fast learning, not grokking in the strict sense:} its shuffled runs cross 0.9 validation accuracy before their training accuracy reaches 0.99 (Table~\ref{tab:83}). What moves $t^*$ is the same question in both groups.

\input{tables/tab_main_t2}

\textbf{Presentation schemes.} All schemes use the same data, model, optimizer and step budget.
\begin{itemize}
\item \textbf{Growing pool} (the usual curriculum): at progress $f = t/T$, sample uniformly from the easiest (or hardest) $0.1 + 0.9f$ quantile of difficulty. Examples tied at the threshold are included, so on tasks with few difficulty levels the pool grows in stages and starts above 10\% (Table~\ref{tab:89}).
\item \textbf{Global sort, matched exposure:} tile the training set to the full step budget so every example appears equally often,\footnote{The tiled multiset is truncated to the $TB$ slots of the budget. In Group B nothing is dropped and every example appears exactly 320 times. In Group A, 3,040 of 51.2M slots are dropped on mod-97 (6,400 on $S_5$); every example but one stays within 0.4\% of 10,885 copies on mod-97.} then sort the whole multiset once by difficulty (ascending or descending, ties broken at random) and draw sequential batches. The shuffled control applies a random permutation to the same multiset.
\item \textbf{Epoch sort, matched prefix:} each epoch is one full pass over the dataset, in one fixed sorted order that is the same in every epoch (ties broken once per run), or freshly shuffled. Exposure is equal at every epoch boundary.
\end{itemize}
The new schemes of \S\ref{sec:5.3}--\ref{sec:5.8} change only the sampler; Box~\ref{box:2} and Appendix~\ref{app:B} define them.

%% file: tables/tab_main_t2.tex
\begin{table}[t]
\centering
\small
\caption{Matched exposure: $t^*$ (val.\ acc.\ $\geq 0.9$; geometric mean over 5 seeds) when every example is seen equally often and only the order differs. In parentheses: ratio to shuffled. ``never'': no seed crossed within the budget (right-censored); $\geq$: lower bound.}
\label{tab:t2}\label{tab:1}
\begin{tabular}{lrrr}
\toprule
Task & Shuffled & Sorted easy$\to$hard & Sorted hard$\to$easy \\
\midrule
mod-97 addition & 1{,}123 & never ($\geq$89$\times$) & never ($\geq$89$\times$) \\
mod-97 multiplication & 1{,}088 & never ($\geq$92$\times$) & never ($\geq$92$\times$) \\
S5 composition & 5{,}108 & never ($\geq$20$\times$) & never ($\geq$20$\times$) \\
4-digit addition & 568 & never ($\geq$88$\times$) & never ($\geq$88$\times$) \\
sort-8 & 570 & 4{,}520 (7.9$\times$) & 4{,}278 (7.5$\times$) \\
GCD & 434 & 12{,}125 (28$\times$) & 26{,}413 (61$\times$) \\
\bottomrule
\end{tabular}
\end{table}

%% file: sections/05_results.tex
\section{Results}\label{sec:5}

\subsection{Matched exposure: exposure counts are not the cause}\label{sec:5.1}

With every example seen equally often, a difficulty sort still prevents the transition within the budget on four of the six tasks. Table~\ref{tab:1} holds per-example exposure equal across arms (exactly in Group B, up to a truncated tail in Group A; \S\ref{sec:4}) and varies only the sequence. Every shuffled run reaches the transition, while no sorted seed of the two modular tasks, $S_5$ or 4-digit addition crosses 0.9 within the budget, in either direction; on sort-8 and GCD the sort delays the transition 7.5--61$\times$. A stratified log-rank test rejects equal survival of the sorted and shuffled arms ($p$ $<$0.001; Appendix~\ref{app:D}). Not crossing 0.9 does not always mean chance accuracy: sorted 4-digit addition peaks at 0.89 (Table~\ref{tab:44}). Per difficulty level, the sorted mod-97 addition and $S_5$ models generalize only within the levels the stream has shown in the last 1,000 steps (Figure~\ref{fig:5} in Appendix~\ref{app:D}). Because exposure is equal in all arms, the delay cannot come from exposure counts; but a global sort equalizes exposure over the run, not over each stretch of it.

\subsection{Matched prefix: fine-grained order is not the cause}\label{sec:5.2}

When every epoch is one full pass over the data, sorting within it costs little. Table~\ref{tab:2} varies only the order within each epoch, on all six tasks, and the orders-of-magnitude effect disappears. On the three Group A tasks epoch-sorted runs stay within 0.87--1.3$\times$ of shuffled ones, and sort-8 is unchanged. A residual remains on GCD (1.3$\times$) and on 4-digit addition (up to 1.9$\times$), whose 156-step epochs are longer than the sorted stretches that already delay mod-97 addition (\S\ref{sec:5.3}). Epoch length alone does not explain it: sort-8 has the same epochs and shows no residual, and it is also the task on which sorted blocks start to delay the transition last; GCD sorted by its label is an exception (\S\ref{sec:5.8}). What separates the global sort from the epoch sort is not the order within any stretch, which is sorted in both, but whether each stretch covers the whole difficulty range.

\subsection{Block length: a dose response at fixed exposure}\label{sec:5.3}

At fixed exposure the delay grows with the length of the sorted stretches on every task, and on mod-97 addition it sets in at stretches of about 22 steps. Sorting within blocks of $K$ epochs interpolates between the epoch sort ($K = 1$) and the global sort: each block holds every example exactly $K$ times, sorted by difficulty, so exposure is equal at every block boundary while the duration $KE$ of each sorted stretch grows. We sweep $K$ on all six tasks in both directions, with two exposure-matched controls: blocks shuffled inside, and blocks whose levels come in random order.

\input{tables/tab_main_t3}

\begin{figure}[t]
\centering
\includegraphics[width=0.55\textwidth]{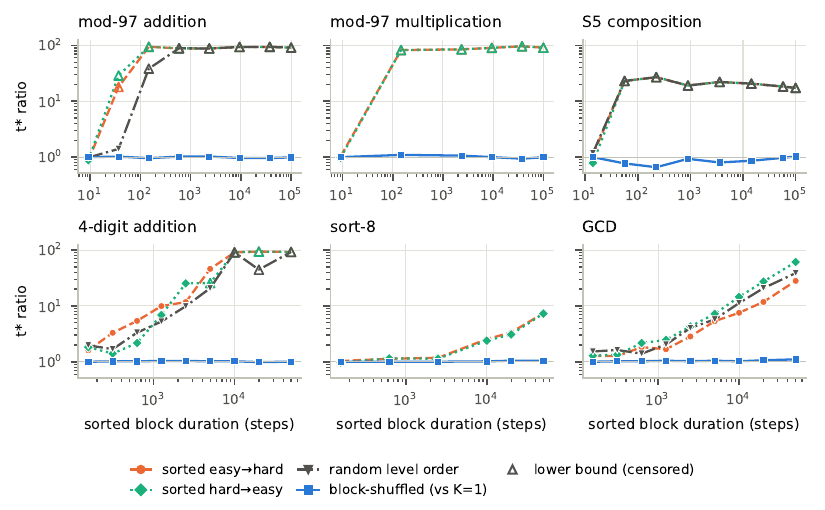}
\vspace{0pt}
\caption{Dose response in the length of sorted blocks at fixed exposure. $t^*$ of block-sorted streams relative to block-shuffled streams with the same $K$, against the block duration $KE$ in steps (block-shuffled streams: relative to $K = 1$). Triangles: lower bounds from runs censored at the budget. Sorted blocks delay the transition in both directions and with random level order; shuffled blocks stay within 1.1$\times$, although their trends in $K$ are significant on GCD and sort-8 (Appendix~\ref{app:E}).}
\label{fig:2}
\end{figure}

On every task $t^*$ rises with $K$ (Figure~\ref{fig:2}, Table~\ref{tab:3}; trend tests in Appendix~\ref{app:E}), while block-shuffled streams stay within 1.1$\times$ of $K = 1$. Random level order delays the transition too, so a monotone easy-to-hard direction is not needed for the delay. On mod-97 addition the onset (Box~\ref{box:1}) on the block grid is $K = 3$, sorted stretches of 18--28 steps. A finer sweep, which sorts chunks of $s$ steps inside shuffled epochs with five seeds, places the $2\times$ crossing at 22.3 steps (95\% bootstrap interval 21.3--24.5; Appendix~\ref{app:E}). That is well below the 100 to 3,000 steps we had predicted from the windows of Adam's second moment and of weight decay. In Group B, whose epochs last 156 steps, the onset differs between tasks and directions (Table~\ref{tab:3}).

\textbf{Optimizer settings.} A hypothesis formed after the first block-length runs was that a sorted stretch hurts once it outlasts Adam's momentum memory $\tau_m = 1/(1 - \beta_1)$, 10 steps at our default. We repeated the mod-97 sweep with $\tau_m$ from 2 to 200 steps (Appendix~\ref{app:E}): the onset stays at $K = 3$ for every $\beta_1$ from 0.5 to 0.995, which refutes the hypothesis, although $\beta_1$ changes the size of the delay at $K = 3$. Of the two $\beta_2$ settings tried instead of 0.98, $\beta_2 = 0.999$ moves it to $K = 4$; $\beta_2 = 0.9$ leaves it at $K = 3$. Weight decay moves the onset more (Appendix~\ref{app:I}): on mod-97 addition the shortest harmful stretch shrinks from 37 steps at $\lambda = 0.3$ to 6 at $\lambda = 3$; in the weight-decay sweep on mod-97 multiplication it is 74 steps at $\lambda = 1$ and more than 147 at $\lambda = 0.3$. At $\lambda = 3$ even the epoch sort fails in 2 of 3 seeds, which do not fit their training set either (possibly the confusion phase of \citet{liu2022towards}). Changing the learning rate at fixed $\eta\lambda$, and so at fixed $\tau_{\mathrm{wd}}$, also moves the onset (Appendix~\ref{app:I}), so their product does not set it alone. Decay within a stretch is small: over 28 steps AdamW multiplies the weights by $(1 - \eta\lambda)^{28} \approx 0.97$ (Proposition~\ref{prop:3}). If $\lambda$ sets the window, it acts through the state it maintains, such as the weight norm or Adam's relative step size, which we did not measure.

\begin{table}[t]
\caption{Block length at fixed exposure. Onset: the smallest $K$ (epochs per sorted block) at which $t^*$ is at least twice that of the block-shuffled stream with the same $K$ and optimizer settings (lower bounds count); in parentheses, the block durations in steps between which it lies. Mod-97 addition easy$\to$hard includes the momentum sweep's default runs at $K = 2, 3, 8$, and multiplication easy$\to$hard the $\lambda = 1$ runs of the weight-decay sweep on multiplication. Whole run: the global sort relative to block-shuffled with the same $K$. Last column: largest ratio of a block-shuffled stream to $K = 1$ (no-delay control). Every cell, trend test and bootstrap interval of the onset $K$: Appendix~\ref{app:E}.}
\label{tab:3}\label{tab:blockmain}
\resizebox{\textwidth}{!}{\small\setlength{\tabcolsep}{3.5pt}\begin{tabular}{lrccccc}
\toprule
 & & \multicolumn{3}{c}{Onset $K$ (block duration in steps)} & & Block-shuffled, \\
\cmidrule{3-5}
Task & $E$ & easy$\to$hard & hard$\to$easy & random level order & Whole run & max over $K$ \\
\midrule
mod-97 addition & 9.2 & 3 (18--28) & 4 (9--37) & 16 (37--147) & $\geq$92$\times$ & 1.0$\times$ \\
mod-97 multiplication & 9.2 & 8 (37--74) & 16 (9--147) & -- & $\geq$91$\times$ & 1.1$\times$ \\
$S_5$ composition & 14.1 & 4 (14--56) & 4 (14--56) & 4 (14--56) & $\geq$17$\times$ & 1.0$\times$ \\
4-digit addition & 156 & 2 (156--312) & 4 (312--625) & 4 (312--625) & $\geq$92$\times$ & 1.0$\times$ \\
sort-8 & 156 & 64 (2,500--10,000) & 64 (2,500--10,000) & -- & 7.3$\times$ & 1.0$\times$ \\
GCD & 156 & 16 (1,250--2,500) & 4 (312--625) & 8 (625--1,250) & 41$\times$ & 1.1$\times$ \\
\bottomrule
\end{tabular}}
\end{table}

\subsection{Size or bias of the support: random versus difficulty-selected subsets}\label{sec:5.4}

Both the size and the bias of the support matter: small random subsets delay the transition when held long enough, and difficulty selection adds to the delay. We split the training set into disjoint subsets, each holding a fraction $m$ of it, at random or contiguous in difficulty, and train on one subset at a time for $D$ steps (the dwell), visiting subsets in random order. At equal $(m, D)$ the two arms match in size, dwell, repetition count $r = DB/(mN)$, within-visit order and total exposure, and differ in bias and, as Limitation (2) notes, in gradient autocorrelation. We use $m$ from 0.05 to 0.5 and $D$ from 10 to 5,000 steps on mod-97 addition and GCD (Figure~\ref{fig:7} in Appendix~\ref{app:F}).

\emph{Size:} random subsets that are small and held long delay the transition with no bias at all; on mod-97 addition, subsets of 10\% held for 1,000 steps cross within the budget in only 1 of 3 seeds. \emph{Bias:} in each of the 26 cells where either arm crosses, difficulty slices are at least as slow as random subsets. With three seeds no single cell is significant, but the pooled seed-paired ratio is 2.7$\times$ (95\% CI 2.2--3.7) on mod-97 addition, a lower bound, and 1.4$\times$ (1.2--1.6) on GCD. We had expected the bias effect to be clearest on GCD, whose difficulty levels are large; it is larger on mod-97 addition.

\textbf{Dwell or repetition.} In these subsets $r$ grows with $D$ at fixed $m$. To separate the two on mod-97 addition, we hold $m = 0.05$ and vary the batch size $B$ at $D \in \{5, 10, 20\}$ steps, so that equal $r$ occurs at different $D$ (Appendix~\ref{app:F}). Subsets held 5 steps cost at most 1.85$\times$ up to $r = 21.8$, while subsets held 10 or 20 steps delay the transition at least 34.8$\times$ from $r = 10.9$ on: on mod-97 addition, at this subset size, the dwell decides, not the repetition count. On GCD, where we had predicted a harmful dwell of hundreds of steps, every tested cell ($D$ from 100 to 1,000 steps) delays the transition, by 2.6$\times$ to 78$\times$, so this comparison cannot be made there, and post hoc the repetition count orders the delays at least as well as the dwell (Appendix~\ref{app:F}). We therefore claim the dwell result for mod-97 addition only.

\textbf{Immediate reuse at full support.} Repeating every batch of a shuffled, exposure-equal stream $k \leq 16$ times in a row, on mod-97 addition, GCD and $S_5$, never blocks the transition, so immediate reuse alone does not reproduce the block of a sorted stream; $k = 2$ gives each batch the second gradient step that \citet{dandi2024benefits} analyse. On GCD $t^*$ rises with $k$, to 6.8$\times$ at $k = 16$, but less than $k$-fold; on mod-97 addition and $S_5$ it does not rise (Table~\ref{tab:34}). Counted in distinct batches, reuse thus speeds the transition, as \citet{dandi2024benefits} and \citet{arnaboldi2024repetita} would predict, largely because $t^*$ in steps hardly moves (Appendix~\ref{app:F}).

\subsection{Replay: the whole training set restores the transition early, seen examples only late}\label{sec:5.5}

Replay from the whole training set restores the transition early and in a graded way; replay of examples already seen restores it only late. In every batch of a global sort we replace a fraction $\rho$ (0.5\% to 25\%) of the slots by examples from a shuffled, exposure-equal pass over the whole training set, so exposure is unchanged; a second arm replays only examples the sort has already shown, which is experience replay against forgetting. We use the four tasks where the global sort blocks the transition.

\begin{figure}[t]
\centering
\includegraphics[width=0.62\textwidth]{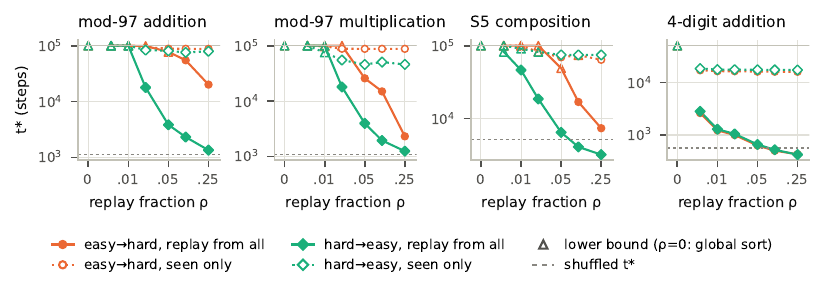}
\vspace{0pt}
\caption{Replay inside a global sort at unchanged exposure: $t^*$ against the replay fraction $\rho$, replaying from all examples (filled) or only from examples already seen (open). Dotted: shuffled $t^*$; triangles at $\rho = 0$: the global sort, a lower bound.}
\label{fig:3}
\end{figure}

Replay from all examples restores the transition in every task--direction cell, and $t^*$ falls as $\rho$ grows (Figure~\ref{fig:3}). The smallest $\rho$ at which every seed crosses ranges from 0.5\% to 10\% across cells; we had predicted that $\rho \leq 5\%$ suffices, which holds in 6 of the 8 cells (Table~\ref{tab:41}). Easy$\to$hard mod-97 addition, whose effective support is the smaller one (Appendix~\ref{app:F}), stays the slowest, at 18$\times$ the shuffled $t^*$ even at $\rho = 25\%$. Replay of seen examples also restores the transition in every cell, but late, at least 12.5$\times$ the shuffled $t^*$: by then the sort has shown 31\% to 89\% of the training set. Where the censoring-aware intervals of the two arms determine their order, replay from all examples is faster in 32 of 33 pairs (Appendix~\ref{app:F}). Keeping already-seen examples in the support, as replay against forgetting does, thus restores the transition only late; representative support restores it early.

\subsection{Censoring: longer budgets and a switch to shuffled data}\label{sec:5.6}

A three times longer sort does not rescue the ``never'' arms of Table~\ref{tab:1}, but a switch to shuffled data rescues almost all of them. First, after the budget $T$ we switch each of these streams to shuffled epochs: 22 of the 24 switched runs then reach the transition, in a median of 0.62$\times$ the shuffled $t^*$; the other two, one seed in each hard$\to$easy modular arm, stay below 0.9 for a further $T$ steps. The slowest recovery, 40,450 steps on hard$\to$easy mod-97 multiplication, is far longer than training from scratch, so a sorted phase can leave the network harder to move than a fresh initialization (Appendix~\ref{app:G}). Second, we rebuild the global sort over $3T$, which holds each difficulty level three times as long; no run crosses 0.9 within $3T$. This test is weaker than the switch, since holding each level longer also narrows the support of every window. At the end of the budget most censored runs do not fit the full training set either (median final training accuracy 0.09 over censored cells; Appendix~\ref{app:G}), so for most of them the delay is not memorization without generalization.

\subsection{One statistic of the data stream ranks transition times}\label{sec:5.7}

The difficulty bias of the recent stream ranks the transition times of held-out schemes better than statistics of the gradients do. A log-normal accelerated-failure-time model with task intercepts and one statistic of a run's index stream is fitted to all scheme families but one and predicts the held-out family; we score these predictions by Harrell's concordance $C$ within each task, over 1,997 runs in 9 families (Appendix~\ref{app:H}). Runs with non-default optimizer settings are left out, so the model is not tested across optimizer settings. Our primary statistic is the mean support bias $\Gamma$ on difficulty deciles (Box~\ref{box:1}). Over $\tau_{\mathrm{wd}}$, the window we had named before the runs, it ranks the held-out runs with $C = 0.65$ (95\% CI 0.62--0.67); over one epoch, a window we chose after the block-length runs had located the onset, $C = 0.72$ (0.69--0.74). $\Gamma$ measures bias and cannot see size: random 5\% subsets held 10 steps have $\Gamma = 0.046$ and never cross. A size statistic, the mean coverage deficit $1 - \operatorname{cov} / \operatorname{cov}_{\mathrm{shuf}}$ over one epoch, does better ($C = 0.77$), but it is the best of 15 candidates chosen after scoring, so its $C$ is optimistic. Two baselines do worse: the log length of the longest sorted stretch and task intercepts alone (Appendix~\ref{app:H}).

\textbf{Gradient statistics.} A narrow window also makes recent gradients alike. In 3,000-step replicas of 39 arms (two seeds each), we logged the cosine between minibatch gradients 1 and 8 steps apart, at no longer lags. Both cosines rise with confinement, but they can disagree with the outcome: in the mod-97 block sweep, $K = 1$ and $K = 4$ have nearly the same cosines (lag 1: 0.40 and 0.37) but very different $\Gamma$, and only $K = 1$ crosses in these seeds; repeating each batch 16 times raises the lag-1 cosine above that of 16-epoch blocks yet costs only 1.2--1.3$\times$. Held out by family, $\Gamma$ ranks these runs better than the lag-1 cosine (0.73 against 0.57), though each adds to the other in sample (Appendix~\ref{app:H}). In a separate set of replicas (34 arms on mod-97 addition and GCD) we had also predicted that, in harmful arms, an average of recent gradients aligns less with the full-training-set gradient at timescales of 8 to 64 steps; it does not, and at 8 to 16 steps it aligns more. At the timescale we had fixed in advance, alignment ranks held-out runs with $C = 0.44$, against 0.77 for $\Gamma$ on the same runs, and adds little to $\Gamma$ (Appendix~\ref{app:H}). The support effect is thus not reducible to how well recent gradients align with the full-data gradient, nor to their autocorrelation.

\subsection{Robustness and growing pools}\label{sec:5.8}

The block of a global sort holds under other difficulty keys and thresholds, and growing pools are not explained by the size of the pool they reach.

\textbf{Difficulty metric.} We repeat both sorts with one to three alternative structured keys per task and with a key that permutes the difficulty values across examples, including input-side keys for $S_5$, whose main metric is a function of the label (Appendix~\ref{app:I}). The global sort delays the transition at least $2\times$ in 24/26 cells with a structured key, and on $S_5$ the input-side keys also block it or strongly delay it, so the $S_5$ result is not only class-incremental learning. Missing input tokens are not needed for the block: sorted by its label, every level of mod-97 addition holds most operand tokens, and the global sort still blocks the transition, as it does under the permuted key, which makes every level a random subset. The epoch sort stays within $1.5\times$ of shuffled in 18 of 26 cells with a structured key and in all 12 with the permuted key. The largest exception is GCD sorted by its label, where one class fills about 60\% of every epoch and even the epoch sort costs $\geq$128$\times$.

\textbf{Pacing.} Before the new runs, we predicted from the linear-pacing runs the transition times of square-root, quadratic and exponential pacing on mod-97 addition at threshold 0.7, assuming that the pool fraction at the transition does not depend on the pacing law (Table~\ref{tab:59}). Quadratic and exponential pacing match within 2\% in both directions; square-root pacing crosses earlier than predicted, by 9\% easy-first and 28\% hard-first. Staged schedules cross shortly after the first stage whose pool reaches that fraction in 6/8 schedules. At 0.7 the pool fraction at the transition varies little across the five rank-based laws on mod-97 addition and GCD (Appendix~\ref{app:I} also gives it at 0.9), but on GCD the pool content at the transition depends on the pacing law (Appendix~\ref{app:Q.4}). $S_5$ is an exception we cannot explain: hard-first, six of the 8 schedules never reach 0.7, among them a pool that is full from $T/2$ on.

\textbf{Growing pools: size, bias and history.} A pool that admits examples in random order at the same pacing has the size of a difficulty pool without its bias; we had predicted that it would delay the transition less. On GCD it does so hard-first, where difficulty bias multiplies the delay by a further 2.8$\times$, but easy-first it delays as much as the difficulty pool. On mod-97 addition random admission costs no less than difficulty admission in either direction, so there bias adds nothing (Table~\ref{tab:9}). Fresh uniform runs on a fixed random fraction of the mod-97 training set cross within the budget from a fraction of 0.4 up, whereas difficulty pools cross only once they hold 76\% (hard-first) to 90\% (easy-first) of the set, after holding at least half of it for tens of thousands of steps (Appendix~\ref{app:C}). On mod-97 addition a growing pool thus needs a far larger share of the data than a fresh random subset, and its history, not its bias, raises that share.

\textbf{Thresholds.} From 0.5 to 0.99 the global sort is at least 5.2$\times$ slower than shuffled in every comparable cell, or never crosses; the epoch sort stays within 0.86--1.4$\times$ of shuffled in Group A and reaches 3.9$\times$ in Group B at some threshold (Appendix~\ref{app:I}).

%% file: tables/tab_main_t3.tex
\begin{table}[t]
\centering
\small
\caption{Matched prefix: every epoch contains the full dataset once; only the within-epoch order varies. $t^*$ (geometric mean, 5 seeds, evaluation every 25 steps); in parentheses: ratio to shuffled per epoch.}
\label{tab:t3}\label{tab:2}
\begin{tabular}{lrrrr}
\toprule
Task & Epoch (steps) & Shuffled & Easy$\to$hard & Hard$\to$easy \\
\midrule
mod-97 addition & 9.2 & 1{,}005 & 988 (0.98$\times$) & 983 (0.98$\times$) \\
mod-97 multiplication & 9.2 & 1{,}054 & 1{,}081 (1.0$\times$) & 1{,}050 (1.0$\times$) \\
S5 composition & 14.1 & 5{,}070 & 6{,}349 (1.3$\times$) & 4{,}432 (0.87$\times$) \\
4-digit addition & 156 & 561 & 1{,}088 (1.9$\times$) & 963 (1.7$\times$) \\
sort-8 & 156 & 559 & 569 (1.0$\times$) & 565 (1.0$\times$) \\
GCD & 156 & 390 & 515 (1.3$\times$) & 488 (1.3$\times$) \\
\bottomrule
\end{tabular}
\end{table}

%% file: sections/06_discussion.tex
\section{Discussion and Limitations}\label{sec:6}

\textbf{What a curriculum does to grokking.} A curriculum controls how long the optimizer trains on an unrepresentative slice of the data. How long is too long depends on weight decay and the learning rate, not on Adam's first-moment timescale (\S\ref{sec:5.3}). The size and the bias of the slice both matter, and on mod-97 addition so does how long each slice is held (\S\ref{sec:5.4}); a growing pool's history adds to its size (\S\ref{sec:5.8}). Neither the autocorrelation of recent gradients nor their alignment with the full-data gradient ranks transition times as well as the support bias (\S\ref{sec:5.7}). The direction of the curriculum matters mostly through the support it creates; of the asymmetries that remain, the support statistics explain the one of replay on mod-97 addition (\S\ref{sec:5.5}) but not the slower hard$\to$easy global sort on GCD (Appendix~\ref{app:F}). The parameter norm, the only weight-space measure in the new runs, is smaller under confinement than in shuffled runs at their transition, against what we had predicted (Appendix~\ref{app:J}). Beyond it, we do not measure the model-internal mechanism.

\textbf{Practical rule.} Keep the recent support close to that of a shuffled stream: avoid contiguous stretches of training confined to a narrow slice of any task-relevant key (difficulty, label or another grouping). In our settings sorted stretches start to hurt between about 22 steps (mod-97 addition) and 147 steps in Group A at $\lambda = 1$, and between 312 and 10,000 steps in Group B at $\lambda = 0.1$ (Table~\ref{tab:3}); stronger weight decay shortens them, and on mod-97 addition random 5\% subsets hurt from a 10-step dwell; these thresholds are specific to our settings. An epoch is not a safe unit: on GCD sorted by its label even the epoch sort fails (\S\ref{sec:5.8}). With our main keys and default weight decay, a curriculum applied within epochs costs at most 1.9$\times$ (Table~\ref{tab:2}), and replaying uniformly drawn examples removes much of the delay of a global ordering (\S\ref{sec:5.5}).

\textbf{Alternative explanations.} Equal \emph{exposure counts} (\S\ref{sec:5.1}--\ref{sec:5.5}), \emph{fine-grained order} (\S\ref{sec:5.2}), \emph{a monotone direction} (\S\ref{sec:5.3}, \S\ref{sec:5.4}), \emph{forgetting} (\S\ref{sec:5.5}), \emph{Adam's first moment} (\S\ref{sec:5.3}), \emph{immediate reuse} at full support (\S\ref{sec:5.4}), \emph{missing input tokens} and \emph{a particular difficulty metric} (\S\ref{sec:5.8}) do not explain the delays; \emph{gradient autocorrelation} and \emph{alignment with the full-data gradient} carry less information than the support bias (\S\ref{sec:5.7}).

\textbf{Limitations.} (1) A longer budget and the switch to shuffled data (\S\ref{sec:5.6}) move the censoring point but cannot exclude a later transition. (2) Matched dwell does not match gradient autocorrelation, because a difficulty slice is more uniform than a random subset of the same size; the two are not fully separated, and we logged gradient cosines at lags of at most 8 steps (\S\ref{sec:5.7}). (3) All controlled results use small transformers trained from scratch on algorithmic tasks. (4) Grokking in the strict sense occurs only in Group A, and there it is mild; Group B is fast learning (\S\ref{sec:4}). (5) The main $S_5$ difficulty is defined by the label, so its global sort is also class-incremental; input-side keys also block or strongly delay it (\S\ref{sec:5.8}). (6) Cells have three or five seeds (one in the per-level logging runs, two per gradient-statistic or parameter-norm arm), and onsets are read on grids; outcomes near a threshold can flip for a minority of seeds \citep{ootani2026grokking}, as after the switch (\S\ref{sec:5.6}); Appendix~\ref{app:E} gives bootstrap intervals for the onsets. (7) The optimizer is AdamW throughout. Weight decay is varied on mod-97 addition and multiplication, and the learning rate at fixed $\eta\lambda$ on addition only; we measure how they move the harmful stretch but do not derive it. (8) The hypothesis that $\Gamma$ and $\phi$ alone determine $t^*$ fails in its simple form (Appendix~\ref{app:Q.4}): on GCD the pool content at the transition depends on the pacing law; $S_5$ hard-first pools never reach 0.7 under most pacing laws, even one that is full from $T/2$ on; $\Gamma$ and $\phi$ miss the direction asymmetries of GCD and 4-digit addition; and its direct test, two streams with the same $\Gamma$ and $\phi$ trajectories but different order, is not run.

%% file: sections/07_conclusion.tex
\section{Conclusion}\label{sec:7}

With exposure held fixed, a difficulty sort still blocks the transition on four of six tasks; when every epoch is a full pass over the data, the effect shrinks to a small residual under our main keys. At fixed exposure the delay returns as sorted stretches grow, whatever the order of levels and Adam's momentum timescale, and weight decay and the learning rate move how short a harmful stretch can be. Small random subsets held long enough delay the transition, difficulty selection adds to the delay, and on every task where the global sort blocks the transition, replay from the whole training set restores it early and replay of the examples already seen only late. These results are consistent with curricula acting on grokking through the support they create, an account of the data stream rather than of the mechanism inside the model. A curriculum is risky to the extent that it confines training to a narrow slice of the data for a sustained stretch, which at our settings means 2 to 64 epochs depending on the task, and in our runs it is harmless when every such stretch is representative.

%% file: sections/08_statements.tex
\section*{Reproducibility Statement}

The supplementary material contains all code, including the samplers that generate every index stream, per-run configurations with the md5 of each stream, per-step evaluation logs for every run new in this version, and the analysis scripts that regenerate every number, table and figure of Section~\ref{sec:5} and of the appendices from those logs. Hyperparameters are in Appendix~\ref{app:B}; the samplers are specified in the Setup, Box~\ref{box:2} and Appendix~\ref{app:B}; Appendix~\ref{app:A} lists every experiment family with its run count. Results carried over from the submitted version, whose runs mostly lack per-step logs, are confined to the appendices on split ratios, optimizer baselines, spectral analyses and pretrained transformers.

\section*{AI Use Statement}

We used AI assistants to help design and run the additional experiments in this revision, write their analysis code, and draft and edit the text. The authors directed this work, verified every reported result against the code and logs, and take full responsibility for the content.

%% file: sections/app_A.tex
\section{Experiment Inventory}
\label{app:A}

\textbf{Runs new in this version.} Table~\ref{tab:4} lists the experiment families of this version and their runs; all 2,513 runs are complete. New runs evaluate every 25 steps (the matched-exposure reruns every 250 steps until validation accuracy first reached 0.2, then every 25; the 3,000-step gradient-statistic replicas every 250 steps) and store their per-step log, their configuration and the md5 of the index stream they trained on. The codes of Table~\ref{tab:4} identify the families inside some appendix tables. Captions give the number of seeds, and the $(k/n)$ of a cell gives the seeds that crossed and the seeds run. In generated tables, ``never'' means that no seed crossed within its budget, and ``---'' a ratio that cannot be formed (for example, because the reference itself never crosses).

\begin{table}[t]
\centering
\small
\caption{Experiment families new in this version: runs finished / planned (all complete).}
\label{tab:4}
\label{tab:inventory}
\begin{tabular}{llr}
\toprule
Code & Experiment & Runs \\
\midrule
E0 & Global sort vs.\ shuffle, matched exposure (\S\ref{sec:5.1}) & 90/90 \\
E5 & Epoch sort vs.\ shuffle, matched prefix (\S\ref{sec:5.2}) & 90/90 \\
P0 & Global sort with per-level logging (Appendix~\ref{app:D}) & 18/18 \\
P1 & Block length, both directions, random level order, block-shuffled (\S\ref{sec:5.3}) & 584/584 \\
P9 & $\beta_1$, $\beta_2$ $\times$ block length (\S\ref{sec:5.3}) & 105/105 \\
P6 & Weight decay $\times$ block length (\S\ref{sec:5.3}) & 60/60 \\
WD2 & Weight decay $\times$ short sorted stretches, second round (\S\ref{sec:5.3}) & 39/39 \\
P2 & Random vs.\ difficulty subsets (\S\ref{sec:5.4}) & 198/198 \\
RU & Each batch repeated $k$ times at full support; 5\% subsets, $D = 5$ (\S\ref{sec:5.4}) & 48/48 \\
P3 & Replay from all or seen examples (\S\ref{sec:5.5}) & 288/288 \\
P8 & Global sort rebuilt over $3T$ (\S\ref{sec:5.6}) & 24/24 \\
P8 & Global sort to $T$, then shuffled (\S\ref{sec:5.6}) & 24/24 \\
GC & Gradient cosines, 3,000-step replicas (\S\ref{sec:5.7}) & 78/78 \\
P5 & Alternative difficulty metrics (\S\ref{sec:5.8}) & 228/228 \\
P4 & Pacing laws of growing pools (\S\ref{sec:5.8}) & 144/144 \\
P7 & Growing pools on all six tasks (Appendix~\ref{app:C}) & 120/120 \\
P10 & GCD data scale, growing pools (Appendix~\ref{app:K}) & 36/36 \\
S3 & Random 5\% subsets, dwell $\times$ batch size (\S\ref{sec:5.4}) & 27/27 \\
RA & Growing pools admitting examples in random order (\S\ref{sec:5.8}) & 12/12 \\
F3 & Uniform sampling on a random fraction of the training set (\S\ref{sec:5.8}) & 21/21 \\
W3a & Weight decay $\times$ block length, mod-97 multiplication (\S\ref{sec:5.3}) & 63/63 \\
W3b & Learning rate at fixed $\eta\lambda$ $\times$ block length (\S\ref{sec:5.3}) & 42/42 \\
W3c & $\beta_2$ $\times$ block length at $K \in \{2, 3\}$ (\S\ref{sec:5.3}) & 12/12 \\
N3 & Parameter-norm logging (Appendix~\ref{app:J}) & 16/16 \\
G4 & Gradient alignment with the full-data gradient, 3,000-step replicas (\S\ref{sec:5.7}) & 68/68 \\
C4 & Chunk sort on mod-97 addition, fine onset curve (\S\ref{sec:5.3}) & 45/45 \\
D4 & Random 5\% subsets of GCD, dwell $\times$ batch size (\S\ref{sec:5.4}) & 33/33 \\
\bottomrule
\end{tabular}
\end{table}

\textbf{Runs carried over from the submitted version.} The submitted release contains 415 curriculum-sweep runs and 84 exposure-control runs (51 matched-exposure, 18 prefix-matched and 15 baseline reruns) under 29 run-id prefixes; only the 84 exposure-control runs have per-step logs. (The submitted text gave 505 runs, 90 controls and 21 phases.) Every cell has at least two seeds; most have three, and the primary multi-hop curricula have five for the seed-variance analysis (Appendix~\ref{app:P.9}). A small number of runs failed on first launch because of environment or data-split issues and were re-run to completion; failed entries remain in the raw log and are excluded from every reported metric. The phases are:
\begin{itemize}[leftmargin=3pc,topsep=4pt plus 1pt minus 2pt,partopsep=1pt plus 0.5pt minus 0.5pt,itemsep=2pt plus 1pt minus 0.5pt,parsep=2pt plus 1pt minus 0.5pt]
\item A--C: primary curriculum sweeps on the three task groups.
\item D--E: spectral features on all A/B/C checkpoints (about 5 CPU-hours) and the spectral forecaster.
\item F.1--F.5: SAM, data-scale, model-depth, GrokFast and SAM-$\rho$ sweeps.
\item G.1--G.6: seed expansion, HotpotQA distractor and gold-paragraph, 355M replication, 12-layer from-scratch control.
\item H.1--H.3: 1B replication (Pythia-1B), GSM8K transfer, MuSiQue replication.
\item I.1, I.5, I.6: pre-transition spectral checkpoints, difficulty-metric ablation, MuSiQue 2-hop filtering.
\item J.1, J.2, J.4: 50-step replication, chain-alignment ablation, spectral transfer to mod-113.
\end{itemize}

%% file: sections/app_B.tex
\section{Hyperparameters and Presentation Schemes}
\label{app:B}

\textbf{Group A (2-layer transformer).} Bidirectional (unmasked) self-attention and MLP blocks; $d_{\text{model}} = 128$, 4 heads, 2 layers, dropout 0. AdamW, learning rate $10^{-3}$, weight decay 1.0, $\beta_1 = 0.9$, $\beta_2 = 0.98$. Batch 512, 100,000 steps, evaluation every 250 steps (every 25 steps in runs new in this version), gradient clipping at norm 1.0.

\textbf{Group B (4-layer transformer).} Same block structure; $d_{\text{model}} = 256$, 8 heads, 4 layers. AdamW, learning rate $3 \times 10^{-4}$, weight decay 0.1, $\beta_1 = 0.9$, $\beta_2 = 0.98$. Batch 256, 50,000 steps, evaluation every 250 steps (every 25 steps in runs new in this version), gradient clipping at norm 1.0.

\textbf{Group C (pretrained GPT-2 125M).} \texttt{openai-community/gpt2} \citep{radford2019language}, 12 layers, $d_{\text{model}} = 768$. Fine-tuned with AdamW, learning rate $5 \times 10^{-5}$, weight decay 0.01, effective batch 32 (micro-batch 8, gradient accumulation 4), 50 epochs ($\approx$40,000 steps), evaluation every 250 steps. Difficulty is the number of supporting hops plus pretrained GPT-2 log-perplexity of the full input. The transition threshold for this group is validation accuracy 0.7, since terminal accuracy plateaus near 0.85--0.90 and chance is about 0.05.

\textbf{Growing-pool curricula.} At progress $f = t/T$, the sampler draws an index batch, uniformly with replacement, from a difficulty-quantile pool that grows linearly from the easiest (easy-first) or hardest (hard-first) 10\% to the full distribution, $0.1 + 0.9f$. Every example tied at the quantile threshold is included, so on tasks with few difficulty levels the pool grows in discrete stages and starts above 10\% (Table~\ref{tab:89}). Difficulties are precomputed once per dataset. The anti-curriculum with split ratio $s$ uses the hard-first law for $f < s$ and the easy-first law for $f \geq s$; the default is $s = 0.5$. \emph{Alternating} switches between the bottom and top 50\% of difficulty in blocks of 100 steps (50 in Group B); \emph{entropy-sorted} is easy-first ordered by input-token Shannon entropy, which on mod-97 is uniform sampling because the entropy takes only two values.

\textbf{Matched-exposure (global sort).} The training set is tiled to the full step budget so every example appears the same number of times. The resulting multiset is ordered once: globally by difficulty, ascending or descending with ties broken at random, for the sorted arms, or by a single random permutation for the shuffled arm. Batches are drawn sequentially and without overlap, with no per-epoch replay. Per-example exposure over the whole run is identical across the three arms in Group~B (320 copies each) and identical up to the truncated tail of the tiled stream in Group A (\S\ref{sec:4}); only the temporal order differs.

\textbf{Prefix-matched (epoch sort).} Training is divided into epochs, each one full pass over the training set, so every example is seen exactly once per epoch and exposure is equal at every epoch boundary. Within each epoch, examples are sorted easy$\to$hard or hard$\to$easy, or shuffled. The sorted arms use one fixed sorted permutation, with ties broken once per run, so every epoch is identical; the shuffled arm draws a fresh permutation every epoch. Because $N$ is not a multiple of $B$, batch boundaries shift by $N \bmod B$ slots from one epoch to the next.

\textbf{Samplers new in this version.} Each builds the full index stream of $TB$ slots, read in sequential batches. \emph{Block sort}: blocks of $K$ consecutive epochs, each the multiset with every example exactly $K$ times, sorted by difficulty inside the block (or shuffled, for the control); $K = 1$ reproduces the epoch sort and $K$ equal to the run reproduces the global sort, bit for bit. \emph{Level-permuted sort}: the global sort with the difficulty levels visited in random order. \emph{Subsets}: the training set split into disjoint subsets of size $m$, at random or contiguous in difficulty; each visit trains on one subset for $D$ steps, subsets are visited in random order in every cycle, and per-example exposure is equal to within one copy at every cycle boundary. \emph{Replay}: in every batch, $\mathrm{round}(\rho B)$ slots come from a shuffled exposure-equal pass over the training set (or uniformly from examples already shown) and the rest follow the global sort built on the remaining slots; $\rho = 0$ reproduces the global sort. \emph{Pacing}: growing pools with linear, square-root, quadratic, exponential or staged pool fractions. \emph{Switch}: the global sort for $T_0$ steps, then shuffled epochs. \emph{Batch repetition}: a shuffled exposure-equal multiset over $\lceil T/k \rceil$ steps, each of whose batches is then repeated $k$ times in a row. \emph{Chunk sort}: shuffled epochs in which every consecutive chunk of $s$ steps is sorted by difficulty ($s = 1$ sorts inside single batches, which leaves each batch gradient unchanged). \emph{Alternative metrics}: any sampler run with another difficulty key; one key permutes the difficulty values across examples.

\textbf{Transition time.} $t^*$ is the first evaluation step at which validation accuracy reaches the threshold (0.9 for Groups A and B, 0.7 for Group C), the same for every scheme within a group; for Groups A and B, 0.5, 0.7 and 0.99 are reported as sensitivity analyses. Tables report the geometric mean of $t^*$ over seeds; when some seeds of a cell are censored, the geometric mean that counts them at the budget is a lower bound (``$\geq$''). The onset of a block sweep is the smallest $K$ at which $t^*(K)$ is at least twice the block-shuffled $t^*$ with the same $K$ and optimizer settings (lower bounds count). This is the only onset rule we use; for comparison only, Appendix~\ref{app:E} shows the $1.5\times$ rule relative to $K = 1$ of the same direction with which the onset predicted before the runs was scored. \emph{Sharpness} is the largest single-interval increase in validation accuracy along a run; values $\geq 0.20$ indicate a step-like transition and values $\leq 0.05$ gradual improvement.

%% file: sections/app_C.tex
\section{Growing-Pool Curricula: Per-Task Values}
\label{app:C}

Tables~\ref{tab:7}--\ref{tab:8} give growing-pool curricula on all six tasks at the 0.9 threshold, from new runs with per-step logs. They replace Tables 1 and 5 of the submitted version, which were computed at 0.7; the 0.7 values are listed alongside. On mod-97 addition, hard-first pools delay the transition 71$\times$ and easy-first pools 84$\times$ relative to uniform sampling, and the anti-curriculum (hard for the first half, easy for the second) 32$\times$. Growing pools barely delay sort-8 (1.1$\times$ easy-first). Counting every example tied at the quantile threshold, the pool held 90\% (easy-first) and 76\% (hard-first) of the mod-97 training set at the transition, and 43\% and 57\% on GCD. Table~\ref{tab:5} summarizes confinement and delay under the three original schemes on mod-97 addition and GCD, and Table~\ref{tab:6} gives the GCD values in both directions. The submitted Figure 2 compared the schemes with growing-pool bars at threshold 0.7 and is not reproduced.

\begin{table}[h]
\centering
\small
\caption{Confinement and delay. Confinement is the recurrence time $t_{\mathrm{rec}}$ (Definition~\ref{def:5}): how long the optimizer trains before it has again seen every difficulty level, derived from each scheme's construction. Delay is $t^*$ relative to shuffled presentation, easy-first / hard-first (epoch sort: Table~\ref{tab:2}; growing pool: Table~\ref{tab:7}; global sort: Table~\ref{tab:1}).}
\label{tab:5}
\begin{tabular}{lcccc}
\toprule
 & \multicolumn{2}{c}{Confinement} & \multicolumn{2}{c}{Delay vs.\ shuffled} \\
Scheme & mod-97 addition & GCD & mod-97 addition & GCD \\
\midrule
Epoch sort & $\approx$9 steps & $\approx$156 steps & 0.98$\times$ / 0.98$\times$ & 1.3$\times$ / 1.3$\times$ \\
Growing pool & widens over the run & widens over the run & 84$\times$ / 71$\times$ & 19$\times$ / 37$\times$ \\
Global sort & whole run & whole run & never within budget & 28$\times$ / 61$\times$ \\
\bottomrule
\end{tabular}
\end{table}

\begin{table}[h]
\centering
\small
\caption{GCD: $t^*$ under the three presentation schemes, in both directions, with each scheme's own shuffled or uniform reference (geometric means; growing pools as in Table~\ref{tab:7}).}
\label{tab:6}
\begin{tabular}{lccc}
\toprule
Scheme & Easy-first & Hard-first & Shuffled / uniform reference \\
\midrule
Epoch sort (prefix-matched) & 515 & 488 & 390 \\
Growing pool & 7,890 & 15,364 & 420 \\
Global sort (matched exposure) & 12,125 & 26,413 & 434 \\
\bottomrule
\end{tabular}
\end{table}

\input{tables/app_T1_T6_growing_pools}

\textbf{Random admission and fresh subsets.} Table~\ref{tab:9} gives growing pools that admit examples in random order (the same linear pacing with the difficulty values permuted across examples) next to the difficulty pools and uniform sampling, with the fraction of the training set in the pool at the transition. Table~\ref{tab:10} gives uniform sampling on a fixed random fraction of the mod-97 training set. The original mod-97 pools first hold half of the training set at step 43,724 (easy-first) and 43,464 (hard-first), and cross at 86,455 and 72,970 steps; a fresh run on a random half crosses after 5,443 steps.

\input{tables/app_T_random_admission}
\input{tables/app_T_training_fraction}

%% file: tables/app_T1_T6_growing_pools.tex
\begin{table}[p]
\centering
\scriptsize
\setlength{\tabcolsep}{3pt}
\caption{Growing-pool curricula (reruns with per-step logs, 5 seeds) at 0.9 and 0.7; pool = fraction of the train set in the pool at the geometric-mean t* (ties included, as the sampler builds it). (part 1 of 2)}
\label{tab:app_T1_T6_growing_pools_part1}
\label{tab:7}
\begin{tabular}{@{}p{2.2cm}p{\dimexpr(\linewidth-2.4cm)/4-2\tabcolsep\relax}p{\dimexpr(\linewidth-2.4cm)/4-2\tabcolsep\relax}p{\dimexpr(\linewidth-2.4cm)/4-2\tabcolsep\relax}p{\dimexpr(\linewidth-2.4cm)/4-2\tabcolsep\relax}@{}}
\toprule
\raggedright Task & \raggedright Schedule & \raggedright t* (0.9) & \raggedright $\times$ uniform (0.9) & \raggedright pool at t* (0.9) \tabularnewline
\midrule
\raggedright mod-97 addition & \raggedright uniform & \raggedright 1,033 (5/5) & \raggedright 1$\times$ & \raggedright --- \tabularnewline
\raggedright mod-97 addition & \raggedright easy-first pool & \raggedright 86,455 (5/5) & \raggedright 83.7$\times$ & \raggedright 0.90 \tabularnewline
\raggedright mod-97 addition & \raggedright hard-first pool & \raggedright 72,970 (5/5) & \raggedright 70.6$\times$ & \raggedright 0.76 \tabularnewline
\raggedright mod-97 addition & \raggedright anti-curriculum & \raggedright 32,568 (5/5) & \raggedright 31.5$\times$ & \raggedright 0.70 \tabularnewline
\raggedright mod-97 multiplication & \raggedright uniform & \raggedright 1,120 (5/5) & \raggedright 1$\times$ & \raggedright --- \tabularnewline
\raggedright mod-97 multiplication & \raggedright easy-first pool & \raggedright 86,445 (5/5) & \raggedright 77.2$\times$ & \raggedright 0.90 \tabularnewline
\raggedright mod-97 multiplication & \raggedright hard-first pool & \raggedright 37,090 (5/5) & \raggedright 33.1$\times$ & \raggedright 0.44 \tabularnewline
\raggedright mod-97 multiplication & \raggedright anti-curriculum & \raggedright 14,396 (5/5) & \raggedright 12.9$\times$ & \raggedright 0.36 \tabularnewline
\raggedright S5 composition & \raggedright uniform & \raggedright 4,371 (5/5) & \raggedright 1$\times$ & \raggedright --- \tabularnewline
\raggedright S5 composition & \raggedright easy-first pool & \raggedright 62,005 (5/5) & \raggedright 14.2$\times$ & \raggedright 1.00 \tabularnewline
\raggedright S5 composition & \raggedright hard-first pool & \raggedright 71,775 (5/5) & \raggedright 16.4$\times$ & \raggedright 0.91 \tabularnewline
\raggedright S5 composition & \raggedright anti-curriculum & \raggedright 35,910 (5/5) & \raggedright 8.21$\times$ & \raggedright 0.91 \tabularnewline
\raggedright 4-digit addition & \raggedright uniform & \raggedright 553 (5/5) & \raggedright 1$\times$ & \raggedright --- \tabularnewline
\raggedright 4-digit addition & \raggedright easy-first pool & \raggedright 12,120 (5/5) & \raggedright 21.9$\times$ & \raggedright 0.66 \tabularnewline
\raggedright 4-digit addition & \raggedright hard-first pool & \raggedright 13,570 (5/5) & \raggedright 24.5$\times$ & \raggedright 0.68 \tabularnewline
\raggedright 4-digit addition & \raggedright anti-curriculum & \raggedright 6,830 (5/5) & \raggedright 12.3$\times$ & \raggedright 0.68 \tabularnewline
\raggedright sort-8 & \raggedright uniform & \raggedright 570 (5/5) & \raggedright 1$\times$ & \raggedright --- \tabularnewline
\raggedright sort-8 & \raggedright easy-first pool & \raggedright 655 (5/5) & \raggedright 1.15$\times$ & \raggedright 0.14 \tabularnewline
\raggedright sort-8 & \raggedright hard-first pool & \raggedright 655 (5/5) & \raggedright 1.15$\times$ & \raggedright 0.13 \tabularnewline
\raggedright sort-8 & \raggedright anti-curriculum & \raggedright 650 (5/5) & \raggedright 1.14$\times$ & \raggedright 0.13 \tabularnewline
\raggedright GCD & \raggedright uniform & \raggedright 420 (5/5) & \raggedright 1$\times$ & \raggedright --- \tabularnewline
\raggedright GCD & \raggedright easy-first pool & \raggedright 7,890 (5/5) & \raggedright 18.8$\times$ & \raggedright 0.43 \tabularnewline
\raggedright GCD & \raggedright hard-first pool & \raggedright 15,364 (5/5) & \raggedright 36.6$\times$ & \raggedright 0.57 \tabularnewline
\raggedright GCD & \raggedright anti-curriculum & \raggedright 7,967 (5/5) & \raggedright 19$\times$ & \raggedright 0.57 \tabularnewline
\bottomrule
\end{tabular}
\end{table}

\begin{table}[p]
\centering
\scriptsize
\setlength{\tabcolsep}{3pt}
\caption{Growing-pool curricula (reruns with per-step logs, 5 seeds) at 0.9 and 0.7; pool = fraction of the train set in the pool at the geometric-mean t* (ties included, as the sampler builds it). (part 2 of 2)}
\label{tab:app_T1_T6_growing_pools_part2}
\label{tab:8}
\begin{tabular}{@{}p{2.2cm}p{\dimexpr(\linewidth-2.4cm)/3-2\tabcolsep\relax}p{\dimexpr(\linewidth-2.4cm)/3-2\tabcolsep\relax}p{\dimexpr(\linewidth-2.4cm)/3-2\tabcolsep\relax}@{}}
\toprule
\raggedright Task & \raggedright t* (0.7) & \raggedright $\times$ uniform (0.7) & \raggedright pool at t* (0.7) \tabularnewline
\midrule
\raggedright mod-97 addition & \raggedright 868 (5/5) & \raggedright 1$\times$ & \raggedright --- \tabularnewline
\raggedright mod-97 addition & \raggedright 63,945 (5/5) & \raggedright 73.6$\times$ & \raggedright 0.69 \tabularnewline
\raggedright mod-97 addition & \raggedright 49,783 (5/5) & \raggedright 57.3$\times$ & \raggedright 0.55 \tabularnewline
\raggedright mod-97 addition & \raggedright 23,917 (5/5) & \raggedright 27.5$\times$ & \raggedright 0.54 \tabularnewline
\raggedright mod-97 multiplication & \raggedright 980 (5/5) & \raggedright 1$\times$ & \raggedright --- \tabularnewline
\raggedright mod-97 multiplication & \raggedright 63,925 (5/5) & \raggedright 65.2$\times$ & \raggedright 0.69 \tabularnewline
\raggedright mod-97 multiplication & \raggedright 29,420 (5/5) & \raggedright 30$\times$ & \raggedright 0.38 \tabularnewline
\raggedright mod-97 multiplication & \raggedright 12,731 (5/5) & \raggedright 13$\times$ & \raggedright 0.34 \tabularnewline
\raggedright S5 composition & \raggedright 4,301 (5/5) & \raggedright 1$\times$ & \raggedright --- \tabularnewline
\raggedright S5 composition & \raggedright 61,920 (5/5) & \raggedright 14.4$\times$ & \raggedright 1.00 \tabularnewline
\raggedright S5 composition & \raggedright 30,987 (5/5) & \raggedright 7.21$\times$ & \raggedright 0.75 \tabularnewline
\raggedright S5 composition & \raggedright 17,578 (5/5) & \raggedright 4.09$\times$ & \raggedright 0.75 \tabularnewline
\raggedright 4-digit addition & \raggedright 524 (5/5) & \raggedright 1$\times$ & \raggedright --- \tabularnewline
\raggedright 4-digit addition & \raggedright 12,050 (5/5) & \raggedright 23$\times$ & \raggedright 0.66 \tabularnewline
\raggedright 4-digit addition & \raggedright 13,136 (5/5) & \raggedright 25.1$\times$ & \raggedright 0.34 \tabularnewline
\raggedright 4-digit addition & \raggedright 6,800 (5/5) & \raggedright 13$\times$ & \raggedright 0.68 \tabularnewline
\raggedright sort-8 & \raggedright 479 (5/5) & \raggedright 1$\times$ & \raggedright --- \tabularnewline
\raggedright sort-8 & \raggedright 554 (5/5) & \raggedright 1.16$\times$ & \raggedright 0.14 \tabularnewline
\raggedright sort-8 & \raggedright 545 (5/5) & \raggedright 1.14$\times$ & \raggedright 0.13 \tabularnewline
\raggedright sort-8 & \raggedright 550 (5/5) & \raggedright 1.15$\times$ & \raggedright 0.13 \tabularnewline
\raggedright GCD & \raggedright 160 (5/5) & \raggedright 1$\times$ & \raggedright --- \tabularnewline
\raggedright GCD & \raggedright 490 (5/5) & \raggedright 3.07$\times$ & \raggedright 0.24 \tabularnewline
\raggedright GCD & \raggedright 224 (5/5) & \raggedright 1.41$\times$ & \raggedright 0.20 \tabularnewline
\raggedright GCD & \raggedright 224 (5/5) & \raggedright 1.41$\times$ & \raggedright 0.20 \tabularnewline
\bottomrule
\end{tabular}
\par\smallskip\scriptsize t* = geometric mean over seeds of the first evaluation step with val acc $\geq$ threshold. (k/n) = seeds crossing / seeds with logs. 'never' = no seed crossed and every run finished its budget; $\geq$ = some seeds censored, so the value is a lower bound on the geometric mean. Ratios: geometric-mean ratio to the matched reference with a seed-bootstrap 95\% CI; $\geq$X$\times$ = lower bound because the cell has censored seeds.
\end{table}

%% file: tables/app_T_random_admission.tex
\begin{table}[p]
\centering
\scriptsize
\setlength{\tabcolsep}{3pt}
\caption{Random-admission growing pools (3 seeds; same pacing as easy-first/hard-first, difficulty key permuted across examples) next to the difficulty pools and uniform sampling of Table~\ref{tab:app_T1_T6_growing_pools_part1}, t* at 0.9; pool = fraction of the train set in the pool at the geometric-mean t*.}
\label{tab:app_T_random_admission}
\label{tab:9}
\begin{tabular}{@{}p{2.2cm}p{\dimexpr(\linewidth-2.4cm)/4-2\tabcolsep\relax}p{\dimexpr(\linewidth-2.4cm)/4-2\tabcolsep\relax}p{\dimexpr(\linewidth-2.4cm)/4-2\tabcolsep\relax}p{\dimexpr(\linewidth-2.4cm)/4-2\tabcolsep\relax}@{}}
\toprule
\raggedright Task & \raggedright Pool & \raggedright t* (0.9) & \raggedright $\times$ uniform & \raggedright pool at t* \tabularnewline
\midrule
\raggedright mod-97 addition & \raggedright uniform (P7) & \raggedright 1,033 (5/5) & \raggedright 1$\times$ & \raggedright 1.00 \tabularnewline
\raggedright mod-97 addition & \raggedright easy-first, difficulty order (P7) & \raggedright 86,455 (5/5) & \raggedright 83.7$\times$ & \raggedright 0.90 \tabularnewline
\raggedright mod-97 addition & \raggedright easy-first, random admission (RA) & \raggedright $\geq$98,313 (1/3) & \raggedright $\geq$95.1$\times$ & \raggedright --- \tabularnewline
\raggedright mod-97 addition & \raggedright hard-first, difficulty order (P7) & \raggedright 72,970 (5/5) & \raggedright 70.6$\times$ & \raggedright 0.76 \tabularnewline
\raggedright mod-97 addition & \raggedright hard-first, random admission (RA) & \raggedright 87,299 (3/3) & \raggedright 84.5$\times$ & \raggedright 0.89 \tabularnewline
\raggedright GCD & \raggedright uniform (P7) & \raggedright 420 (5/5) & \raggedright 1$\times$ & \raggedright 1.00 \tabularnewline
\raggedright GCD & \raggedright easy-first, difficulty order (P7) & \raggedright 7,890 (5/5) & \raggedright 18.8$\times$ & \raggedright 0.43 \tabularnewline
\raggedright GCD & \raggedright easy-first, random admission (RA) & \raggedright 7,925 (3/3) & \raggedright 18.9$\times$ & \raggedright 0.43 \tabularnewline
\raggedright GCD & \raggedright hard-first, difficulty order (P7) & \raggedright 15,364 (5/5) & \raggedright 36.6$\times$ & \raggedright 0.57 \tabularnewline
\raggedright GCD & \raggedright hard-first, random admission (RA) & \raggedright 5,525 (3/3) & \raggedright 13.2$\times$ & \raggedright 0.37 \tabularnewline
\bottomrule
\end{tabular}
\par\smallskip\scriptsize t* = geometric mean over seeds of the first evaluation step with val acc $\geq$ threshold. (k/n) = seeds crossing / seeds with logs. 'never' = no seed crossed and every run finished its budget; $\geq$ = some seeds censored, so the value is a lower bound on the geometric mean. Ratios: geometric-mean ratio to the matched reference with a seed-bootstrap 95\% CI; $\geq$X$\times$ = lower bound because the cell has censored seeds.
\end{table}

%% file: tables/app_T_training_fraction.tex
\begin{table}[p]
\centering
\scriptsize
\setlength{\tabcolsep}{3pt}
\caption{Training-fraction law (3 seeds): uniform sampling on a random fraction of the mod-97 addition training set (fraction 1 = uniform sampling of Table~\ref{tab:app_T1_T6_growing_pools_part1}). Critical fraction (smallest at which every seed crosses 0.9): 0.4.}
\label{tab:app_T_training_fraction}
\label{tab:10}
\begin{tabular}{@{}p{2.2cm}p{\dimexpr(\linewidth-2.4cm)/4-2\tabcolsep\relax}p{\dimexpr(\linewidth-2.4cm)/4-2\tabcolsep\relax}p{\dimexpr(\linewidth-2.4cm)/4-2\tabcolsep\relax}p{\dimexpr(\linewidth-2.4cm)/4-2\tabcolsep\relax}@{}}
\toprule
\raggedright fraction of the training set & \raggedright N & \raggedright epoch (steps) & \raggedright t* (0.9), uniform & \raggedright $\times$ full set (P7 uniform) \tabularnewline
\midrule
\raggedright 0.1 & \raggedright 470 & \raggedright 0.9 & \raggedright never (0/3) & \raggedright $\geq$96.8$\times$ \tabularnewline
\raggedright 0.2 & \raggedright 941 & \raggedright 1.8 & \raggedright never (0/3) & \raggedright $\geq$96.8$\times$ \tabularnewline
\raggedright 0.3 & \raggedright 1,411 & \raggedright 2.8 & \raggedright never (0/3) & \raggedright $\geq$96.8$\times$ \tabularnewline
\raggedright 0.4 & \raggedright 1,882 & \raggedright 3.7 & \raggedright 17,958 (3/3) & \raggedright 17.4$\times$ \tabularnewline
\raggedright 0.5 & \raggedright 2,352 & \raggedright 4.6 & \raggedright 5,443 (3/3) & \raggedright 5.27$\times$ \tabularnewline
\raggedright 0.7 & \raggedright 3,293 & \raggedright 6.4 & \raggedright 2,058 (3/3) & \raggedright 1.99$\times$ \tabularnewline
\raggedright 0.9 & \raggedright 4,234 & \raggedright 8.3 & \raggedright 1,410 (3/3) & \raggedright 1.36$\times$ \tabularnewline
\raggedright 1 & \raggedright 4,704 & \raggedright 9.2 & \raggedright 1,033 (5/5) & \raggedright 1$\times$ \tabularnewline
\bottomrule
\end{tabular}
\par\smallskip\scriptsize t* = geometric mean over seeds of the first evaluation step with val acc $\geq$ threshold. (k/n) = seeds crossing / seeds with logs. 'never' = no seed crossed and every run finished its budget; $\geq$ = some seeds censored, so the value is a lower bound on the geometric mean. Ratios: geometric-mean ratio to the matched reference with a seed-bootstrap 95\% CI; $\geq$X$\times$ = lower bound because the cell has censored seeds.
\end{table}

%% file: sections/app_D.tex
\clearpage
\section{Matched Exposure and Matched Prefix: Full Results}
\label{app:D}

\begin{figure}[h]
\centering
\includegraphics[width=\textwidth]{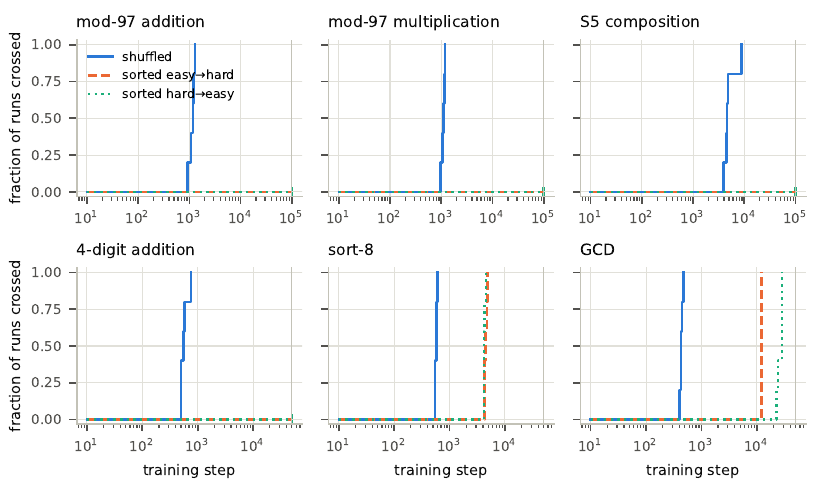}
\vspace{0pt}
\caption{Matched exposure: Kaplan--Meier estimates of the fraction of runs that have crossed 0.9 validation accuracy, per task, for shuffled and globally sorted streams (five seeds each; runs that never cross are censored at the budget).}
\label{fig:4}
\end{figure}

Tables~\ref{tab:11}--\ref{tab:12} give the matched-exposure runs with per-seed detail, and Figure~\ref{fig:4} their Kaplan--Meier curves. An exact permutation log-rank test of the shuffled against both sorted arms gives $p = 0.0003$ on every task, the smallest value its 3,003 relabellings allow, and the test stratified by task gives $p<$0.001. Table~\ref{tab:13} compares Table~\ref{tab:1} with the submitted values and with the original 84 runs. The rerun replaces the submitted table: it uses five seeds, full budgets and per-step logs (the submitted sorted mod-97 multiplication logs ended at 6,250--6,750 steps), and it reports geometric rather than arithmetic means. Tables~\ref{tab:15}--\ref{tab:16} give the matched-prefix runs.

\input{tables/app_T2_matched_exposure}
\input{tables/app_T2_compare_original}
\input{tables/app_T3_matched_prefix}

\begin{figure}[p]
\centering
\includegraphics[width=\textwidth]{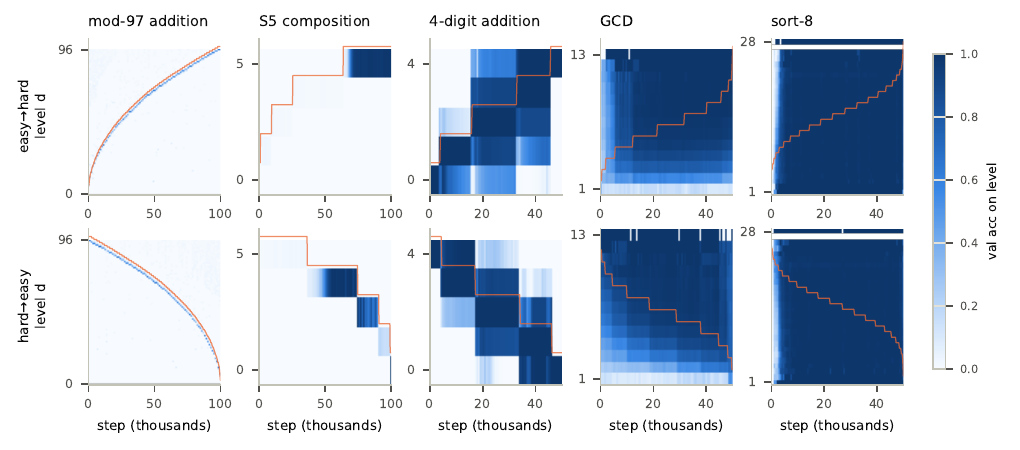}
\vspace{0pt}
\caption{Validation accuracy per difficulty level under the global sort (one seed): each panel is one task, time runs left to right, difficulty levels bottom to top, and the line marks the level the stream is on; top row easy$\to$hard, bottom row hard$\to$easy.}
\label{fig:5}
\end{figure}

\textbf{Accuracy per difficulty level.} Figure~\ref{fig:5} shows, for the globally sorted runs with per-level logging (one seed per task and direction), validation accuracy on each difficulty level over training. We call a level recent if it occurs in the stream's last 1,000 steps and average over evaluations after step 1,000. On mod-97 addition the model generalizes only within recent levels: 0.33 there (easy$\to$hard; 0.34 hard$\to$easy) against 0.00 on the other levels, with chance at 0.013 (multiplication: 0.34 against 0.01). On $S_5$, whose levels are functions of the label, the pattern is the same (0.32 against 0.00). On 4-digit addition the model is nearly exact on recent levels (0.98) and keeps part of its accuracy on the others (0.49 easy$\to$hard, 0.42 hard$\to$easy). On GCD (0.90 against 0.87, chance 0.603) and sort-8 (0.97 against 0.96) the two differ little. Where the sort blocks the transition, what the model learns thus tracks the recent support.

\clearpage

\clearpage

%% file: tables/app_T2_matched_exposure.tex
\begin{table}[p]
\centering
\scriptsize
\setlength{\tabcolsep}{3pt}
\caption{Matched exposure (global sort), rerun: t* at val acc $\geq$ 0.9, 5 seeds. (part 1 of 2)}
\label{tab:app_T2_matched_exposure_part1}
\label{tab:11}
\begin{tabular}{@{}p{2.2cm}p{\dimexpr(\linewidth-2.4cm)/6-2\tabcolsep\relax}p{\dimexpr(\linewidth-2.4cm)/6-2\tabcolsep\relax}p{\dimexpr(\linewidth-2.4cm)/6-2\tabcolsep\relax}p{\dimexpr(\linewidth-2.4cm)/6-2\tabcolsep\relax}p{\dimexpr(\linewidth-2.4cm)/6-2\tabcolsep\relax}p{\dimexpr(\linewidth-2.4cm)/6-2\tabcolsep\relax}@{}}
\toprule
\raggedright Task & \raggedright Shuffled & \raggedright Sorted easy$\to$hard & \raggedright $\times$ vs shuffled (easy) & \raggedright Sorted hard$\to$easy & \raggedright $\times$ vs shuffled (hard) & \raggedright Last-logged acc shuffled \tabularnewline
\midrule
\raggedright mod-97 addition & \raggedright 1,123 (5/5) & \raggedright never (0/5) & \raggedright $\geq$89$\times$ & \raggedright never (0/5) & \raggedright $\geq$89$\times$ & \raggedright 0.998 [0.996--1.000] \tabularnewline
\raggedright mod-97 multiplication & \raggedright 1,088 (5/5) & \raggedright never (0/5) & \raggedright $\geq$91.9$\times$ & \raggedright never (0/5) & \raggedright $\geq$91.9$\times$ & \raggedright 0.999 [0.999--0.999] \tabularnewline
\raggedright S5 composition & \raggedright 5,108 (5/5) & \raggedright never (0/5) & \raggedright $\geq$19.6$\times$ & \raggedright never (0/5) & \raggedright $\geq$19.6$\times$ & \raggedright 0.999 [0.997--1.000] \tabularnewline
\raggedright 4-digit addition & \raggedright 568 (5/5) & \raggedright never (0/5) & \raggedright $\geq$88$\times$ & \raggedright never (0/5) & \raggedright $\geq$88$\times$ & \raggedright 0.996 [0.990--0.999] \tabularnewline
\raggedright sort-8 & \raggedright 570 (5/5) & \raggedright 4,520 (5/5) & \raggedright 7.93$\times$ [7.55, 8.35] & \raggedright 4,278 (5/5) & \raggedright 7.51$\times$ [7.25, 7.81] & \raggedright 0.993 [0.990--0.995] \tabularnewline
\raggedright GCD & \raggedright 434 (5/5) & \raggedright 12,125 (5/5) & \raggedright 27.9$\times$ [26.6, 29.2] & \raggedright 26,413 (5/5) & \raggedright 60.8$\times$ [54.6, 67] & \raggedright 0.982 [0.981--0.984] \tabularnewline
\bottomrule
\end{tabular}
\end{table}

\begin{table}[p]
\centering
\scriptsize
\setlength{\tabcolsep}{3pt}
\caption{Matched exposure (global sort), rerun: t* at val acc $\geq$ 0.9, 5 seeds. (part 2 of 2)}
\label{tab:app_T2_matched_exposure_part2}
\label{tab:12}
\begin{tabular}{@{}p{2.2cm}p{\dimexpr(\linewidth-2.4cm)/6-2\tabcolsep\relax}p{\dimexpr(\linewidth-2.4cm)/6-2\tabcolsep\relax}p{\dimexpr(\linewidth-2.4cm)/6-2\tabcolsep\relax}p{\dimexpr(\linewidth-2.4cm)/6-2\tabcolsep\relax}p{\dimexpr(\linewidth-2.4cm)/6-2\tabcolsep\relax}p{\dimexpr(\linewidth-2.4cm)/6-2\tabcolsep\relax}@{}}
\toprule
\raggedright Task & \raggedright Last-logged acc easy & \raggedright Last-logged acc hard & \raggedright Early-stopped (shuf/easy/hard) & \raggedright Peak acc sorted (max seed) & \raggedright Censored at budget & \raggedright Chance acc (most common answer) \tabularnewline
\midrule
\raggedright mod-97 addition & \raggedright 0.012 [0.011--0.013] & \raggedright 0.010 [0.010--0.011] & \raggedright 5/0/0 & \raggedright 0.014 & \raggedright 10 & \raggedright 0.013 \tabularnewline
\raggedright mod-97 multiplication & \raggedright 0.011 [0.011--0.013] & \raggedright 0.021 [0.019--0.029] & \raggedright 5/0/0 & \raggedright 0.033 & \raggedright 10 & \raggedright 0.019 \tabularnewline
\raggedright S5 composition & \raggedright 0.078 [0.004--0.366] & \raggedright 0.008 [0.008--0.008] & \raggedright 5/0/0 & \raggedright 0.446 & \raggedright 10 & \raggedright 0.010 \tabularnewline
\raggedright 4-digit addition & \raggedright 0.090 [0.090--0.090] & \raggedright 0.073 [0.073--0.073] & \raggedright 5/0/0 & \raggedright 0.887 & \raggedright 10 & \raggedright 0.001 \tabularnewline
\raggedright sort-8 & \raggedright 0.992 [0.991--0.993] & \raggedright 0.992 [0.991--0.993] & \raggedright 5/5/5 & \raggedright 0.993 & \raggedright 0 & \raggedright 0.000 \tabularnewline
\raggedright GCD & \raggedright 0.794 [0.661--0.843] & \raggedright 0.204 [0.166--0.235] & \raggedright 0/0/0 & \raggedright 0.944 & \raggedright 0 & \raggedright 0.603 \tabularnewline
\bottomrule
\end{tabular}
\par\smallskip\scriptsize t* = geometric mean over seeds of the first evaluation step with val acc $\geq$ threshold. (k/n) = seeds crossing / seeds with logs. 'never' = no seed crossed and every run finished its budget; $\geq$ = some seeds censored, so the value is a lower bound on the geometric mean. Ratios: geometric-mean ratio to the matched reference with a seed-bootstrap 95\% CI; $\geq$X$\times$ = lower bound because the cell has censored seeds. Chance accuracy (always giving the most common answer) is 0.60 on GCD, so t*(0.5) is trivially the first evaluation there; it is $\leq$ 0.02 on every other task. Last-logged acc = mean [min--max] over finished runs at their last evaluation. E0/E5 runs stop early after 8 consecutive evaluations $\geq$ 0.99, so for early-stopped runs this is the accuracy at the stop step, not at the budget, and a later loss of generalisation (seen at the budget in the original sort-8/GCD runs) cannot be observed.
\end{table}

%% file: tables/app_T2_compare_original.tex
\begin{table}[p]
\centering
\scriptsize
\setlength{\tabcolsep}{3pt}
\caption{Table 2 at 0.9: submitted paper vs the original 84 released runs vs the rerun with per-step logs.}
\label{tab:app_T2_compare_original}
\label{tab:13}
\begin{tabular}{@{}p{2.2cm}p{\dimexpr(\linewidth-2.4cm)/5-2\tabcolsep\relax}p{\dimexpr(\linewidth-2.4cm)/5-2\tabcolsep\relax}p{\dimexpr(\linewidth-2.4cm)/5-2\tabcolsep\relax}p{\dimexpr(\linewidth-2.4cm)/5-2\tabcolsep\relax}p{\dimexpr(\linewidth-2.4cm)/5-2\tabcolsep\relax}@{}}
\toprule
\raggedright Task & \raggedright Arm & \raggedright Submitted paper (arith. mean) & \raggedright Original 84 runs (3 seeds, 250-step evals; geo. mean) & \raggedright E0 rerun (5 seeds; geo. mean) & \raggedright E0 arith. mean \tabularnewline
\midrule
\raggedright mod-97 addition & \raggedright shuffled & \raggedright 1,167 & \raggedright 1,160 (arith. mean 1,167; 3/3) & \raggedright 1,123 (5/5) & \raggedright 1,130 \tabularnewline
\raggedright mod-97 addition & \raggedright easy$\to$hard & \raggedright never & \raggedright $\geq$100,000 (0/3) & \raggedright never (0/5) & \raggedright --- \tabularnewline
\raggedright mod-97 addition & \raggedright hard$\to$easy & \raggedright never & \raggedright $\geq$100,000 (0/3) & \raggedright never (0/5) & \raggedright --- \tabularnewline
\raggedright mod-97 multiplication & \raggedright shuffled & \raggedright 1,167 & \raggedright no released log & \raggedright 1,088 (5/5) & \raggedright 1,090 \tabularnewline
\raggedright mod-97 multiplication & \raggedright easy$\to$hard & \raggedright never & \raggedright $\geq$6,579 (0/3) logs end at 6,250--6,750 & \raggedright never (0/5) & \raggedright --- \tabularnewline
\raggedright mod-97 multiplication & \raggedright hard$\to$easy & \raggedright never & \raggedright $\geq$6,579 (0/3) logs end at 6,250--6,750 & \raggedright never (0/5) & \raggedright --- \tabularnewline
\raggedright S5 composition & \raggedright shuffled & \raggedright 6,167 & \raggedright 5,872 (arith. mean 6,167; 3/3) & \raggedright 5,108 (5/5) & \raggedright 5,330 \tabularnewline
\raggedright S5 composition & \raggedright easy$\to$hard & \raggedright never & \raggedright $\geq$100,000 (0/3) & \raggedright never (0/5) & \raggedright --- \tabularnewline
\raggedright S5 composition & \raggedright hard$\to$easy & \raggedright never & \raggedright $\geq$100,000 (0/3) & \raggedright never (0/5) & \raggedright --- \tabularnewline
\raggedright 4-digit addition & \raggedright shuffled & \raggedright 667 & \raggedright 655 (arith. mean 667; 3/3) & \raggedright 568 (5/5) & \raggedright 575 \tabularnewline
\raggedright 4-digit addition & \raggedright easy$\to$hard & \raggedright never & \raggedright $\geq$50,000 (0/3) & \raggedright never (0/5) & \raggedright --- \tabularnewline
\raggedright 4-digit addition & \raggedright hard$\to$easy & \raggedright never & \raggedright $\geq$50,000 (0/3) & \raggedright never (0/5) & \raggedright --- \tabularnewline
\raggedright sort-8 & \raggedright shuffled & \raggedright 750 & \raggedright 750 (arith. mean 750; 3/3) & \raggedright 570 (5/5) & \raggedright 570 \tabularnewline
\raggedright sort-8 & \raggedright easy$\to$hard & \raggedright 4,417 & \raggedright 4,386 (arith. mean 4,417; 3/3) & \raggedright 4,520 (5/5) & \raggedright 4,525 \tabularnewline
\raggedright sort-8 & \raggedright hard$\to$easy & \raggedright 4,500 & \raggedright 4,495 (arith. mean 4,500; 3/3) & \raggedright 4,278 (5/5) & \raggedright 4,280 \tabularnewline
\raggedright GCD & \raggedright shuffled & \raggedright 500 & \raggedright 500 (arith. mean 500; 3/3) & \raggedright 434 (5/5) & \raggedright 435 \tabularnewline
\raggedright GCD & \raggedright easy$\to$hard & \raggedright 12,250 & \raggedright 12,250 (arith. mean 12,250; 3/3) & \raggedright 12,125 (5/5) & \raggedright 12,125 \tabularnewline
\bottomrule
\end{tabular}
\end{table}

\begin{table}[p]
\centering
\scriptsize
\setlength{\tabcolsep}{3pt}
\caption{Table 2 at 0.9: submitted paper vs the original 84 released runs vs the rerun with per-step logs. (continued)}
\label{tab:app_T2_compare_original_cont2}
\label{tab:14}
\begin{tabular}{@{}p{2.2cm}p{\dimexpr(\linewidth-2.4cm)/5-2\tabcolsep\relax}p{\dimexpr(\linewidth-2.4cm)/5-2\tabcolsep\relax}p{\dimexpr(\linewidth-2.4cm)/5-2\tabcolsep\relax}p{\dimexpr(\linewidth-2.4cm)/5-2\tabcolsep\relax}p{\dimexpr(\linewidth-2.4cm)/5-2\tabcolsep\relax}@{}}
\toprule
\raggedright Task & \raggedright Arm & \raggedright Submitted paper (arith. mean) & \raggedright Original 84 runs (3 seeds, 250-step evals; geo. mean) & \raggedright E0 rerun (5 seeds; geo. mean) & \raggedright E0 arith. mean \tabularnewline
\midrule
\raggedright GCD & \raggedright hard$\to$easy & \raggedright 27,250 & \raggedright 27,164 (arith. mean 27,250; 3/3) & \raggedright 26,413 (5/5) & \raggedright 26,555 \tabularnewline
\bottomrule
\end{tabular}
\par\smallskip\scriptsize Original runs evaluated every 250 steps; E0 every 250 steps until val $\geq$ 0.2, then every 25.
\end{table}

%% file: tables/app_T3_matched_prefix.tex
\begin{table}[p]
\centering
\scriptsize
\setlength{\tabcolsep}{3pt}
\caption{Matched prefix (epoch sort): 6 tasks, 5 seeds, evaluation every 25 steps. (part 1 of 2)}
\label{tab:app_T3_matched_prefix_part1}
\label{tab:15}
\begin{tabular}{@{}p{2.2cm}p{\dimexpr(\linewidth-2.4cm)/5-2\tabcolsep\relax}p{\dimexpr(\linewidth-2.4cm)/5-2\tabcolsep\relax}p{\dimexpr(\linewidth-2.4cm)/5-2\tabcolsep\relax}p{\dimexpr(\linewidth-2.4cm)/5-2\tabcolsep\relax}p{\dimexpr(\linewidth-2.4cm)/5-2\tabcolsep\relax}@{}}
\toprule
\raggedright Task & \raggedright Epoch length (steps) & \raggedright Shuffled per epoch & \raggedright Easy$\to$hard per epoch & \raggedright $\times$ (easy) & \raggedright Hard$\to$easy per epoch \tabularnewline
\midrule
\raggedright mod-97 addition & \raggedright 9.2 & \raggedright 1,005 (5/5) & \raggedright 988 (5/5) & \raggedright 0.984$\times$ [0.832, 1.19] & \raggedright 983 (5/5) \tabularnewline
\raggedright mod-97 multiplication & \raggedright 9.2 & \raggedright 1,054 (5/5) & \raggedright 1,081 (5/5) & \raggedright 1.03$\times$ [0.862, 1.26] & \raggedright 1,050 (5/5) \tabularnewline
\raggedright S5 composition & \raggedright 14.1 & \raggedright 5,070 (5/5) & \raggedright 6,349 (5/5) & \raggedright 1.25$\times$ [0.806, 1.94] & \raggedright 4,432 (5/5) \tabularnewline
\raggedright 4-digit addition & \raggedright 156.2 & \raggedright 561 (5/5) & \raggedright 1,088 (5/5) & \raggedright 1.94$\times$ [1.69, 2.26] & \raggedright 963 (5/5) \tabularnewline
\raggedright sort-8 & \raggedright 156.2 & \raggedright 559 (5/5) & \raggedright 569 (5/5) & \raggedright 1.02$\times$ [0.956, 1.07] & \raggedright 565 (5/5) \tabularnewline
\raggedright GCD & \raggedright 156.2 & \raggedright 390 (5/5) & \raggedright 515 (5/5) & \raggedright 1.32$\times$ [1.27, 1.37] & \raggedright 488 (5/5) \tabularnewline
\bottomrule
\end{tabular}
\end{table}

\begin{table}[p]
\centering
\scriptsize
\setlength{\tabcolsep}{3pt}
\caption{Matched prefix (epoch sort): 6 tasks, 5 seeds, evaluation every 25 steps. (part 2 of 2)}
\label{tab:app_T3_matched_prefix_part2}
\label{tab:16}
\begin{tabular}{@{}p{2.2cm}p{\dimexpr(\linewidth-2.4cm)/4-2\tabcolsep\relax}p{\dimexpr(\linewidth-2.4cm)/4-2\tabcolsep\relax}p{\dimexpr(\linewidth-2.4cm)/4-2\tabcolsep\relax}p{\dimexpr(\linewidth-2.4cm)/4-2\tabcolsep\relax}@{}}
\toprule
\raggedright Task & \raggedright $\times$ (hard) & \raggedright Epoch / shuffled t* & \raggedright Median eval interval at t* & \raggedright Chance acc \tabularnewline
\midrule
\raggedright mod-97 addition & \raggedright 0.978$\times$ [0.814, 1.2] & \raggedright 0.009 & \raggedright 25 & \raggedright 0.013 \tabularnewline
\raggedright mod-97 multiplication & \raggedright 0.996$\times$ [0.88, 1.12] & \raggedright 0.009 & \raggedright 25 & \raggedright 0.019 \tabularnewline
\raggedright S5 composition & \raggedright 0.874$\times$ [0.56, 1.31] & \raggedright 0.003 & \raggedright 25 & \raggedright 0.010 \tabularnewline
\raggedright 4-digit addition & \raggedright 1.72$\times$ [1.37, 2.16] & \raggedright 0.279 & \raggedright 25 & \raggedright 0.001 \tabularnewline
\raggedright sort-8 & \raggedright 1.01$\times$ [0.958, 1.06] & \raggedright 0.279 & \raggedright 25 & \raggedright 0.000 \tabularnewline
\raggedright GCD & \raggedright 1.25$\times$ [1.15, 1.37] & \raggedright 0.401 & \raggedright 25 & \raggedright 0.603 \tabularnewline
\bottomrule
\end{tabular}
\par\smallskip\scriptsize t* = geometric mean over seeds of the first evaluation step with val acc $\geq$ threshold. (k/n) = seeds crossing / seeds with logs. 'never' = no seed crossed and every run finished its budget; $\geq$ = some seeds censored, so the value is a lower bound on the geometric mean. Ratios: geometric-mean ratio to the matched reference with a seed-bootstrap 95\% CI; $\geq$X$\times$ = lower bound because the cell has censored seeds.
\end{table}

%% file: sections/app_E.tex
\clearpage
\section{Block Length: Details}
\label{app:E}

Table~\ref{tab:20} gives every cell of the sweep, and Tables~\ref{tab:23}--\ref{tab:25} the trend tests: a one-sided Jonckheere--Terpstra test that $t^*$ increases with $K$, with censored runs tied at the top; Page's $L$ test with seeds as blocks; and the slope of $\log t^*$ per doubling of $K$ in a log-normal accelerated-failure-time model. Table~\ref{tab:91} in Appendix~\ref{app:Q.3} gives the support bias of the mod-97 block streams at each $K$. For comparison only, Table~\ref{tab:19} applies a different rule, 1.5$\times$ the $t^*$ at $K = 1$ of the same direction, with which we scored the onset predicted before the runs (100--3,000 steps); every statement in the paper uses the 2$\times$ rule of Box~\ref{box:1}.

\textbf{Momentum and second moment.} The onset on mod-97 addition came at much shorter blocks than we had expected. A hypothesis formed after the first block-length runs was that the relevant memory is Adam's first-moment timescale $\tau_m = 1/(1-\beta_1)$, 10 steps at the default $\beta_1 = 0.9$: a sorted block would hurt once it outlasts $\tau_m$. It predicts that the onset moves to $K \leq 2$ at $\beta_1 = 0.5$ ($\tau_m = 2$), to $K \geq 8$ at $\beta_1 = 0.98$ ($\tau_m = 50$) and to $K \geq 16$ at $\beta_1 = 0.995$ ($\tau_m = 200$), and that $\beta_2$ moves it less; these predictions were written down before the runs were made. Tables~\ref{tab:27}--\ref{tab:28} give the result (block\_easy on mod-97 addition, $K \in \{1, 2, 3, 4, 8, 16, 64\}$, three seeds). Each optimizer setting has its own block-shuffled reference, run at $K = 4$ only; it stands in for every $K$ because block-shuffled $t^*$ hardly depends on $K$ (at most 1.0$\times$ from $K = 1$ at the default setting). The onset is $K = 3$ (28 steps) for every $\beta_1$, so the hypothesis is refuted. The size of the delay at $K = 3$ varies with $\beta_1$, non-monotonically: $\geq$96$\times$, 2.3$\times$, 2.3$\times$ and 6.4$\times$ at $\beta_1 = 0.5$, 0.9, 0.98 and 0.995. The shuffled reference itself slows as $\beta_1$ grows. With $K = 2, 3$ added, $\beta_2 = 0.9$ and 0.999 give an onset at $K = 3$ ($\beta_2 = 0.9$) and $K = 4$ ($\beta_2 = 0.999$). At $K = 4$ the default row uses seeds 42, 123 and 456 ($\geq$53$\times$); all five seeds of the block sweep give $\geq$18$\times$, with 3 of 5 crossing.

\begin{figure}[h]
\centering
\includegraphics[width=0.5\textwidth]{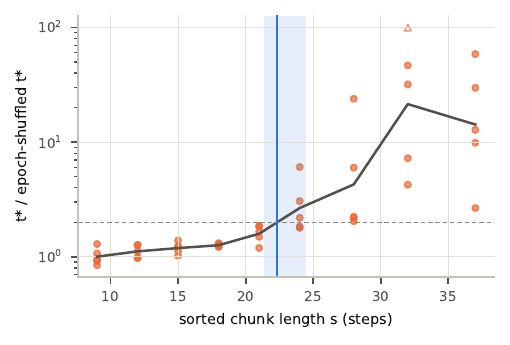}
\vspace{0pt}
\caption{Fine onset curve on mod-97 addition: $t^*$ with every chunk of $s$ steps sorted inside shuffled epochs, relative to epoch-shuffled training, against $s$ (dots: seeds; line: geometric means; dashed: 2$\times$; vertical line and band: the interpolated crossing and its 95\% seed-bootstrap interval; triangle: lower bound from a censored seed).}
\label{fig:6}
\end{figure}

\textbf{Fine onset curve and onset intervals.} On mod-97 addition the block grid puts the onset between $K = 2$ and $K = 3$, from three seeds at $K = 3$. A further sweep sorts every consecutive chunk of $s \in \{9, 12, 15, 18, 21, 24, 28, 32, 37\}$ steps inside epoch-shuffled streams, five seeds each, and compares $t^*$ with the epoch-shuffled runs of the matched-prefix experiment (Table~\ref{tab:18}, Figure~\ref{fig:6}). The ratio grows from 1.3$\times$ at $s = 18$ to 4.3$\times$ at $s = 28$; interpolated in $\log t^*$, it passes 2$\times$ at 22.3 steps, with a 95\% seed-bootstrap interval of 21.3--24.5 steps. We had predicted a crossing between 18 and 37 steps. Table~\ref{tab:17} gives, for every block sweep of Table~\ref{tab:3}, a seed-bootstrap interval of the onset $K$ (each cell and its reference resampled), the ratio at the onset, and the ratio at the tested $K$ below it.

\input{tables/onset_ci}
\input{tables/app_T_chunk_onset}
\input{tables/tab_main_block}
\input{tables/app_T_block}
\input{tables/app_T_block_tests}
\input{tables/app_T_momentum}

%% file: tables/onset_ci.tex
\begin{table}[h]
\centering
\footnotesize
\caption{Uncertainty of the block-sweep onsets of Table~\ref{tab:blockmain} ($2\times$ rule of Box~\ref{box:defs}). Interval: 95\% seed-bootstrap interval of the onset $K$, resampling the seeds of every cell and of its matched reference. Last two columns: the ratio to block-shuffled at the onset $K$, and at the tested $K$ just below it with its 95\% seed-bootstrap interval.}
\label{tab:onsetci}\label{tab:17}
\resizebox{\textwidth}{!}{\begin{tabular}{llcccc}
\toprule
Task & Order & Onset $K$ & 95\% interval of $K$ & Ratio at onset & $K$ below: ratio [95\% CI] \\
\midrule
mod-97 addition & easy$\to$hard & 3& 3--4& 2.3\ensuremath{\times}& $K=2$: 1.2\ensuremath{\times} [1.0--1.3]\\
 & hard$\to$easy & 4& 4& \ensuremath{\geq}29\ensuremath{\times}& $K=1$: 0.88\ensuremath{\times} [0.75--1.1]\\
 & random level order & 16& 16& \ensuremath{\geq}38\ensuremath{\times}& $K=4$: 1.4\ensuremath{\times} [1.2--1.6]\\
mod-97 multiplication & easy$\to$hard & 8& 4--8& 2.7\ensuremath{\times}& $K=4$: 1.7\ensuremath{\times} [1.3--2.2]\\
 & hard$\to$easy & 16& 16& \ensuremath{\geq}83\ensuremath{\times}& $K=1$: 0.97\ensuremath{\times} [0.84--1.1]\\
$S_5$ composition & easy$\to$hard & 4& 4& \ensuremath{\geq}23\ensuremath{\times}& $K=1$: 1.1\ensuremath{\times} [0.60--1.8]\\
 & hard$\to$easy & 4& 4& \ensuremath{\geq}23\ensuremath{\times}& $K=1$: 0.79\ensuremath{\times} [0.44--1.3]\\
 & random level order & 4& 4& \ensuremath{\geq}23\ensuremath{\times}& $K=1$: 1.2\ensuremath{\times} [0.65--2.0]\\
4-digit addition & easy$\to$hard & 2& 2--4& 3.3\ensuremath{\times}& $K=1$: 1.6\ensuremath{\times} [1.3--1.9]\\
 & hard$\to$easy & 4& 1--8& 2.2\ensuremath{\times}& $K=2$: 1.4\ensuremath{\times} [1.3--1.5]\\
 & random level order & 4& 1--4& 3.3\ensuremath{\times}& $K=2$: 1.7\ensuremath{\times} [1.5--1.9]\\
sort-8 & easy$\to$hard & 64& 64& 2.5\ensuremath{\times}& $K=16$: 1.2\ensuremath{\times} [1.1--1.2]\\
 & hard$\to$easy & 64& 64& 2.4\ensuremath{\times}& $K=16$: 1.1\ensuremath{\times} [1.1--1.2]\\
GCD & easy$\to$hard & 16& 16& 2.8\ensuremath{\times}& $K=8$: 1.7\ensuremath{\times} [1.6--1.8]\\
 & hard$\to$easy & 4& 4& 2.2\ensuremath{\times}& $K=2$: 1.3\ensuremath{\times} [1.3--1.4]\\
 & random level order & 8& 8--16& 2.0\ensuremath{\times}& $K=4$: 1.4\ensuremath{\times} [1.3--1.5]\\
\bottomrule
\end{tabular}}
\end{table}

%% file: tables/app_T_chunk_onset.tex
\begin{table}[p]
\centering
\scriptsize
\setlength{\tabcolsep}{3pt}
\caption{Fine onset curve (mod-97 addition, $\lambda$ = 1, 5 seeds): sorting inside chunks of s steps of an epoch-shuffled stream; ratio to the epoch-shuffled runs of the matched-prefix experiment (5 seeds). 2$\times$ crossing (interpolated in log t*): 22.3 steps, 95\% seed-bootstrap interval 21.3--24.5.}
\label{tab:app_T_chunk_onset}\label{tab:18}
\begin{tabular}{@{}p{2.2cm}p{\dimexpr(\linewidth-2.4cm)/2-2\tabcolsep\relax}p{\dimexpr(\linewidth-2.4cm)/2-2\tabcolsep\relax}@{}}
\toprule
\raggedright chunk length s (steps) & \raggedright t* (0.9) & \raggedright $\times$ epoch-shuffled (matched prefix) \tabularnewline
\midrule
\raggedright 9 & \raggedright 1,009 (5/5) & \raggedright 1$\times$ \tabularnewline
\raggedright 12 & \raggedright 1,123 (5/5) & \raggedright 1.12$\times$ \tabularnewline
\raggedright 15 & \raggedright 1,198 (5/5) & \raggedright 1.19$\times$ \tabularnewline
\raggedright 18 & \raggedright 1,269 (5/5) & \raggedright 1.26$\times$ \tabularnewline
\raggedright 21 & \raggedright 1,599 (5/5) & \raggedright 1.59$\times$ \tabularnewline
\raggedright 24 & \raggedright 2,677 (5/5) & \raggedright 2.66$\times$ \tabularnewline
\raggedright 28 & \raggedright 4,298 (5/5) & \raggedright 4.28$\times$ \tabularnewline
\raggedright 32 & \raggedright $\geq$21,560 (4/5) & \raggedright $\geq$21.5$\times$ \tabularnewline
\raggedright 37 & \raggedright 14,306 (5/5) & \raggedright 14.2$\times$ \tabularnewline
\bottomrule
\end{tabular}
\par\smallskip\scriptsize t* = geometric mean over seeds of the first evaluation step with val acc $\geq$ threshold. (k/n) = seeds crossing / seeds with logs. 'never' = no seed crossed and every run finished its budget; $\geq$ = some seeds censored, so the value is a lower bound on the geometric mean. Ratios: geometric-mean ratio to the matched reference with a seed-bootstrap 95\% CI; $\geq$X$\times$ = lower bound because the cell has censored seeds.
\end{table}

%% file: tables/tab_main_block.tex
\begin{table}[t]
\centering
\footnotesize
\caption{Block length at fixed exposure ($K$ epochs per sorted block). Onset: smallest $K$ whose restricted geometric-mean $t^*$ exceeds $1.5\times$ that at $K{=}1$ (block duration in steps in parentheses: the onset lies in this interval). Global sort: $K$ = all epochs, ratio to block-shuffled at the same $K$. Last column: largest block-shuffled ratio over all $K$ (no-delay control).}
\label{tab:block}\label{tab:19}
\begin{tabular}{lrrrrr}
\toprule
& \multicolumn{2}{c}{Onset $K$ (steps)} & \multicolumn{2}{c}{Global sort} & Shuffled \\ \cmidrule(lr){2-3}\cmidrule(lr){4-5}
Task & easy$\to$hard & hard$\to$easy & easy$\to$hard & hard$\to$easy & max \\
\midrule
mod-97 addition & 4 (9--37) & 4 (9--37) & $\geq$92$\times$ & $\geq$92$\times$ & 1.03$\times$ \\
mod-97 multiplication & 16 (9--147) & 16 (9--147) & $\geq$91$\times$ & $\geq$91$\times$ & 1.10$\times$ \\
S5 composition & 4 (14--56) & 4 (14--56) & $\geq$17$\times$ & $\geq$17$\times$ & 1.03$\times$ \\
4-digit addition & 2 (156--312) & 8 (625--1{,}250) & $\geq$92$\times$ & $\geq$92$\times$ & 1.03$\times$ \\
sort-8 & 64 (2{,}500--10{,}000) & 64 (2{,}500--10{,}000) & 7.4$\times$ & 7.3$\times$ & 1.05$\times$ \\
GCD & 16 (1{,}250--2{,}500) & 4 (312--625) & 28$\times$ & 61$\times$ & 1.10$\times$ \\
\bottomrule
\end{tabular}
\end{table}

%% file: tables/app_T_block.tex
\begin{table}[p]
\centering
\scriptsize
\setlength{\tabcolsep}{3pt}
\caption{Block length K at fixed exposure: t* at 0.9. Cell: t* (k/n) $\cdot$ ratio to block\_shuffled at the same K. K = epochs per sorted block; the largest K is the global sort.}
\label{tab:app_T_block}\label{tab:20}
\begin{tabular}{@{}p{2.2cm}p{\dimexpr(\linewidth-2.4cm)/6-2\tabcolsep\relax}p{\dimexpr(\linewidth-2.4cm)/6-2\tabcolsep\relax}p{\dimexpr(\linewidth-2.4cm)/6-2\tabcolsep\relax}p{\dimexpr(\linewidth-2.4cm)/6-2\tabcolsep\relax}p{\dimexpr(\linewidth-2.4cm)/6-2\tabcolsep\relax}p{\dimexpr(\linewidth-2.4cm)/6-2\tabcolsep\relax}@{}}
\toprule
\raggedright Task & \raggedright K (epochs) & \raggedright block (steps) & \raggedright block sort easy$\to$hard & \raggedright block sort hard$\to$easy & \raggedright random level order & \raggedright block shuffled \tabularnewline
\midrule
\raggedright mod-97 addition & \raggedright 1 & \raggedright 9 & \raggedright 951 (5/5) $\cdot$ 0.863$\times$ & \raggedright 972 (5/5) $\cdot$ 0.882$\times$ & \raggedright 1,085 (3/3) $\cdot$ 0.984$\times$ & \raggedright 1,102 (3/3) \tabularnewline
\raggedright mod-97 addition & \raggedright 4 & \raggedright 37 & \raggedright $\geq$20,367 (3/5) $\cdot$ $\geq$18.1$\times$ & \raggedright $\geq$32,644 (2/5) $\cdot$ $\geq$29$\times$ & \raggedright 1,582 (3/3) $\cdot$ 1.4$\times$ & \raggedright 1,127 (3/3) \tabularnewline
\raggedright mod-97 addition & \raggedright 16 & \raggedright 147 & \raggedright never (0/5) $\cdot$ $\geq$94.6$\times$ & \raggedright never (0/5) $\cdot$ $\geq$94.6$\times$ & \raggedright $\geq$40,615 (2/3) $\cdot$ $\geq$38.4$\times$ & \raggedright 1,057 (3/3) \tabularnewline
\raggedright mod-97 addition & \raggedright 64 & \raggedright 588 & \raggedright never (0/5) $\cdot$ $\geq$88.9$\times$ & \raggedright never (0/5) $\cdot$ $\geq$88.9$\times$ & \raggedright never (0/3) $\cdot$ $\geq$88.9$\times$ & \raggedright 1,125 (3/3) \tabularnewline
\raggedright mod-97 addition & \raggedright 256 & \raggedright 2,352 & \raggedright never (0/5) $\cdot$ $\geq$88.5$\times$ & \raggedright never (0/5) $\cdot$ $\geq$88.5$\times$ & \raggedright never (0/3) $\cdot$ $\geq$88.5$\times$ & \raggedright 1,130 (3/3) \tabularnewline
\raggedright mod-97 addition & \raggedright 1024 & \raggedright 9,408 & \raggedright never (0/5) $\cdot$ $\geq$93.9$\times$ & \raggedright never (0/5) $\cdot$ $\geq$93.9$\times$ & \raggedright never (0/3) $\cdot$ $\geq$93.9$\times$ & \raggedright 1,065 (3/3) \tabularnewline
\raggedright mod-97 addition & \raggedright 4096 & \raggedright 37,632 & \raggedright never (0/5) $\cdot$ $\geq$94.3$\times$ & \raggedright never (0/5) $\cdot$ $\geq$94.3$\times$ & \raggedright never (0/3) $\cdot$ $\geq$94.3$\times$ & \raggedright 1,061 (3/3) \tabularnewline
\raggedright mod-97 addition & \raggedright 10885 & \raggedright 100,006 & \raggedright never (0/5) $\cdot$ $\geq$91.5$\times$ & \raggedright never (0/5) $\cdot$ $\geq$91.5$\times$ & \raggedright never (0/3) $\cdot$ $\geq$91.5$\times$ & \raggedright 1,093 (3/3) \tabularnewline
\raggedright mod-97 multiplication & \raggedright 1 & \raggedright 9 & \raggedright 1,137 (3/3) $\cdot$ 1.03$\times$ & \raggedright 1,072 (3/3) $\cdot$ 0.974$\times$ & \raggedright  & \raggedright 1,101 (3/3) \tabularnewline
\raggedright mod-97 multiplication & \raggedright 16 & \raggedright 147 & \raggedright never (0/3) $\cdot$ $\geq$82.8$\times$ & \raggedright never (0/3) $\cdot$ $\geq$82.8$\times$ & \raggedright  & \raggedright 1,208 (3/3) \tabularnewline
\raggedright mod-97 multiplication & \raggedright 256 & \raggedright 2,352 & \raggedright never (0/3) $\cdot$ $\geq$85.2$\times$ & \raggedright never (0/3) $\cdot$ $\geq$85.2$\times$ & \raggedright  & \raggedright 1,173 (3/3) \tabularnewline
\raggedright mod-97 multiplication & \raggedright 1024 & \raggedright 9,408 & \raggedright never (0/3) $\cdot$ $\geq$90.7$\times$ & \raggedright never (0/3) $\cdot$ $\geq$90.7$\times$ & \raggedright  & \raggedright 1,103 (3/3) \tabularnewline
\raggedright mod-97 multiplication & \raggedright 4096 & \raggedright 37,632 & \raggedright never (0/3) $\cdot$ $\geq$96.7$\times$ & \raggedright never (0/3) $\cdot$ $\geq$96.7$\times$ & \raggedright  & \raggedright 1,034 (3/3) \tabularnewline
\raggedright mod-97 multiplication & \raggedright 10885 & \raggedright 100,006 & \raggedright never (0/3) $\cdot$ $\geq$91.2$\times$ & \raggedright never (0/3) $\cdot$ $\geq$91.2$\times$ & \raggedright  & \raggedright 1,096 (3/3) \tabularnewline
\raggedright S5 composition & \raggedright 1 & \raggedright 14 & \raggedright 6,105 (3/3) $\cdot$ 1.09$\times$ & \raggedright 4,419 (3/3) $\cdot$ 0.789$\times$ & \raggedright 6,636 (3/3) $\cdot$ 1.18$\times$ & \raggedright 5,601 (3/3) \tabularnewline
\raggedright S5 composition & \raggedright 4 & \raggedright 56 & \raggedright never (0/3) $\cdot$ $\geq$23.1$\times$ & \raggedright never (0/3) $\cdot$ $\geq$23.1$\times$ & \raggedright never (0/3) $\cdot$ $\geq$23.1$\times$ & \raggedright 4,323 (3/3) \tabularnewline
\raggedright S5 composition & \raggedright 16 & \raggedright 225 & \raggedright never (0/3) $\cdot$ $\geq$27.1$\times$ & \raggedright never (0/3) $\cdot$ $\geq$27.1$\times$ & \raggedright never (0/3) $\cdot$ $\geq$27.1$\times$ & \raggedright 3,696 (3/3) \tabularnewline
\raggedright S5 composition & \raggedright 64 & \raggedright 900 & \raggedright never (0/3) $\cdot$ $\geq$19.2$\times$ & \raggedright never (0/3) $\cdot$ $\geq$19.2$\times$ & \raggedright never (0/3) $\cdot$ $\geq$19.2$\times$ & \raggedright 5,220 (3/3) \tabularnewline
\raggedright S5 composition & \raggedright 256 & \raggedright 3,600 & \raggedright never (0/3) $\cdot$ $\geq$22.2$\times$ & \raggedright never (0/3) $\cdot$ $\geq$22.2$\times$ & \raggedright never (0/3) $\cdot$ $\geq$22.2$\times$ & \raggedright 4,502 (3/3) \tabularnewline
\raggedright S5 composition & \raggedright 1024 & \raggedright 14,400 & \raggedright never (0/3) $\cdot$ $\geq$20.7$\times$ & \raggedright never (0/3) $\cdot$ $\geq$20.7$\times$ & \raggedright never (0/3) $\cdot$ $\geq$20.7$\times$ & \raggedright 4,825 (3/3) \tabularnewline
\bottomrule
\end{tabular}
\end{table}

\begin{table}[p]
\centering
\scriptsize
\setlength{\tabcolsep}{3pt}
\caption{Block length K at fixed exposure: t* at 0.9. Cell: t* (k/n) $\cdot$ ratio to block\_shuffled at the same K. K = epochs per sorted block; the largest K is the global sort. (continued)}
\label{tab:app_T_block_cont2}\label{tab:21}
\begin{tabular}{@{}p{2.2cm}p{\dimexpr(\linewidth-2.4cm)/6-2\tabcolsep\relax}p{\dimexpr(\linewidth-2.4cm)/6-2\tabcolsep\relax}p{\dimexpr(\linewidth-2.4cm)/6-2\tabcolsep\relax}p{\dimexpr(\linewidth-2.4cm)/6-2\tabcolsep\relax}p{\dimexpr(\linewidth-2.4cm)/6-2\tabcolsep\relax}p{\dimexpr(\linewidth-2.4cm)/6-2\tabcolsep\relax}@{}}
\toprule
\raggedright Task & \raggedright K (epochs) & \raggedright block (steps) & \raggedright block sort easy$\to$hard & \raggedright block sort hard$\to$easy & \raggedright random level order & \raggedright block shuffled \tabularnewline
\midrule
\raggedright S5 composition & \raggedright 4096 & \raggedright 57,600 & \raggedright never (0/3) $\cdot$ $\geq$18.4$\times$ & \raggedright never (0/3) $\cdot$ $\geq$18.4$\times$ & \raggedright never (0/3) $\cdot$ $\geq$18.4$\times$ & \raggedright 5,445 (3/3) \tabularnewline
\raggedright S5 composition & \raggedright 7112 & \raggedright 100,012 & \raggedright never (0/3) $\cdot$ $\geq$17.4$\times$ & \raggedright never (0/3) $\cdot$ $\geq$17.4$\times$ & \raggedright never (0/3) $\cdot$ $\geq$17.4$\times$ & \raggedright 5,753 (3/3) \tabularnewline
\raggedright 4-digit addition & \raggedright 1 & \raggedright 156 & \raggedright 866 (3/3) $\cdot$ 1.61$\times$ & \raggedright 983 (3/3) $\cdot$ 1.82$\times$ & \raggedright 1,060 (3/3) $\cdot$ 1.97$\times$ & \raggedright 539 (3/3) \tabularnewline
\raggedright 4-digit addition & \raggedright 2 & \raggedright 312 & \raggedright 1,809 (3/3) $\cdot$ 3.3$\times$ & \raggedright 767 (3/3) $\cdot$ 1.4$\times$ & \raggedright 921 (3/3) $\cdot$ 1.68$\times$ & \raggedright 548 (3/3) \tabularnewline
\raggedright 4-digit addition & \raggedright 4 & \raggedright 625 & \raggedright 2,958 (3/3) $\cdot$ 5.39$\times$ & \raggedright 1,190 (3/3) $\cdot$ 2.17$\times$ & \raggedright 1,823 (3/3) $\cdot$ 3.32$\times$ & \raggedright 549 (3/3) \tabularnewline
\raggedright 4-digit addition & \raggedright 8 & \raggedright 1,250 & \raggedright 5,539 (3/3) $\cdot$ 9.93$\times$ & \raggedright 3,847 (3/3) $\cdot$ 6.9$\times$ & \raggedright 2,930 (3/3) $\cdot$ 5.25$\times$ & \raggedright 558 (3/3) \tabularnewline
\raggedright 4-digit addition & \raggedright 16 & \raggedright 2,500 & \raggedright 6,527 (3/3) $\cdot$ 11.7$\times$ & \raggedright 14,092 (3/3) $\cdot$ 25.3$\times$ & \raggedright 5,494 (3/3) $\cdot$ 9.87$\times$ & \raggedright 557 (3/3) \tabularnewline
\raggedright 4-digit addition & \raggedright 32 & \raggedright 5,000 & \raggedright 25,323 (3/3) $\cdot$ 46.1$\times$ & \raggedright $\geq$14,120 (2/3) $\cdot$ $\geq$25.7$\times$ & \raggedright 11,398 (3/3) $\cdot$ 20.7$\times$ & \raggedright 550 (3/3) \tabularnewline
\raggedright 4-digit addition & \raggedright 64 & \raggedright 10,000 & \raggedright never (0/3) $\cdot$ $\geq$91$\times$ & \raggedright never (0/3) $\cdot$ $\geq$91$\times$ & \raggedright never (0/3) $\cdot$ $\geq$91$\times$ & \raggedright 550 (3/3) \tabularnewline
\raggedright 4-digit addition & \raggedright 128 & \raggedright 20,000 & \raggedright never (0/3) $\cdot$ $\geq$94.1$\times$ & \raggedright never (0/3) $\cdot$ $\geq$94.1$\times$ & \raggedright $\geq$23,700 (1/3) $\cdot$ $\geq$44.6$\times$ & \raggedright 532 (3/3) \tabularnewline
\raggedright 4-digit addition & \raggedright 320 & \raggedright 50,000 & \raggedright never (0/3) $\cdot$ $\geq$92.5$\times$ & \raggedright never (0/3) $\cdot$ $\geq$92.5$\times$ & \raggedright never (0/3) $\cdot$ $\geq$92.5$\times$ & \raggedright 541 (3/3) \tabularnewline
\raggedright sort-8 & \raggedright 1 & \raggedright 156 & \raggedright 575 (3/3) $\cdot$ 1.03$\times$ & \raggedright 542 (3/3) $\cdot$ 0.971$\times$ & \raggedright  & \raggedright 557 (3/3) \tabularnewline
\raggedright sort-8 & \raggedright 4 & \raggedright 625 & \raggedright 632 (3/3) $\cdot$ 1.13$\times$ & \raggedright 641 (3/3) $\cdot$ 1.15$\times$ & \raggedright  & \raggedright 558 (3/3) \tabularnewline
\raggedright sort-8 & \raggedright 16 & \raggedright 2,500 & \raggedright 658 (3/3) $\cdot$ 1.18$\times$ & \raggedright 633 (3/3) $\cdot$ 1.13$\times$ & \raggedright  & \raggedright 558 (3/3) \tabularnewline
\raggedright sort-8 & \raggedright 64 & \raggedright 10,000 & \raggedright 1,441 (3/3) $\cdot$ 2.54$\times$ & \raggedright 1,350 (3/3) $\cdot$ 2.38$\times$ & \raggedright  & \raggedright 567 (3/3) \tabularnewline
\raggedright sort-8 & \raggedright 128 & \raggedright 20,000 & \raggedright 1,950 (3/3) $\cdot$ 3.35$\times$ & \raggedright 1,798 (3/3) $\cdot$ 3.09$\times$ & \raggedright  & \raggedright 583 (3/3) \tabularnewline
\raggedright sort-8 & \raggedright 320 & \raggedright 50,000 & \raggedright 4,306 (3/3) $\cdot$ 7.39$\times$ & \raggedright 4,242 (3/3) $\cdot$ 7.28$\times$ & \raggedright  & \raggedright 583 (3/3) \tabularnewline
\raggedright GCD & \raggedright 1 & \raggedright 156 & \raggedright 500 (5/5) $\cdot$ 1.28$\times$ & \raggedright 503 (5/5) $\cdot$ 1.28$\times$ & \raggedright 599 (3/3) $\cdot$ 1.53$\times$ & \raggedright 391 (3/3) \tabularnewline
\raggedright GCD & \raggedright 2 & \raggedright 312 & \raggedright 504 (5/5) $\cdot$ 1.26$\times$ & \raggedright 535 (5/5) $\cdot$ 1.34$\times$ & \raggedright 649 (3/3) $\cdot$ 1.62$\times$ & \raggedright 399 (3/3) \tabularnewline
\raggedright GCD & \raggedright 4 & \raggedright 625 & \raggedright 730 (5/5) $\cdot$ 1.83$\times$ & \raggedright 865 (5/5) $\cdot$ 2.16$\times$ & \raggedright 557 (3/3) $\cdot$ 1.4$\times$ & \raggedright 399 (3/3) \tabularnewline
\bottomrule
\end{tabular}
\end{table}

\begin{table}[p]
\centering
\scriptsize
\setlength{\tabcolsep}{3pt}
\caption{Block length K at fixed exposure: t* at 0.9. Cell: t* (k/n) $\cdot$ ratio to block\_shuffled at the same K. K = epochs per sorted block; the largest K is the global sort. (continued)}
\label{tab:app_T_block_cont3}\label{tab:22}
\begin{tabular}{@{}p{2.2cm}p{\dimexpr(\linewidth-2.4cm)/6-2\tabcolsep\relax}p{\dimexpr(\linewidth-2.4cm)/6-2\tabcolsep\relax}p{\dimexpr(\linewidth-2.4cm)/6-2\tabcolsep\relax}p{\dimexpr(\linewidth-2.4cm)/6-2\tabcolsep\relax}p{\dimexpr(\linewidth-2.4cm)/6-2\tabcolsep\relax}p{\dimexpr(\linewidth-2.4cm)/6-2\tabcolsep\relax}@{}}
\toprule
\raggedright Task & \raggedright K (epochs) & \raggedright block (steps) & \raggedright block sort easy$\to$hard & \raggedright block sort hard$\to$easy & \raggedright random level order & \raggedright block shuffled \tabularnewline
\midrule
\raggedright GCD & \raggedright 8 & \raggedright 1,250 & \raggedright 684 (5/5) $\cdot$ 1.67$\times$ & \raggedright 1,005 (5/5) $\cdot$ 2.46$\times$ & \raggedright 833 (3/3) $\cdot$ 2.04$\times$ & \raggedright 408 (3/3) \tabularnewline
\raggedright GCD & \raggedright 16 & \raggedright 2,500 & \raggedright 1,135 (5/5) $\cdot$ 2.84$\times$ & \raggedright 1,714 (5/5) $\cdot$ 4.29$\times$ & \raggedright 1,609 (3/3) $\cdot$ 4.02$\times$ & \raggedright 400 (3/3) \tabularnewline
\raggedright GCD & \raggedright 32 & \raggedright 5,000 & \raggedright 2,175 (5/5) $\cdot$ 5.33$\times$ & \raggedright 2,940 (5/5) $\cdot$ 7.2$\times$ & \raggedright 2,339 (3/3) $\cdot$ 5.73$\times$ & \raggedright 408 (3/3) \tabularnewline
\raggedright GCD & \raggedright 64 & \raggedright 10,000 & \raggedright 3,008 (5/5) $\cdot$ 7.53$\times$ & \raggedright 5,790 (5/5) $\cdot$ 14.5$\times$ & \raggedright 4,487 (3/3) $\cdot$ 11.2$\times$ & \raggedright 399 (3/3) \tabularnewline
\raggedright GCD & \raggedright 128 & \raggedright 20,000 & \raggedright 4,900 (5/5) $\cdot$ 11.8$\times$ & \raggedright 11,330 (5/5) $\cdot$ 27.2$\times$ & \raggedright 8,653 (3/3) $\cdot$ 20.8$\times$ & \raggedright 416 (3/3) \tabularnewline
\raggedright GCD & \raggedright 320 & \raggedright 50,000 & \raggedright 12,125 (5/5) $\cdot$ 28.1$\times$ & \raggedright 26,413 (5/5) $\cdot$ 61.1$\times$ & \raggedright 16,741 (3/3) $\cdot$ 38.7$\times$ & \raggedright 432 (3/3) \tabularnewline
\bottomrule
\end{tabular}
\par\smallskip\scriptsize t* = geometric mean over seeds of the first evaluation step with val acc $\geq$ threshold. (k/n) = seeds crossing / seeds with logs. 'never' = no seed crossed and every run finished its budget; $\geq$ = some seeds censored, so the value is a lower bound on the geometric mean. Ratios: geometric-mean ratio to the matched reference with a seed-bootstrap 95\% CI; $\geq$X$\times$ = lower bound because the cell has censored seeds.
\end{table}

%% file: tables/app_T_block_tests.tex
\begin{table}[p]
\centering
\scriptsize
\setlength{\tabcolsep}{3pt}
\caption{Dose-response tests for the block sweep (t* at 0.9; resolved runs, plus running uncrossed runs already followed past every observed crossing of the series). JT = one-sided Jonckheere--Terpstra that t* increases with K, censored runs tied at the top (20,000 permutations); Page = Page's L with seeds as blocks (complete seeds only); AFT = log-normal accelerated failure time slope with seed-cluster bootstrap CI; onset = smallest K whose restricted geometric-mean t* exceeds 1.5$\times$ that at K = 1, and the step interval it implies. (part 1 of 2)}
\label{tab:app_T_block_tests_part1}\label{tab:23}
\begin{tabular}{@{}p{2.2cm}p{\dimexpr(\linewidth-2.4cm)/5-2\tabcolsep\relax}p{\dimexpr(\linewidth-2.4cm)/5-2\tabcolsep\relax}p{\dimexpr(\linewidth-2.4cm)/5-2\tabcolsep\relax}p{\dimexpr(\linewidth-2.4cm)/5-2\tabcolsep\relax}p{\dimexpr(\linewidth-2.4cm)/5-2\tabcolsep\relax}@{}}
\toprule
\raggedright Task & \raggedright Scheme & \raggedright resolved runs & \raggedright JT p (1-sided) & \raggedright Page p (seeds as blocks) & \raggedright AFT slope of log t* per doubling of K \tabularnewline
\midrule
\raggedright mod-97 addition & \raggedright block\_easy & \raggedright 40/40 & \raggedright 5e-05 & \raggedright 0.00025 (5 seeds) & \raggedright 1.76 [1.36, 2.40] \tabularnewline
\raggedright mod-97 addition & \raggedright block\_hard & \raggedright 40/40 & \raggedright 5e-05 & \raggedright 0.00025 (5 seeds) & \raggedright 2.02 [1.52, 2.51] \tabularnewline
\raggedright mod-97 addition & \raggedright levelperm & \raggedright 24/24 & \raggedright 5e-05 & \raggedright 0.00025 (3 seeds) & \raggedright 1.08 [0.86, 1.40] \tabularnewline
\raggedright mod-97 addition & \raggedright block\_shuffled & \raggedright 24/24 & \raggedright 0.612 & \raggedright 0.744 (3 seeds) & \raggedright -0.00 [-0.00, -0.00] \tabularnewline
\raggedright mod-97 multiplication & \raggedright block\_easy & \raggedright 18/18 & \raggedright 0.00085 & \raggedright 0.00475 (3 seeds) & \raggedright 1.35 [1.20, 1.37] \tabularnewline
\raggedright mod-97 multiplication & \raggedright block\_hard & \raggedright 18/18 & \raggedright 0.0011 & \raggedright 0.006 (3 seeds) & \raggedright 1.20 [1.14, 1.22] \tabularnewline
\raggedright mod-97 multiplication & \raggedright block\_shuffled & \raggedright 18/18 & \raggedright 0.768 & \raggedright 0.803 (3 seeds) & \raggedright -0.00 [-0.01, 0.00] \tabularnewline
\raggedright S5 composition & \raggedright block\_easy & \raggedright 24/24 & \raggedright 0.0006 & \raggedright 0.00225 (3 seeds) & \raggedright 1.78 [1.45, 1.89] \tabularnewline
\raggedright S5 composition & \raggedright block\_hard & \raggedright 24/24 & \raggedright 0.0003 & \raggedright 0.00175 (3 seeds) & \raggedright 1.91 [1.68, 1.93] \tabularnewline
\raggedright S5 composition & \raggedright levelperm & \raggedright 24/24 & \raggedright 0.0005 & \raggedright 0.002 (3 seeds) & \raggedright 1.74 [1.44, 1.85] \tabularnewline
\raggedright S5 composition & \raggedright block\_shuffled & \raggedright 24/24 & \raggedright 0.142 & \raggedright 0.19 (3 seeds) & \raggedright 0.01 [0.00, 0.02] \tabularnewline
\raggedright 4-digit addition & \raggedright block\_easy & \raggedright 27/27 & \raggedright 5e-05 & \raggedright 0.00025 (3 seeds) & \raggedright 0.70 [0.61, 0.76] \tabularnewline
\raggedright 4-digit addition & \raggedright block\_hard & \raggedright 27/27 & \raggedright 5e-05 & \raggedright 0.00025 (3 seeds) & \raggedright 0.81 [0.77, 0.90] \tabularnewline
\raggedright 4-digit addition & \raggedright levelperm & \raggedright 27/27 & \raggedright 5e-05 & \raggedright 0.00025 (3 seeds) & \raggedright 0.66 [0.59, 0.76] \tabularnewline
\raggedright 4-digit addition & \raggedright block\_shuffled & \raggedright 27/27 & \raggedright 0.702 & \raggedright 0.731 (3 seeds) & \raggedright -0.00 [-0.00, 0.00] \tabularnewline
\raggedright sort-8 & \raggedright block\_easy & \raggedright 18/18 & \raggedright 5e-05 & \raggedright 0.00025 (3 seeds) & \raggedright 0.23 [0.22, 0.25] \tabularnewline
\raggedright sort-8 & \raggedright block\_hard & \raggedright 18/18 & \raggedright 5e-05 & \raggedright 0.00025 (3 seeds) & \raggedright 0.23 [0.23, 0.23] \tabularnewline
\raggedright sort-8 & \raggedright block\_shuffled & \raggedright 18/18 & \raggedright 0.0729 & \raggedright 0.005 (3 seeds) & \raggedright 0.01 [0.00, 0.01] \tabularnewline
\raggedright GCD & \raggedright block\_easy & \raggedright 45/45 & \raggedright 5e-05 & \raggedright 0.00025 (5 seeds) & \raggedright 0.39 [0.38, 0.39] \tabularnewline
\raggedright GCD & \raggedright block\_hard & \raggedright 45/45 & \raggedright 5e-05 & \raggedright 0.00025 (5 seeds) & \raggedright 0.49 [0.48, 0.50] \tabularnewline
\raggedright GCD & \raggedright levelperm & \raggedright 27/27 & \raggedright 5e-05 & \raggedright 0.00025 (3 seeds) & \raggedright 0.43 [0.42, 0.45] \tabularnewline
\bottomrule
\end{tabular}
\end{table}

\begin{table}[p]
\centering
\scriptsize
\setlength{\tabcolsep}{3pt}
\caption{Dose-response tests for the block sweep (t* at 0.9; resolved runs, plus running uncrossed runs already followed past every observed crossing of the series). JT = one-sided Jonckheere--Terpstra that t* increases with K, censored runs tied at the top (20,000 permutations); Page = Page's L with seeds as blocks (complete seeds only); AFT = log-normal accelerated failure time slope with seed-cluster bootstrap CI; onset = smallest K whose restricted geometric-mean t* exceeds 1.5$\times$ that at K = 1, and the step interval it implies. (part 1 of 2) (continued)}
\label{tab:app_T_block_tests_part1_cont2}\label{tab:24}
\begin{tabular}{@{}p{2.2cm}p{\dimexpr(\linewidth-2.4cm)/5-2\tabcolsep\relax}p{\dimexpr(\linewidth-2.4cm)/5-2\tabcolsep\relax}p{\dimexpr(\linewidth-2.4cm)/5-2\tabcolsep\relax}p{\dimexpr(\linewidth-2.4cm)/5-2\tabcolsep\relax}p{\dimexpr(\linewidth-2.4cm)/5-2\tabcolsep\relax}@{}}
\toprule
\raggedright Task & \raggedright Scheme & \raggedright resolved runs & \raggedright JT p (1-sided) & \raggedright Page p (seeds as blocks) & \raggedright AFT slope of log t* per doubling of K \tabularnewline
\midrule
\raggedright GCD & \raggedright block\_shuffled & \raggedright 27/27 & \raggedright 0.0272 & \raggedright 0.0112 (3 seeds) & \raggedright 0.01 [0.01, 0.01] \tabularnewline
\bottomrule
\end{tabular}
\end{table}

\begin{table}[p]
\centering
\scriptsize
\setlength{\tabcolsep}{3pt}
\caption{Dose-response tests for the block sweep (t* at 0.9; resolved runs, plus running uncrossed runs already followed past every observed crossing of the series). JT = one-sided Jonckheere--Terpstra that t* increases with K, censored runs tied at the top (20,000 permutations); Page = Page's L with seeds as blocks (complete seeds only); AFT = log-normal accelerated failure time slope with seed-cluster bootstrap CI; onset = smallest K whose restricted geometric-mean t* exceeds 1.5$\times$ that at K = 1, and the step interval it implies. (part 2 of 2)}
\label{tab:app_T_block_tests_part2}\label{tab:25}
\begin{tabular}{@{}p{2.2cm}p{\dimexpr(\linewidth-2.4cm)/4-2\tabcolsep\relax}p{\dimexpr(\linewidth-2.4cm)/4-2\tabcolsep\relax}p{\dimexpr(\linewidth-2.4cm)/4-2\tabcolsep\relax}p{\dimexpr(\linewidth-2.4cm)/4-2\tabcolsep\relax}@{}}
\toprule
\raggedright Task & \raggedright onset K (1.5$\times$) & \raggedright onset K (2$\times$, vs same-K shuffled) & \raggedright onset in steps & \raggedright 2$\times$ onset: steps $\cdot$ 95\% bootstrap K $\cdot$ ratio at / below \tabularnewline
\midrule
\raggedright mod-97 addition & \raggedright 4 & \raggedright K=3 & \raggedright (9, 37] & \raggedright (18, 28] $\cdot$ K 3--4 $\cdot$ 2.3$\times$ at K=3, 1.2$\times$ at K=2 \tabularnewline
\raggedright mod-97 addition & \raggedright 4 & \raggedright K=4 & \raggedright (9, 37] & \raggedright (9, 37] $\cdot$ K 4 $\cdot$ $\geq$29$\times$ at K=4, 0.88$\times$ at K=1 \tabularnewline
\raggedright mod-97 addition & \raggedright 16 & \raggedright K=16 & \raggedright (37, 147] & \raggedright (37, 147] $\cdot$ K 16 $\cdot$ $\geq$38$\times$ at K=16, 1.4$\times$ at K=4 \tabularnewline
\raggedright mod-97 addition & \raggedright none & \raggedright  & \raggedright --- & \raggedright  \tabularnewline
\raggedright mod-97 multiplication & \raggedright 16 & \raggedright K=8 & \raggedright (9, 147] & \raggedright (37, 74] $\cdot$ K 4--8 $\cdot$ 2.7$\times$ at K=8, 1.7$\times$ at K=4 \tabularnewline
\raggedright mod-97 multiplication & \raggedright 16 & \raggedright K=16 & \raggedright (9, 147] & \raggedright (9, 147] $\cdot$ K 16 $\cdot$ $\geq$83$\times$ at K=16, 0.97$\times$ at K=1 \tabularnewline
\raggedright mod-97 multiplication & \raggedright none & \raggedright  & \raggedright --- & \raggedright  \tabularnewline
\raggedright S5 composition & \raggedright 4 & \raggedright K=4 & \raggedright (14, 56] & \raggedright (14, 56] $\cdot$ K 4 $\cdot$ $\geq$23$\times$ at K=4, 1.1$\times$ at K=1 \tabularnewline
\raggedright S5 composition & \raggedright 4 & \raggedright K=4 & \raggedright (14, 56] & \raggedright (14, 56] $\cdot$ K 4 $\cdot$ $\geq$23$\times$ at K=4, 0.79$\times$ at K=1 \tabularnewline
\raggedright S5 composition & \raggedright 4 & \raggedright K=4 & \raggedright (14, 56] & \raggedright (14, 56] $\cdot$ K 4 $\cdot$ $\geq$23$\times$ at K=4, 1.2$\times$ at K=1 \tabularnewline
\raggedright S5 composition & \raggedright none & \raggedright  & \raggedright --- & \raggedright  \tabularnewline
\raggedright 4-digit addition & \raggedright 2 & \raggedright K=2 & \raggedright (156, 312] & \raggedright (156, 312] $\cdot$ K 2--4 $\cdot$ 3.3$\times$ at K=2, 1.6$\times$ at K=1 \tabularnewline
\raggedright 4-digit addition & \raggedright 8 & \raggedright K=4 & \raggedright (625, 1,250] & \raggedright (312, 625] $\cdot$ K 1--8 $\cdot$ 2.2$\times$ at K=4, 1.4$\times$ at K=2 \tabularnewline
\raggedright 4-digit addition & \raggedright 4 & \raggedright K=4 & \raggedright (312, 625] & \raggedright (312, 625] $\cdot$ K 1--4 $\cdot$ 3.3$\times$ at K=4, 1.7$\times$ at K=2 \tabularnewline
\raggedright 4-digit addition & \raggedright none & \raggedright  & \raggedright --- & \raggedright  \tabularnewline
\bottomrule
\end{tabular}
\end{table}

\begin{table}[p]
\centering
\scriptsize
\setlength{\tabcolsep}{3pt}
\caption{Dose-response tests for the block sweep (t* at 0.9; resolved runs, plus running uncrossed runs already followed past every observed crossing of the series). JT = one-sided Jonckheere--Terpstra that t* increases with K, censored runs tied at the top (20,000 permutations); Page = Page's L with seeds as blocks (complete seeds only); AFT = log-normal accelerated failure time slope with seed-cluster bootstrap CI; onset = smallest K whose restricted geometric-mean t* exceeds 1.5$\times$ that at K = 1, and the step interval it implies. (part 2 of 2) (continued)}
\label{tab:app_T_block_tests_part2_cont2}\label{tab:26}
\begin{tabular}{@{}p{2.2cm}p{\dimexpr(\linewidth-2.4cm)/4-2\tabcolsep\relax}p{\dimexpr(\linewidth-2.4cm)/4-2\tabcolsep\relax}p{\dimexpr(\linewidth-2.4cm)/4-2\tabcolsep\relax}p{\dimexpr(\linewidth-2.4cm)/4-2\tabcolsep\relax}@{}}
\toprule
\raggedright Task & \raggedright onset K (1.5$\times$) & \raggedright onset K (2$\times$, vs same-K shuffled) & \raggedright onset in steps & \raggedright 2$\times$ onset: steps $\cdot$ 95\% bootstrap K $\cdot$ ratio at / below \tabularnewline
\midrule
\raggedright sort-8 & \raggedright 64 & \raggedright K=64 & \raggedright (2,500, 10,000] & \raggedright (2,500, 10,000] $\cdot$ K 64 $\cdot$ 2.5$\times$ at K=64, 1.2$\times$ at K=16 \tabularnewline
\raggedright sort-8 & \raggedright 64 & \raggedright K=64 & \raggedright (2,500, 10,000] & \raggedright (2,500, 10,000] $\cdot$ K 64 $\cdot$ 2.4$\times$ at K=64, 1.1$\times$ at K=16 \tabularnewline
\raggedright sort-8 & \raggedright none & \raggedright  & \raggedright --- & \raggedright  \tabularnewline
\raggedright GCD & \raggedright 16 & \raggedright K=16 & \raggedright (1,250, 2,500] & \raggedright (1,250, 2,500] $\cdot$ K 16 $\cdot$ 2.8$\times$ at K=16, 1.7$\times$ at K=8 \tabularnewline
\raggedright GCD & \raggedright 4 & \raggedright K=4 & \raggedright (312, 625] & \raggedright (312, 625] $\cdot$ K 4 $\cdot$ 2.2$\times$ at K=4, 1.3$\times$ at K=2 \tabularnewline
\raggedright GCD & \raggedright 16 & \raggedright K=8 & \raggedright (1,250, 2,500] & \raggedright (625, 1,250] $\cdot$ K 8--16 $\cdot$ 2$\times$ at K=8, 1.4$\times$ at K=4 \tabularnewline
\raggedright GCD & \raggedright none & \raggedright  & \raggedright --- & \raggedright  \tabularnewline
\bottomrule
\end{tabular}
\end{table}

%% file: tables/app_T_momentum.tex
\begin{table}[p]
\centering
\scriptsize
\setlength{\tabcolsep}{3pt}
\caption{Optimizer-timescale test (a hypothesis formed after the first block-length runs), mod-97 addition block\_easy, t* at 0.9. Cell: t* (k/n) $\cdot$ ratio to block\_shuffled K=4 with the same AdamW betas. The default row ($\beta$1=0.9, $\beta$2=0.98) pools the block sweep (K=1,4,16,64; seeds 42/123/456) with this sweep (K=2,3,8); its reference is the block sweep's block\_shuffled K=4. (part 1 of 2)}
\label{tab:app_T_momentum_part1}\label{tab:27}
\begin{tabular}{@{}p{2.2cm}p{\dimexpr(\linewidth-2.4cm)/6-2\tabcolsep\relax}p{\dimexpr(\linewidth-2.4cm)/6-2\tabcolsep\relax}p{\dimexpr(\linewidth-2.4cm)/6-2\tabcolsep\relax}p{\dimexpr(\linewidth-2.4cm)/6-2\tabcolsep\relax}p{\dimexpr(\linewidth-2.4cm)/6-2\tabcolsep\relax}p{\dimexpr(\linewidth-2.4cm)/6-2\tabcolsep\relax}@{}}
\toprule
\raggedright Optimizer & \raggedright $\tau$\_m = 1/(1$-$$\beta$1) & \raggedright $\tau$\_v = 1/(1$-$$\beta$2) & \raggedright shuffled ref. t* (K=4) & \raggedright K=1 (9 st.) & \raggedright K=2 (18 st.) & \raggedright K=3 (28 st.) \tabularnewline
\midrule
\raggedright $\beta$1=0.5 & \raggedright 2 & \raggedright 50 & \raggedright 974 & \raggedright 1,029 (3/3) $\cdot$ 1.06$\times$ & \raggedright 1,267 (3/3) $\cdot$ 1.3$\times$ & \raggedright $\geq$93,808 (1/3) $\cdot$ $\geq$96.3$\times$ \tabularnewline
\raggedright $\beta$1=0.9 (default) & \raggedright 10 & \raggedright 50 & \raggedright 1,127 & \raggedright 1,068 (3/3) $\cdot$ 0.948$\times$ & \raggedright 1,298 (3/3) $\cdot$ 1.15$\times$ & \raggedright 2,618 (3/3) $\cdot$ 2.32$\times$ \tabularnewline
\raggedright $\beta$1=0.98 & \raggedright 50 & \raggedright 50 & \raggedright 1,477 & \raggedright 1,475 (3/3) $\cdot$ 0.998$\times$ & \raggedright 1,553 (3/3) $\cdot$ 1.05$\times$ & \raggedright 3,408 (3/3) $\cdot$ 2.31$\times$ \tabularnewline
\raggedright $\beta$1=0.995 & \raggedright 200 & \raggedright 50 & \raggedright 2,262 & \raggedright 2,333 (3/3) $\cdot$ 1.03$\times$ & \raggedright 2,544 (3/3) $\cdot$ 1.12$\times$ & \raggedright 14,472 (3/3) $\cdot$ 6.4$\times$ \tabularnewline
\raggedright $\beta$2=0.9 ($\beta$1=0.9) & \raggedright 10 & \raggedright 10 & \raggedright 1,086 & \raggedright 1,120 (3/3) $\cdot$ 1.03$\times$ & \raggedright 1,329 (3/3) $\cdot$ 1.22$\times$ & \raggedright 3,151 (3/3) $\cdot$ 2.9$\times$ \tabularnewline
\raggedright $\beta$2=0.999 ($\beta$1=0.9) & \raggedright 10 & \raggedright 1000 & \raggedright 1,654 & \raggedright 1,148 (3/3) $\cdot$ 0.694$\times$ & \raggedright 1,274 (3/3) $\cdot$ 0.77$\times$ & \raggedright 2,699 (3/3) $\cdot$ 1.63$\times$ \tabularnewline
\bottomrule
\end{tabular}
\end{table}

\begin{table}[p]
\centering
\scriptsize
\setlength{\tabcolsep}{3pt}
\caption{Optimizer-timescale test (a hypothesis formed after the first block-length runs), mod-97 addition block\_easy, t* at 0.9. Cell: t* (k/n) $\cdot$ ratio to block\_shuffled K=4 with the same AdamW betas. The default row ($\beta$1=0.9, $\beta$2=0.98) pools the block sweep (K=1,4,16,64; seeds 42/123/456) with this sweep (K=2,3,8); its reference is the block sweep's block\_shuffled K=4. (part 2 of 2)}
\label{tab:app_T_momentum_part2}\label{tab:28}
\begin{tabular}{@{}p{2.2cm}p{\dimexpr(\linewidth-2.4cm)/6-2\tabcolsep\relax}p{\dimexpr(\linewidth-2.4cm)/6-2\tabcolsep\relax}p{\dimexpr(\linewidth-2.4cm)/6-2\tabcolsep\relax}p{\dimexpr(\linewidth-2.4cm)/6-2\tabcolsep\relax}p{\dimexpr(\linewidth-2.4cm)/6-2\tabcolsep\relax}p{\dimexpr(\linewidth-2.4cm)/6-2\tabcolsep\relax}@{}}
\toprule
\raggedright Optimizer & \raggedright K=4 (37 st.) & \raggedright K=8 (74 st.) & \raggedright K=16 (147 st.) & \raggedright K=64 (588 st.) & \raggedright onset ($\geq$2$\times$) & \raggedright onset (steps) \tabularnewline
\midrule
\raggedright $\beta$1=0.5 & \raggedright never (0/3) $\cdot$ $\geq$103$\times$ & \raggedright never (0/3) $\cdot$ $\geq$103$\times$ & \raggedright never (0/3) $\cdot$ $\geq$103$\times$ & \raggedright never (0/3) $\cdot$ $\geq$103$\times$ & \raggedright K=3 (28 steps) & \raggedright 28 \tabularnewline
\raggedright $\beta$1=0.9 (default) & \raggedright $\geq$59,202 (1/3) $\cdot$ $\geq$52.5$\times$ & \raggedright never (0/3) $\cdot$ $\geq$88.8$\times$ & \raggedright never (0/3) $\cdot$ $\geq$88.8$\times$ & \raggedright never (0/3) $\cdot$ $\geq$88.8$\times$ & \raggedright K=3 (28 steps) & \raggedright 28 \tabularnewline
\raggedright $\beta$1=0.98 & \raggedright $\geq$10,452 (2/3) $\cdot$ $\geq$7.07$\times$ & \raggedright never (0/3) $\cdot$ $\geq$67.7$\times$ & \raggedright never (0/3) $\cdot$ $\geq$67.7$\times$ & \raggedright never (0/3) $\cdot$ $\geq$67.7$\times$ & \raggedright K=3 (28 steps) & \raggedright 28 \tabularnewline
\raggedright $\beta$1=0.995 & \raggedright never (0/3) $\cdot$ $\geq$44.2$\times$ & \raggedright never (0/3) $\cdot$ $\geq$44.2$\times$ & \raggedright never (0/3) $\cdot$ $\geq$44.2$\times$ & \raggedright never (0/3) $\cdot$ $\geq$44.2$\times$ & \raggedright K=3 (28 steps) & \raggedright 28 \tabularnewline
\raggedright $\beta$2=0.9 ($\beta$1=0.9) & \raggedright $\geq$74,993 (1/3) $\cdot$ $\geq$69$\times$ & \raggedright  & \raggedright never (0/3) $\cdot$ $\geq$92.1$\times$ & \raggedright  & \raggedright K=3 (28 steps) & \raggedright 28 \tabularnewline
\raggedright $\beta$2=0.999 ($\beta$1=0.9) & \raggedright never (0/3) $\cdot$ $\geq$60.5$\times$ & \raggedright  & \raggedright never (0/3) $\cdot$ $\geq$60.5$\times$ & \raggedright  & \raggedright K=4 (37 steps) & \raggedright 37 \tabularnewline
\bottomrule
\end{tabular}
\par\smallskip\scriptsize Onset = smallest K with ratio $\geq$ 2$\times$ (lower bounds $\geq$ 2$\times$ count); Onset in steps = K $\times$ 9.19 (one epoch). t* = geometric mean over seeds of the first evaluation step with val acc $\geq$ threshold. (k/n) = seeds crossing / seeds with logs. 'never' = no seed crossed and every run finished its budget; $\geq$ = some seeds censored, so the value is a lower bound on the geometric mean. Ratios: geometric-mean ratio to the matched reference with a seed-bootstrap 95\% CI; $\geq$X$\times$ = lower bound because the cell has censored seeds.
\end{table}

%% file: sections/app_F.tex
\clearpage
\section{Subsets, Repetition and Replay: Details}
\label{app:F}

\begin{figure}[h]
\centering
\includegraphics[width=0.6\textwidth]{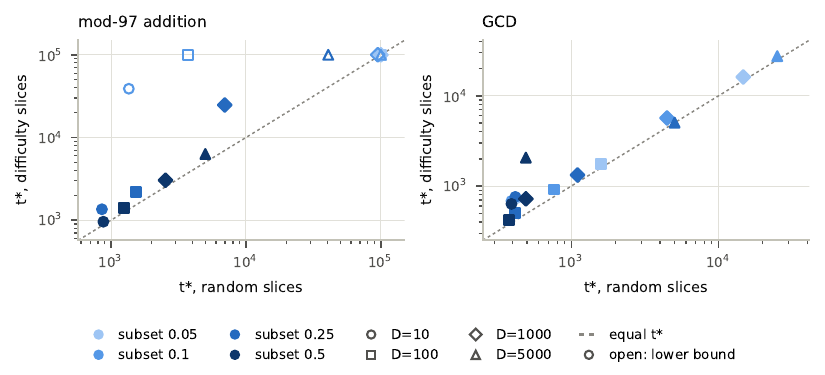}
\vspace{0pt}
\caption{Random versus difficulty-selected subsets at matched size $m$, dwell $D$, repetition and exposure. Each point is one $(m, D)$ cell: $t^*$ with random subsets (x-axis) against $t^*$ with difficulty slices (y-axis); open markers are lower bounds from censored runs. Points far to the right show the size effect, points above the diagonal the bias effect.}
\label{fig:7}
\end{figure}

Table~\ref{tab:29} gives the seed-paired ratio of difficulty slices to random subsets for every $(m, D)$ cell, and Tables~\ref{tab:30}--\ref{tab:32} every arm relative to the shuffled anchor, with the repetitions per visit. The slice-width prediction stated in the submitted version, that difficulty slices visited in random order delay more when they are narrower and held longer, holds on both tasks. On mod-97 addition, difficulty slices with $m = 0.25$ cost 1.2$\times$ with 10-step visits and 22$\times$ with 1,000-step visits. On GCD, slices with $m = 0.1$ cost 1.6$\times$ with 10-step visits and 63$\times$ with 5,000-step visits.

\textbf{Immediate repetition at full support.} Each batch of a shuffled, exposure-equal stream over $\lceil T/k \rceil$ steps is repeated $k \in \{1, 2, 4, 8, 16\}$ times in a row. Every window longer than $k$ epochs then has full support and $\Gamma \approx 0$, and the run sees $k$ times fewer distinct batches. Before these runs we wrote down three readings: under the support account no $k$ blocks the transition and $t^*$ in steps rises at most about $k$-fold; if immediate repetition caused the block of a sort, $t^*$ would rise steeply with $k$; if reuse helps as in \citet{dandi2024benefits} and \citet{arnaboldi2024repetita}, small $k$ needs no more distinct batches than $k = 1$. Table~\ref{tab:34} gives $t^*$, the ratio to $k = 1$ and $t^*/k$, the number of distinct batches before the transition. Table~\ref{tab:35} places the random 5\% subsets held for 5 steps next to those held for 10 to 5,000 steps. At $k = 2$ the number of distinct batches before the transition is 0.56$\times$ (mod-97 addition), 0.65$\times$ (GCD) and 0.42$\times$ ($S_5$) of that at $k = 1$, and at $k = 4$ it is 0.33$\times$ (mod-97 addition), 0.47$\times$ (GCD) and 0.22$\times$ ($S_5$) of that at $k = 1$.

Tables~\ref{tab:38} and~\ref{tab:39}--\ref{tab:40} give the replay runs, and Table~\ref{tab:41} the smallest $\rho$ at which every seed of each arm crosses. The order of a task, direction and $\rho$ is determined when the censoring-aware intervals of $t^*$ of the two arms do not overlap; a censored arm's interval reaches to infinity. Of the 48 pairs, neither arm crosses in 8 and the intervals overlap in 7; of the other 33, replay from all examples is faster in 32 and seen-only replay in 1. In three easy$\to$hard cells seen-only replay gets every seed across at a smaller $\rho$ than replay from all, though much later (Table~\ref{tab:41}). On hard$\to$easy mod-97 addition the delay falls to 3.4$\times$ at $\rho = 5\%$ and 1.2$\times$ at $\rho = 25\%$; on 4-digit addition, $\rho = 1\%$ already brings $t^*$ to 1,228 steps (easy$\to$hard; shuffled 568).

\input{tables/tab_main_slices}

\textbf{Dwell or repetition on mod-97 addition.} Table~\ref{tab:36} gives random 5\% subsets of mod-97 addition at $D \in \{5, 10, 20\}$ steps and $B \in \{256, 512, 1024\}$, each $B$ with its own shuffled reference (at $B = 512$ the cells come from the reuse and subset experiments). In this grid $r = DB/(mN)$ and the number of samples per visit $DB$ are the same variable, so the design separates $r$ from $D$, not $r$ from $DB$. Classifying the 27 resolved runs as blocked or not by one threshold misclassifies 3 of them on $D$ and 5 on $r$.

\textbf{Dwell or repetition on GCD.} Table~\ref{tab:37} repeats the design on GCD with random 5\% subsets held $D \in \{100, 300, 1000\}$ steps at $B \in \{128, 256, 512\}$, each $B$ with its own shuffled reference. Here $r = DB/2{,}000$, so again $r$ and $DB$ are the same variable. We had predicted that, as on mod-97 addition, the dwell separates delayed from undelayed cells better than $r$, with a harmful dwell of hundreds of steps. Every cell delays the transition at least twofold (2.6$\times$ to 78$\times$), so the comparison planned in advance cannot be made. Post hoc, at thresholds of 5$\times$ and 10$\times$ a threshold on $r$ misclassifies 0 and 0 of the 9 cells, one on $D$ 1 and 1, and the cell ratios have concordance 0.94 with $r$ and 0.88 with $D$: on GCD the repetition count orders the delays at least as well as the dwell. Held for 10 steps, the same 5\% subsets of GCD cost 0.98$\times$ (Table~\ref{tab:30}).

\textbf{Direction asymmetries.} Tables~\ref{tab:42}--\ref{tab:43} compare the two directions where they differ most. Over the whole run a time-reversed stream has the same support statistics, so a difference can only come from when the narrow stretches occur. With replay at $\rho = 25\%$ on mod-97 addition, $\Gamma$ is the same in both directions, but up to the faster direction's $t^*$ the effective support is smaller easy$\to$hard ($\phi = 0.01$ against 0.08), because the easiest levels of $\max(a, b)$ hold the fewest pairs; this matches the slower easy$\to$hard transition. On the GCD global sort $\phi$ is the same in both directions, and over the first tenth of the run $\Gamma$ is higher easy$\to$hard (0.94 against 0.80), yet hard$\to$easy is the slower direction; neither statistic explains this asymmetry. On 4-digit addition with blocks of 2 to 8 epochs the statistics of the two directions are identical and easy$\to$hard is slower, which the support statistics do not explain either.

\input{tables/app_T_slice}
\input{tables/app_T_reuse}
\input{tables/app_T_reuse_slices}
\input{tables/app_T_size_repetition}
\input{tables/app_T_dwell_repetition_gcd}
\input{tables/tab_main_replay}
\input{tables/app_T_replay}
\input{tables/app_T_replay_rho}
\input{tables/app_T_direction_asymmetry}

%% file: tables/tab_main_slices.tex
\begin{table}[t]
\centering
\footnotesize
\caption{Random versus difficulty-selected subsets at matched subset size, dwell $D$ (steps per visit), repetitions and exposure. Entries: seed-paired ratio $t^*$(difficulty slices) / $t^*$(random slices) (3 seeds; $>1$: difficulty selection delays more; $\geq$/$\leq$: bound because one arm has censored seeds; ---: neither arm has crossed). Last column: mean over cells where at least one arm crossed, with a cluster-bootstrap 95\% CI.}
\label{tab:slices}\label{tab:29}
\begin{tabular}{llrrrrr}
\toprule
Task & Subset & $D{=}10$ & $D{=}100$ & $D{=}1{,}000$ & $D{=}5{,}000$ & Pooled \\
\midrule
mod-97 addition & 0.05 & --- & --- & --- & --- & 2.69$\times$ [2.2--3.7] \\
 & 0.1 & $\geq$29$\times$ & $\geq$27$\times$ & 1.1$\times$ & --- &  \\
 & 0.25 & 1.6$\times$ & 1.4$\times$ & 3.6$\times$ & 2.5$\times$ &  \\
 & 0.5 & 1.1$\times$ & 1.1$\times$ & 1.2$\times$ & 1.3$\times$ &  \\
GCD & 0.05 & 1.7$\times$ & 1.1$\times$ & 1.1$\times$ &  & 1.41$\times$ [1.2--1.6] \\
 & 0.1 & 1.7$\times$ & 1.2$\times$ & 1.3$\times$ & 1.1$\times$ &  \\
 & 0.25 & 1.8$\times$ & 1.2$\times$ & 1.2$\times$ & 1.0$\times$ &  \\
 & 0.5 & 1.6$\times$ & 1.1$\times$ & 1.5$\times$ & 4.2$\times$ &  \\
\bottomrule
\end{tabular}
\end{table}

%% file: tables/app_T_slice.tex
\begin{table}[p]
\centering
\scriptsize
\setlength{\tabcolsep}{3pt}
\caption{Random vs difficulty slices at matched size, dwell and repetition (3 seeds). $\times$ shuffled = vs the matched-exposure shuffled runs. (part 1 of 2)}
\label{tab:app_T_slice_part1}\label{tab:30}
\begin{tabular}{@{}p{2.2cm}p{\dimexpr(\linewidth-2.4cm)/5-2\tabcolsep\relax}p{\dimexpr(\linewidth-2.4cm)/5-2\tabcolsep\relax}p{\dimexpr(\linewidth-2.4cm)/5-2\tabcolsep\relax}p{\dimexpr(\linewidth-2.4cm)/5-2\tabcolsep\relax}p{\dimexpr(\linewidth-2.4cm)/5-2\tabcolsep\relax}@{}}
\toprule
\raggedright Task & \raggedright subset frac & \raggedright dwell D & \raggedright within & \raggedright repetitions/visit & \raggedright random slices t* \tabularnewline
\midrule
\raggedright mod-97 addition & \raggedright 0.05 & \raggedright 10 & \raggedright shuffle & \raggedright 22 & \raggedright never (0/3) \tabularnewline
\raggedright mod-97 addition & \raggedright 0.05 & \raggedright 100 & \raggedright shuffle & \raggedright 218 & \raggedright never (0/3) \tabularnewline
\raggedright mod-97 addition & \raggedright 0.05 & \raggedright 1000 & \raggedright shuffle & \raggedright 2177 & \raggedright never (0/3) \tabularnewline
\raggedright mod-97 addition & \raggedright 0.05 & \raggedright 5000 & \raggedright shuffle & \raggedright 10884 & \raggedright never (0/3) \tabularnewline
\raggedright mod-97 addition & \raggedright 0.1 & \raggedright 10 & \raggedright shuffle & \raggedright 11 & \raggedright 1,355 (3/3) \tabularnewline
\raggedright mod-97 addition & \raggedright 0.1 & \raggedright 100 & \raggedright shuffle & \raggedright 109 & \raggedright 3,698 (3/3) \tabularnewline
\raggedright mod-97 addition & \raggedright 0.1 & \raggedright 100 & \raggedright sorted & \raggedright 109 & \raggedright (same as shuffle row) \tabularnewline
\raggedright mod-97 addition & \raggedright 0.1 & \raggedright 1000 & \raggedright shuffle & \raggedright 1088 & \raggedright $\geq$94,745 (1/3) \tabularnewline
\raggedright mod-97 addition & \raggedright 0.1 & \raggedright 1000 & \raggedright sorted & \raggedright 1088 & \raggedright (same as shuffle row) \tabularnewline
\raggedright mod-97 addition & \raggedright 0.1 & \raggedright 5000 & \raggedright shuffle & \raggedright 5442 & \raggedright never (0/3) \tabularnewline
\raggedright mod-97 addition & \raggedright 0.25 & \raggedright 10 & \raggedright shuffle & \raggedright 4 & \raggedright 856 (3/3) \tabularnewline
\raggedright mod-97 addition & \raggedright 0.25 & \raggedright 100 & \raggedright shuffle & \raggedright 44 & \raggedright 1,521 (3/3) \tabularnewline
\raggedright mod-97 addition & \raggedright 0.25 & \raggedright 1000 & \raggedright shuffle & \raggedright 435 & \raggedright 6,964 (3/3) \tabularnewline
\raggedright mod-97 addition & \raggedright 0.25 & \raggedright 5000 & \raggedright shuffle & \raggedright 2177 & \raggedright $\geq$40,749 (2/3) \tabularnewline
\raggedright mod-97 addition & \raggedright 0.5 & \raggedright 10 & \raggedright shuffle & \raggedright 2 & \raggedright 877 (3/3) \tabularnewline
\raggedright mod-97 addition & \raggedright 0.5 & \raggedright 100 & \raggedright shuffle & \raggedright 22 & \raggedright 1,247 (3/3) \tabularnewline
\raggedright mod-97 addition & \raggedright 0.5 & \raggedright 1000 & \raggedright shuffle & \raggedright 218 & \raggedright 2,534 (3/3) \tabularnewline
\raggedright mod-97 addition & \raggedright 0.5 & \raggedright 5000 & \raggedright shuffle & \raggedright 1088 & \raggedright 5,000 (3/3) \tabularnewline
\raggedright GCD & \raggedright 0.05 & \raggedright 10 & \raggedright shuffle & \raggedright 1 & \raggedright 425 (3/3) \tabularnewline
\raggedright GCD & \raggedright 0.05 & \raggedright 100 & \raggedright shuffle & \raggedright 13 & \raggedright 1,586 (3/3) \tabularnewline
\raggedright GCD & \raggedright 0.05 & \raggedright 1000 & \raggedright shuffle & \raggedright 128 & \raggedright 14,704 (3/3) \tabularnewline
\raggedright GCD & \raggedright 0.1 & \raggedright 10 & \raggedright shuffle & \raggedright 1 & \raggedright 391 (3/3) \tabularnewline
\raggedright GCD & \raggedright 0.1 & \raggedright 100 & \raggedright shuffle & \raggedright 6 & \raggedright 764 (3/3) \tabularnewline
\raggedright GCD & \raggedright 0.1 & \raggedright 100 & \raggedright sorted & \raggedright 6 & \raggedright (same as shuffle row) \tabularnewline
\raggedright GCD & \raggedright 0.1 & \raggedright 1000 & \raggedright shuffle & \raggedright 64 & \raggedright 4,463 (3/3) \tabularnewline
\raggedright GCD & \raggedright 0.1 & \raggedright 1000 & \raggedright sorted & \raggedright 64 & \raggedright (same as shuffle row) \tabularnewline
\bottomrule
\end{tabular}
\end{table}

\begin{table}[p]
\centering
\scriptsize
\setlength{\tabcolsep}{3pt}
\caption{Random vs difficulty slices at matched size, dwell and repetition (3 seeds). $\times$ shuffled = vs the matched-exposure shuffled runs. (part 1 of 2) (continued)}
\label{tab:app_T_slice_part1_cont2}\label{tab:31}
\begin{tabular}{@{}p{2.2cm}p{\dimexpr(\linewidth-2.4cm)/5-2\tabcolsep\relax}p{\dimexpr(\linewidth-2.4cm)/5-2\tabcolsep\relax}p{\dimexpr(\linewidth-2.4cm)/5-2\tabcolsep\relax}p{\dimexpr(\linewidth-2.4cm)/5-2\tabcolsep\relax}p{\dimexpr(\linewidth-2.4cm)/5-2\tabcolsep\relax}@{}}
\toprule
\raggedright Task & \raggedright subset frac & \raggedright dwell D & \raggedright within & \raggedright repetitions/visit & \raggedright random slices t* \tabularnewline
\midrule
\raggedright GCD & \raggedright 0.1 & \raggedright 5000 & \raggedright shuffle & \raggedright 320 & \raggedright 25,050 (3/3) \tabularnewline
\raggedright GCD & \raggedright 0.25 & \raggedright 10 & \raggedright shuffle & \raggedright 0 & \raggedright 416 (3/3) \tabularnewline
\raggedright GCD & \raggedright 0.25 & \raggedright 100 & \raggedright shuffle & \raggedright 3 & \raggedright 416 (3/3) \tabularnewline
\raggedright GCD & \raggedright 0.25 & \raggedright 1000 & \raggedright shuffle & \raggedright 26 & \raggedright 1,100 (3/3) \tabularnewline
\raggedright GCD & \raggedright 0.25 & \raggedright 5000 & \raggedright shuffle & \raggedright 128 & \raggedright 5,025 (3/3) \tabularnewline
\raggedright GCD & \raggedright 0.5 & \raggedright 10 & \raggedright shuffle & \raggedright 0 & \raggedright 391 (3/3) \tabularnewline
\raggedright GCD & \raggedright 0.5 & \raggedright 100 & \raggedright shuffle & \raggedright 1 & \raggedright 375 (3/3) \tabularnewline
\raggedright GCD & \raggedright 0.5 & \raggedright 1000 & \raggedright shuffle & \raggedright 13 & \raggedright 491 (3/3) \tabularnewline
\raggedright GCD & \raggedright 0.5 & \raggedright 5000 & \raggedright shuffle & \raggedright 64 & \raggedright 491 (3/3) \tabularnewline
\bottomrule
\end{tabular}
\end{table}

\begin{table}[p]
\centering
\scriptsize
\setlength{\tabcolsep}{3pt}
\caption{Random vs difficulty slices at matched size, dwell and repetition (3 seeds). $\times$ shuffled = vs the matched-exposure shuffled runs. (part 2 of 2)}
\label{tab:app_T_slice_part2}\label{tab:32}
\begin{tabular}{@{}p{2.2cm}p{\dimexpr(\linewidth-2.4cm)/5-2\tabcolsep\relax}p{\dimexpr(\linewidth-2.4cm)/5-2\tabcolsep\relax}p{\dimexpr(\linewidth-2.4cm)/5-2\tabcolsep\relax}p{\dimexpr(\linewidth-2.4cm)/5-2\tabcolsep\relax}p{\dimexpr(\linewidth-2.4cm)/5-2\tabcolsep\relax}@{}}
\toprule
\raggedright Task & \raggedright $\times$ shuffled (random) & \raggedright difficulty slices t* & \raggedright $\times$ shuffled (difficulty) & \raggedright difficulty / random (seed-paired) & \raggedright sign-flip p \tabularnewline
\midrule
\raggedright mod-97 addition & \raggedright $\geq$89$\times$ & \raggedright never (0/3) & \raggedright $\geq$89$\times$ & \raggedright 1$\times$ [1, 1] & \raggedright 1 \tabularnewline
\raggedright mod-97 addition & \raggedright $\geq$89$\times$ & \raggedright never (0/3) & \raggedright $\geq$89$\times$ & \raggedright 1$\times$ [1, 1] & \raggedright 1 \tabularnewline
\raggedright mod-97 addition & \raggedright $\geq$89$\times$ & \raggedright never (0/3) & \raggedright $\geq$89$\times$ & \raggedright 1$\times$ [1, 1] & \raggedright 1 \tabularnewline
\raggedright mod-97 addition & \raggedright $\geq$89$\times$ & \raggedright never (0/3) & \raggedright $\geq$89$\times$ & \raggedright 1$\times$ [1, 1] & \raggedright 1 \tabularnewline
\raggedright mod-97 addition & \raggedright 1.21$\times$ & \raggedright $\geq$38,875 (1/3) & \raggedright $\geq$34.6$\times$ & \raggedright 28.7$\times$ [5.22, 67.8] (bound) & \raggedright 0.125 \tabularnewline
\raggedright mod-97 addition & \raggedright 3.29$\times$ & \raggedright never (0/3) & \raggedright $\geq$89$\times$ & \raggedright 27$\times$ [23.1, 31] (bound) & \raggedright 0.125 \tabularnewline
\raggedright mod-97 addition & \raggedright  & \raggedright $\geq$57,108 (1/3) & \raggedright $\geq$50.8$\times$ & \raggedright 15.4$\times$ [4.31, 31] (bound) & \raggedright 0.125 \tabularnewline
\raggedright mod-97 addition & \raggedright $\geq$84.4$\times$ & \raggedright never (0/3) & \raggedright $\geq$89$\times$ & \raggedright 1.06$\times$ [1, 1.18] & \raggedright 0.5 \tabularnewline
\raggedright mod-97 addition & \raggedright  & \raggedright never (0/3) & \raggedright $\geq$89$\times$ & \raggedright 1.06$\times$ [1, 1.18] & \raggedright 0.5 \tabularnewline
\raggedright mod-97 addition & \raggedright $\geq$89$\times$ & \raggedright never (0/3) & \raggedright $\geq$89$\times$ & \raggedright 1$\times$ [1, 1] & \raggedright 1 \tabularnewline
\raggedright mod-97 addition & \raggedright 0.762$\times$ & \raggedright 1,355 (3/3) & \raggedright 1.21$\times$ & \raggedright 1.58$\times$ [1.32, 2.1] & \raggedright 0.125 \tabularnewline
\raggedright mod-97 addition & \raggedright 1.35$\times$ & \raggedright 2,200 (3/3) & \raggedright 1.96$\times$ & \raggedright 1.45$\times$ [1.03, 2.12] & \raggedright 0.125 \tabularnewline
\raggedright mod-97 addition & \raggedright 6.2$\times$ & \raggedright 24,726 (3/3) & \raggedright 22$\times$ & \raggedright 3.55$\times$ [1.68, 9.86] & \raggedright 0.125 \tabularnewline
\raggedright mod-97 addition & \raggedright $\geq$36.3$\times$ & \raggedright never (0/3) & \raggedright $\geq$89$\times$ & \raggedright 2.45$\times$ [1, 3.86] & \raggedright 0.25 \tabularnewline
\raggedright mod-97 addition & \raggedright 0.781$\times$ & \raggedright 958 (3/3) & \raggedright 0.853$\times$ & \raggedright 1.09$\times$ [1, 1.15] & \raggedright 0.25 \tabularnewline
\raggedright mod-97 addition & \raggedright 1.11$\times$ & \raggedright 1,409 (3/3) & \raggedright 1.25$\times$ & \raggedright 1.13$\times$ [1.04, 1.25] & \raggedright 0.125 \tabularnewline
\raggedright mod-97 addition & \raggedright 2.26$\times$ & \raggedright 3,033 (3/3) & \raggedright 2.7$\times$ & \raggedright 1.2$\times$ [1, 1.48] & \raggedright 0.25 \tabularnewline
\raggedright mod-97 addition & \raggedright 4.45$\times$ & \raggedright 6,326 (3/3) & \raggedright 5.63$\times$ & \raggedright 1.27$\times$ [1, 2] & \raggedright 0.25 \tabularnewline
\raggedright GCD & \raggedright 0.978$\times$ & \raggedright 733 (3/3) & \raggedright 1.69$\times$ & \raggedright 1.73$\times$ [1.67, 1.81] & \raggedright 0.125 \tabularnewline
\bottomrule
\end{tabular}
\end{table}

\begin{table}[p]
\centering
\scriptsize
\setlength{\tabcolsep}{3pt}
\caption{Random vs difficulty slices at matched size, dwell and repetition (3 seeds). $\times$ shuffled = vs the matched-exposure shuffled runs. (part 2 of 2) (continued)}
\label{tab:app_T_slice_part2_cont2}\label{tab:33}
\begin{tabular}{@{}p{2.2cm}p{\dimexpr(\linewidth-2.4cm)/5-2\tabcolsep\relax}p{\dimexpr(\linewidth-2.4cm)/5-2\tabcolsep\relax}p{\dimexpr(\linewidth-2.4cm)/5-2\tabcolsep\relax}p{\dimexpr(\linewidth-2.4cm)/5-2\tabcolsep\relax}p{\dimexpr(\linewidth-2.4cm)/5-2\tabcolsep\relax}@{}}
\toprule
\raggedright Task & \raggedright $\times$ shuffled (random) & \raggedright difficulty slices t* & \raggedright $\times$ shuffled (difficulty) & \raggedright difficulty / random (seed-paired) & \raggedright sign-flip p \tabularnewline
\midrule
\raggedright GCD & \raggedright 3.65$\times$ & \raggedright 1,757 (3/3) & \raggedright 4.05$\times$ & \raggedright 1.11$\times$ [1.01, 1.28] & \raggedright 0.125 \tabularnewline
\raggedright GCD & \raggedright 33.9$\times$ & \raggedright 16,158 (3/3) & \raggedright 37.2$\times$ & \raggedright 1.1$\times$ [1, 1.16] & \raggedright 0.25 \tabularnewline
\raggedright GCD & \raggedright 0.902$\times$ & \raggedright 683 (3/3) & \raggedright 1.57$\times$ & \raggedright 1.75$\times$ [1.69, 1.8] & \raggedright 0.125 \tabularnewline
\raggedright GCD & \raggedright 1.76$\times$ & \raggedright 914 (3/3) & \raggedright 2.1$\times$ & \raggedright 1.19$\times$ [1.17, 1.21] & \raggedright 0.125 \tabularnewline
\raggedright GCD & \raggedright  & \raggedright 886 (3/3) & \raggedright 2.04$\times$ & \raggedright 1.16$\times$ [0.882, 1.55] & \raggedright 0.25 \tabularnewline
\raggedright GCD & \raggedright 10.3$\times$ & \raggedright 5,687 (3/3) & \raggedright 13.1$\times$ & \raggedright 1.27$\times$ [1.18, 1.43] & \raggedright 0.125 \tabularnewline
\raggedright GCD & \raggedright  & \raggedright 5,474 (3/3) & \raggedright 12.6$\times$ & \raggedright 1.23$\times$ [1.05, 1.44] & \raggedright 0.125 \tabularnewline
\raggedright GCD & \raggedright 57.7$\times$ & \raggedright 27,556 (3/3) & \raggedright 63.5$\times$ & \raggedright 1.1$\times$ [1, 1.2] & \raggedright 0.25 \tabularnewline
\raggedright GCD & \raggedright 0.958$\times$ & \raggedright 758 (3/3) & \raggedright 1.74$\times$ & \raggedright 1.82$\times$ [1.61, 2] & \raggedright 0.125 \tabularnewline
\raggedright GCD & \raggedright 0.958$\times$ & \raggedright 499 (3/3) & \raggedright 1.15$\times$ & \raggedright 1.2$\times$ [1.13, 1.31] & \raggedright 0.125 \tabularnewline
\raggedright GCD & \raggedright 2.53$\times$ & \raggedright 1,323 (3/3) & \raggedright 3.05$\times$ & \raggedright 1.2$\times$ [0.955, 1.82] & \raggedright 0.5 \tabularnewline
\raggedright GCD & \raggedright 11.6$\times$ & \raggedright 5,050 (3/3) & \raggedright 11.6$\times$ & \raggedright 1$\times$ [1, 1.01] & \raggedright 0.25 \tabularnewline
\raggedright GCD & \raggedright 0.902$\times$ & \raggedright 633 (3/3) & \raggedright 1.46$\times$ & \raggedright 1.62$\times$ [1.56, 1.67] & \raggedright 0.125 \tabularnewline
\raggedright GCD & \raggedright 0.864$\times$ & \raggedright 416 (3/3) & \raggedright 0.958$\times$ & \raggedright 1.11$\times$ [1.07, 1.2] & \raggedright 0.125 \tabularnewline
\raggedright GCD & \raggedright 1.13$\times$ & \raggedright 722 (3/3) & \raggedright 1.66$\times$ & \raggedright 1.47$\times$ [0.778, 2.1] & \raggedright 0.25 \tabularnewline
\raggedright GCD & \raggedright 1.13$\times$ & \raggedright 2,068 (3/3) & \raggedright 4.76$\times$ & \raggedright 4.21$\times$ [0.778, 10.1] & \raggedright 0.25 \tabularnewline
\bottomrule
\end{tabular}
\par\smallskip\scriptsize t* = geometric mean over seeds of the first evaluation step with val acc $\geq$ threshold. (k/n) = seeds crossing / seeds with logs. 'never' = no seed crossed and every run finished its budget; $\geq$ = some seeds censored, so the value is a lower bound on the geometric mean. Ratios: geometric-mean ratio to the matched reference with a seed-bootstrap 95\% CI; $\geq$X$\times$ = lower bound because the cell has censored seeds. Seed-paired contrast: mean over seeds of log t*(difficulty) $-$ log t*(random) with the same seed, bootstrap over seeds; '(bound)' = difficulty arm censored.
\end{table}

%% file: tables/app_T_reuse.tex
\begin{table}[p]
\centering
\scriptsize
\setlength{\tabcolsep}{3pt}
\caption{Immediate reuse at full support (3 seeds): every batch of an exposure-matched shuffled stream is repeated k times in a row. t* at 0.9; ratio to k = 1 on the same task; t*/k = distinct batches seen by t*.}
\label{tab:app_T_reuse}\label{tab:34}
\begin{tabular}{@{}p{2.2cm}p{\dimexpr(\linewidth-2.4cm)/5-2\tabcolsep\relax}p{\dimexpr(\linewidth-2.4cm)/5-2\tabcolsep\relax}p{\dimexpr(\linewidth-2.4cm)/5-2\tabcolsep\relax}p{\dimexpr(\linewidth-2.4cm)/5-2\tabcolsep\relax}p{\dimexpr(\linewidth-2.4cm)/5-2\tabcolsep\relax}@{}}
\toprule
\raggedright Task & \raggedright repeats k & \raggedright t* (steps) & \raggedright $\times$ k=1 & \raggedright t*/k (distinct batches) & \raggedright $\times$ E0 shuffled \tabularnewline
\midrule
\raggedright mod-97 addition & \raggedright 1 & \raggedright 1,093 (3/3) & \raggedright 1$\times$ & \raggedright 1,093 & \raggedright 0.973$\times$ \tabularnewline
\raggedright mod-97 addition & \raggedright 2 & \raggedright 1,225 (3/3) & \raggedright 1.12$\times$ [1.02, 1.32] & \raggedright 612 & \raggedright 1.09$\times$ \tabularnewline
\raggedright mod-97 addition & \raggedright 4 & \raggedright 1,442 (3/3) & \raggedright 1.32$\times$ [1.12, 1.57] & \raggedright 360 & \raggedright 1.28$\times$ \tabularnewline
\raggedright mod-97 addition & \raggedright 8 & \raggedright 1,134 (3/3) & \raggedright 1.04$\times$ [0.871, 1.25] & \raggedright 142 & \raggedright 1.01$\times$ \tabularnewline
\raggedright mod-97 addition & \raggedright 16 & \raggedright 1,348 (3/3) & \raggedright 1.23$\times$ [1.08, 1.44] & \raggedright 84 & \raggedright 1.2$\times$ \tabularnewline
\raggedright GCD & \raggedright 1 & \raggedright 432 (3/3) & \raggedright 1$\times$ & \raggedright 432 & \raggedright 0.995$\times$ \tabularnewline
\raggedright GCD & \raggedright 2 & \raggedright 566 (3/3) & \raggedright 1.31$\times$ [1.18, 1.45] & \raggedright 283 & \raggedright 1.3$\times$ \tabularnewline
\raggedright GCD & \raggedright 4 & \raggedright 815 (3/3) & \raggedright 1.88$\times$ [1.69, 2.1] & \raggedright 204 & \raggedright 1.88$\times$ \tabularnewline
\raggedright GCD & \raggedright 8 & \raggedright 1,491 (3/3) & \raggedright 3.45$\times$ [3.14, 3.75] & \raggedright 186 & \raggedright 3.43$\times$ \tabularnewline
\raggedright GCD & \raggedright 16 & \raggedright 2,957 (3/3) & \raggedright 6.84$\times$ [6.34, 7.39] & \raggedright 185 & \raggedright 6.81$\times$ \tabularnewline
\raggedright S5 composition & \raggedright 1 & \raggedright 5,770 (3/3) & \raggedright 1$\times$ & \raggedright 5,770 & \raggedright 1.13$\times$ \tabularnewline
\raggedright S5 composition & \raggedright 2 & \raggedright 4,895 (3/3) & \raggedright 0.848$\times$ [0.556, 1.25] & \raggedright 2,448 & \raggedright 0.958$\times$ \tabularnewline
\raggedright S5 composition & \raggedright 4 & \raggedright 5,182 (3/3) & \raggedright 0.898$\times$ [0.589, 1.29] & \raggedright 1,295 & \raggedright 1.01$\times$ \tabularnewline
\raggedright S5 composition & \raggedright 8 & \raggedright 5,652 (3/3) & \raggedright 0.98$\times$ [0.625, 1.53] & \raggedright 707 & \raggedright 1.11$\times$ \tabularnewline
\raggedright S5 composition & \raggedright 16 & \raggedright 3,965 (3/3) & \raggedright 0.687$\times$ [0.451, 0.989] & \raggedright 248 & \raggedright 0.776$\times$ \tabularnewline
\bottomrule
\end{tabular}
\par\smallskip\scriptsize t* = geometric mean over seeds of the first evaluation step with val acc $\geq$ threshold. (k/n) = seeds crossing / seeds with logs. 'never' = no seed crossed and every run finished its budget; $\geq$ = some seeds censored, so the value is a lower bound on the geometric mean. Ratios: geometric-mean ratio to the matched reference with a seed-bootstrap 95\% CI; $\geq$X$\times$ = lower bound because the cell has censored seeds.
\end{table}

%% file: tables/app_T_reuse_slices.tex
\begin{table}[p]
\centering
\scriptsize
\setlength{\tabcolsep}{3pt}
\caption{mod-97 addition, subsets of 5\% of the training set: random subsets held D = 5 steps (reuse experiment) next to those held D = 10--5,000 steps (subset experiment); ratios to the matched-exposure shuffled t*.}
\label{tab:app_T_reuse_slices}\label{tab:35}
\begin{tabular}{@{}p{2.2cm}p{\dimexpr(\linewidth-2.4cm)/4-2\tabcolsep\relax}p{\dimexpr(\linewidth-2.4cm)/4-2\tabcolsep\relax}p{\dimexpr(\linewidth-2.4cm)/4-2\tabcolsep\relax}p{\dimexpr(\linewidth-2.4cm)/4-2\tabcolsep\relax}@{}}
\toprule
\raggedright Subset 0.05, dwell D & \raggedright random slices t* & \raggedright $\times$ E0 shuffled (random) & \raggedright difficulty slices t* & \raggedright $\times$ E0 shuffled (difficulty) \tabularnewline
\midrule
\raggedright 5 (RU) & \raggedright 2,074 (3/3) & \raggedright 1.85$\times$ & \raggedright not run & \raggedright  \tabularnewline
\raggedright 10 (P2) & \raggedright never (0/3) & \raggedright $\geq$89$\times$ & \raggedright never (0/3) & \raggedright $\geq$89$\times$ \tabularnewline
\raggedright 100 (P2) & \raggedright never (0/3) & \raggedright $\geq$89$\times$ & \raggedright never (0/3) & \raggedright $\geq$89$\times$ \tabularnewline
\raggedright 1000 (P2) & \raggedright never (0/3) & \raggedright $\geq$89$\times$ & \raggedright never (0/3) & \raggedright $\geq$89$\times$ \tabularnewline
\raggedright 5000 (P2) & \raggedright never (0/3) & \raggedright $\geq$89$\times$ & \raggedright never (0/3) & \raggedright $\geq$89$\times$ \tabularnewline
\bottomrule
\end{tabular}
\par\smallskip\scriptsize t* = geometric mean over seeds of the first evaluation step with val acc $\geq$ threshold. (k/n) = seeds crossing / seeds with logs. 'never' = no seed crossed and every run finished its budget; $\geq$ = some seeds censored, so the value is a lower bound on the geometric mean. Ratios: geometric-mean ratio to the matched reference with a seed-bootstrap 95\% CI; $\geq$X$\times$ = lower bound because the cell has censored seeds.
\end{table}

%% file: tables/app_T_size_repetition.tex
\begin{table}[p]
\centering
\scriptsize
\setlength{\tabcolsep}{3pt}
\caption{Size versus repetition (mod-97 addition, random slices of 5\% of the training set): dwell D (rows) $\times$ batch size B (columns). r = D$\cdot$B/(0.05$\cdot$4,704) repetitions per visit, D$\cdot$B samples per visit; ratio to matched\_random at the same B (run with this grid at B = 256 and 1,024; the matched-exposure shuffled runs at 512).}
\label{tab:app_T_size_repetition}\label{tab:36}
\begin{tabular}{@{}p{2.2cm}p{\dimexpr(\linewidth-2.4cm)/3-2\tabcolsep\relax}p{\dimexpr(\linewidth-2.4cm)/3-2\tabcolsep\relax}p{\dimexpr(\linewidth-2.4cm)/3-2\tabcolsep\relax}@{}}
\toprule
\raggedright dwell D (steps) & \raggedright B = 256 & \raggedright B = 512 & \raggedright B = 1024 \tabularnewline
\midrule
\raggedright 5 & \raggedright r=5.4, D$\cdot$B=1,280 $\cdot$ t* 1,981 (3/3) $\cdot$ 1.69$\times$ (S3) & \raggedright r=10.9, D$\cdot$B=2,560 $\cdot$ t* 2,074 (3/3) $\cdot$ 1.85$\times$ (RU) & \raggedright r=21.8, D$\cdot$B=5,120 $\cdot$ t* 1,875 (3/3) $\cdot$ 1.59$\times$ (S3) \tabularnewline
\raggedright 10 & \raggedright r=10.9, D$\cdot$B=2,560 $\cdot$ t* $\geq$40,830 (2/3) $\cdot$ $\geq$34.8$\times$ (S3) & \raggedright r=21.8, D$\cdot$B=5,120 $\cdot$ t* never (0/3) $\cdot$ $\geq$89$\times$ (P2) & \raggedright r=43.5, D$\cdot$B=10,240 $\cdot$ t* $\geq$96,217 (1/3) $\cdot$ $\geq$81.5$\times$ (S3) \tabularnewline
\raggedright 20 & \raggedright r=21.8, D$\cdot$B=5,120 $\cdot$ t* never (0/3) $\cdot$ $\geq$85.3$\times$ (S3) & \raggedright r=43.5, D$\cdot$B=10,240 $\cdot$ t* never (0/3) $\cdot$ $\geq$89$\times$ (S3) & \raggedright r=87.1, D$\cdot$B=20,480 $\cdot$ t* never (0/3) $\cdot$ $\geq$84.7$\times$ (S3) \tabularnewline
\bottomrule
\end{tabular}
\par\smallskip\scriptsize t* = geometric mean over seeds of the first evaluation step with val acc $\geq$ threshold. (k/n) = seeds crossing / seeds with logs. 'never' = no seed crossed and every run finished its budget; $\geq$ = some seeds censored, so the value is a lower bound on the geometric mean. Ratios: geometric-mean ratio to the matched reference with a seed-bootstrap 95\% CI; $\geq$X$\times$ = lower bound because the cell has censored seeds. In this grid r = D$\cdot$B/235.2, so r and D$\cdot$B are the same variable; the design separates r from D. Blocked-vs-crossing, run level (resolved runs: 27, blocked 15, 9 cells): r: log-lik -11.54, separable False, min. misclassified 5; D: log-lik -5.73, separable False, min. misclassified 3; DB: log-lik -11.54, separable False, min. misclassified 5.
\end{table}

%% file: tables/app_T_dwell_repetition_gcd.tex
\begin{table}[p]
\centering
\scriptsize
\setlength{\tabcolsep}{3pt}
\caption{Dwell versus repetition on GCD (random 5\% subsets, 3 seeds): dwell D $\times$ batch B; r = D$\cdot$B/(0.05$\cdot$40,000) repetitions per visit; ratio to shuffled training at the same B (run with this grid at B = 128 and 512; the matched-exposure shuffled runs at 256).}
\label{tab:app_T_dwell_repetition_gcd}\label{tab:37}
\begin{tabular}{@{}p{2.2cm}p{\dimexpr(\linewidth-2.4cm)/3-2\tabcolsep\relax}p{\dimexpr(\linewidth-2.4cm)/3-2\tabcolsep\relax}p{\dimexpr(\linewidth-2.4cm)/3-2\tabcolsep\relax}@{}}
\toprule
\raggedright dwell D (steps) & \raggedright B = 128 & \raggedright B = 256 & \raggedright B = 512 \tabularnewline
\midrule
\raggedright 100 & \raggedright r=6.4, D$\cdot$B=12,800 $\cdot$ t* 1,655 (3/3) $\cdot$ 2.58$\times$ & \raggedright r=12.8, D$\cdot$B=25,600 $\cdot$ t* 1,586 (3/3) $\cdot$ 3.65$\times$ & \raggedright r=25.6, D$\cdot$B=51,200 $\cdot$ t* 1,823 (3/3) $\cdot$ 6.09$\times$ \tabularnewline
\raggedright 300 & \raggedright r=19.2, D$\cdot$B=38,400 $\cdot$ t* 4,257 (3/3) $\cdot$ 6.64$\times$ & \raggedright r=38.4, D$\cdot$B=76,800 $\cdot$ t* 4,664 (3/3) $\cdot$ 10.7$\times$ & \raggedright r=76.8, D$\cdot$B=153,600 $\cdot$ t* 5,065 (3/3) $\cdot$ 16.9$\times$ \tabularnewline
\raggedright 1000 & \raggedright r=64.0, D$\cdot$B=128,000 $\cdot$ t* 11,800 (3/3) $\cdot$ 18.4$\times$ & \raggedright r=128.0, D$\cdot$B=256,000 $\cdot$ t* 14,704 (3/3) $\cdot$ 33.9$\times$ & \raggedright r=256.0, D$\cdot$B=512,000 $\cdot$ t* 23,287 (3/3) $\cdot$ 77.8$\times$ \tabularnewline
\bottomrule
\end{tabular}
\par\smallskip\scriptsize t* = geometric mean over seeds of the first evaluation step with val acc $\geq$ threshold. (k/n) = seeds crossing / seeds with logs. 'never' = no seed crossed and every run finished its budget; $\geq$ = some seeds censored, so the value is a lower bound on the geometric mean. Ratios: geometric-mean ratio to the matched reference with a seed-bootstrap 95\% CI; $\geq$X$\times$ = lower bound because the cell has censored seeds. GCD: r = D$\cdot$B/2,000 exactly, so r and D$\cdot$B carry the same information; 'delayed' = finished run in a cell whose geometric-mean t* is $\geq$ 2$\times$ the same-B shuffled reference, or a run that never crosses. Resolved runs 27, delayed 27:  (no variation at 2$\times$: the comparison planned in advance cannot be made). Cell level (9 cells), fewest misclassified cells by a threshold on r / D / D$\cdot$B: $\geq$2$\times$ (fixed in advance): no variation (9 of 9 delayed); $\geq$5$\times$ (post hoc): 0 / 1 / 0 of 9; $\geq$10$\times$ (post hoc): 0 / 1 / 0 of 9. Concordance of the cell ratio with r: 0.94, with D: 0.88 (ties in D count \textonehalf; post hoc).
\end{table}

%% file: tables/tab_main_replay.tex
\begin{table}[t]
\centering
\small
\caption{Replay: a fraction $\rho$ of every batch of the global sort is replaced by uniformly drawn examples, either from all examples (exposure stays matched) or from examples already seen. Entries: smallest $\rho$ at which every seed reaches val.\ acc.\ $0.9$ within the budget (``none'': no tested $\rho\leq 0.25$ does).}
\label{tab:replay}\label{tab:38}
\begin{tabular}{lrrrrr}
\toprule
& \multicolumn{2}{c}{Easy$\to$hard} & \multicolumn{2}{c}{Hard$\to$easy} & \\ \cmidrule(lr){2-3}\cmidrule(lr){4-5}
Task & all & seen & all & seen & Shuffled $t^*$ \\
\midrule
mod-97 addition & 0.1 & 0.05 & 0.02 & 0.02 & 1{,}123 \\
mod-97 multiplication & 0.05 & 0.02 & 0.02 & 0.02 & 1{,}088 \\
S5 composition & 0.1 & 0.05 & 0.01 & 0.05 & 5{,}108 \\
4-digit addition & 0.005 & 0.005 & 0.005 & 0.005 & 568 \\
\bottomrule
\end{tabular}
\end{table}

%% file: tables/app_T_replay.tex
\begin{table}[p]
\centering
\scriptsize
\setlength{\tabcolsep}{3pt}
\caption{Replay: fraction $\rho$ of each batch replaced by uniform replay (3 seeds). 'all' keeps exposure exactly matched; 'seen' replays only already-seen examples. (part 1 of 2)}
\label{tab:app_T_replay_part1}\label{tab:39}
\begin{tabular}{@{}p{2.2cm}p{\dimexpr(\linewidth-2.4cm)/5-2\tabcolsep\relax}p{\dimexpr(\linewidth-2.4cm)/5-2\tabcolsep\relax}p{\dimexpr(\linewidth-2.4cm)/5-2\tabcolsep\relax}p{\dimexpr(\linewidth-2.4cm)/5-2\tabcolsep\relax}p{\dimexpr(\linewidth-2.4cm)/5-2\tabcolsep\relax}@{}}
\toprule
\raggedright Task & \raggedright Direction & \raggedright Replay pool & \raggedright $\rho$=0 (E0 sort) & \raggedright $\rho$=0.005 & \raggedright $\rho$=0.01 \tabularnewline
\midrule
\raggedright mod-97 addition & \raggedright easy & \raggedright all & \raggedright never (0/5) & \raggedright never (0/3) & \raggedright never (0/3) \tabularnewline
\raggedright mod-97 addition & \raggedright easy & \raggedright seen & \raggedright never (0/5) & \raggedright never (0/3) & \raggedright never (0/3) \tabularnewline
\raggedright mod-97 addition & \raggedright hard & \raggedright all & \raggedright never (0/5) & \raggedright never (0/3) & \raggedright never (0/3) \tabularnewline
\raggedright mod-97 addition & \raggedright hard & \raggedright seen & \raggedright never (0/5) & \raggedright never (0/3) & \raggedright never (0/3) \tabularnewline
\raggedright mod-97 addition & \raggedright shuffled (E0) & \raggedright  & \raggedright 1,123 (5/5) & \raggedright  & \raggedright  \tabularnewline
\raggedright mod-97 multiplication & \raggedright easy & \raggedright all & \raggedright never (0/5) & \raggedright never (0/3) & \raggedright never (0/3) \tabularnewline
\raggedright mod-97 multiplication & \raggedright easy & \raggedright seen & \raggedright never (0/5) & \raggedright never (0/3) & \raggedright $\geq$97,061 (2/3) \tabularnewline
\raggedright mod-97 multiplication & \raggedright hard & \raggedright all & \raggedright never (0/5) & \raggedright never (0/3) & \raggedright never (0/3) \tabularnewline
\raggedright mod-97 multiplication & \raggedright hard & \raggedright seen & \raggedright never (0/5) & \raggedright never (0/3) & \raggedright $\geq$75,295 (2/3) \tabularnewline
\raggedright mod-97 multiplication & \raggedright shuffled (E0) & \raggedright  & \raggedright 1,088 (5/5) & \raggedright  & \raggedright  \tabularnewline
\raggedright S5 composition & \raggedright easy & \raggedright all & \raggedright never (0/5) & \raggedright never (0/3) & \raggedright never (0/3) \tabularnewline
\raggedright S5 composition & \raggedright easy & \raggedright seen & \raggedright never (0/5) & \raggedright never (0/3) & \raggedright never (0/3) \tabularnewline
\raggedright S5 composition & \raggedright hard & \raggedright all & \raggedright never (0/5) & \raggedright $\geq$82,218 (2/3) & \raggedright 46,173 (3/3) \tabularnewline
\raggedright S5 composition & \raggedright hard & \raggedright seen & \raggedright never (0/5) & \raggedright never (0/3) & \raggedright $\geq$90,714 (1/3) \tabularnewline
\raggedright S5 composition & \raggedright shuffled (E0) & \raggedright  & \raggedright 5,108 (5/5) & \raggedright  & \raggedright  \tabularnewline
\raggedright 4-digit addition & \raggedright easy & \raggedright all & \raggedright never (0/5) & \raggedright 2,617 (3/3) & \raggedright 1,228 (3/3) \tabularnewline
\raggedright 4-digit addition & \raggedright easy & \raggedright seen & \raggedright never (0/5) & \raggedright 17,037 (3/3) & \raggedright 16,365 (3/3) \tabularnewline
\raggedright 4-digit addition & \raggedright hard & \raggedright all & \raggedright never (0/5) & \raggedright 2,823 (3/3) & \raggedright 1,290 (3/3) \tabularnewline
\raggedright 4-digit addition & \raggedright hard & \raggedright seen & \raggedright never (0/5) & \raggedright 18,365 (3/3) & \raggedright 17,523 (3/3) \tabularnewline
\raggedright 4-digit addition & \raggedright shuffled (E0) & \raggedright  & \raggedright 568 (5/5) & \raggedright  & \raggedright  \tabularnewline
\bottomrule
\end{tabular}
\end{table}

\begin{table}[p]
\centering
\scriptsize
\setlength{\tabcolsep}{3pt}
\caption{Replay: fraction $\rho$ of each batch replaced by uniform replay (3 seeds). 'all' keeps exposure exactly matched; 'seen' replays only already-seen examples. (part 2 of 2)}
\label{tab:app_T_replay_part2}\label{tab:40}
\begin{tabular}{@{}p{2.2cm}p{\dimexpr(\linewidth-2.4cm)/4-2\tabcolsep\relax}p{\dimexpr(\linewidth-2.4cm)/4-2\tabcolsep\relax}p{\dimexpr(\linewidth-2.4cm)/4-2\tabcolsep\relax}p{\dimexpr(\linewidth-2.4cm)/4-2\tabcolsep\relax}@{}}
\toprule
\raggedright Task & \raggedright $\rho$=0.02 & \raggedright $\rho$=0.05 & \raggedright $\rho$=0.1 & \raggedright $\rho$=0.25 \tabularnewline
\midrule
\raggedright mod-97 addition & \raggedright $\geq$98,998 (1/3) & \raggedright $\geq$77,473 (1/3) & \raggedright 54,857 (3/3) & \raggedright 20,130 (3/3) \tabularnewline
\raggedright mod-97 addition & \raggedright $\geq$93,884 (2/3) & \raggedright 88,512 (3/3) & \raggedright 87,883 (3/3) & \raggedright 87,800 (3/3) \tabularnewline
\raggedright mod-97 addition & \raggedright 17,863 (3/3) & \raggedright 3,841 (3/3) & \raggedright 2,317 (3/3) & \raggedright 1,351 (3/3) \tabularnewline
\raggedright mod-97 addition & \raggedright 83,573 (3/3) & \raggedright 80,924 (3/3) & \raggedright 75,829 (3/3) & \raggedright 79,247 (3/3) \tabularnewline
\raggedright mod-97 addition & \raggedright  & \raggedright  & \raggedright  & \raggedright  \tabularnewline
\raggedright mod-97 multiplication & \raggedright never (0/3) & \raggedright 25,814 (3/3) & \raggedright 15,010 (3/3) & \raggedright 2,325 (3/3) \tabularnewline
\raggedright mod-97 multiplication & \raggedright 88,108 (3/3) & \raggedright 87,825 (3/3) & \raggedright 87,817 (3/3) & \raggedright 87,808 (3/3) \tabularnewline
\raggedright mod-97 multiplication & \raggedright 18,064 (3/3) & \raggedright 3,976 (3/3) & \raggedright 1,957 (3/3) & \raggedright 1,256 (3/3) \tabularnewline
\raggedright mod-97 multiplication & \raggedright 55,079 (3/3) & \raggedright 45,925 (3/3) & \raggedright 50,612 (3/3) & \raggedright 46,029 (3/3) \tabularnewline
\raggedright mod-97 multiplication & \raggedright  & \raggedright  & \raggedright  & \raggedright  \tabularnewline
\raggedright S5 composition & \raggedright never (0/3) & \raggedright $\geq$49,158 (2/3) & \raggedright 16,841 (3/3) & \raggedright 7,327 (3/3) \tabularnewline
\raggedright S5 composition & \raggedright $\geq$82,169 (2/3) & \raggedright 69,249 (3/3) & \raggedright $\geq$74,043 (2/3) & \raggedright 64,024 (3/3) \tabularnewline
\raggedright S5 composition & \raggedright 18,520 (3/3) & \raggedright 6,420 (3/3) & \raggedright 4,051 (3/3) & \raggedright 3,174 (3/3) \tabularnewline
\raggedright S5 composition & \raggedright $\geq$82,236 (2/3) & \raggedright 74,575 (3/3) & \raggedright 74,567 (3/3) & \raggedright 74,592 (3/3) \tabularnewline
\raggedright S5 composition & \raggedright  & \raggedright  & \raggedright  & \raggedright  \tabularnewline
\raggedright 4-digit addition & \raggedright 1,000 (3/3) & \raggedright 633 (3/3) & \raggedright 503 (3/3) & \raggedright 430 (3/3) \tabularnewline
\raggedright 4-digit addition & \raggedright 16,341 (3/3) & \raggedright 16,033 (3/3) & \raggedright 16,008 (3/3) & \raggedright 15,950 (3/3) \tabularnewline
\raggedright 4-digit addition & \raggedright 1,049 (3/3) & \raggedright 662 (3/3) & \raggedright 523 (3/3) & \raggedright 424 (3/3) \tabularnewline
\raggedright 4-digit addition & \raggedright 17,500 (3/3) & \raggedright 17,383 (3/3) & \raggedright 17,325 (3/3) & \raggedright 17,233 (3/3) \tabularnewline
\raggedright 4-digit addition & \raggedright  & \raggedright  & \raggedright  & \raggedright  \tabularnewline
\bottomrule
\end{tabular}
\par\smallskip\scriptsize t* = geometric mean over seeds of the first evaluation step with val acc $\geq$ threshold. (k/n) = seeds crossing / seeds with logs. 'never' = no seed crossed and every run finished its budget; $\geq$ = some seeds censored, so the value is a lower bound on the geometric mean. Ratios: geometric-mean ratio to the matched reference with a seed-bootstrap 95\% CI; $\geq$X$\times$ = lower bound because the cell has censored seeds.
\end{table}

%% file: tables/app_T_replay_rho.tex
\begin{table}[p]
\centering
\scriptsize
\setlength{\tabcolsep}{3pt}
\caption{Replay: smallest $\rho$ at which every seed reaches 0.9 within the budget, replay from all examples vs from already-seen examples, per task and direction.}
\label{tab:app_T_replay_rho}\label{tab:41}
\begin{tabular}{@{}p{2.2cm}p{\dimexpr(\linewidth-2.4cm)/3-2\tabcolsep\relax}p{\dimexpr(\linewidth-2.4cm)/3-2\tabcolsep\relax}p{\dimexpr(\linewidth-2.4cm)/3-2\tabcolsep\relax}@{}}
\toprule
\raggedright Task & \raggedright Direction & \raggedright $\rho$* (all) & \raggedright $\rho$* (seen) \tabularnewline
\midrule
\raggedright mod-97 addition & \raggedright easy & \raggedright 0.1 & \raggedright 0.05 \tabularnewline
\raggedright mod-97 addition & \raggedright hard & \raggedright 0.02 & \raggedright 0.02 \tabularnewline
\raggedright mod-97 multiplication & \raggedright easy & \raggedright 0.05 & \raggedright 0.02 \tabularnewline
\raggedright mod-97 multiplication & \raggedright hard & \raggedright 0.02 & \raggedright 0.02 \tabularnewline
\raggedright S5 composition & \raggedright easy & \raggedright 0.1 & \raggedright 0.05 \tabularnewline
\raggedright S5 composition & \raggedright hard & \raggedright 0.01 & \raggedright 0.05 \tabularnewline
\raggedright 4-digit addition & \raggedright easy & \raggedright 0.005 & \raggedright 0.005 \tabularnewline
\raggedright 4-digit addition & \raggedright hard & \raggedright 0.005 & \raggedright 0.005 \tabularnewline
\bottomrule
\end{tabular}
\par\smallskip\scriptsize t* = geometric mean over seeds of the first evaluation step with val acc $\geq$ threshold. (k/n) = seeds crossing / seeds with logs. 'never' = no seed crossed and every run finished its budget; $\geq$ = some seeds censored, so the value is a lower bound on the geometric mean. Ratios: geometric-mean ratio to the matched reference with a seed-bootstrap 95\% CI; $\geq$X$\times$ = lower bound because the cell has censored seeds.
\end{table}

%% file: tables/app_T_direction_asymmetry.tex
\begin{table}[p]
\centering
\scriptsize
\setlength{\tabcolsep}{3pt}
\caption{Direction asymmetries and the support statistics of each direction (means over the cell's runs): $\Gamma$ = support bias on difficulty deciles; $\phi$ = relative effective support exp(H)/N; coverage = fraction of training examples seen in the last window (one epoch); coverage deficit = 1 $-$ coverage/coverage(shuffled). Whole-run means are identical for the two directions by construction (a time-reversed stream visits the same windows); early-window means (first 10\% of the budget; up to the faster direction's t*) can differ. (part 1 of 2)}
\label{tab:app_T_direction_asymmetry_part1}\label{tab:42}
\begin{tabular}{@{}p{2.2cm}p{\dimexpr(\linewidth-2.4cm)/6-2\tabcolsep\relax}p{\dimexpr(\linewidth-2.4cm)/6-2\tabcolsep\relax}p{\dimexpr(\linewidth-2.4cm)/6-2\tabcolsep\relax}p{\dimexpr(\linewidth-2.4cm)/6-2\tabcolsep\relax}p{\dimexpr(\linewidth-2.4cm)/6-2\tabcolsep\relax}p{\dimexpr(\linewidth-2.4cm)/6-2\tabcolsep\relax}@{}}
\toprule
\raggedright Case & \raggedright Direction & \raggedright t* & \raggedright ratio & \raggedright $\Gamma$ (1 epoch), whole run & \raggedright $\phi$ (1 epoch), whole run & \raggedright coverage deficit (1 epoch), whole run \tabularnewline
\midrule
\raggedright GCD, global sort (E0) & \raggedright easy$\to$hard & \raggedright 12,125 (5/5) & \raggedright 27.9$\times$ & \raggedright 0.824 & \raggedright 0.145 & \raggedright 0.768 \tabularnewline
\raggedright GCD, global sort (E0) & \raggedright hard$\to$easy & \raggedright 26,413 (5/5) & \raggedright 60.8$\times$ & \raggedright 0.823 & \raggedright 0.145 & \raggedright 0.768 \tabularnewline
\raggedright mod-97 addition, replay from all, $\rho$ = 0.25 (P3) & \raggedright easy$\to$hard & \raggedright 20,130 (3/3) & \raggedright 17.9$\times$ & \raggedright 0.674 & \raggedright 0.055 & \raggedright 0.625 \tabularnewline
\raggedright mod-97 addition, replay from all, $\rho$ = 0.25 (P3) & \raggedright hard$\to$easy & \raggedright 1,351 (3/3) & \raggedright 1.2$\times$ & \raggedright 0.674 & \raggedright 0.055 & \raggedright 0.625 \tabularnewline
\raggedright 4-digit addition, block K = 2 (P1) & \raggedright easy$\to$hard & \raggedright 1,809 (3/3) & \raggedright 3.3$\times$ & \raggedright 0.171 & \raggedright 0.882 & \raggedright 0.077 \tabularnewline
\raggedright 4-digit addition, block K = 2 (P1) & \raggedright hard$\to$easy & \raggedright 767 (3/3) & \raggedright 1.4$\times$ & \raggedright 0.171 & \raggedright 0.882 & \raggedright 0.077 \tabularnewline
\raggedright 4-digit addition, block K = 4 (P1) & \raggedright easy$\to$hard & \raggedright 2,958 (3/3) & \raggedright 5.39$\times$ & \raggedright 0.306 & \raggedright 0.711 & \raggedright 0.367 \tabularnewline
\raggedright 4-digit addition, block K = 4 (P1) & \raggedright hard$\to$easy & \raggedright 1,190 (3/3) & \raggedright 2.17$\times$ & \raggedright 0.306 & \raggedright 0.711 & \raggedright 0.367 \tabularnewline
\raggedright 4-digit addition, block K = 8 (P1) & \raggedright easy$\to$hard & \raggedright 5,539 (3/3) & \raggedright 9.93$\times$ & \raggedright 0.462 & \raggedright 0.494 & \raggedright 0.496 \tabularnewline
\raggedright 4-digit addition, block K = 8 (P1) & \raggedright hard$\to$easy & \raggedright 3,847 (3/3) & \raggedright 6.9$\times$ & \raggedright 0.462 & \raggedright 0.494 & \raggedright 0.495 \tabularnewline
\bottomrule
\end{tabular}
\end{table}

\begin{table}[p]
\centering
\scriptsize
\setlength{\tabcolsep}{3pt}
\caption{Direction asymmetries and the support statistics of each direction (means over the cell's runs): $\Gamma$ = support bias on difficulty deciles; $\phi$ = relative effective support exp(H)/N; coverage = fraction of training examples seen in the last window (one epoch); coverage deficit = 1 $-$ coverage/coverage(shuffled). Whole-run means are identical for the two directions by construction (a time-reversed stream visits the same windows); early-window means (first 10\% of the budget; up to the faster direction's t*) can differ. (part 2 of 2)}
\label{tab:app_T_direction_asymmetry_part2}\label{tab:43}
\begin{tabular}{@{}p{2.2cm}p{\dimexpr(\linewidth-2.4cm)/6-2\tabcolsep\relax}p{\dimexpr(\linewidth-2.4cm)/6-2\tabcolsep\relax}p{\dimexpr(\linewidth-2.4cm)/6-2\tabcolsep\relax}p{\dimexpr(\linewidth-2.4cm)/6-2\tabcolsep\relax}p{\dimexpr(\linewidth-2.4cm)/6-2\tabcolsep\relax}p{\dimexpr(\linewidth-2.4cm)/6-2\tabcolsep\relax}@{}}
\toprule
\raggedright Case & \raggedright $\Gamma$, first 10\% & \raggedright $\phi$, first 10\% & \raggedright coverage, first 10\% & \raggedright $\Gamma$, to faster t* & \raggedright $\phi$, to faster t* & \raggedright coverage, to faster t* \tabularnewline
\midrule
\raggedright GCD, global sort (E0) & \raggedright 0.936 & \raggedright 0.056 & \raggedright 0.056 & \raggedright 0.893 & \raggedright 0.100 & \raggedright 0.101 \tabularnewline
\raggedright GCD, global sort (E0) & \raggedright 0.804 & \raggedright 0.056 & \raggedright 0.054 & \raggedright 0.802 & \raggedright 0.100 & \raggedright 0.099 \tabularnewline
\raggedright mod-97 addition, replay from all, $\rho$ = 0.25 (P3) & \raggedright 0.678 & \raggedright 0.024 & \raggedright 0.242 & \raggedright 0.678 & \raggedright 0.012 & \raggedright 0.239 \tabularnewline
\raggedright mod-97 addition, replay from all, $\rho$ = 0.25 (P3) & \raggedright 0.673 & \raggedright 0.075 & \raggedright 0.254 & \raggedright 0.673 & \raggedright 0.079 & \raggedright 0.255 \tabularnewline
\raggedright 4-digit addition, block K = 2 (P1) & \raggedright 0.185 & \raggedright 0.862 & \raggedright 0.579 & \raggedright 0.276 & \raggedright 0.734 & \raggedright 0.533 \tabularnewline
\raggedright 4-digit addition, block K = 2 (P1) & \raggedright 0.184 & \raggedright 0.862 & \raggedright 0.579 & \raggedright 0.269 & \raggedright 0.735 & \raggedright 0.534 \tabularnewline
\raggedright 4-digit addition, block K = 4 (P1) & \raggedright 0.325 & \raggedright 0.686 & \raggedright 0.397 & \raggedright 0.387 & \raggedright 0.597 & \raggedright 0.384 \tabularnewline
\raggedright 4-digit addition, block K = 4 (P1) & \raggedright 0.324 & \raggedright 0.685 & \raggedright 0.397 & \raggedright 0.381 & \raggedright 0.597 & \raggedright 0.386 \tabularnewline
\raggedright 4-digit addition, block K = 8 (P1) & \raggedright 0.481 & \raggedright 0.473 & \raggedright 0.317 & \raggedright 0.489 & \raggedright 0.465 & \raggedright 0.314 \tabularnewline
\raggedright 4-digit addition, block K = 8 (P1) & \raggedright 0.478 & \raggedright 0.473 & \raggedright 0.317 & \raggedright 0.482 & \raggedright 0.465 & \raggedright 0.315 \tabularnewline
\bottomrule
\end{tabular}
\par\smallskip\scriptsize t* = geometric mean over seeds of the first evaluation step with val acc $\geq$ threshold. (k/n) = seeds crossing / seeds with logs. 'never' = no seed crossed and every run finished its budget; $\geq$ = some seeds censored, so the value is a lower bound on the geometric mean. Ratios: geometric-mean ratio to the matched reference with a seed-bootstrap 95\% CI; $\geq$X$\times$ = lower bound because the cell has censored seeds.
\end{table}

%% file: sections/app_G.tex
\clearpage
\section{Censoring: Details}
\label{app:G}

\begin{figure}[h]
\centering
\includegraphics[width=\textwidth]{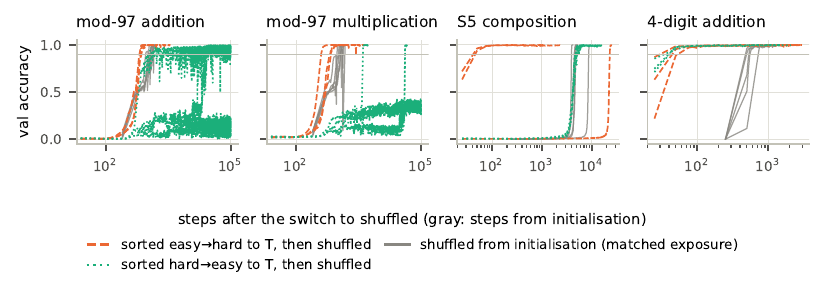}
\vspace{0pt}
\caption{Switch to shuffled data after the budget $T$: validation accuracy against steps after the switch for the globally sorted streams, and against steps from initialization for shuffled training (grey).}
\label{fig:8}
\end{figure}

Tables~\ref{tab:44}--\ref{tab:45} give the runs rebuilt over $3T$ and the runs switched to shuffled epochs after $T$; Figure~\ref{fig:8} shows the switched runs. Before these runs we expected recovery after the switch to take about the shuffled $t^*$ plus a small overhead, independent of how long the sorted phase lasted. The first part holds in 6 of the 8 task--direction cells, where every seed crosses and the geometric-mean recovery is at most twice the shuffled $t^*$. The exceptions are the hard$\to$easy modular arms: two of three seeds recover, in a geometric mean of 5,180 steps on addition and 12,680 on multiplication, and the third does not cross within a further $T$ steps. The second part needs several switch points per task and is not tested by this design.

\textbf{Training-set fit of censored runs.} Table~\ref{tab:46} summarizes, per experiment family, the accuracy on the full training set at the last evaluation of the runs that never reach 0.9 within their budget, over 227 censored cells with training-accuracy logs (Table~\ref{tab:47} lists every cell). The median over cells is 0.09. Sorted, block-sorted and replay arms mostly fit only a small part of the full training set, in line with their per-level accuracy (Appendix~\ref{app:D}). Only random-admission pools (1 of 1 cells), fresh runs on small random fractions of the mod-97 training set (3 of 3 cells) and growing pools on the small GCD training sets (5 of 5 cells) fit their training set (at least 0.99) without crossing 0.9, and growing pools under other pacing laws come close (median 0.95).

\input{tables/app_T_ext}

\input{tables/trainfit}

\clearpage

\input{tables/censored_cells}

%% file: tables/app_T_ext.tex
\begin{table}[p]
\centering
\scriptsize
\setlength{\tabcolsep}{3pt}
\caption{Extended budget for the 'never' arms: global sort rebuilt over 3T, and global sort to T then shuffled. Recovery = t* $-$ T. (part 1 of 2)}
\label{tab:app_T_ext_part1}\label{tab:44}
\begin{tabular}{@{}p{2.2cm}p{\dimexpr(\linewidth-2.4cm)/5-2\tabcolsep\relax}p{\dimexpr(\linewidth-2.4cm)/5-2\tabcolsep\relax}p{\dimexpr(\linewidth-2.4cm)/5-2\tabcolsep\relax}p{\dimexpr(\linewidth-2.4cm)/5-2\tabcolsep\relax}p{\dimexpr(\linewidth-2.4cm)/5-2\tabcolsep\relax}@{}}
\toprule
\raggedright Task & \raggedright Direction & \raggedright Global sort, T & \raggedright peak acc (T) & \raggedright Global sort rebuilt over 3T & \raggedright peak acc (3T) \tabularnewline
\midrule
\raggedright mod-97 addition & \raggedright easy & \raggedright never (0/5) & \raggedright 0.014 & \raggedright never (0/3) & \raggedright 0.014 \tabularnewline
\raggedright mod-97 addition & \raggedright hard & \raggedright never (0/5) & \raggedright 0.014 & \raggedright never (0/3) & \raggedright 0.018 \tabularnewline
\raggedright mod-97 multiplication & \raggedright easy & \raggedright never (0/5) & \raggedright 0.033 & \raggedright never (0/3) & \raggedright 0.034 \tabularnewline
\raggedright mod-97 multiplication & \raggedright hard & \raggedright never (0/5) & \raggedright 0.033 & \raggedright never (0/3) & \raggedright 0.034 \tabularnewline
\raggedright S5 composition & \raggedright easy & \raggedright never (0/5) & \raggedright 0.370 & \raggedright never (0/3) & \raggedright 0.012 \tabularnewline
\raggedright S5 composition & \raggedright hard & \raggedright never (0/5) & \raggedright 0.446 & \raggedright never (0/3) & \raggedright 0.738 \tabularnewline
\raggedright 4-digit addition & \raggedright easy & \raggedright never (0/5) & \raggedright 0.887 & \raggedright never (0/3) & \raggedright 0.824 \tabularnewline
\raggedright 4-digit addition & \raggedright hard & \raggedright never (0/5) & \raggedright 0.878 & \raggedright never (0/3) & \raggedright 0.839 \tabularnewline
\bottomrule
\end{tabular}
\end{table}

\begin{table}[p]
\centering
\scriptsize
\setlength{\tabcolsep}{3pt}
\caption{Extended budget for the 'never' arms: global sort rebuilt over 3T, and global sort to T then shuffled. Recovery = t* $-$ T. (part 2 of 2)}
\label{tab:app_T_ext_part2}\label{tab:45}
\begin{tabular}{@{}p{2.2cm}p{\dimexpr(\linewidth-2.4cm)/4-2\tabcolsep\relax}p{\dimexpr(\linewidth-2.4cm)/4-2\tabcolsep\relax}p{\dimexpr(\linewidth-2.4cm)/4-2\tabcolsep\relax}p{\dimexpr(\linewidth-2.4cm)/4-2\tabcolsep\relax}@{}}
\toprule
\raggedright Task & \raggedright Switch to shuffled at T: t* & \raggedright recovery t* $-$ T (gm) & \raggedright crossed before the switch & \raggedright recovery / shuffled t* \tabularnewline
\midrule
\raggedright mod-97 addition & \raggedright 100,692 (3/3) & \raggedright 691 (3/3) & \raggedright 0 & \raggedright 0.62 \tabularnewline
\raggedright mod-97 addition & \raggedright $\geq$136,608 (2/3) & \raggedright 5,180 (2/3) & \raggedright 0 & \raggedright 4.61 \tabularnewline
\raggedright mod-97 multiplication & \raggedright 100,592 (3/3) & \raggedright 574 (3/3) & \raggedright 0 & \raggedright 0.53 \tabularnewline
\raggedright mod-97 multiplication & \raggedright $\geq$142,942 (2/3) & \raggedright 12,680 (2/3) & \raggedright 0 & \raggedright 11.66 \tabularnewline
\raggedright S5 composition & \raggedright 107,202 (3/3) & \raggedright 386 (3/3) & \raggedright 0 & \raggedright 0.08 \tabularnewline
\raggedright S5 composition & \raggedright 104,850 (3/3) & \raggedright 4,848 (3/3) & \raggedright 0 & \raggedright 0.95 \tabularnewline
\raggedright 4-digit addition & \raggedright 50,058 (3/3) & \raggedright 57 (3/3) & \raggedright 0 & \raggedright 0.10 \tabularnewline
\raggedright 4-digit addition & \raggedright 50,050 (3/3) & \raggedright 50 (3/3) & \raggedright 0 & \raggedright 0.09 \tabularnewline
\bottomrule
\end{tabular}
\par\smallskip\scriptsize t* = geometric mean over seeds of the first evaluation step with val acc $\geq$ threshold. (k/n) = seeds crossing / seeds with logs. 'never' = no seed crossed and every run finished its budget; $\geq$ = some seeds censored, so the value is a lower bound on the geometric mean. Ratios: geometric-mean ratio to the matched reference with a seed-bootstrap 95\% CI; $\geq$X$\times$ = lower bound because the cell has censored seeds.
\end{table}

%% file: tables/trainfit.tex
\begin{table}[h]
\centering
\footnotesize
\caption{Training-set fit of runs that never reach 0.9 within their budget: accuracy on the full training set at the last logged evaluation, summarized per experiment family (per cell: Table~\ref{tab:app_T_censored_train_acc}). Median and range over the cells' mean accuracies; last column: cells whose mean is at least 0.99.}
\label{tab:trainfit}\label{tab:46}
\resizebox{\textwidth}{!}{\begin{tabular}{llrrccr}
\toprule
Code & Experiment & Cells & Runs & Median & Range & $\geq0.99$ \\
\midrule
P0 & Global sort with per-level logging & 8 & 8 & 0.03 & 0.01--0.36 & 0 \\
P1 & Block length (both directions, random level order) & 61 & 201 & 0.03 & 0.01--0.64 & 0 \\
P9 & $\beta_1$, $\beta_2$ $\times$ block length & 18 & 50 & 0.05 & 0.01--0.51 & 0 \\
P6 & Weight decay $\times$ block length & 9 & 26 & 0.03 & 0.01--0.52 & 0 \\
WD2 & Weight decay $\times$ short sorted stretches & 2 & 4 & 0.30 & 0.09--0.51 & 0 \\
W3a & Weight decay $\times$ block length, multiplication & 8 & 19 & 0.34 & 0.03--0.53 & 0 \\
W3b & Learning rate at fixed $\eta\lambda$ $\times$ block length & 7 & 18 & 0.08 & 0.01--0.54 & 0 \\
C4 & Chunk sort, fine onset curve & 1 & 1 & 0.44 & 0.44--0.44 & 0 \\
P2 & Random vs. difficulty subsets & 18 & 49 & 0.14 & 0.05--0.34 & 0 \\
S3 & Random 5\% subsets of mod-97 addition, dwell $\times$ batch size & 5 & 12 & 0.21 & 0.19--0.43 & 0 \\
P3 & Replay from all or seen examples & 32 & 77 & 0.17 & 0.01--0.84 & 0 \\
P8x3 & Global sort rebuilt over $3T$ & 8 & 24 & 0.02 & 0.01--0.36 & 0 \\
P8sw & Global sort, then shuffled & 2 & 2 & 0.40 & 0.25--0.55 & 0 \\
P5 & Alternative difficulty metrics & 26 & 76 & 0.02 & 0.00--0.63 & 0 \\
P4 & Pacing laws of growing pools & 10 & 26 & 0.95 & 0.93--0.97 & 0 \\
RA & Growing pools admitting at random & 1 & 2 & 0.99 & 0.99--0.99 & 1 \\
F3 & Uniform sampling on a random fraction & 3 & 9 & 1.00 & 1.00--1.00 & 3 \\
P10 & GCD data scale, growing pools & 5 & 14 & 1.00 & 1.00--1.00 & 5 \\
N3 & Parameter-norm logging & 3 & 6 & 0.02 & 0.01--0.62 & 0 \\
\midrule
All & & 227 & 624 & 0.09 & 0.00--1.00 & 9 \\
\bottomrule
\end{tabular}}
\end{table}

%% file: tables/censored_cells.tex
{\scriptsize\setlength{\tabcolsep}{3pt}
\begin{longtable}{@{}lllrlr@{}}
\caption{Runs that never reach val acc 0.9 within the budget: accuracy on the full training set at the last logged evaluation (logged every 250 steps; runs without train-accuracy logs are not listed). Code: experiment family (Table~\ref{tab:inventory}).}\label{tab:app_T_censored_train_acc}\label{tab:47}\\
\toprule
Code & Task & Arm & Runs & Final train acc., mean [min--max] & Final val acc. \\
\midrule
\endfirsthead
\multicolumn{6}{@{}l}{\emph{(continued)}}\\
\toprule
Code & Task & Arm & Runs & Final train acc., mean [min--max] & Final val acc. \\
\midrule
\endhead
\bottomrule
\endfoot
C4 & mod-97 addition & chunk sort, s=32 & 1 & 0.443 [0.443--0.443] & 0.405 \\
F3 & mod-97 addition & random, train n=1411 & 3 & 0.999 [0.997--1.000] & 0.061 \\
F3 & mod-97 addition & random, train n=470 & 3 & 1.000 [1.000--1.000] & 0.028 \\
F3 & mod-97 addition & random, train n=941 & 3 & 1.000 [1.000--1.000] & 0.073 \\
N3 & mod-97 addition & block sort easy, K=4 & 2 & 0.622 [0.472--0.771] & 0.586 \\
N3 & mod-97 addition & global sort easy & 2 & 0.023 [0.023--0.023] & 0.011 \\
N3 & mod-97 addition & global sort hard & 2 & 0.011 [0.011--0.011] & 0.010 \\
P0 & 4-digit addition & global sort easy & 1 & 0.088 [0.088--0.088] & 0.090 \\
P0 & 4-digit addition & global sort hard & 1 & 0.076 [0.076--0.076] & 0.073 \\
P0 & mod-97 addition & global sort easy & 1 & 0.023 [0.023--0.023] & 0.011 \\
P0 & mod-97 addition & global sort hard & 1 & 0.011 [0.011--0.011] & 0.010 \\
P0 & mod-97 multiplication & global sort easy & 1 & 0.023 [0.023--0.023] & 0.012 \\
P0 & mod-97 multiplication & global sort hard & 1 & 0.032 [0.032--0.032] & 0.029 \\
P0 & S5 composition & global sort easy & 1 & 0.363 [0.363--0.363] & 0.366 \\
P0 & S5 composition & global sort hard & 1 & 0.009 [0.009--0.009] & 0.008 \\
P1 & 4-digit addition & block sort easy, K=128 & 3 & 0.094 [0.088--0.097] & 0.097 \\
P1 & 4-digit addition & block sort easy, K=320 & 3 & 0.088 [0.088--0.088] & 0.090 \\
P1 & 4-digit addition & block sort easy, K=64 & 3 & 0.090 [0.089--0.090] & 0.093 \\
P1 & 4-digit addition & block sort hard, K=128 & 3 & 0.145 [0.076--0.283] & 0.142 \\
P1 & 4-digit addition & block sort hard, K=32 & 1 & 0.105 [0.105--0.105] & 0.101 \\
P1 & 4-digit addition & block sort hard, K=320 & 3 & 0.076 [0.076--0.076] & 0.073 \\
P1 & 4-digit addition & block sort hard, K=64 & 3 & 0.095 [0.078--0.125] & 0.091 \\
P1 & 4-digit addition & random level order, K=128 & 2 & 0.636 [0.586--0.686] & 0.650 \\
P1 & 4-digit addition & random level order, K=320 & 3 & 0.317 [0.076--0.788] & 0.314 \\
P1 & 4-digit addition & random level order, K=64 & 3 & 0.568 [0.076--0.838] & 0.563 \\
P1 & mod-97 addition & block sort easy, K=1024 & 5 & 0.028 [0.028--0.029] & 0.015 \\
P1 & mod-97 addition & block sort easy, K=10885 & 5 & 0.024 [0.023--0.026] & 0.012 \\
P1 & mod-97 addition & block sort easy, K=16 & 5 & 0.012 [0.009--0.016] & 0.008 \\
P1 & mod-97 addition & block sort easy, K=256 & 5 & 0.029 [0.028--0.030] & 0.016 \\
P1 & mod-97 addition & block sort easy, K=4 & 2 & 0.611 [0.550--0.672] & 0.573 \\
P1 & mod-97 addition & block sort easy, K=4096 & 5 & 0.026 [0.026--0.026] & 0.013 \\
P1 & mod-97 addition & block sort easy, K=64 & 5 & 0.010 [0.007--0.012] & 0.009 \\
P1 & mod-97 addition & block sort hard, K=1024 & 5 & 0.011 [0.010--0.011] & 0.010 \\
P1 & mod-97 addition & block sort hard, K=10885 & 5 & 0.011 [0.010--0.011] & 0.010 \\
P1 & mod-97 addition & block sort hard, K=16 & 5 & 0.014 [0.011--0.016] & 0.008 \\
P1 & mod-97 addition & block sort hard, K=256 & 5 & 0.012 [0.011--0.013] & 0.010 \\
P1 & mod-97 addition & block sort hard, K=4 & 3 & 0.399 [0.171--0.702] & 0.366 \\
P1 & mod-97 addition & block sort hard, K=4096 & 5 & 0.012 [0.011--0.013] & 0.009 \\
P1 & mod-97 addition & block sort hard, K=64 & 5 & 0.013 [0.011--0.014] & 0.008 \\
P1 & mod-97 addition & random level order, K=1024 & 3 & 0.020 [0.019--0.022] & 0.011 \\
P1 & mod-97 addition & random level order, K=10885 & 3 & 0.017 [0.012--0.019] & 0.008 \\
P1 & mod-97 addition & random level order, K=16 & 1 & 0.468 [0.468--0.468] & 0.410 \\
P1 & mod-97 addition & random level order, K=256 & 3 & 0.028 [0.011--0.048] & 0.025 \\
P1 & mod-97 addition & random level order, K=4096 & 3 & 0.022 [0.018--0.025] & 0.010 \\
P1 & mod-97 addition & random level order, K=64 & 3 & 0.108 [0.056--0.151] & 0.085 \\
P1 & mod-97 multiplication & block sort easy, K=1024 & 3 & 0.026 [0.026--0.027] & 0.014 \\
P1 & mod-97 multiplication & block sort easy, K=10885 & 3 & 0.024 [0.023--0.026] & 0.012 \\
P1 & mod-97 multiplication & block sort easy, K=16 & 3 & 0.190 [0.165--0.220] & 0.162 \\
P1 & mod-97 multiplication & block sort easy, K=256 & 3 & 0.037 [0.034--0.042] & 0.029 \\
P1 & mod-97 multiplication & block sort easy, K=4096 & 3 & 0.025 [0.025--0.026] & 0.013 \\
P1 & mod-97 multiplication & block sort hard, K=1024 & 3 & 0.033 [0.032--0.034] & 0.029 \\
P1 & mod-97 multiplication & block sort hard, K=10885 & 3 & 0.025 [0.021--0.032] & 0.023 \\
P1 & mod-97 multiplication & block sort hard, K=16 & 3 & 0.371 [0.158--0.573] & 0.331 \\
P1 & mod-97 multiplication & block sort hard, K=256 & 3 & 0.093 [0.065--0.123] & 0.085 \\
P1 & mod-97 multiplication & block sort hard, K=4096 & 3 & 0.032 [0.032--0.033] & 0.029 \\
P1 & S5 composition & block sort easy, K=1024 & 3 & 0.360 [0.356--0.363] & 0.195 \\
P1 & S5 composition & block sort easy, K=16 & 3 & 0.010 [0.010--0.011] & 0.007 \\
P1 & S5 composition & block sort easy, K=256 & 3 & 0.278 [0.119--0.361] & 0.165 \\
P1 & S5 composition & block sort easy, K=4 & 3 & 0.010 [0.010--0.010] & 0.007 \\
P1 & S5 composition & block sort easy, K=4096 & 3 & 0.359 [0.358--0.362] & 0.100 \\
P1 & S5 composition & block sort easy, K=64 & 3 & 0.127 [0.009--0.362] & 0.126 \\
P1 & S5 composition & block sort easy, K=7112 & 3 & 0.360 [0.358--0.361] & 0.005 \\
P1 & S5 composition & block sort hard, K=1024 & 3 & 0.009 [0.009--0.009] & 0.008 \\
P1 & S5 composition & block sort hard, K=16 & 3 & 0.010 [0.010--0.011] & 0.006 \\
P1 & S5 composition & block sort hard, K=256 & 3 & 0.011 [0.009--0.017] & 0.008 \\
P1 & S5 composition & block sort hard, K=4 & 3 & 0.010 [0.010--0.010] & 0.007 \\
P1 & S5 composition & block sort hard, K=4096 & 3 & 0.009 [0.009--0.009] & 0.008 \\
P1 & S5 composition & block sort hard, K=64 & 3 & 0.207 [0.162--0.285] & 0.205 \\
P1 & S5 composition & block sort hard, K=7112 & 3 & 0.009 [0.009--0.009] & 0.008 \\
P1 & S5 composition & random level order, K=1024 & 3 & 0.105 [0.085--0.146] & 0.004 \\
P1 & S5 composition & random level order, K=16 & 3 & 0.009 [0.009--0.010] & 0.007 \\
P1 & S5 composition & random level order, K=256 & 3 & 0.159 [0.021--0.374] & 0.100 \\
P1 & S5 composition & random level order, K=4 & 3 & 0.010 [0.010--0.010] & 0.007 \\
P1 & S5 composition & random level order, K=4096 & 3 & 0.207 [0.085--0.377] & 0.003 \\
P1 & S5 composition & random level order, K=64 & 3 & 0.316 [0.265--0.352] & 0.292 \\
P1 & S5 composition & random level order, K=7112 & 3 & 0.151 [0.009--0.359] & 0.005 \\
P10 & GCD & easy first, train n=10000 & 2 & 1.000 [1.000--1.000] & 0.878 \\
P10 & GCD & easy first, train n=5000 & 3 & 1.000 [0.999--1.000] & 0.780 \\
P10 & GCD & hard first, train n=10000 & 3 & 0.999 [0.998--0.999] & 0.889 \\
P10 & GCD & hard first, train n=5000 & 3 & 1.000 [0.999--1.000] & 0.766 \\
P10 & GCD & random, train n=5000 & 3 & 1.000 [1.000--1.000] & 0.815 \\
P2 & mod-97 addition & difficulty slices, subset 0.05, D=10 & 3 & 0.075 [0.061--0.092] & 0.056 \\
P2 & mod-97 addition & difficulty slices, subset 0.1, D=10 & 2 & 0.322 [0.118--0.525] & 0.303 \\
P2 & mod-97 addition & difficulty slices, subset 0.05, D=100 & 3 & 0.143 [0.132--0.149] & 0.141 \\
P2 & mod-97 addition & difficulty slices, subset 0.1, D=100 & 3 & 0.345 [0.271--0.466] & 0.340 \\
P2 & mod-97 addition & difficulty slices, subset 0.1, D=100, within=sorted & 2 & 0.338 [0.223--0.453] & 0.328 \\
P2 & mod-97 addition & difficulty slices, subset 0.05, D=1000 & 3 & 0.055 [0.052--0.059] & 0.028 \\
P2 & mod-97 addition & difficulty slices, subset 0.1, D=1000 & 3 & 0.125 [0.121--0.127] & 0.123 \\
P2 & mod-97 addition & difficulty slices, subset 0.1, D=1000, within=sorted & 3 & 0.160 [0.141--0.188] & 0.157 \\
P2 & mod-97 addition & difficulty slices, subset 0.05, D=5000 & 3 & 0.052 [0.050--0.054] & 0.027 \\
P2 & mod-97 addition & difficulty slices, subset 0.1, D=5000 & 3 & 0.109 [0.105--0.118] & 0.097 \\
P2 & mod-97 addition & difficulty slices, subset 0.25, D=5000 & 3 & 0.311 [0.264--0.360] & 0.314 \\
P2 & mod-97 addition & random slices, subset 0.05, D=10 & 3 & 0.212 [0.122--0.378] & 0.192 \\
P2 & mod-97 addition & random slices, subset 0.05, D=100 & 3 & 0.065 [0.061--0.068] & 0.011 \\
P2 & mod-97 addition & random slices, subset 0.05, D=1000 & 3 & 0.063 [0.061--0.066] & 0.016 \\
P2 & mod-97 addition & random slices, subset 0.1, D=1000 & 2 & 0.141 [0.139--0.143] & 0.043 \\
P2 & mod-97 addition & random slices, subset 0.05, D=5000 & 3 & 0.062 [0.062--0.062] & 0.012 \\
P2 & mod-97 addition & random slices, subset 0.1, D=5000 & 3 & 0.137 [0.133--0.140] & 0.041 \\
P2 & mod-97 addition & random slices, subset 0.25, D=5000 & 1 & 0.342 [0.342--0.342] & 0.123 \\
P3 & mod-97 addition & replay easy, replay pool=all, rho=0.005 & 3 & 0.069 [0.063--0.074] & 0.043 \\
P3 & mod-97 addition & replay easy, replay pool=all, rho=0.01 & 3 & 0.131 [0.089--0.183] & 0.080 \\
P3 & mod-97 addition & replay easy, replay pool=all, rho=0.02 & 2 & 0.161 [0.150--0.171] & 0.123 \\
P3 & mod-97 addition & replay easy, replay pool=all, rho=0.05 & 2 & 0.605 [0.547--0.663] & 0.489 \\
P3 & mod-97 addition & replay easy, replay pool=seen, rho=0.005 & 3 & 0.185 [0.165--0.213] & 0.138 \\
P3 & mod-97 addition & replay easy, replay pool=seen, rho=0.01 & 3 & 0.454 [0.347--0.645] & 0.391 \\
P3 & mod-97 addition & replay easy, replay pool=seen, rho=0.02 & 1 & 0.844 [0.844--0.844] & 0.803 \\
P3 & mod-97 addition & replay hard, replay pool=all, rho=0.005 & 3 & 0.011 [0.011--0.011] & 0.010 \\
P3 & mod-97 addition & replay hard, replay pool=all, rho=0.01 & 3 & 0.012 [0.010--0.014] & 0.011 \\
P3 & mod-97 addition & replay hard, replay pool=seen, rho=0.005 & 3 & 0.011 [0.011--0.011] & 0.010 \\
P3 & mod-97 addition & replay hard, replay pool=seen, rho=0.01 & 3 & 0.015 [0.012--0.021] & 0.012 \\
P3 & mod-97 multiplication & replay easy, replay pool=all, rho=0.005 & 3 & 0.092 [0.078--0.104] & 0.061 \\
P3 & mod-97 multiplication & replay easy, replay pool=all, rho=0.01 & 3 & 0.125 [0.114--0.135] & 0.083 \\
P3 & mod-97 multiplication & replay easy, replay pool=all, rho=0.02 & 3 & 0.538 [0.418--0.682] & 0.445 \\
P3 & mod-97 multiplication & replay easy, replay pool=seen, rho=0.005 & 3 & 0.143 [0.119--0.162] & 0.096 \\
P3 & mod-97 multiplication & replay easy, replay pool=seen, rho=0.01 & 1 & 0.804 [0.804--0.804] & 0.743 \\
P3 & mod-97 multiplication & replay hard, replay pool=all, rho=0.005 & 3 & 0.032 [0.031--0.032] & 0.029 \\
P3 & mod-97 multiplication & replay hard, replay pool=all, rho=0.01 & 3 & 0.066 [0.034--0.128] & 0.055 \\
P3 & mod-97 multiplication & replay hard, replay pool=seen, rho=0.005 & 3 & 0.033 [0.033--0.034] & 0.028 \\
P3 & mod-97 multiplication & replay hard, replay pool=seen, rho=0.01 & 1 & 0.527 [0.527--0.527] & 0.482 \\
P3 & S5 composition & replay easy, replay pool=all, rho=0.005 & 3 & 0.361 [0.359--0.362] & 0.024 \\
P3 & S5 composition & replay easy, replay pool=all, rho=0.01 & 3 & 0.512 [0.359--0.597] & 0.389 \\
P3 & S5 composition & replay easy, replay pool=all, rho=0.02 & 3 & 0.496 [0.358--0.771] & 0.261 \\
P3 & S5 composition & replay easy, replay pool=all, rho=0.05 & 1 & 0.832 [0.832--0.832] & 0.814 \\
P3 & S5 composition & replay easy, replay pool=seen, rho=0.005 & 3 & 0.361 [0.360--0.362] & 0.008 \\
P3 & S5 composition & replay easy, replay pool=seen, rho=0.01 & 3 & 0.500 [0.361--0.775] & 0.260 \\
P3 & S5 composition & replay easy, replay pool=seen, rho=0.02 & 1 & 0.766 [0.766--0.766] & 0.741 \\
P3 & S5 composition & replay easy, replay pool=seen, rho=0.1 & 1 & 0.388 [0.388--0.388] & 0.007 \\
P3 & S5 composition & replay hard, replay pool=all, rho=0.005 & 1 & 0.017 [0.017--0.017] & 0.008 \\
P3 & S5 composition & replay hard, replay pool=seen, rho=0.005 & 3 & 0.016 [0.015--0.016] & 0.009 \\
P3 & S5 composition & replay hard, replay pool=seen, rho=0.01 & 2 & 0.022 [0.020--0.025] & 0.013 \\
P3 & S5 composition & replay hard, replay pool=seen, rho=0.02 & 1 & 0.643 [0.643--0.643] & 0.591 \\
P4 & S5 composition & pool easy, n stages=10, pacing=step & 2 & 0.964 [0.961--0.967] & 0.016 \\
P4 & S5 composition & pool easy, pacing=exponential & 2 & 0.934 [0.925--0.943] & 0.010 \\
P4 & S5 composition & pool easy, pacing=linear & 2 & 0.944 [0.938--0.949] & 0.015 \\
P4 & S5 composition & pool easy, pacing=quadratic & 2 & 0.944 [0.923--0.965] & 0.039 \\
P4 & S5 composition & pool hard, n stages=10, pacing=step & 3 & 0.959 [0.948--0.968] & 0.010 \\
P4 & S5 composition & pool hard, n stages=4, pacing=step & 3 & 0.961 [0.960--0.963] & 0.013 \\
P4 & S5 composition & pool hard, pacing=exponential & 3 & 0.944 [0.940--0.947] & 0.008 \\
P4 & S5 composition & pool hard, pacing=linear & 3 & 0.953 [0.949--0.961] & 0.008 \\
P4 & S5 composition & pool hard, pacing=linear, t full=0.5 & 3 & 0.966 [0.955--0.975] & 0.008 \\
P4 & S5 composition & pool hard, pacing=quadratic & 3 & 0.943 [0.939--0.948] & 0.009 \\
P5 & 4-digit addition & global sort easy, key=carry chain & 3 & 0.097 [0.088--0.117] & 0.100 \\
P5 & 4-digit addition & global sort hard, key=carry chain & 3 & 0.160 [0.076--0.281] & 0.156 \\
P5 & GCD & epoch easy, key=label & 3 & 0.268 [0.013--0.723] & 0.268 \\
P5 & GCD & epoch hard, key=label & 3 & 0.608 [0.608--0.608] & 0.603 \\
P5 & GCD & global sort easy, key=label & 3 & 0.001 [0.000--0.002] & 0.001 \\
P5 & GCD & global sort easy, key=max & 3 & 0.545 [0.533--0.557] & 0.538 \\
P5 & GCD & global sort hard, key=label & 3 & 0.608 [0.608--0.608] & 0.603 \\
P5 & GCD & global sort hard, key=max & 3 & 0.629 [0.615--0.637] & 0.621 \\
P5 & mod-97 addition & global sort easy, key=label & 3 & 0.010 [0.010--0.010] & 0.011 \\
P5 & mod-97 addition & global sort easy, key=min & 3 & 0.012 [0.012--0.012] & 0.009 \\
P5 & mod-97 addition & global sort easy, key=shuffled d & 3 & 0.027 [0.025--0.028] & 0.004 \\
P5 & mod-97 addition & global sort easy, key=sum & 3 & 0.011 [0.010--0.011] & 0.010 \\
P5 & mod-97 addition & global sort hard, key=label & 3 & 0.011 [0.011--0.011] & 0.010 \\
P5 & mod-97 addition & global sort hard, key=min & 3 & 0.022 [0.022--0.023] & 0.010 \\
P5 & mod-97 addition & global sort hard, key=shuffled d & 3 & 0.012 [0.011--0.013] & 0.009 \\
P5 & mod-97 addition & global sort hard, key=sum & 3 & 0.011 [0.011--0.011] & 0.010 \\
P5 & mod-97 multiplication & global sort easy, key=label & 3 & 0.010 [0.010--0.010] & 0.011 \\
P5 & mod-97 multiplication & global sort easy, key=shuffled d & 3 & 0.041 [0.037--0.043] & 0.018 \\
P5 & mod-97 multiplication & global sort hard, key=label & 3 & 0.022 [0.022--0.022] & 0.019 \\
P5 & mod-97 multiplication & global sort hard, key=shuffled d & 3 & 0.011 [0.011--0.012] & 0.009 \\
P5 & S5 composition & global sort easy, key=cayley & 3 & 0.043 [0.043--0.045] & 0.039 \\
P5 & S5 composition & global sort easy, key=input nonfixed & 3 & 0.139 [0.138--0.139] & 0.009 \\
P5 & S5 composition & global sort easy, key=shuffled d & 3 & 0.366 [0.365--0.367] & 0.006 \\
P5 & S5 composition & global sort hard, key=cayley & 1 & 0.006 [0.006--0.006] & 0.007 \\
P5 & S5 composition & global sort hard, key=input nonfixed & 3 & 0.008 [0.007--0.009] & 0.007 \\
P5 & S5 composition & global sort hard, key=shuffled d & 3 & 0.013 [0.012--0.014] & 0.005 \\
P6 & mod-97 addition & block sort easy, K=1, wd=3 & 2 & 0.519 [0.399--0.639] & 0.476 \\
P6 & mod-97 addition & block sort easy, K=1024, wd=0.3 & 3 & 0.028 [0.027--0.030] & 0.017 \\
P6 & mod-97 addition & block sort easy, K=1024, wd=3 & 3 & 0.026 [0.025--0.026] & 0.013 \\
P6 & mod-97 addition & block sort easy, K=16, wd=0.3 & 3 & 0.014 [0.013--0.016] & 0.008 \\
P6 & mod-97 addition & block sort easy, K=16, wd=3 & 3 & 0.011 [0.010--0.013] & 0.007 \\
P6 & mod-97 addition & block sort easy, K=256, wd=0.3 & 3 & 0.027 [0.026--0.028] & 0.017 \\
P6 & mod-97 addition & block sort easy, K=256, wd=3 & 3 & 0.025 [0.023--0.027] & 0.014 \\
P6 & mod-97 addition & block sort easy, K=64, wd=0.3 & 3 & 0.012 [0.010--0.014] & 0.011 \\
P6 & mod-97 addition & block sort easy, K=64, wd=3 & 3 & 0.013 [0.012--0.014] & 0.009 \\
P8sw & mod-97 addition & switch hard, base steps=100000, T=200000 & 1 & 0.249 [0.249--0.249] & 0.121 \\
P8sw & mod-97 multiplication & switch hard, base steps=100000, T=200000 & 1 & 0.547 [0.547--0.547] & 0.301 \\
P8x3 & 4-digit addition & global sort easy, T=150000 & 3 & 0.088 [0.088--0.088] & 0.090 \\
P8x3 & 4-digit addition & global sort hard, T=150000 & 3 & 0.076 [0.076--0.076] & 0.073 \\
P8x3 & mod-97 addition & global sort easy, T=300000 & 3 & 0.023 [0.023--0.023] & 0.011 \\
P8x3 & mod-97 addition & global sort hard, T=300000 & 3 & 0.011 [0.010--0.011] & 0.010 \\
P8x3 & mod-97 multiplication & global sort easy, T=300000 & 3 & 0.023 [0.023--0.023] & 0.011 \\
P8x3 & mod-97 multiplication & global sort hard, T=300000 & 3 & 0.022 [0.022--0.022] & 0.019 \\
P8x3 & S5 composition & global sort easy, T=300000 & 3 & 0.358 [0.357--0.359] & 0.006 \\
P8x3 & S5 composition & global sort hard, T=300000 & 3 & 0.009 [0.009--0.009] & 0.008 \\
P9 & mod-97 addition & block sort easy, K=16, beta1=0.5 & 3 & 0.022 [0.017--0.025] & 0.014 \\
P9 & mod-97 addition & block sort easy, K=16, beta1=0.98 & 3 & 0.014 [0.014--0.014] & 0.007 \\
P9 & mod-97 addition & block sort easy, K=16, beta1=0.995 & 3 & 0.068 [0.063--0.077] & 0.049 \\
P9 & mod-97 addition & block sort easy, K=16, beta2=0.9 & 3 & 0.012 [0.011--0.015] & 0.009 \\
P9 & mod-97 addition & block sort easy, K=16, beta2=0.999 & 3 & 0.014 [0.014--0.014] & 0.007 \\
P9 & mod-97 addition & block sort easy, K=3, beta1=0.5 & 2 & 0.431 [0.348--0.514] & 0.285 \\
P9 & mod-97 addition & block sort easy, K=4, beta1=0.5 & 3 & 0.444 [0.244--0.666] & 0.396 \\
P9 & mod-97 addition & block sort easy, K=4, beta1=0.98 & 1 & 0.211 [0.211--0.211] & 0.163 \\
P9 & mod-97 addition & block sort easy, K=4, beta1=0.995 & 3 & 0.313 [0.088--0.545] & 0.276 \\
P9 & mod-97 addition & block sort easy, K=4, beta2=0.9 & 2 & 0.514 [0.276--0.752] & 0.495 \\
P9 & mod-97 addition & block sort easy, K=4, beta2=0.999 & 3 & 0.183 [0.126--0.278] & 0.150 \\
P9 & mod-97 addition & block sort easy, K=64, beta1=0.5 & 3 & 0.013 [0.010--0.017] & 0.013 \\
P9 & mod-97 addition & block sort easy, K=64, beta1=0.98 & 3 & 0.013 [0.011--0.015] & 0.011 \\
P9 & mod-97 addition & block sort easy, K=64, beta1=0.995 & 3 & 0.012 [0.011--0.013] & 0.009 \\
P9 & mod-97 addition & block sort easy, K=8 & 3 & 0.034 [0.014--0.058] & 0.022 \\
P9 & mod-97 addition & block sort easy, K=8, beta1=0.5 & 3 & 0.013 [0.012--0.014] & 0.010 \\
P9 & mod-97 addition & block sort easy, K=8, beta1=0.98 & 3 & 0.165 [0.122--0.232] & 0.125 \\
P9 & mod-97 addition & block sort easy, K=8, beta1=0.995 & 3 & 0.092 [0.071--0.124] & 0.068 \\
RA & mod-97 addition & easy first, key=shuffled d & 2 & 0.995 [0.994--0.995] & 0.490 \\
S3 & mod-97 addition & random slices, subset 0.05, D=10, B=1024 & 2 & 0.427 [0.234--0.619] & 0.375 \\
S3 & mod-97 addition & random slices, subset 0.05, D=10, B=256 & 1 & 0.264 [0.264--0.264] & 0.228 \\
S3 & mod-97 addition & random slices, subset 0.05, D=20 & 3 & 0.189 [0.165--0.235] & 0.156 \\
S3 & mod-97 addition & random slices, subset 0.05, D=20, B=1024 & 3 & 0.212 [0.197--0.226] & 0.167 \\
S3 & mod-97 addition & random slices, subset 0.05, D=20, B=256 & 3 & 0.200 [0.134--0.236] & 0.146 \\
W3a & mod-97 multiplication & block sort easy, K=1, wd=3 & 2 & 0.386 [0.335--0.438] & 0.323 \\
W3a & mod-97 multiplication & block sort easy, K=16, wd=3 & 3 & 0.034 [0.033--0.034] & 0.028 \\
W3a & mod-97 multiplication & block sort easy, K=2, wd=3 & 2 & 0.313 [0.242--0.383] & 0.251 \\
W3a & mod-97 multiplication & block sort easy, K=3, wd=3 & 3 & 0.363 [0.265--0.489] & 0.311 \\
W3a & mod-97 multiplication & block sort easy, K=4, wd=3 & 3 & 0.272 [0.110--0.482] & 0.233 \\
W3a & mod-97 multiplication & block sort easy, K=8, wd=3 & 3 & 0.113 [0.071--0.155] & 0.090 \\
W3a & mod-97 multiplication & block shuffled, K=1, wd=3 & 1 & 0.534 [0.534--0.534] & 0.470 \\
W3a & mod-97 multiplication & block shuffled, K=4, wd=3 & 2 & 0.388 [0.386--0.390] & 0.322 \\
W3b & mod-97 addition & block sort easy, K=2, wd=3.3333, lr=0.0003 & 2 & 0.436 [0.415--0.457] & 0.389 \\
W3b & mod-97 addition & block sort easy, K=3, wd=0.33333, lr=0.003 & 1 & 0.063 [0.063--0.063] & 0.044 \\
W3b & mod-97 addition & block sort easy, K=3, wd=3.3333, lr=0.0003 & 3 & 0.537 [0.409--0.634] & 0.486 \\
W3b & mod-97 addition & block sort easy, K=4, wd=0.33333, lr=0.003 & 3 & 0.078 [0.031--0.123] & 0.053 \\
W3b & mod-97 addition & block sort easy, K=4, wd=3.3333, lr=0.0003 & 3 & 0.325 [0.282--0.389] & 0.278 \\
W3b & mod-97 addition & block sort easy, K=8, wd=0.33333, lr=0.003 & 3 & 0.014 [0.013--0.014] & 0.007 \\
W3b & mod-97 addition & block sort easy, K=8, wd=3.3333, lr=0.0003 & 3 & 0.082 [0.033--0.131] & 0.067 \\
WD2 & mod-97 addition & block sort easy, K=1, wd=3 & 2 & 0.507 [0.358--0.656] & 0.462 \\
WD2 & mod-97 addition & block sort easy, K=8, wd=0.3 & 2 & 0.091 [0.071--0.111] & 0.064 \\
\end{longtable}}

%% file: sections/app_H.tex
\section{One Statistic: Details, Baselines and Gradient Autocorrelation}
\label{app:H}

\textbf{Statistics.} All are computed from the exact index stream of each run, rebuilt with the training code and checked against the md5 stored with the run, every 25 steps, with an exponential kernel of time constant $\tau \in \{50\text{ steps},\ \text{one epoch},\ \tau_{\mathrm{wd}}\}$ (coverage uses a boxcar window of the same length):
\begin{itemize}[leftmargin=1.5em,nosep]
\item $\Gamma$: total-variation distance between the windowed difficulty-decile distribution and that of the training set (Box~\ref{box:1}), on the paper's difficulty.
\item $\Gamma_{\mathrm{act}}$: the same on the key that orders the stream; it differs from $\Gamma$ only for the alternative-metric runs.
\item Support deficit $1-\phi/\phi_{\mathrm{shuf}}$ and coverage deficit $1-\operatorname{cov}/\operatorname{cov}_{\mathrm{shuf}}$, relative to a shuffled stream with the same window.
\item Open time: the first step after which $\Gamma \leq 0.1$ for 1,000 consecutive steps, on a log scale.
\end{itemize}
Each statistic except the open time is averaged over the run. The mean of $\Gamma$ equals the confinement duration $T_\theta/T$ averaged over thresholds $\theta \in [0,1]$ (Box~\ref{box:1}).

\textbf{Model and score.} For each statistic, a log-normal accelerated-failure-time model, $\log t^*_i = a_{\mathrm{task}(i)} + b\,z_i + \sigma\varepsilon_i$, with $z$ the statistic standardized on the training fold and right-censored runs entering through the survival likelihood, is fitted to all scheme families but one (the families are the rows of Table~\ref{tab:49}) and predicts the median $t^*$ of every run of the held-out family. Runs with non-default optimizer settings are left out, since they change the optimizer, not the stream. Harrell's $C$ is computed within each task and averaged; 95\% intervals come from a bootstrap over configurations. Table~\ref{tab:48} gives $C$ for all fifteen statistic--window pairs. The primary statistic, specified before the runs, is $\Gamma$ on difficulty deciles; we report it over one epoch, a window we chose after the block-length runs had located the onset, and also over $\tau_{\mathrm{wd}}$, the window named before the runs. All other statistics, and the choice of the best of the fifteen, are post hoc. Two baselines use the same protocol: the log length of the longest sorted stretch in the stream, a measure of confinement that ignores what the stretch contains, and task intercepts alone, which score 0.50 in sample by construction and 0.26 held out, because holding out a slow family biases its task intercepts. Tables~\ref{tab:49}--\ref{tab:50} give $C$ within each held-out family: $\Gamma$ ranks runs well where it varies strongly (block sorts, random level order, replay, subsets) and near chance within epoch sorts and shuffled runs, where it hardly varies.

\begin{table}[h]
\centering
\caption{One statistic: held-out within-task Harrell's $C$ with 95\% intervals (leave one scheme family out; 1,997 runs, 1,437 with a crossing). The primary statistic is $\Gamma$ on difficulty deciles; every other row and the choice of the best cell are post hoc.}
\label{tab:48}
\small
\begin{tabular}{lccc}
\toprule
Statistic & $\tau = 50$ steps & $\tau$ = one epoch & $\tau = \tau_{\mathrm{wd}}$ \\
\midrule
$\Gamma$, difficulty deciles (primary) & 0.69 [0.67--0.71] & 0.72 [0.69--0.74] & 0.65 [0.62--0.67] \\
$\Gamma_{\mathrm{act}}$, key that orders the stream & 0.72 [0.70--0.74] & 0.76 [0.73--0.78] & 0.67 [0.65--0.70] \\
Support deficit $1-\phi/\phi_{\mathrm{shuf}}$ & 0.72 [0.70--0.74] & 0.75 [0.73--0.77] & 0.68 [0.65--0.70] \\
Coverage deficit $1-\operatorname{cov}/\operatorname{cov}_{\mathrm{shuf}}$ & 0.77 [0.75--0.78] & 0.77 [0.74--0.79] & 0.74 [0.72--0.77] \\
Open time ($\log_{10}$) & 0.61 [0.58--0.63] & 0.59 [0.55--0.62] & 0.68 [0.65--0.70] \\
\midrule
Longest sorted stretch ($\log$; baseline) & \multicolumn{3}{c}{0.60 [0.58--0.62]} \\
Task intercepts only (baseline) & \multicolumn{3}{c}{0.26} \\
\bottomrule
\end{tabular}
\end{table}

\textbf{Gradient autocorrelation.} The gradient-cosine replicas replay 39 arms of the block sweep, the subsets and the other samplers for 3,000 steps with the same seed and index stream (md5-checked) as a full-length run, and log the mean cosine between consecutive clipped minibatch gradients (lag 1) and between gradients 8 steps apart (lag 8) over steps 250--3,000. Tables~\ref{tab:51}--\ref{tab:54} give the cosines and $\Gamma$ of every arm with the $t^*$ of its full-length run, and Table~\ref{tab:56} the censoring-aware models with each covariate, both, and task intercepts only, with likelihood-ratio tests. The concordances there are in sample, unlike those of Table~\ref{tab:48}; held out by family, $\Gamma$ ranks these runs with $C = 0.73$, the lag-1 cosine with 0.57 and both together with 0.73. Over all matched runs the lag-1 cosine correlates with $\Gamma$ at 0.29 (Pearson); the Spearman correlations with $K$ use the 14 mod-97 block-sweep runs, and the mean lag-1 cosine of difficulty slices exceeds that of matched random subsets by +0.073. Within the mod-97 block sweep, $K = 1$ and $K = 4$ have nearly the same cosines (lag 1: 0.40 and 0.37; lag 8: $-0.14$ and $-0.15$) but $\Gamma$ of 0.12 and 0.40; with the same two seeds the full-length runs of $K = 1$ cross at 1,118 steps (geometric mean) and those of $K = 4$ do not cross within the budget. All cosines are at lags 1 and 8; longer lags were not logged.

\begin{figure}[h]
\centering
\includegraphics[width=0.5\textwidth]{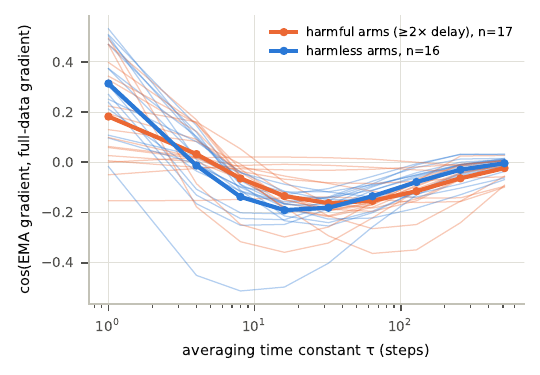}
\vspace{0pt}
\caption{Alignment of an exponential average of minibatch gradients with the full-training-set gradient, against its time constant $\tau$ (3,000-step replicas; thin lines: arms; thick lines: means of harmful arms, delayed at least $2\times$, and of harmless arms).}
\label{fig:9}
\end{figure}

\textbf{Gradient alignment with the full-data gradient.} The alignment replicas run 34 arms of the samplers above on mod-97 addition and GCD for 3,000 steps, with the same seed and stream as a full-length run and two seeds per arm. Every 50 steps they log the cosine between the gradient on the full training set and an exponential average of minibatch gradients with time constant $\tau \in \{1, 4, 8, 16, \dots, 512\}$ steps. An arm is harmful when its full-length run is delayed at least $2\times$ (lower bounds count): 17 arms are harmful and 16 harmless. Table~\ref{tab:57} and Figure~\ref{fig:9} give the mean alignment over steps 250--3,000. We had predicted lower alignment in harmful arms at $\tau$ from 8 to 64 steps, with an AUC above 0.7 at some such $\tau$. The largest AUC there is 0.60, and at $\tau = 8$ and 16 harmful arms align more (AUC 0.19 and 0.32; 0.5 means no separation). The harmless $K = 2$ and the harmful $K = 3$ block sorts are separated only at $\tau = 1$ (at $\tau = 32$: $-0.24$ and $-0.22$), so no alignment timescale marks the onset. In censoring-aware models with task intercepts (Table~\ref{tab:58}), alignment at $\tau = 32$, fixed in advance, ranks held-out runs with $C = 0.44$, alignment at the post-hoc best $\tau = 8$ with 0.66, and $\Gamma$ with 0.77. $\Gamma$ adds to either alignment ($p < 0.001$), while neither alignment adds significantly to $\Gamma$ ($p = 0.117$ and 0.823; optimistic, since the two seeds of an arm are not independent).

\input{tables/app_T_e10_family}

\input{tables/app_T_gc_arms}

\input{tables/app_T_gc_models}

\input{tables/gradalign}

\input{tables/app_T_grad_align_models}

\clearpage

%% file: tables/app_T_e10_family.tex
\begin{table}[p]
\centering
\scriptsize
\setlength{\tabcolsep}{3pt}
\caption{One statistic: within-task C inside each held-out scheme family (a family whose runs share one statistic value, or have no comparable pairs, shows ---). (part 1 of 2)}
\label{tab:app_T_e10_family_part1}\label{tab:49}
\begin{tabular}{@{}p{2.2cm}p{\dimexpr(\linewidth-2.4cm)/4-2\tabcolsep\relax}p{\dimexpr(\linewidth-2.4cm)/4-2\tabcolsep\relax}p{\dimexpr(\linewidth-2.4cm)/4-2\tabcolsep\relax}p{\dimexpr(\linewidth-2.4cm)/4-2\tabcolsep\relax}@{}}
\toprule
\raggedright held-out family & \raggedright runs & \raggedright $\Gamma$ $\tau$=50 & \raggedright $\Gamma$ $\tau$=1/(lr$\cdot$$\lambda$) & \raggedright $\Gamma$ 1 epoch \tabularnewline
\midrule
\raggedright block\_sort & \raggedright 446 & \raggedright 0.913 & \raggedright 0.914 & \raggedright 0.912 \tabularnewline
\raggedright epoch\_sort & \raggedright 174 & \raggedright 0.59 & \raggedright 0.575 & \raggedright 0.575 \tabularnewline
\raggedright global\_sort & \raggedright 210 & \raggedright 0.667 & \raggedright 0.673 & \raggedright 0.672 \tabularnewline
\raggedright growing\_pool & \raggedright 252 & \raggedright 0.69 & \raggedright 0.704 & \raggedright 0.691 \tabularnewline
\raggedright levelperm & \raggedright 102 & \raggedright 0.927 & \raggedright 0.934 & \raggedright 0.931 \tabularnewline
\raggedright replay & \raggedright 288 & \raggedright 0.781 & \raggedright 0.794 & \raggedright 0.777 \tabularnewline
\raggedright shuffled & \raggedright 288 & \raggedright 0.551 & \raggedright 0.499 & \raggedright 0.558 \tabularnewline
\raggedright slice & \raggedright 213 & \raggedright 0.739 & \raggedright 0.761 & \raggedright 0.745 \tabularnewline
\raggedright switch & \raggedright 24 & \raggedright 0.698 & \raggedright 0.398 & \raggedright 0.698 \tabularnewline
\bottomrule
\end{tabular}
\end{table}

\begin{table}[p]
\centering
\scriptsize
\setlength{\tabcolsep}{3pt}
\caption{One statistic: within-task C inside each held-out scheme family (a family whose runs share one statistic value, or have no comparable pairs, shows ---). (part 2 of 2)}
\label{tab:app_T_e10_family_part2}\label{tab:50}
\begin{tabular}{@{}p{2.2cm}p{\dimexpr(\linewidth-2.4cm)/3-2\tabcolsep\relax}p{\dimexpr(\linewidth-2.4cm)/3-2\tabcolsep\relax}p{\dimexpr(\linewidth-2.4cm)/3-2\tabcolsep\relax}@{}}
\toprule
\raggedright held-out family & \raggedright mean coverage deficit 1-cov/cov\_shuf, $\tau$=1 epoch & \raggedright log10 longest sorted stretch (steps), naive baseline & \raggedright task only (LOFO) \tabularnewline
\midrule
\raggedright block\_sort & \raggedright 0.917 & \raggedright 0.916 & \raggedright 0.5 \tabularnewline
\raggedright epoch\_sort & \raggedright 0.5 & \raggedright 0.5 & \raggedright 0.5 \tabularnewline
\raggedright global\_sort & \raggedright 0.472 & \raggedright 0.55 & \raggedright 0.5 \tabularnewline
\raggedright growing\_pool & \raggedright 0.711 & \raggedright 0.5 & \raggedright 0.5 \tabularnewline
\raggedright levelperm & \raggedright 0.929 & \raggedright 0.933 & \raggedright 0.5 \tabularnewline
\raggedright replay & \raggedright 0.771 & \raggedright 0.5 & \raggedright 0.5 \tabularnewline
\raggedright shuffled & \raggedright 0.543 & \raggedright 0.5 & \raggedright 0.5 \tabularnewline
\raggedright slice & \raggedright 0.834 & \raggedright 0.508 & \raggedright 0.5 \tabularnewline
\raggedright switch & \raggedright 0.693 & \raggedright 0.5 & \raggedright 0.5 \tabularnewline
\bottomrule
\end{tabular}
\end{table}

%% file: tables/app_T_gc_arms.tex
\begin{table}[p]
\centering
\scriptsize
\setlength{\tabcolsep}{3pt}
\caption{Gradient autocorrelation (3,000-step replicas, 2 seeds per arm): mean cosine between consecutive clipped gradients (lag 1) and 8 steps apart, steps 250--3,000; $\Gamma$ on difficulty deciles (one-epoch window) over the same steps of the identical stream; t* (0.9) of the full-length run with the same sampler and seed. (part 1 of 2)}
\label{tab:app_T_gc_arms_part1}\label{tab:51}
\begin{tabular}{@{}p{2.2cm}p{\dimexpr(\linewidth-2.4cm)/4-2\tabcolsep\relax}p{\dimexpr(\linewidth-2.4cm)/4-2\tabcolsep\relax}p{\dimexpr(\linewidth-2.4cm)/4-2\tabcolsep\relax}p{\dimexpr(\linewidth-2.4cm)/4-2\tabcolsep\relax}@{}}
\toprule
\raggedright Task & \raggedright Arm & \raggedright GC runs & \raggedright grad cos lag 1 & \raggedright grad cos lag 8 \tabularnewline
\midrule
\raggedright mod-97 addition & \raggedright block sort easy, K=1 & \raggedright 2/2 & \raggedright 0.396 & \raggedright -0.138 \tabularnewline
\raggedright mod-97 addition & \raggedright block sort easy, K=2 & \raggedright 2/2 & \raggedright 0.475 & \raggedright -0.225 \tabularnewline
\raggedright mod-97 addition & \raggedright block sort easy, K=3 & \raggedright 2/2 & \raggedright 0.471 & \raggedright -0.260 \tabularnewline
\raggedright mod-97 addition & \raggedright block sort easy, K=4 & \raggedright 2/2 & \raggedright 0.371 & \raggedright -0.155 \tabularnewline
\raggedright mod-97 addition & \raggedright block sort easy, K=8 & \raggedright 2/2 & \raggedright 0.588 & \raggedright 0.151 \tabularnewline
\raggedright mod-97 addition & \raggedright block sort easy, K=16 & \raggedright 2/2 & \raggedright 0.548 & \raggedright -0.049 \tabularnewline
\raggedright mod-97 addition & \raggedright block sort easy, K=64 & \raggedright 2/2 & \raggedright 0.527 & \raggedright 0.091 \tabularnewline
\raggedright mod-97 addition & \raggedright block shuffled, K=1 & \raggedright 2/2 & \raggedright 0.207 & \raggedright -0.029 \tabularnewline
\raggedright mod-97 addition & \raggedright block shuffled, K=16 & \raggedright 2/2 & \raggedright 0.245 & \raggedright -0.038 \tabularnewline
\raggedright mod-97 addition & \raggedright random level order, K=4 & \raggedright 2/2 & \raggedright 0.255 & \raggedright -0.101 \tabularnewline
\raggedright mod-97 addition & \raggedright random level order, K=16 & \raggedright 2/2 & \raggedright 0.479 & \raggedright -0.055 \tabularnewline
\raggedright mod-97 addition & \raggedright random slices, subset 0.05, D=10 & \raggedright 2/2 & \raggedright 0.703 & \raggedright 0.046 \tabularnewline
\raggedright mod-97 addition & \raggedright difficulty slices, subset 0.05, D=10 & \raggedright 2/2 & \raggedright 0.841 & \raggedright 0.134 \tabularnewline
\raggedright mod-97 addition & \raggedright random slices, subset 0.1, D=10 & \raggedright 2/2 & \raggedright 0.348 & \raggedright -0.002 \tabularnewline
\raggedright mod-97 addition & \raggedright difficulty slices, subset 0.1, D=10 & \raggedright 2/2 & \raggedright 0.707 & \raggedright 0.075 \tabularnewline
\raggedright mod-97 addition & \raggedright random slices, subset 0.25, D=100 & \raggedright 2/2 & \raggedright 0.247 & \raggedright -0.013 \tabularnewline
\raggedright mod-97 addition & \raggedright difficulty slices, subset 0.25, D=100 & \raggedright 2/2 & \raggedright 0.321 & \raggedright -0.027 \tabularnewline
\raggedright mod-97 addition & \raggedright random slices, subset 0.25, D=1000 & \raggedright 2/2 & \raggedright 0.070 & \raggedright -0.021 \tabularnewline
\raggedright mod-97 addition & \raggedright difficulty slices, subset 0.25, D=1000 & \raggedright 2/2 & \raggedright 0.059 & \raggedright -0.017 \tabularnewline
\bottomrule
\end{tabular}
\end{table}

\begin{table}[p]
\centering
\scriptsize
\setlength{\tabcolsep}{3pt}
\caption{Gradient autocorrelation (3,000-step replicas, 2 seeds per arm): mean cosine between consecutive clipped gradients (lag 1) and 8 steps apart, steps 250--3,000; $\Gamma$ on difficulty deciles (one-epoch window) over the same steps of the identical stream; t* (0.9) of the full-length run with the same sampler and seed. (part 1 of 2) (continued)}
\label{tab:app_T_gc_arms_part1_cont2}\label{tab:52}
\begin{tabular}{@{}p{2.2cm}p{\dimexpr(\linewidth-2.4cm)/4-2\tabcolsep\relax}p{\dimexpr(\linewidth-2.4cm)/4-2\tabcolsep\relax}p{\dimexpr(\linewidth-2.4cm)/4-2\tabcolsep\relax}p{\dimexpr(\linewidth-2.4cm)/4-2\tabcolsep\relax}@{}}
\toprule
\raggedright Task & \raggedright Arm & \raggedright GC runs & \raggedright grad cos lag 1 & \raggedright grad cos lag 8 \tabularnewline
\midrule
\raggedright mod-97 addition & \raggedright random slices, subset 0.5, D=1000 & \raggedright 2/2 & \raggedright 0.163 & \raggedright 0.000 \tabularnewline
\raggedright mod-97 addition & \raggedright difficulty slices, subset 0.5, D=1000 & \raggedright 2/2 & \raggedright 0.146 & \raggedright -0.013 \tabularnewline
\raggedright mod-97 addition & \raggedright global sort easy & \raggedright 2/2 & \raggedright 0.780 & \raggedright 0.645 \tabularnewline
\raggedright mod-97 addition & \raggedright shuffled (matched exposure) & \raggedright 2/2 & \raggedright 0.230 & \raggedright -0.037 \tabularnewline
\raggedright mod-97 addition & \raggedright batch repeat, k=1 & \raggedright 2/2 & \raggedright 0.230 & \raggedright -0.037 \tabularnewline
\raggedright mod-97 addition & \raggedright batch repeat, k=4 & \raggedright 2/2 & \raggedright 0.569 & \raggedright -0.023 \tabularnewline
\raggedright mod-97 addition & \raggedright batch repeat, k=16 & \raggedright 2/2 & \raggedright 0.643 & \raggedright 0.014 \tabularnewline
\raggedright GCD & \raggedright block sort easy, K=1 & \raggedright 2/2 & \raggedright 0.158 & \raggedright -0.021 \tabularnewline
\raggedright GCD & \raggedright block sort easy, K=4 & \raggedright 2/2 & \raggedright 0.153 & \raggedright -0.010 \tabularnewline
\raggedright GCD & \raggedright block sort easy, K=16 & \raggedright 2/2 & \raggedright 0.162 & \raggedright -0.003 \tabularnewline
\raggedright GCD & \raggedright block sort easy, K=64 & \raggedright 2/2 & \raggedright 0.143 & \raggedright -0.011 \tabularnewline
\raggedright GCD & \raggedright block sort easy, K=320 & \raggedright 2/2 & \raggedright 0.304 & \raggedright 0.185 \tabularnewline
\raggedright GCD & \raggedright block shuffled, K=1 & \raggedright 2/2 & \raggedright 0.107 & \raggedright -0.011 \tabularnewline
\raggedright GCD & \raggedright block shuffled, K=64 & \raggedright 2/2 & \raggedright 0.110 & \raggedright -0.014 \tabularnewline
\raggedright GCD & \raggedright random slices, subset 0.1, D=100 & \raggedright 2/2 & \raggedright 0.130 & \raggedright -0.011 \tabularnewline
\raggedright GCD & \raggedright difficulty slices, subset 0.1, D=100 & \raggedright 2/2 & \raggedright 0.154 & \raggedright 0.000 \tabularnewline
\raggedright GCD & \raggedright random slices, subset 0.25, D=1000 & \raggedright 2/2 & \raggedright 0.112 & \raggedright -0.018 \tabularnewline
\raggedright GCD & \raggedright difficulty slices, subset 0.25, D=1000 & \raggedright 2/2 & \raggedright 0.119 & \raggedright -0.015 \tabularnewline
\raggedright GCD & \raggedright random slices, subset 0.5, D=5000 & \raggedright 2/2 & \raggedright 0.108 & \raggedright -0.016 \tabularnewline
\bottomrule
\end{tabular}
\end{table}

\begin{table}[p]
\centering
\scriptsize
\setlength{\tabcolsep}{3pt}
\caption{Gradient autocorrelation (3,000-step replicas, 2 seeds per arm): mean cosine between consecutive clipped gradients (lag 1) and 8 steps apart, steps 250--3,000; $\Gamma$ on difficulty deciles (one-epoch window) over the same steps of the identical stream; t* (0.9) of the full-length run with the same sampler and seed. (part 1 of 2) (continued)}
\label{tab:app_T_gc_arms_part1_cont3}\label{tab:53}
\begin{tabular}{@{}p{2.2cm}p{\dimexpr(\linewidth-2.4cm)/4-2\tabcolsep\relax}p{\dimexpr(\linewidth-2.4cm)/4-2\tabcolsep\relax}p{\dimexpr(\linewidth-2.4cm)/4-2\tabcolsep\relax}p{\dimexpr(\linewidth-2.4cm)/4-2\tabcolsep\relax}@{}}
\toprule
\raggedright Task & \raggedright Arm & \raggedright GC runs & \raggedright grad cos lag 1 & \raggedright grad cos lag 8 \tabularnewline
\midrule
\raggedright GCD & \raggedright difficulty slices, subset 0.5, D=5000 & \raggedright 2/2 & \raggedright 0.116 & \raggedright -0.008 \tabularnewline
\bottomrule
\end{tabular}
\end{table}

\begin{table}[p]
\centering
\scriptsize
\setlength{\tabcolsep}{3pt}
\caption{Gradient autocorrelation (3,000-step replicas, 2 seeds per arm): mean cosine between consecutive clipped gradients (lag 1) and 8 steps apart, steps 250--3,000; $\Gamma$ on difficulty deciles (one-epoch window) over the same steps of the identical stream; t* (0.9) of the full-length run with the same sampler and seed. (part 2 of 2)}
\label{tab:app_T_gc_arms_part2}\label{tab:54}
\begin{tabular}{@{}p{2.2cm}p{\dimexpr(\linewidth-2.4cm)/3-2\tabcolsep\relax}p{\dimexpr(\linewidth-2.4cm)/3-2\tabcolsep\relax}p{\dimexpr(\linewidth-2.4cm)/3-2\tabcolsep\relax}@{}}
\toprule
\raggedright Task & \raggedright $\Gamma$ (1 epoch, steps 250--3000) & \raggedright t* of the full-length run & \raggedright full-length run \tabularnewline
\midrule
\raggedright mod-97 addition & \raggedright 0.117 & \raggedright 1,118 (2/2) & \raggedright P1 \tabularnewline
\raggedright mod-97 addition & \raggedright 0.226 & \raggedright 1,336 (2/2) & \raggedright P9 \tabularnewline
\raggedright mod-97 addition & \raggedright 0.319 & \raggedright 2,565 (2/2) & \raggedright P9 \tabularnewline
\raggedright mod-97 addition & \raggedright 0.397 & \raggedright never (0/2) & \raggedright P1 \tabularnewline
\raggedright mod-97 addition & \raggedright 0.582 & \raggedright never (0/2) & \raggedright P9 \tabularnewline
\raggedright mod-97 addition & \raggedright 0.720 & \raggedright never (0/2) & \raggedright P1 \tabularnewline
\raggedright mod-97 addition & \raggedright 0.851 & \raggedright never (0/2) & \raggedright P1 \tabularnewline
\raggedright mod-97 addition & \raggedright 0.006 & \raggedright 1,057 (2/2) & \raggedright P1 \tabularnewline
\raggedright mod-97 addition & \raggedright 0.012 & \raggedright 1,036 (2/2) & \raggedright P1 \tabularnewline
\raggedright mod-97 addition & \raggedright 0.160 & \raggedright 1,537 (2/2) & \raggedright P1 \tabularnewline
\raggedright mod-97 addition & \raggedright 0.371 & \raggedright $\geq$25,884 (1/2) & \raggedright P1 \tabularnewline
\raggedright mod-97 addition & \raggedright 0.047 & \raggedright never (0/2) & \raggedright P2 \tabularnewline
\raggedright mod-97 addition & \raggedright 0.651 & \raggedright never (0/2) & \raggedright P2 \tabularnewline
\raggedright mod-97 addition & \raggedright 0.028 & \raggedright 1,288 (2/2) & \raggedright P2 \tabularnewline
\raggedright mod-97 addition & \raggedright 0.627 & \raggedright $\geq$24,238 (1/2) & \raggedright P2 \tabularnewline
\raggedright mod-97 addition & \raggedright 0.025 & \raggedright 1,572 (2/2) & \raggedright P2 \tabularnewline
\raggedright mod-97 addition & \raggedright 0.682 & \raggedright 2,322 (2/2) & \raggedright P2 \tabularnewline
\raggedright mod-97 addition & \raggedright 0.024 & \raggedright 6,873 (2/2) & \raggedright P2 \tabularnewline
\raggedright mod-97 addition & \raggedright 0.697 & \raggedright 35,455 (2/2) & \raggedright P2 \tabularnewline
\raggedright mod-97 addition & \raggedright 0.014 & \raggedright 2,818 (2/2) & \raggedright P2 \tabularnewline
\raggedright mod-97 addition & \raggedright 0.492 & \raggedright 3,037 (2/2) & \raggedright P2 \tabularnewline
\bottomrule
\end{tabular}
\end{table}

\begin{table}[p]
\centering
\scriptsize
\setlength{\tabcolsep}{3pt}
\caption{Gradient autocorrelation (3,000-step replicas, 2 seeds per arm): mean cosine between consecutive clipped gradients (lag 1) and 8 steps apart, steps 250--3,000; $\Gamma$ on difficulty deciles (one-epoch window) over the same steps of the identical stream; t* (0.9) of the full-length run with the same sampler and seed. (part 2 of 2) (continued)}
\label{tab:app_T_gc_arms_part2_cont2}\label{tab:55}
\begin{tabular}{@{}p{2.2cm}p{\dimexpr(\linewidth-2.4cm)/3-2\tabcolsep\relax}p{\dimexpr(\linewidth-2.4cm)/3-2\tabcolsep\relax}p{\dimexpr(\linewidth-2.4cm)/3-2\tabcolsep\relax}@{}}
\toprule
\raggedright Task & \raggedright $\Gamma$ (1 epoch, steps 250--3000) & \raggedright t* of the full-length run & \raggedright full-length run \tabularnewline
\midrule
\raggedright mod-97 addition & \raggedright 0.905 & \raggedright never (0/2) & \raggedright E0 \tabularnewline
\raggedright mod-97 addition & \raggedright 0.013 & \raggedright 1,054 (2/2) & \raggedright E0 \tabularnewline
\raggedright mod-97 addition & \raggedright 0.013 & \raggedright 1,054 (2/2) & \raggedright RU \tabularnewline
\raggedright mod-97 addition & \raggedright 0.023 & \raggedright 1,425 (2/2) & \raggedright RU \tabularnewline
\raggedright mod-97 addition & \raggedright 0.038 & \raggedright 1,399 (2/2) & \raggedright RU \tabularnewline
\raggedright GCD & \raggedright 0.105 & \raggedright 500 (2/2) & \raggedright P1 \tabularnewline
\raggedright GCD & \raggedright 0.363 & \raggedright 737 (2/2) & \raggedright P1 \tabularnewline
\raggedright GCD & \raggedright 0.680 & \raggedright 1,125 (2/2) & \raggedright P1 \tabularnewline
\raggedright GCD & \raggedright 0.833 & \raggedright 3,154 (2/2) & \raggedright P1 \tabularnewline
\raggedright GCD & \raggedright 0.940 & \raggedright 12,112 (2/2) & \raggedright P1 \tabularnewline
\raggedright GCD & \raggedright 0.002 & \raggedright 387 (2/2) & \raggedright P1 \tabularnewline
\raggedright GCD & \raggedright 0.003 & \raggedright 412 (2/2) & \raggedright P1 \tabularnewline
\raggedright GCD & \raggedright 0.006 & \raggedright 785 (2/2) & \raggedright P2 \tabularnewline
\raggedright GCD & \raggedright 0.364 & \raggedright 947 (2/2) & \raggedright P2 \tabularnewline
\raggedright GCD & \raggedright 0.007 & \raggedright 1,087 (2/2) & \raggedright P2 \tabularnewline
\raggedright GCD & \raggedright 0.594 & \raggedright 1,062 (2/2) & \raggedright P2 \tabularnewline
\raggedright GCD & \raggedright 0.004 & \raggedright 486 (2/2) & \raggedright P2 \tabularnewline
\raggedright GCD & \raggedright 0.426 & \raggedright 1,326 (2/2) & \raggedright P2 \tabularnewline
\bottomrule
\end{tabular}
\par\smallskip\scriptsize $\Gamma$ = total-variation distance between the difficulty-decile histogram of the exponentially weighted recent stream (time constant one epoch) and that of the training set.
\end{table}

%% file: tables/app_T_gc_models.tex
\begin{table}[p]
\centering
\scriptsize
\setlength{\tabcolsep}{3pt}
\caption{Does $\Gamma$ add information beyond gradient autocorrelation, and vice versa? Censoring-aware log-normal AFT on t* of the matched full-length runs, task intercepts, covariates standardised; likelihood-ratio tests with 1 df.}
\label{tab:app_T_gc_models}\label{tab:56}
\begin{tabular}{@{}p{2.2cm}p{\dimexpr(\linewidth-2.4cm)/4-2\tabcolsep\relax}p{\dimexpr(\linewidth-2.4cm)/4-2\tabcolsep\relax}p{\dimexpr(\linewidth-2.4cm)/4-2\tabcolsep\relax}p{\dimexpr(\linewidth-2.4cm)/4-2\tabcolsep\relax}@{}}
\toprule
\raggedright Model (log-normal AFT, log t*) & \raggedright log-lik. & \raggedright AIC & \raggedright C (within task, in-sample) & \raggedright coefficients per SD \tabularnewline
\midrule
\raggedright task intercepts only & \raggedright -606.98 & \raggedright 1220.0 & \raggedright 0.500 & \raggedright --- \tabularnewline
\raggedright grad cos lag 1 & \raggedright -592.58 & \raggedright 1193.2 & \raggedright 0.670 & \raggedright gc1: +1.46 \tabularnewline
\raggedright grad cos lag 8 & \raggedright -592.62 & \raggedright 1193.2 & \raggedright 0.658 & \raggedright gc8: +1.58 \tabularnewline
\raggedright $\Gamma$ (1 epoch) & \raggedright -584.22 & \raggedright 1176.4 & \raggedright 0.815 & \raggedright gam: +1.36 \tabularnewline
\raggedright grad cos lag 1 + $\Gamma$ & \raggedright -576.02 & \raggedright 1162.0 & \raggedright 0.793 & \raggedright gc1: +0.89, gam: +1.11 \tabularnewline
\raggedright grad cos lag 8 + $\Gamma$ & \raggedright -577.07 & \raggedright 1164.1 & \raggedright 0.790 & \raggedright gc8: +0.98, gam: +1.09 \tabularnewline
\raggedright LR test: $\Gamma$ added to grad cos lag 1 & \raggedright $\chi^2$(1) = 33.12 & \raggedright  & \raggedright p = 8.67e-09 & \raggedright  \tabularnewline
\raggedright LR test: grad cos lag 1 added to $\Gamma$ & \raggedright $\chi^2$(1) = 16.39 & \raggedright  & \raggedright p = 5.16e-05 & \raggedright  \tabularnewline
\raggedright LR test: $\Gamma$ added to grad cos lag 8 & \raggedright $\chi^2$(1) = 31.09 & \raggedright  & \raggedright p = 2.46e-08 & \raggedright  \tabularnewline
\raggedright LR test: grad cos lag 8 added to $\Gamma$ & \raggedright $\chi^2$(1) = 14.29 & \raggedright  & \raggedright p = 0.000156 & \raggedright  \tabularnewline
\bottomrule
\end{tabular}
\par\smallskip\scriptsize Run-level (each GC run paired with its full-length counterpart, same seed); 2 seeds per arm, so runs of an arm are not independent and the LR p-values are optimistic. Only resolved outcomes are used. n = 78 runs, 62 crossings, 39 arms.
\end{table}

%% file: tables/gradalign.tex
\begin{table}[p]
\centering
\scriptsize
\setlength{\tabcolsep}{2.5pt}
\caption{Gradient alignment (3,000-step replicas, two seeds per arm): mean cosine over steps 250--3,000 between the full-training-set gradient and an exponential average of minibatch gradients with time constant $\tau$ steps, with the delay of the full-length run of the same sampler, seed and optimizer (harmful: delayed at least $2\times$; lower bounds count; ?: no full-length counterpart).}
\label{tab:gradalign}\label{tab:57}
\resizebox{\textwidth}{!}{\begin{tabular}{llrrrrrrrrrrr}
\toprule
Task & Arm & Delay & Harmful & $\tau=1$ & $\tau=4$ & $\tau=8$ & $\tau=16$ & $\tau=32$ & $\tau=64$ & $\tau=128$ & $\tau=256$ & $\tau=512$ \\
\midrule
mod-97 addition & block sort easy, K=1 & 0.863$\times$ & no & 0.49 & 0.09 & -0.07 & -0.14 & -0.14 & -0.11 & -0.06 & -0.01 & 0.02 \\
 & block sort easy, K=2 & 1.15$\times$ & no & 0.51 & 0.15 & -0.09 & -0.21 & -0.24 & -0.19 & -0.12 & -0.05 & -0.01 \\
 & block sort easy, K=3 & 2.32$\times$ & yes & 0.47 & 0.17 & -0.05 & -0.18 & -0.22 & -0.18 & -0.11 & -0.04 & -0.01 \\
 & block sort easy, K=4 & $\geq$18.1$\times$ & yes & 0.33 & 0.12 & -0.06 & -0.16 & -0.19 & -0.16 & -0.08 & -0.01 & 0.01 \\
 & block sort easy, K=8 & $\geq$88.8$\times$ & yes & 0.22 & 0.16 & 0.05 & -0.08 & -0.17 & -0.18 & -0.15 & -0.06 & -0.01 \\
 & block sort easy, K=16 & $\geq$94.6$\times$ & yes & 0.06 & 0.02 & -0.02 & -0.05 & -0.08 & -0.12 & -0.14 & -0.14 & -0.10 \\
 & block shuffled, K=1 & 1$\times$ & no & 0.24 & -0.17 & -0.25 & -0.25 & -0.19 & -0.11 & -0.05 & -0.01 & 0.01 \\
 & block shuffled, K=4 & 1.02$\times$ & no & 0.27 & -0.13 & -0.22 & -0.23 & -0.17 & -0.10 & -0.04 & 0.00 & 0.01 \\
 & random level order, K=4 & 1.4$\times$ & no & 0.37 & 0.10 & -0.07 & -0.17 & -0.19 & -0.15 & -0.08 & -0.03 & -0.00 \\
 & random level order, K=16 & $\geq$38.4$\times$ & yes & 0.19 & 0.09 & -0.04 & -0.15 & -0.19 & -0.17 & -0.07 & 0.03 & 0.03 \\
 & global sort easy & $\geq$89$\times$ & yes & -0.15 & -0.15 & -0.15 & -0.14 & -0.14 & -0.15 & -0.16 & -0.16 & -0.10 \\
 & shuffled (matched exposure) & 1$\times$ & no & 0.31 & -0.11 & -0.20 & -0.21 & -0.15 & -0.09 & -0.05 & -0.01 & 0.01 \\
 & batch repeat, k=4 & 1.28$\times$ & no & 0.50 & 0.01 & -0.12 & -0.16 & -0.14 & -0.08 & -0.02 & 0.01 & 0.02 \\
 & batch repeat, k=16 & 1.2$\times$ & no & 0.37 & 0.02 & -0.07 & -0.12 & -0.12 & -0.09 & -0.05 & -0.01 & 0.01 \\
 & random slices, subset 0.05, D=5 & 1.85$\times$ & no & 0.21 & -0.03 & -0.11 & -0.16 & -0.14 & -0.09 & -0.01 & 0.03 & 0.03 \\
 & difficulty slices, subset 0.05, D=5 & --- & ? & 0.24 & 0.09 & -0.03 & -0.13 & -0.18 & -0.16 & -0.08 & 0.01 & 0.03 \\
 & random slices, subset 0.05, D=10 & $\geq$89$\times$ & yes & 0.06 & 0.02 & -0.06 & -0.14 & -0.19 & -0.20 & -0.15 & -0.07 & 0.01 \\
 & difficulty slices, subset 0.05, D=10 & $\geq$89$\times$ & yes & 0.03 & 0.00 & -0.07 & -0.18 & -0.29 & -0.36 & -0.35 & -0.24 & -0.09 \\
 & random slices, subset 0.1, D=10 & 1.21$\times$ & no & 0.30 & -0.01 & -0.10 & -0.13 & -0.10 & -0.06 & -0.01 & 0.03 & 0.03 \\
 & difficulty slices, subset 0.1, D=10 & $\geq$34.6$\times$ & yes & 0.13 & 0.08 & -0.01 & -0.12 & -0.21 & -0.26 & -0.25 & -0.15 & -0.06 \\
 & random slices, subset 0.25, D=1000 & 6.2$\times$ & yes & -0.05 & -0.02 & -0.01 & -0.01 & -0.01 & -0.02 & -0.03 & -0.04 & -0.02 \\
 & difficulty slices, subset 0.25, D=1000 & 22$\times$ & yes & 0.00 & 0.02 & 0.02 & 0.02 & 0.02 & 0.01 & 0.00 & -0.01 & -0.01 \\
 & chunk sort, s=9 & 1$\times$ & no & 0.53 & 0.10 & -0.09 & -0.17 & -0.17 & -0.13 & -0.07 & -0.02 & 0.01 \\
 & chunk sort, s=18 & 1.26$\times$ & no & 0.47 & 0.12 & -0.11 & -0.23 & -0.25 & -0.20 & -0.11 & -0.04 & -0.00 \\
 & chunk sort, s=28 & 4.28$\times$ & yes & 0.40 & 0.16 & -0.06 & -0.18 & -0.21 & -0.17 & -0.09 & -0.03 & -0.00 \\
 & chunk sort, s=37 & 14.2$\times$ & yes & 0.34 & 0.16 & -0.03 & -0.15 & -0.19 & -0.16 & -0.10 & -0.03 & 0.00 \\
 & chunk sort, s=6, $\lambda$=3 & 2.85$\times$ & yes & 0.47 & -0.18 & -0.32 & -0.36 & -0.32 & -0.22 & -0.11 & -0.04 & -0.01 \\
 & block sort easy, K=1, $\lambda$=3 & $\geq$26.4$\times$ & yes & 0.49 & -0.08 & -0.25 & -0.30 & -0.26 & -0.16 & -0.07 & -0.01 & 0.01 \\
 & block shuffled, K=1, $\lambda$=3 & 1$\times$ & no & -0.02 & -0.45 & -0.51 & -0.50 & -0.40 & -0.26 & -0.13 & -0.05 & -0.01 \\
GCD & block sort easy, K=1 & 1.28$\times$ & no & 0.10 & -0.01 & -0.10 & -0.18 & -0.23 & -0.22 & -0.18 & -0.13 & -0.07 \\
 & block sort easy, K=4 & 1.83$\times$ & no & 0.11 & 0.03 & -0.04 & -0.09 & -0.12 & -0.14 & -0.14 & -0.10 & -0.06 \\
 & block sort easy, K=16 & 2.84$\times$ & yes & 0.10 & 0.02 & -0.04 & -0.07 & -0.08 & -0.08 & -0.08 & -0.06 & -0.06 \\
 & block sort easy, K=320 & 28.1$\times$ & yes & 0.01 & -0.02 & -0.03 & -0.03 & -0.03 & -0.03 & -0.02 & -0.01 & 0.01 \\
 & block shuffled, K=4 & 1.02$\times$ & no & 0.25 & 0.08 & -0.04 & -0.12 & -0.15 & -0.15 & -0.13 & -0.09 & -0.04 \\
\bottomrule
\end{tabular}}
\end{table}

%% file: tables/app_T_grad_align_models.tex
\begin{table}[p]
\centering
\scriptsize
\setlength{\tabcolsep}{3pt}
\caption{Alignment versus $\Gamma$ as predictors of t* (alignment replicas paired with their full-length runs): alignment at $\tau$ = 32 (fixed in advance) and at the best $\tau$ (post hoc), $\Gamma$ on difficulty deciles (one epoch, same steps).}
\label{tab:app_T_grad_align_models}\label{tab:58}
\begin{tabular}{@{}p{2.2cm}p{\dimexpr(\linewidth-2.4cm)/3-2\tabcolsep\relax}p{\dimexpr(\linewidth-2.4cm)/3-2\tabcolsep\relax}p{\dimexpr(\linewidth-2.4cm)/3-2\tabcolsep\relax}@{}}
\toprule
\raggedright Model (log-normal AFT on log t*, task intercepts) & \raggedright log-lik. & \raggedright C in-sample & \raggedright C held out (leave one family out) \tabularnewline
\midrule
\raggedright task intercepts only & \raggedright -515.46 & \raggedright 0.500 & \raggedright -- \tabularnewline
\raggedright alignment, $\tau$=8 (post hoc) & \raggedright -508.53 & \raggedright 0.742 & \raggedright 0.660 \tabularnewline
\raggedright alignment, $\tau$=32 (fixed in advance) & \raggedright -514.25 & \raggedright 0.594 & \raggedright 0.439 \tabularnewline
\raggedright $\Gamma$ (one epoch) & \raggedright -492.89 & \raggedright 0.813 & \raggedright 0.769 \tabularnewline
\raggedright alignment $\tau$=8 + $\tau$=32 & \raggedright -508.05 & \raggedright 0.701 & \raggedright 0.550 \tabularnewline
\raggedright alignment $\tau$=8 + $\Gamma$ & \raggedright -491.66 & \raggedright 0.815 & \raggedright 0.790 \tabularnewline
\raggedright alignment $\tau$=32 + $\Gamma$ & \raggedright -492.86 & \raggedright 0.812 & \raggedright 0.754 \tabularnewline
\raggedright LR test: alignment $\tau$=8 given $\tau$=32 & \raggedright $\chi^2$ = 12.39 & \raggedright p = 0.000431 & \raggedright  \tabularnewline
\raggedright LR test: alignment $\tau$=8 given $\Gamma$ & \raggedright $\chi^2$ = 2.45 & \raggedright p = 0.117 & \raggedright  \tabularnewline
\raggedright LR test: alignment $\tau$=32 given $\tau$=8 & \raggedright $\chi^2$ = 0.95 & \raggedright p = 0.329 & \raggedright  \tabularnewline
\raggedright LR test: alignment $\tau$=32 given $\Gamma$ & \raggedright $\chi^2$ = 0.05 & \raggedright p = 0.823 & \raggedright  \tabularnewline
\raggedright LR test: $\Gamma$ given alignment $\tau$=8 & \raggedright $\chi^2$ = 33.74 & \raggedright p = 6.29e-09 & \raggedright  \tabularnewline
\raggedright LR test: $\Gamma$ given alignment $\tau$=32 & \raggedright $\chi^2$ = 42.78 & \raggedright p = 6.12e-11 & \raggedright  \tabularnewline
\bottomrule
\end{tabular}
\par\smallskip\scriptsize Run level, 2 seeds per arm (runs of an arm are not independent; LR p-values are optimistic). tau = 32 was fixed before the runs; the 'best' tau is chosen post hoc on the same data. n = 66 runs, 51 crossings, 7 scheme families.
\end{table}

%% file: sections/app_I.tex
\section{Robustness: Difficulty Metrics, Pacing, Thresholds, Weight Decay}
\label{app:I}

\textbf{Difficulty metrics.} Table~\ref{tab:60} repeats the global and the epoch sort with alternative keys: on mod-97 addition the sum $a+b$, $\min(a,b)$ and the label; on mod-97 multiplication the label; on $S_5$ the number of non-fixed points of both input permutations and their transposition (Cayley) distance, both input-side; on 4-digit addition the longest carry chain and the digit sum; on sort-8 the number of descents and $8$ minus the longest non-decreasing subsequence; on GCD Euclid's steps with ordered operands, $\max(a,b)$ and the label. On every task a further key permutes the paper's difficulty values across examples, which keeps every level size, dwell and exposure and makes each level a random subset; the other keys are structured. Under $\max(a,b)$ on mod-97, the operand tokens above $k$ are absent from the stream until level $k$ begins, for most of the run in the easy$\to$hard direction. Under the label key every level holds 58 to 92 of the 97 operand tokens in the training set (median 75), and no token is absent for more than seven consecutive levels; this sort still blocks the transition (\S\ref{sec:5.8}).

\textbf{Pacing.} Tables~\ref{tab:62}--\ref{tab:64} give every pacing law and direction on mod-97 addition, $S_5$ and GCD; ``linear (threshold, = original)'' is the original growing pool, which admits every example tied at the quantile threshold, while ``linear'' and the other laws fill the pool by difficulty rank. Table~\ref{tab:59} compares the transition times predicted from the linear-pacing runs before the new runs were made with those observed. The predictions assumed that the pool fraction at the transition stays at its linear-pacing value, 68\% easy-first and 60\% hard-first at threshold 0.7; the new linear runs give 68\% and 63\%. The square-root predictions were computed with the square-root competence function of \citet{platanios2019competence}, not with the law the sampler implements, $q_0 + (1-q_0)\sqrt{f}$; their error therefore mixes this bookkeeping mismatch with any real deviation from the assumption. At threshold 0.9 the pool fraction at the transition over the same five rank-based laws is 88\% (easy-first) and 72--86\% (hard-first) on mod-97 addition and 25--34\% and 48--52\% on GCD. On $S_5$ hard-first, six of the 8 schedules never reach 0.7 in any seed, among them linear pacing that fills the pool by $T/2$ and then trains on the full set for 50,000 steps; the original pool (at 75\% of the set at its transition) and square-root pacing (at 58\%) cross. The pool these schedules reach does not explain this path dependence.

\begin{table}[h]
\caption{Pacing on mod-97 addition: transition times predicted from the linear-pacing runs before the new runs were made, against the observed geometric mean, at threshold 0.7 (at which the linear runs had been calibrated).}
\label{tab:59}
\centering
\small
\begin{tabular}{llrrr}
\toprule
Pacing & Direction & Predicted $t^*$ & Observed $t^*$ & Observed / predicted \\
\midrule
Square root & easy-first & 45,100 & 40,892 & 0.91 \\
Square root & hard-first & 35,100 & 25,099 & 0.72 \\
Quadratic & easy-first & 80,000 & 80,008 & 1.00 \\
Quadratic & hard-first & 74,400 & 75,608 & 1.02 \\
Exponential & easy-first & 83,000 & 83,033 & 1.00 \\
Exponential & hard-first & 77,700 & 77,761 & 1.00 \\
\bottomrule
\end{tabular}
\end{table}

\textbf{Thresholds.} Tables~\ref{tab:67}--\ref{tab:74} repeat Tables~\ref{tab:1} and~\ref{tab:2} at 0.5, 0.7 and 0.99. The number of globally sorted cells that never cross is 6/12 at 0.5, 6/12 at 0.7, 8/12 at 0.9 and 10/12 at 0.99. Over all tasks, directions and thresholds the epoch sort ranges from 0.86$\times$ to 3.9$\times$ of shuffled. On GCD, always answering $\gcd = 1$ already scores 0.603, so threshold 0.5 is trivial there and is left out of the threshold summaries of \S\ref{sec:5.8}.

\textbf{Weight decay.} Tables~\ref{tab:75}--\ref{tab:76} give the block sweep at $\lambda \in \{0.3, 1, 3\}$ ($\tau_{\mathrm{wd}}$ = 3,333, 1,000 and 333 steps), each with its own block-shuffled control. Table~\ref{tab:77} merges it with a second round that adds shorter sorted stretches: blocks of $K \in \{2, 3, 4, 8\}$ epochs at $\lambda = 0.3$, and chunks of $s \in \{1, 2, 4, 6\}$ steps sorted inside shuffled epochs at $\lambda = 3$ ($s \in \{2, 4\}$ at $\lambda = 1$). The $2\times$ onset, as the shortest harmful sorted stretch, is 37 steps at $\lambda = 0.3$, 28 at $\lambda = 1$ and 6 at $\lambda = 3$. Before the second round we wrote down that the onset moves monotonically with $\lambda$, that sorting inside single batches ($s = 1$) changes nothing, since the gradient of a batch does not depend on the order within it, that chunks of $s \geq 4$ steps already delay the transition at least twofold at $\lambda = 3$, and that chunks of $s \leq 4$ are harmless at $\lambda = 1$. Sorting inside single batches changes nothing (1.0$\times$ at $\lambda = 3$), and chunks of up to 4 steps are harmless at $\lambda = 1$ (1.0$\times$) and also at $\lambda = 3$ (0.97$\times$), which refutes the prediction for $\lambda = 3$: there the harmful stretch begins between 4 and 6 steps (6-step chunks: 2.8$\times$). At $\lambda = 1$ it lies between 18 and 28 steps (1.2$\times$ and 2.3$\times$). If $\tau_{\mathrm{wd}}$ set the window in proportion, the onset would scale as $1/\lambda$ and lie near 1,000 steps at $\lambda = 1$; it is far shorter, so weight decay moves the window but $\tau_{\mathrm{wd}}$ does not measure it. At $\lambda = 3$ the epoch-sorted runs that do not cross (2 of 3) do not fit their training set within the budget either (final training accuracy 0.40 and 0.64; the third crosses at 850 steps), and their index stream is that of the harmless $\lambda = 1$ epoch sort ($\Gamma^{(\tau_{\mathrm{wd}})} = 0.00$ at $K = 1$; Table~\ref{tab:91}).

\textbf{Weight decay on mod-97 multiplication.} Table~\ref{tab:79} repeats the block sweep on multiplication at $\lambda \in \{0.3, 1, 3\}$ ($\lambda = 1$ pooled with the block sweep), each $\lambda$ with its own block-shuffled reference. The onset is more than 147 steps at $\lambda = 0.3$ and 74 at $\lambda = 1$. At $\lambda = 3$ three of the six block-shuffled runs do not reach 0.9 either, so no onset can be read there.

\textbf{Learning rate at fixed $\eta\lambda$.} Table~\ref{tab:81} repeats the block sweep on mod-97 addition at $\eta\lambda = 10^{-3}$ with $\eta = 3 \times 10^{-4}$ ($\lambda = 3.33$) and $\eta = 3 \times 10^{-3}$ ($\lambda = 0.33$). If $\tau_{\mathrm{wd}} = 1/(\eta\lambda)$ set the window, both would keep the default onset. The onset is at most 9 steps at $\eta = 3 \times 10^{-4}$, where already the epoch sort delays the transition 2.34$\times$, as at $\lambda = 3$, and 18 steps at $\eta = 3 \times 10^{-3}$, against 28 at the default.

\textbf{Memorization before generalization.} Tables~\ref{tab:83}--\ref{tab:84} compare, for shuffled training, the first step at which training accuracy reaches 0.99 with $t^*$.

\input{tables/app_T_alt}
\input{tables/app_T_pacing}
\input{tables/app_T2_matched_exposure_thr0p5}
\input{tables/app_T2_matched_exposure_thr0p7}
\input{tables/app_T2_matched_exposure_thr0p99}
\input{tables/app_T3_matched_prefix_thr0p99}
\input{tables/app_T_wd}
\input{tables/app_T_wd_merged}
\input{tables/app_T_wd_mult}
\input{tables/app_T_wd_fixed_product}
\input{tables/app_T_gap}

\clearpage

%% file: tables/app_T_alt.tex
\begin{table}[p]
\centering
\scriptsize
\setlength{\tabcolsep}{3pt}
\caption{Alternative difficulty metrics (3 seeds): global sort (vs the matched-exposure shuffled runs) and epoch sort (vs the matched-prefix shuffled runs) at 0.9. Cell: t* (k/n) $\cdot$ ratio.}
\label{tab:app_T_alt}\label{tab:60}
\begin{tabular}{@{}p{2.2cm}p{\dimexpr(\linewidth-2.4cm)/5-2\tabcolsep\relax}p{\dimexpr(\linewidth-2.4cm)/5-2\tabcolsep\relax}p{\dimexpr(\linewidth-2.4cm)/5-2\tabcolsep\relax}p{\dimexpr(\linewidth-2.4cm)/5-2\tabcolsep\relax}p{\dimexpr(\linewidth-2.4cm)/5-2\tabcolsep\relax}@{}}
\toprule
\raggedright Task & \raggedright Difficulty key & \raggedright global sort easy & \raggedright global sort hard & \raggedright epoch sort easy & \raggedright epoch sort hard \tabularnewline
\midrule
\raggedright mod-97 addition & \raggedright d (paper; E0/E5) & \raggedright never (0/5) $\cdot$ $\geq$89$\times$ & \raggedright never (0/5) $\cdot$ $\geq$89$\times$ & \raggedright 988 (5/5) $\cdot$ 0.984$\times$ & \raggedright 983 (5/5) $\cdot$ 0.978$\times$ \tabularnewline
\raggedright mod-97 addition & \raggedright label & \raggedright never (0/3) $\cdot$ $\geq$89$\times$ & \raggedright never (0/3) $\cdot$ $\geq$89$\times$ & \raggedright 1,285 (3/3) $\cdot$ 1.28$\times$ & \raggedright 1,606 (3/3) $\cdot$ 1.6$\times$ \tabularnewline
\raggedright mod-97 addition & \raggedright min & \raggedright never (0/3) $\cdot$ $\geq$89$\times$ & \raggedright never (0/3) $\cdot$ $\geq$89$\times$ & \raggedright 1,114 (3/3) $\cdot$ 1.11$\times$ & \raggedright 1,024 (3/3) $\cdot$ 1.02$\times$ \tabularnewline
\raggedright mod-97 addition & \raggedright shuffled\_d & \raggedright never (0/3) $\cdot$ $\geq$89$\times$ & \raggedright never (0/3) $\cdot$ $\geq$89$\times$ & \raggedright 981 (3/3) $\cdot$ 0.977$\times$ & \raggedright 912 (3/3) $\cdot$ 0.908$\times$ \tabularnewline
\raggedright mod-97 addition & \raggedright sum & \raggedright never (0/3) $\cdot$ $\geq$89$\times$ & \raggedright never (0/3) $\cdot$ $\geq$89$\times$ & \raggedright 1,311 (3/3) $\cdot$ 1.3$\times$ & \raggedright 1,272 (3/3) $\cdot$ 1.27$\times$ \tabularnewline
\raggedright mod-97 multiplication & \raggedright d (paper; E0/E5) & \raggedright never (0/5) $\cdot$ $\geq$91.9$\times$ & \raggedright never (0/5) $\cdot$ $\geq$91.9$\times$ & \raggedright 1,081 (5/5) $\cdot$ 1.03$\times$ & \raggedright 1,050 (5/5) $\cdot$ 0.996$\times$ \tabularnewline
\raggedright mod-97 multiplication & \raggedright label & \raggedright never (0/3) $\cdot$ $\geq$91.9$\times$ & \raggedright never (0/3) $\cdot$ $\geq$91.9$\times$ & \raggedright 1,434 (3/3) $\cdot$ 1.36$\times$ & \raggedright 1,506 (3/3) $\cdot$ 1.43$\times$ \tabularnewline
\raggedright mod-97 multiplication & \raggedright shuffled\_d & \raggedright never (0/3) $\cdot$ $\geq$91.9$\times$ & \raggedright never (0/3) $\cdot$ $\geq$91.9$\times$ & \raggedright 925 (3/3) $\cdot$ 0.878$\times$ & \raggedright 995 (3/3) $\cdot$ 0.944$\times$ \tabularnewline
\raggedright S5 composition & \raggedright d (paper; E0/E5) & \raggedright never (0/5) $\cdot$ $\geq$19.6$\times$ & \raggedright never (0/5) $\cdot$ $\geq$19.6$\times$ & \raggedright 6,349 (5/5) $\cdot$ 1.25$\times$ & \raggedright 4,432 (5/5) $\cdot$ 0.874$\times$ \tabularnewline
\raggedright S5 composition & \raggedright cayley & \raggedright never (0/3) $\cdot$ $\geq$19.6$\times$ & \raggedright $\geq$62,681 (2/3) $\cdot$ $\geq$12.3$\times$ & \raggedright 4,286 (3/3) $\cdot$ 0.845$\times$ & \raggedright 4,460 (3/3) $\cdot$ 0.88$\times$ \tabularnewline
\raggedright S5 composition & \raggedright input\_nonfixed & \raggedright never (0/3) $\cdot$ $\geq$19.6$\times$ & \raggedright never (0/3) $\cdot$ $\geq$19.6$\times$ & \raggedright 4,055 (3/3) $\cdot$ 0.8$\times$ & \raggedright 3,106 (3/3) $\cdot$ 0.613$\times$ \tabularnewline
\raggedright S5 composition & \raggedright shuffled\_d & \raggedright never (0/3) $\cdot$ $\geq$19.6$\times$ & \raggedright never (0/3) $\cdot$ $\geq$19.6$\times$ & \raggedright 4,733 (3/3) $\cdot$ 0.933$\times$ & \raggedright 3,576 (3/3) $\cdot$ 0.705$\times$ \tabularnewline
\raggedright 4-digit addition & \raggedright d (paper; E0/E5) & \raggedright never (0/5) $\cdot$ $\geq$88$\times$ & \raggedright never (0/5) $\cdot$ $\geq$88$\times$ & \raggedright 1,088 (5/5) $\cdot$ 1.94$\times$ & \raggedright 963 (5/5) $\cdot$ 1.72$\times$ \tabularnewline
\raggedright 4-digit addition & \raggedright carry\_chain & \raggedright never (0/3) $\cdot$ $\geq$88$\times$ & \raggedright never (0/3) $\cdot$ $\geq$88$\times$ & \raggedright 1,018 (3/3) $\cdot$ 1.81$\times$ & \raggedright 1,041 (3/3) $\cdot$ 1.86$\times$ \tabularnewline
\raggedright 4-digit addition & \raggedright digit\_sum & \raggedright 13,913 (3/3) $\cdot$ 24.5$\times$ & \raggedright 11,434 (3/3) $\cdot$ 20.1$\times$ & \raggedright 760 (3/3) $\cdot$ 1.35$\times$ & \raggedright 872 (3/3) $\cdot$ 1.55$\times$ \tabularnewline
\raggedright 4-digit addition & \raggedright shuffled\_d & \raggedright 871 (3/3) $\cdot$ 1.53$\times$ & \raggedright 573 (3/3) $\cdot$ 1.01$\times$ & \raggedright 548 (3/3) $\cdot$ 0.978$\times$ & \raggedright 533 (3/3) $\cdot$ 0.95$\times$ \tabularnewline
\raggedright sort-8 & \raggedright d (paper; E0/E5) & \raggedright 4,520 (5/5) $\cdot$ 7.93$\times$ & \raggedright 4,278 (5/5) $\cdot$ 7.51$\times$ & \raggedright 569 (5/5) $\cdot$ 1.02$\times$ & \raggedright 565 (5/5) $\cdot$ 1.01$\times$ \tabularnewline
\raggedright sort-8 & \raggedright descents & \raggedright 807 (3/3) $\cdot$ 1.42$\times$ & \raggedright 617 (3/3) $\cdot$ 1.08$\times$ & \raggedright 566 (3/3) $\cdot$ 1.01$\times$ & \raggedright 567 (3/3) $\cdot$ 1.01$\times$ \tabularnewline
\raggedright sort-8 & \raggedright lis\_def & \raggedright 1,383 (3/3) $\cdot$ 2.43$\times$ & \raggedright 1,683 (3/3) $\cdot$ 2.95$\times$ & \raggedright 567 (3/3) $\cdot$ 1.01$\times$ & \raggedright 541 (3/3) $\cdot$ 0.967$\times$ \tabularnewline
\raggedright sort-8 & \raggedright shuffled\_d & \raggedright 3,547 (3/3) $\cdot$ 6.23$\times$ & \raggedright 2,808 (3/3) $\cdot$ 4.93$\times$ & \raggedright 558 (3/3) $\cdot$ 0.998$\times$ & \raggedright 550 (3/3) $\cdot$ 0.982$\times$ \tabularnewline
\raggedright GCD & \raggedright d (paper; E0/E5) & \raggedright 12,125 (5/5) $\cdot$ 27.9$\times$ & \raggedright 26,413 (5/5) $\cdot$ 60.8$\times$ & \raggedright 515 (5/5) $\cdot$ 1.32$\times$ & \raggedright 488 (5/5) $\cdot$ 1.25$\times$ \tabularnewline
\bottomrule
\end{tabular}
\end{table}

\begin{table}[p]
\centering
\scriptsize
\setlength{\tabcolsep}{3pt}
\caption{Alternative difficulty metrics (3 seeds): global sort (vs the matched-exposure shuffled runs) and epoch sort (vs the matched-prefix shuffled runs) at 0.9. Cell: t* (k/n) $\cdot$ ratio. (continued)}
\label{tab:app_T_alt_cont2}\label{tab:61}
\begin{tabular}{@{}p{2.2cm}p{\dimexpr(\linewidth-2.4cm)/5-2\tabcolsep\relax}p{\dimexpr(\linewidth-2.4cm)/5-2\tabcolsep\relax}p{\dimexpr(\linewidth-2.4cm)/5-2\tabcolsep\relax}p{\dimexpr(\linewidth-2.4cm)/5-2\tabcolsep\relax}p{\dimexpr(\linewidth-2.4cm)/5-2\tabcolsep\relax}@{}}
\toprule
\raggedright Task & \raggedright Difficulty key & \raggedright global sort easy & \raggedright global sort hard & \raggedright epoch sort easy & \raggedright epoch sort hard \tabularnewline
\midrule
\raggedright GCD & \raggedright label & \raggedright never (0/3) $\cdot$ $\geq$115$\times$ & \raggedright never (0/3) $\cdot$ $\geq$115$\times$ & \raggedright never (0/3) $\cdot$ $\geq$128$\times$ & \raggedright never (0/3) $\cdot$ $\geq$128$\times$ \tabularnewline
\raggedright GCD & \raggedright max & \raggedright never (0/3) $\cdot$ $\geq$115$\times$ & \raggedright never (0/3) $\cdot$ $\geq$115$\times$ & \raggedright 958 (3/3) $\cdot$ 2.46$\times$ & \raggedright 1,017 (3/3) $\cdot$ 2.61$\times$ \tabularnewline
\raggedright GCD & \raggedright shuffled\_d & \raggedright 14,941 (3/3) $\cdot$ 34.4$\times$ & \raggedright 17,649 (3/3) $\cdot$ 40.6$\times$ & \raggedright 366 (3/3) $\cdot$ 0.94$\times$ & \raggedright 391 (3/3) $\cdot$ 1$\times$ \tabularnewline
\raggedright GCD & \raggedright steps\_ordered & \raggedright 10,289 (3/3) $\cdot$ 23.7$\times$ & \raggedright 23,566 (3/3) $\cdot$ 54.3$\times$ & \raggedright 508 (3/3) $\cdot$ 1.3$\times$ & \raggedright 533 (3/3) $\cdot$ 1.37$\times$ \tabularnewline
\bottomrule
\end{tabular}
\par\smallskip\scriptsize t* = geometric mean over seeds of the first evaluation step with val acc $\geq$ threshold. (k/n) = seeds crossing / seeds with logs. 'never' = no seed crossed and every run finished its budget; $\geq$ = some seeds censored, so the value is a lower bound on the geometric mean. Ratios: geometric-mean ratio to the matched reference with a seed-bootstrap 95\% CI; $\geq$X$\times$ = lower bound because the cell has censored seeds.
\end{table}

%% file: tables/app_T_pacing.tex
\begin{table}[p]
\centering
\scriptsize
\setlength{\tabcolsep}{3pt}
\caption{Growing-pool pacing laws (3 seeds), with the t* values predicted before these runs were made (mod-97 addition, threshold 0.7). (part 1 of 2)}
\label{tab:app_T_pacing_part1}\label{tab:62}
\begin{tabular}{@{}p{2.2cm}p{\dimexpr(\linewidth-2.4cm)/5-2\tabcolsep\relax}p{\dimexpr(\linewidth-2.4cm)/5-2\tabcolsep\relax}p{\dimexpr(\linewidth-2.4cm)/5-2\tabcolsep\relax}p{\dimexpr(\linewidth-2.4cm)/5-2\tabcolsep\relax}p{\dimexpr(\linewidth-2.4cm)/5-2\tabcolsep\relax}@{}}
\toprule
\raggedright Task & \raggedright Direction & \raggedright Pacing & \raggedright t* (0.9) & \raggedright $\times$ uniform (0.9) & \raggedright pool at t* (0.9) \tabularnewline
\midrule
\raggedright mod-97 addition & \raggedright easy & \raggedright linear (threshold, = original) & \raggedright 86,458 (3/3) & \raggedright 83.7$\times$ & \raggedright 0.90 \tabularnewline
\raggedright mod-97 addition & \raggedright easy & \raggedright linear & \raggedright 86,492 (3/3) & \raggedright 83.7$\times$ & \raggedright 0.88 \tabularnewline
\raggedright mod-97 addition & \raggedright easy & \raggedright root & \raggedright 74,733 (3/3) & \raggedright 72.3$\times$ & \raggedright 0.88 \tabularnewline
\raggedright mod-97 addition & \raggedright easy & \raggedright quadratic & \raggedright 93,025 (3/3) & \raggedright 90$\times$ & \raggedright 0.88 \tabularnewline
\raggedright mod-97 addition & \raggedright easy & \raggedright exponential & \raggedright 94,417 (3/3) & \raggedright 91.4$\times$ & \raggedright 0.88 \tabularnewline
\raggedright mod-97 addition & \raggedright easy & \raggedright step 4,step & \raggedright 75,025 (3/3) & \raggedright 72.6$\times$ & \raggedright 1.00 \tabularnewline
\raggedright mod-97 addition & \raggedright easy & \raggedright step 10,step & \raggedright 80,025 (3/3) & \raggedright 77.4$\times$ & \raggedright 0.90 \tabularnewline
\raggedright mod-97 addition & \raggedright easy & \raggedright linear, full at T/2 & \raggedright 43,267 (3/3) & \raggedright 41.9$\times$ & \raggedright 0.88 \tabularnewline
\raggedright mod-97 addition & \raggedright hard & \raggedright linear (threshold, = original) & \raggedright 71,130 (3/3) & \raggedright 68.8$\times$ & \raggedright 0.74 \tabularnewline
\raggedright mod-97 addition & \raggedright hard & \raggedright linear & \raggedright 84,603 (3/3) & \raggedright 81.9$\times$ & \raggedright 0.86 \tabularnewline
\raggedright mod-97 addition & \raggedright hard & \raggedright root & \raggedright 55,720 (3/3) & \raggedright 53.9$\times$ & \raggedright 0.77 \tabularnewline
\raggedright mod-97 addition & \raggedright hard & \raggedright quadratic & \raggedright 86,117 (3/3) & \raggedright 83.3$\times$ & \raggedright 0.77 \tabularnewline
\raggedright mod-97 addition & \raggedright hard & \raggedright exponential & \raggedright 85,655 (3/3) & \raggedright 82.9$\times$ & \raggedright 0.72 \tabularnewline
\raggedright mod-97 addition & \raggedright hard & \raggedright step 4,step & \raggedright 59,600 (3/3) & \raggedright 57.7$\times$ & \raggedright 0.70 \tabularnewline
\raggedright mod-97 addition & \raggedright hard & \raggedright step 10,step & \raggedright 73,324 (3/3) & \raggedright 71$\times$ & \raggedright 0.80 \tabularnewline
\raggedright mod-97 addition & \raggedright hard & \raggedright linear, full at T/2 & \raggedright 39,348 (3/3) & \raggedright 38.1$\times$ & \raggedright 0.81 \tabularnewline
\raggedright S5 composition & \raggedright easy & \raggedright linear (threshold, = original) & \raggedright 64,425 (3/3) & \raggedright 14.7$\times$ & \raggedright 1.00 \tabularnewline
\raggedright S5 composition & \raggedright easy & \raggedright linear & \raggedright $\geq$97,294 (1/3) & \raggedright $\geq$22.3$\times$ & \raggedright --- \tabularnewline
\raggedright S5 composition & \raggedright easy & \raggedright root & \raggedright 40,473 (3/3) & \raggedright 9.26$\times$ & \raggedright 0.67 \tabularnewline
\raggedright S5 composition & \raggedright easy & \raggedright quadratic & \raggedright $\geq$98,201 (1/3) & \raggedright $\geq$22.5$\times$ & \raggedright --- \tabularnewline
\raggedright S5 composition & \raggedright easy & \raggedright exponential & \raggedright $\geq$99,983 (1/3) & \raggedright $\geq$22.9$\times$ & \raggedright --- \tabularnewline
\raggedright S5 composition & \raggedright easy & \raggedright step 4,step & \raggedright 82,525 (3/3) & \raggedright 18.9$\times$ & \raggedright 1.00 \tabularnewline
\bottomrule
\end{tabular}
\end{table}

\begin{table}[p]
\centering
\scriptsize
\setlength{\tabcolsep}{3pt}
\caption{Growing-pool pacing laws (3 seeds), with the t* values predicted before these runs were made (mod-97 addition, threshold 0.7). (part 1 of 2) (continued)}
\label{tab:app_T_pacing_part1_cont2}\label{tab:63}
\begin{tabular}{@{}p{2.2cm}p{\dimexpr(\linewidth-2.4cm)/5-2\tabcolsep\relax}p{\dimexpr(\linewidth-2.4cm)/5-2\tabcolsep\relax}p{\dimexpr(\linewidth-2.4cm)/5-2\tabcolsep\relax}p{\dimexpr(\linewidth-2.4cm)/5-2\tabcolsep\relax}p{\dimexpr(\linewidth-2.4cm)/5-2\tabcolsep\relax}@{}}
\toprule
\raggedright Task & \raggedright Direction & \raggedright Pacing & \raggedright t* (0.9) & \raggedright $\times$ uniform (0.9) & \raggedright pool at t* (0.9) \tabularnewline
\midrule
\raggedright S5 composition & \raggedright easy & \raggedright step 10,step & \raggedright $\geq$97,785 (1/3) & \raggedright $\geq$22.4$\times$ & \raggedright --- \tabularnewline
\raggedright S5 composition & \raggedright easy & \raggedright linear, full at T/2 & \raggedright 46,559 (3/3) & \raggedright 10.7$\times$ & \raggedright 0.94 \tabularnewline
\raggedright S5 composition & \raggedright hard & \raggedright linear (threshold, = original) & \raggedright 71,758 (3/3) & \raggedright 16.4$\times$ & \raggedright 0.91 \tabularnewline
\raggedright S5 composition & \raggedright hard & \raggedright linear & \raggedright never (0/3) & \raggedright $\geq$22.9$\times$ & \raggedright --- \tabularnewline
\raggedright S5 composition & \raggedright hard & \raggedright root & \raggedright 53,600 (3/3) & \raggedright 12.3$\times$ & \raggedright 0.76 \tabularnewline
\raggedright S5 composition & \raggedright hard & \raggedright quadratic & \raggedright never (0/3) & \raggedright $\geq$22.9$\times$ & \raggedright --- \tabularnewline
\raggedright S5 composition & \raggedright hard & \raggedright exponential & \raggedright never (0/3) & \raggedright $\geq$22.9$\times$ & \raggedright --- \tabularnewline
\raggedright S5 composition & \raggedright hard & \raggedright step 4,step & \raggedright never (0/3) & \raggedright $\geq$22.9$\times$ & \raggedright --- \tabularnewline
\raggedright S5 composition & \raggedright hard & \raggedright step 10,step & \raggedright never (0/3) & \raggedright $\geq$22.9$\times$ & \raggedright --- \tabularnewline
\raggedright S5 composition & \raggedright hard & \raggedright linear, full at T/2 & \raggedright never (0/3) & \raggedright $\geq$22.9$\times$ & \raggedright --- \tabularnewline
\raggedright GCD & \raggedright easy & \raggedright linear (threshold, = original) & \raggedright 7,892 (3/3) & \raggedright 18.8$\times$ & \raggedright 0.43 \tabularnewline
\raggedright GCD & \raggedright easy & \raggedright linear & \raggedright 10,190 (3/3) & \raggedright 24.3$\times$ & \raggedright 0.28 \tabularnewline
\raggedright GCD & \raggedright easy & \raggedright root & \raggedright 3,581 (3/3) & \raggedright 8.54$\times$ & \raggedright 0.34 \tabularnewline
\raggedright GCD & \raggedright easy & \raggedright quadratic & \raggedright 20,828 (3/3) & \raggedright 49.6$\times$ & \raggedright 0.26 \tabularnewline
\raggedright GCD & \raggedright easy & \raggedright exponential & \raggedright 20,166 (3/3) & \raggedright 48.1$\times$ & \raggedright 0.25 \tabularnewline
\raggedright GCD & \raggedright easy & \raggedright step 4,step & \raggedright 13,423 (3/3) & \raggedright 32$\times$ & \raggedright 0.40 \tabularnewline
\raggedright GCD & \raggedright easy & \raggedright step 10,step & \raggedright 10,574 (3/3) & \raggedright 25.2$\times$ & \raggedright 0.30 \tabularnewline
\raggedright GCD & \raggedright easy & \raggedright linear, full at T/2 & \raggedright 5,972 (3/3) & \raggedright 14.2$\times$ & \raggedright 0.31 \tabularnewline
\raggedright GCD & \raggedright hard & \raggedright linear (threshold, = original) & \raggedright 15,407 (3/3) & \raggedright 36.7$\times$ & \raggedright 0.57 \tabularnewline
\raggedright GCD & \raggedright hard & \raggedright linear & \raggedright 21,354 (3/3) & \raggedright 50.9$\times$ & \raggedright 0.48 \tabularnewline
\raggedright GCD & \raggedright hard & \raggedright root & \raggedright 9,837 (3/3) & \raggedright 23.4$\times$ & \raggedright 0.50 \tabularnewline
\raggedright GCD & \raggedright hard & \raggedright quadratic & \raggedright 32,772 (3/3) & \raggedright 78.1$\times$ & \raggedright 0.49 \tabularnewline
\raggedright GCD & \raggedright hard & \raggedright exponential & \raggedright 34,450 (3/3) & \raggedright 82.1$\times$ & \raggedright 0.49 \tabularnewline
\raggedright GCD & \raggedright hard & \raggedright step 4,step & \raggedright 25,117 (3/3) & \raggedright 59.9$\times$ & \raggedright 0.70 \tabularnewline
\raggedright GCD & \raggedright hard & \raggedright step 10,step & \raggedright 22,108 (3/3) & \raggedright 52.7$\times$ & \raggedright 0.50 \tabularnewline
\raggedright GCD & \raggedright hard & \raggedright linear, full at T/2 & \raggedright 11,789 (3/3) & \raggedright 28.1$\times$ & \raggedright 0.52 \tabularnewline
\bottomrule
\end{tabular}
\end{table}

\begin{table}[p]
\centering
\scriptsize
\setlength{\tabcolsep}{3pt}
\caption{Growing-pool pacing laws (3 seeds), with the t* values predicted before these runs were made (mod-97 addition, threshold 0.7). (part 2 of 2)}
\label{tab:app_T_pacing_part2}\label{tab:64}
\begin{tabular}{@{}p{2.2cm}p{\dimexpr(\linewidth-2.4cm)/5-2\tabcolsep\relax}p{\dimexpr(\linewidth-2.4cm)/5-2\tabcolsep\relax}p{\dimexpr(\linewidth-2.4cm)/5-2\tabcolsep\relax}p{\dimexpr(\linewidth-2.4cm)/5-2\tabcolsep\relax}p{\dimexpr(\linewidth-2.4cm)/5-2\tabcolsep\relax}@{}}
\toprule
\raggedright Task & \raggedright t* (0.7) & \raggedright pool at t* (0.7) & \raggedright predicted t*(0.7) & \raggedright observed / predicted & \raggedright stage start at q* (0.7) \tabularnewline
\midrule
\raggedright mod-97 addition & \raggedright 63,933 (3/3) & \raggedright 0.69 & \raggedright  & \raggedright  & \raggedright  \tabularnewline
\raggedright mod-97 addition & \raggedright 63,983 (3/3) & \raggedright 0.68 & \raggedright  & \raggedright  & \raggedright  \tabularnewline
\raggedright mod-97 addition & \raggedright 40,892 (3/3) & \raggedright 0.68 & \raggedright 45,100 & \raggedright 0.91 & \raggedright  \tabularnewline
\raggedright mod-97 addition & \raggedright 80,008 (3/3) & \raggedright 0.68 & \raggedright 80,000 & \raggedright 1.00 & \raggedright  \tabularnewline
\raggedright mod-97 addition & \raggedright 83,033 (3/3) & \raggedright 0.68 & \raggedright 83,000 & \raggedright 1.00 & \raggedright  \tabularnewline
\raggedright mod-97 addition & \raggedright 50,033 (3/3) & \raggedright 0.70 & \raggedright  & \raggedright  & \raggedright q*=0.68: stage at 50,001, t*$-$stage 32 \tabularnewline
\raggedright mod-97 addition & \raggedright 60,025 (3/3) & \raggedright 0.70 & \raggedright  & \raggedright  & \raggedright q*=0.68: stage at 60,001, t*$-$stage 24 \tabularnewline
\raggedright mod-97 addition & \raggedright 32,042 (3/3) & \raggedright 0.68 & \raggedright  & \raggedright  & \raggedright  \tabularnewline
\raggedright mod-97 addition & \raggedright 52,903 (3/3) & \raggedright 0.58 & \raggedright  & \raggedright  & \raggedright  \tabularnewline
\raggedright mod-97 addition & \raggedright 58,758 (3/3) & \raggedright 0.63 & \raggedright  & \raggedright  & \raggedright  \tabularnewline
\raggedright mod-97 addition & \raggedright 25,099 (3/3) & \raggedright 0.55 & \raggedright 35,100 & \raggedright 0.72 & \raggedright  \tabularnewline
\raggedright mod-97 addition & \raggedright 75,608 (3/3) & \raggedright 0.61 & \raggedright 74,400 & \raggedright 1.02 & \raggedright  \tabularnewline
\raggedright mod-97 addition & \raggedright 77,761 (3/3) & \raggedright 0.60 & \raggedright 77,700 & \raggedright 1.00 & \raggedright  \tabularnewline
\raggedright mod-97 addition & \raggedright 45,584 (3/3) & \raggedright 0.40 & \raggedright  & \raggedright  & \raggedright q*=0.63: stage at 50,001, t*$-$stage -4,417 \tabularnewline
\raggedright mod-97 addition & \raggedright 54,616 (3/3) & \raggedright 0.60 & \raggedright  & \raggedright  & \raggedright q*=0.63: stage at 60,001, t*$-$stage -5,385 \tabularnewline
\raggedright mod-97 addition & \raggedright 26,983 (3/3) & \raggedright 0.59 & \raggedright  & \raggedright  & \raggedright  \tabularnewline
\raggedright S5 composition & \raggedright 64,349 (3/3) & \raggedright 1.00 & \raggedright  & \raggedright  & \raggedright  \tabularnewline
\bottomrule
\end{tabular}
\end{table}

\begin{table}[p]
\centering
\scriptsize
\setlength{\tabcolsep}{3pt}
\caption{Growing-pool pacing laws (3 seeds), with the t* values predicted before these runs were made (mod-97 addition, threshold 0.7). (part 2 of 2) (continued)}
\label{tab:app_T_pacing_part2_cont2}\label{tab:65}
\begin{tabular}{@{}p{2.2cm}p{\dimexpr(\linewidth-2.4cm)/5-2\tabcolsep\relax}p{\dimexpr(\linewidth-2.4cm)/5-2\tabcolsep\relax}p{\dimexpr(\linewidth-2.4cm)/5-2\tabcolsep\relax}p{\dimexpr(\linewidth-2.4cm)/5-2\tabcolsep\relax}p{\dimexpr(\linewidth-2.4cm)/5-2\tabcolsep\relax}@{}}
\toprule
\raggedright Task & \raggedright t* (0.7) & \raggedright pool at t* (0.7) & \raggedright predicted t*(0.7) & \raggedright observed / predicted & \raggedright stage start at q* (0.7) \tabularnewline
\midrule
\raggedright S5 composition & \raggedright $\geq$97,250 (1/3) & \raggedright --- & \raggedright  & \raggedright  & \raggedright  \tabularnewline
\raggedright S5 composition & \raggedright 39,768 (3/3) & \raggedright 0.67 & \raggedright  & \raggedright  & \raggedright  \tabularnewline
\raggedright S5 composition & \raggedright $\geq$98,167 (1/3) & \raggedright --- & \raggedright  & \raggedright  & \raggedright  \tabularnewline
\raggedright S5 composition & \raggedright $\geq$99,942 (1/3) & \raggedright --- & \raggedright  & \raggedright  & \raggedright  \tabularnewline
\raggedright S5 composition & \raggedright 82,225 (3/3) & \raggedright 1.00 & \raggedright  & \raggedright  & \raggedright  \tabularnewline
\raggedright S5 composition & \raggedright $\geq$97,758 (1/3) & \raggedright --- & \raggedright  & \raggedright  & \raggedright  \tabularnewline
\raggedright S5 composition & \raggedright 46,263 (3/3) & \raggedright 0.93 & \raggedright  & \raggedright  & \raggedright  \tabularnewline
\raggedright S5 composition & \raggedright 31,453 (3/3) & \raggedright 0.75 & \raggedright  & \raggedright  & \raggedright  \tabularnewline
\raggedright S5 composition & \raggedright never (0/3) & \raggedright --- & \raggedright  & \raggedright  & \raggedright  \tabularnewline
\raggedright S5 composition & \raggedright 28,015 (3/3) & \raggedright 0.58 & \raggedright  & \raggedright  & \raggedright  \tabularnewline
\raggedright S5 composition & \raggedright never (0/3) & \raggedright --- & \raggedright  & \raggedright  & \raggedright  \tabularnewline
\raggedright S5 composition & \raggedright never (0/3) & \raggedright --- & \raggedright  & \raggedright  & \raggedright  \tabularnewline
\raggedright S5 composition & \raggedright never (0/3) & \raggedright --- & \raggedright  & \raggedright  & \raggedright  \tabularnewline
\raggedright S5 composition & \raggedright never (0/3) & \raggedright --- & \raggedright  & \raggedright  & \raggedright  \tabularnewline
\raggedright S5 composition & \raggedright never (0/3) & \raggedright --- & \raggedright  & \raggedright  & \raggedright  \tabularnewline
\raggedright GCD & \raggedright 483 (3/3) & \raggedright 0.24 & \raggedright  & \raggedright  & \raggedright  \tabularnewline
\raggedright GCD & \raggedright 2,902 (3/3) & \raggedright 0.15 & \raggedright  & \raggedright  & \raggedright  \tabularnewline
\raggedright GCD & \raggedright 442 (3/3) & \raggedright 0.18 & \raggedright  & \raggedright  & \raggedright  \tabularnewline
\raggedright GCD & \raggedright 9,290 (3/3) & \raggedright 0.13 & \raggedright  & \raggedright  & \raggedright  \tabularnewline
\raggedright GCD & \raggedright 6,571 (3/3) & \raggedright 0.14 & \raggedright  & \raggedright  & \raggedright  \tabularnewline
\raggedright GCD & \raggedright 12,533 (3/3) & \raggedright 0.40 & \raggedright  & \raggedright  & \raggedright q*=0.15: stage at 12,501, t*$-$stage 32 \tabularnewline
\raggedright GCD & \raggedright 5,050 (3/3) & \raggedright 0.20 & \raggedright  & \raggedright  & \raggedright q*=0.15: stage at 5,001, t*$-$stage 49 \tabularnewline
\raggedright GCD & \raggedright 1,746 (3/3) & \raggedright 0.16 & \raggedright  & \raggedright  & \raggedright  \tabularnewline
\raggedright GCD & \raggedright 216 (3/3) & \raggedright 0.20 & \raggedright  & \raggedright  & \raggedright  \tabularnewline
\raggedright GCD & \raggedright 1,312 (3/3) & \raggedright 0.12 & \raggedright  & \raggedright  & \raggedright  \tabularnewline
\raggedright GCD & \raggedright 257 (3/3) & \raggedright 0.16 & \raggedright  & \raggedright  & \raggedright  \tabularnewline
\raggedright GCD & \raggedright 4,266 (3/3) & \raggedright 0.11 & \raggedright  & \raggedright  & \raggedright  \tabularnewline
\raggedright GCD & \raggedright 2,471 (3/3) & \raggedright 0.11 & \raggedright  & \raggedright  & \raggedright  \tabularnewline
\raggedright GCD & \raggedright 12,542 (3/3) & \raggedright 0.40 & \raggedright  & \raggedright  & \raggedright q*=0.12: stage at 12,501, t*$-$stage 41 \tabularnewline
\bottomrule
\end{tabular}
\end{table}

\begin{table}[p]
\centering
\scriptsize
\setlength{\tabcolsep}{3pt}
\caption{Growing-pool pacing laws (3 seeds), with the t* values predicted before these runs were made (mod-97 addition, threshold 0.7). (part 2 of 2) (continued)}
\label{tab:app_T_pacing_part2_cont3}\label{tab:66}
\begin{tabular}{@{}p{2.2cm}p{\dimexpr(\linewidth-2.4cm)/5-2\tabcolsep\relax}p{\dimexpr(\linewidth-2.4cm)/5-2\tabcolsep\relax}p{\dimexpr(\linewidth-2.4cm)/5-2\tabcolsep\relax}p{\dimexpr(\linewidth-2.4cm)/5-2\tabcolsep\relax}p{\dimexpr(\linewidth-2.4cm)/5-2\tabcolsep\relax}@{}}
\toprule
\raggedright Task & \raggedright t* (0.7) & \raggedright pool at t* (0.7) & \raggedright predicted t*(0.7) & \raggedright observed / predicted & \raggedright stage start at q* (0.7) \tabularnewline
\midrule
\raggedright GCD & \raggedright 5,042 (3/3) & \raggedright 0.20 & \raggedright  & \raggedright  & \raggedright q*=0.12: stage at 5,001, t*$-$stage 41 \tabularnewline
\raggedright GCD & \raggedright 833 (3/3) & \raggedright 0.13 & \raggedright  & \raggedright  & \raggedright  \tabularnewline
\bottomrule
\end{tabular}
\par\smallskip\scriptsize t* = geometric mean over seeds of the first evaluation step with val acc $\geq$ threshold. (k/n) = seeds crossing / seeds with logs. 'never' = no seed crossed and every run finished its budget; $\geq$ = some seeds censored, so the value is a lower bound on the geometric mean. Ratios: geometric-mean ratio to the matched reference with a seed-bootstrap 95\% CI; $\geq$X$\times$ = lower bound because the cell has censored seeds.
\end{table}

%% file: tables/app_T2_matched_exposure_thr0p5.tex
\begin{table}[p]
\centering
\scriptsize
\setlength{\tabcolsep}{3pt}
\caption{As Table~\ref{tab:app_T2_matched_exposure_part1} at threshold 0.5 (sensitivity). (part 1 of 2)}
\label{tab:app_T2_matched_exposure_thr0.5_part1}\label{tab:67}
\begin{tabular}{@{}p{2.2cm}p{\dimexpr(\linewidth-2.4cm)/6-2\tabcolsep\relax}p{\dimexpr(\linewidth-2.4cm)/6-2\tabcolsep\relax}p{\dimexpr(\linewidth-2.4cm)/6-2\tabcolsep\relax}p{\dimexpr(\linewidth-2.4cm)/6-2\tabcolsep\relax}p{\dimexpr(\linewidth-2.4cm)/6-2\tabcolsep\relax}p{\dimexpr(\linewidth-2.4cm)/6-2\tabcolsep\relax}@{}}
\toprule
\raggedright Task & \raggedright Shuffled & \raggedright Sorted easy$\to$hard & \raggedright $\times$ vs shuffled (easy) & \raggedright Sorted hard$\to$easy & \raggedright $\times$ vs shuffled (hard) & \raggedright Last-logged acc shuffled \tabularnewline
\midrule
\raggedright mod-97 addition & \raggedright 594 (5/5) & \raggedright never (0/5) & \raggedright $\geq$168$\times$ & \raggedright never (0/5) & \raggedright $\geq$168$\times$ & \raggedright 0.998 [0.996--1.000] \tabularnewline
\raggedright mod-97 multiplication & \raggedright 583 (5/5) & \raggedright never (0/5) & \raggedright $\geq$172$\times$ & \raggedright never (0/5) & \raggedright $\geq$172$\times$ & \raggedright 0.999 [0.999--0.999] \tabularnewline
\raggedright S5 composition & \raggedright 4,909 (5/5) & \raggedright never (0/5) & \raggedright $\geq$20.4$\times$ & \raggedright never (0/5) & \raggedright $\geq$20.4$\times$ & \raggedright 0.999 [0.997--1.000] \tabularnewline
\raggedright 4-digit addition & \raggedright 542 (5/5) & \raggedright 15,940 (5/5) & \raggedright 29.4$\times$ [25, 31.9] & \raggedright 15,689 (5/5) & \raggedright 28.9$\times$ [23.3, 34.4] & \raggedright 0.996 [0.990--0.999] \tabularnewline
\raggedright sort-8 & \raggedright 500 (5/5) & \raggedright 2,875 (5/5) & \raggedright 5.75$\times$ [5.7, 5.82] & \raggedright 2,585 (5/5) & \raggedright 5.17$\times$ [5.15, 5.19] & \raggedright 0.993 [0.990--0.995] \tabularnewline
\raggedright GCD & \raggedright 250 (5/5) & \raggedright 1,800 (5/5) & \raggedright 7.2$\times$ [7.2, 7.2] & \raggedright 250 (5/5) & \raggedright 1$\times$ [1, 1] & \raggedright 0.982 [0.981--0.984] \tabularnewline
\bottomrule
\end{tabular}
\end{table}

\begin{table}[p]
\centering
\scriptsize
\setlength{\tabcolsep}{3pt}
\caption{As Table~\ref{tab:app_T2_matched_exposure_part1} at threshold 0.5 (sensitivity). (part 2 of 2)}
\label{tab:app_T2_matched_exposure_thr0.5_part2}\label{tab:68}
\begin{tabular}{@{}p{2.2cm}p{\dimexpr(\linewidth-2.4cm)/6-2\tabcolsep\relax}p{\dimexpr(\linewidth-2.4cm)/6-2\tabcolsep\relax}p{\dimexpr(\linewidth-2.4cm)/6-2\tabcolsep\relax}p{\dimexpr(\linewidth-2.4cm)/6-2\tabcolsep\relax}p{\dimexpr(\linewidth-2.4cm)/6-2\tabcolsep\relax}p{\dimexpr(\linewidth-2.4cm)/6-2\tabcolsep\relax}@{}}
\toprule
\raggedright Task & \raggedright Last-logged acc easy & \raggedright Last-logged acc hard & \raggedright Early-stopped (shuf/easy/hard) & \raggedright Peak acc sorted (max seed) & \raggedright Censored at budget & \raggedright Chance acc (most common answer) \tabularnewline
\midrule
\raggedright mod-97 addition & \raggedright 0.012 [0.011--0.013] & \raggedright 0.010 [0.010--0.011] & \raggedright 5/0/0 & \raggedright 0.014 & \raggedright 10 & \raggedright 0.013 \tabularnewline
\raggedright mod-97 multiplication & \raggedright 0.011 [0.011--0.013] & \raggedright 0.021 [0.019--0.029] & \raggedright 5/0/0 & \raggedright 0.033 & \raggedright 10 & \raggedright 0.019 \tabularnewline
\raggedright S5 composition & \raggedright 0.078 [0.004--0.366] & \raggedright 0.008 [0.008--0.008] & \raggedright 5/0/0 & \raggedright 0.446 & \raggedright 10 & \raggedright 0.010 \tabularnewline
\raggedright 4-digit addition & \raggedright 0.090 [0.090--0.090] & \raggedright 0.073 [0.073--0.073] & \raggedright 5/0/0 & \raggedright 0.887 & \raggedright 0 & \raggedright 0.001 \tabularnewline
\raggedright sort-8 & \raggedright 0.992 [0.991--0.993] & \raggedright 0.992 [0.991--0.993] & \raggedright 5/5/5 & \raggedright 0.993 & \raggedright 0 & \raggedright 0.000 \tabularnewline
\raggedright GCD & \raggedright 0.794 [0.661--0.843] & \raggedright 0.204 [0.166--0.235] & \raggedright 0/0/0 & \raggedright 0.944 & \raggedright 0 & \raggedright 0.603 \tabularnewline
\bottomrule
\end{tabular}
\par\smallskip\scriptsize t* = geometric mean over seeds of the first evaluation step with val acc $\geq$ threshold. (k/n) = seeds crossing / seeds with logs. 'never' = no seed crossed and every run finished its budget; $\geq$ = some seeds censored, so the value is a lower bound on the geometric mean. Ratios: geometric-mean ratio to the matched reference with a seed-bootstrap 95\% CI; $\geq$X$\times$ = lower bound because the cell has censored seeds. Chance accuracy (always giving the most common answer) is 0.60 on GCD, so t*(0.5) is trivially the first evaluation there; it is $\leq$ 0.02 on every other task. Last-logged acc = mean [min--max] over finished runs at their last evaluation. E0/E5 runs stop early after 8 consecutive evaluations $\geq$ 0.99, so for early-stopped runs this is the accuracy at the stop step, not at the budget, and a later loss of generalisation (seen at the budget in the original sort-8/GCD runs) cannot be observed.
\end{table}

%% file: tables/app_T2_matched_exposure_thr0p7.tex
\begin{table}[p]
\centering
\scriptsize
\setlength{\tabcolsep}{3pt}
\caption{As Table~\ref{tab:app_T2_matched_exposure_part1} at threshold 0.7 (sensitivity). (part 1 of 2)}
\label{tab:app_T2_matched_exposure_thr0.7_part1}\label{tab:69}
\begin{tabular}{@{}p{2.2cm}p{\dimexpr(\linewidth-2.4cm)/6-2\tabcolsep\relax}p{\dimexpr(\linewidth-2.4cm)/6-2\tabcolsep\relax}p{\dimexpr(\linewidth-2.4cm)/6-2\tabcolsep\relax}p{\dimexpr(\linewidth-2.4cm)/6-2\tabcolsep\relax}p{\dimexpr(\linewidth-2.4cm)/6-2\tabcolsep\relax}p{\dimexpr(\linewidth-2.4cm)/6-2\tabcolsep\relax}@{}}
\toprule
\raggedright Task & \raggedright Shuffled & \raggedright Sorted easy$\to$hard & \raggedright $\times$ vs shuffled (easy) & \raggedright Sorted hard$\to$easy & \raggedright $\times$ vs shuffled (hard) & \raggedright Last-logged acc shuffled \tabularnewline
\midrule
\raggedright mod-97 addition & \raggedright 967 (5/5) & \raggedright never (0/5) & \raggedright $\geq$103$\times$ & \raggedright never (0/5) & \raggedright $\geq$103$\times$ & \raggedright 0.998 [0.996--1.000] \tabularnewline
\raggedright mod-97 multiplication & \raggedright 933 (5/5) & \raggedright never (0/5) & \raggedright $\geq$107$\times$ & \raggedright never (0/5) & \raggedright $\geq$107$\times$ & \raggedright 0.999 [0.999--0.999] \tabularnewline
\raggedright S5 composition & \raggedright 5,003 (5/5) & \raggedright never (0/5) & \raggedright $\geq$20$\times$ & \raggedright never (0/5) & \raggedright $\geq$20$\times$ & \raggedright 0.999 [0.997--1.000] \tabularnewline
\raggedright 4-digit addition & \raggedright 553 (5/5) & \raggedright 15,990 (5/5) & \raggedright 28.9$\times$ [24.8, 31.7] & \raggedright 17,250 (5/5) & \raggedright 31.2$\times$ [26.8, 34.2] & \raggedright 0.996 [0.990--0.999] \tabularnewline
\raggedright sort-8 & \raggedright 500 (5/5) & \raggedright 2,980 (5/5) & \raggedright 5.96$\times$ [5.95, 5.98] & \raggedright 2,795 (5/5) & \raggedright 5.59$\times$ [5.32, 5.86] & \raggedright 0.993 [0.990--0.995] \tabularnewline
\raggedright GCD & \raggedright 250 (5/5) & \raggedright 5,420 (5/5) & \raggedright 21.7$\times$ [21.6, 21.7] & \raggedright 4,598 (5/5) & \raggedright 18.4$\times$ [17.7, 19.3] & \raggedright 0.982 [0.981--0.984] \tabularnewline
\bottomrule
\end{tabular}
\end{table}

\begin{table}[p]
\centering
\scriptsize
\setlength{\tabcolsep}{3pt}
\caption{As Table~\ref{tab:app_T2_matched_exposure_part1} at threshold 0.7 (sensitivity). (part 2 of 2)}
\label{tab:app_T2_matched_exposure_thr0.7_part2}\label{tab:70}
\begin{tabular}{@{}p{2.2cm}p{\dimexpr(\linewidth-2.4cm)/6-2\tabcolsep\relax}p{\dimexpr(\linewidth-2.4cm)/6-2\tabcolsep\relax}p{\dimexpr(\linewidth-2.4cm)/6-2\tabcolsep\relax}p{\dimexpr(\linewidth-2.4cm)/6-2\tabcolsep\relax}p{\dimexpr(\linewidth-2.4cm)/6-2\tabcolsep\relax}p{\dimexpr(\linewidth-2.4cm)/6-2\tabcolsep\relax}@{}}
\toprule
\raggedright Task & \raggedright Last-logged acc easy & \raggedright Last-logged acc hard & \raggedright Early-stopped (shuf/easy/hard) & \raggedright Peak acc sorted (max seed) & \raggedright Censored at budget & \raggedright Chance acc (most common answer) \tabularnewline
\midrule
\raggedright mod-97 addition & \raggedright 0.012 [0.011--0.013] & \raggedright 0.010 [0.010--0.011] & \raggedright 5/0/0 & \raggedright 0.014 & \raggedright 10 & \raggedright 0.013 \tabularnewline
\raggedright mod-97 multiplication & \raggedright 0.011 [0.011--0.013] & \raggedright 0.021 [0.019--0.029] & \raggedright 5/0/0 & \raggedright 0.033 & \raggedright 10 & \raggedright 0.019 \tabularnewline
\raggedright S5 composition & \raggedright 0.078 [0.004--0.366] & \raggedright 0.008 [0.008--0.008] & \raggedright 5/0/0 & \raggedright 0.446 & \raggedright 10 & \raggedright 0.010 \tabularnewline
\raggedright 4-digit addition & \raggedright 0.090 [0.090--0.090] & \raggedright 0.073 [0.073--0.073] & \raggedright 5/0/0 & \raggedright 0.887 & \raggedright 0 & \raggedright 0.001 \tabularnewline
\raggedright sort-8 & \raggedright 0.992 [0.991--0.993] & \raggedright 0.992 [0.991--0.993] & \raggedright 5/5/5 & \raggedright 0.993 & \raggedright 0 & \raggedright 0.000 \tabularnewline
\raggedright GCD & \raggedright 0.794 [0.661--0.843] & \raggedright 0.204 [0.166--0.235] & \raggedright 0/0/0 & \raggedright 0.944 & \raggedright 0 & \raggedright 0.603 \tabularnewline
\bottomrule
\end{tabular}
\par\smallskip\scriptsize t* = geometric mean over seeds of the first evaluation step with val acc $\geq$ threshold. (k/n) = seeds crossing / seeds with logs. 'never' = no seed crossed and every run finished its budget; $\geq$ = some seeds censored, so the value is a lower bound on the geometric mean. Ratios: geometric-mean ratio to the matched reference with a seed-bootstrap 95\% CI; $\geq$X$\times$ = lower bound because the cell has censored seeds. Chance accuracy (always giving the most common answer) is 0.60 on GCD, so t*(0.5) is trivially the first evaluation there; it is $\leq$ 0.02 on every other task. Last-logged acc = mean [min--max] over finished runs at their last evaluation. E0/E5 runs stop early after 8 consecutive evaluations $\geq$ 0.99, so for early-stopped runs this is the accuracy at the stop step, not at the budget, and a later loss of generalisation (seen at the budget in the original sort-8/GCD runs) cannot be observed.
\end{table}

%% file: tables/app_T2_matched_exposure_thr0p99.tex
\begin{table}[p]
\centering
\scriptsize
\setlength{\tabcolsep}{3pt}
\caption{As Table~\ref{tab:app_T2_matched_exposure_part1} at threshold 0.99 (sensitivity). (part 1 of 2)}
\label{tab:app_T2_matched_exposure_thr0.99_part1}\label{tab:71}
\begin{tabular}{@{}p{2.2cm}p{\dimexpr(\linewidth-2.4cm)/6-2\tabcolsep\relax}p{\dimexpr(\linewidth-2.4cm)/6-2\tabcolsep\relax}p{\dimexpr(\linewidth-2.4cm)/6-2\tabcolsep\relax}p{\dimexpr(\linewidth-2.4cm)/6-2\tabcolsep\relax}p{\dimexpr(\linewidth-2.4cm)/6-2\tabcolsep\relax}p{\dimexpr(\linewidth-2.4cm)/6-2\tabcolsep\relax}@{}}
\toprule
\raggedright Task & \raggedright Shuffled & \raggedright Sorted easy$\to$hard & \raggedright $\times$ vs shuffled (easy) & \raggedright Sorted hard$\to$easy & \raggedright $\times$ vs shuffled (hard) & \raggedright Last-logged acc shuffled \tabularnewline
\midrule
\raggedright mod-97 addition & \raggedright 1,298 (5/5) & \raggedright never (0/5) & \raggedright $\geq$77$\times$ & \raggedright never (0/5) & \raggedright $\geq$77$\times$ & \raggedright 0.998 [0.996--1.000] \tabularnewline
\raggedright mod-97 multiplication & \raggedright 1,264 (5/5) & \raggedright never (0/5) & \raggedright $\geq$79.1$\times$ & \raggedright never (0/5) & \raggedright $\geq$79.1$\times$ & \raggedright 0.999 [0.999--0.999] \tabularnewline
\raggedright S5 composition & \raggedright 5,248 (5/5) & \raggedright never (0/5) & \raggedright $\geq$19.1$\times$ & \raggedright never (0/5) & \raggedright $\geq$19.1$\times$ & \raggedright 0.999 [0.997--1.000] \tabularnewline
\raggedright 4-digit addition & \raggedright 787 (5/5) & \raggedright never (0/5) & \raggedright $\geq$63.6$\times$ & \raggedright never (0/5) & \raggedright $\geq$63.6$\times$ & \raggedright 0.996 [0.990--0.999] \tabularnewline
\raggedright sort-8 & \raggedright 932 (5/5) & \raggedright 7,666 (5/5) & \raggedright 8.23$\times$ [6.55, 10.5] & \raggedright 7,657 (5/5) & \raggedright 8.22$\times$ [6.64, 10.3] & \raggedright 0.993 [0.990--0.995] \tabularnewline
\raggedright GCD & \raggedright never (0/5) & \raggedright never (0/5) & \raggedright (1$\times$; ref. censored) & \raggedright never (0/5) & \raggedright (1$\times$; ref. censored) & \raggedright 0.982 [0.981--0.984] \tabularnewline
\bottomrule
\end{tabular}
\end{table}

\begin{table}[p]
\centering
\scriptsize
\setlength{\tabcolsep}{3pt}
\caption{As Table~\ref{tab:app_T2_matched_exposure_part1} at threshold 0.99 (sensitivity). (part 2 of 2)}
\label{tab:app_T2_matched_exposure_thr0.99_part2}\label{tab:72}
\begin{tabular}{@{}p{2.2cm}p{\dimexpr(\linewidth-2.4cm)/6-2\tabcolsep\relax}p{\dimexpr(\linewidth-2.4cm)/6-2\tabcolsep\relax}p{\dimexpr(\linewidth-2.4cm)/6-2\tabcolsep\relax}p{\dimexpr(\linewidth-2.4cm)/6-2\tabcolsep\relax}p{\dimexpr(\linewidth-2.4cm)/6-2\tabcolsep\relax}p{\dimexpr(\linewidth-2.4cm)/6-2\tabcolsep\relax}@{}}
\toprule
\raggedright Task & \raggedright Last-logged acc easy & \raggedright Last-logged acc hard & \raggedright Early-stopped (shuf/easy/hard) & \raggedright Peak acc sorted (max seed) & \raggedright Censored at budget & \raggedright Chance acc (most common answer) \tabularnewline
\midrule
\raggedright mod-97 addition & \raggedright 0.012 [0.011--0.013] & \raggedright 0.010 [0.010--0.011] & \raggedright 5/0/0 & \raggedright 0.014 & \raggedright 10 & \raggedright 0.013 \tabularnewline
\raggedright mod-97 multiplication & \raggedright 0.011 [0.011--0.013] & \raggedright 0.021 [0.019--0.029] & \raggedright 5/0/0 & \raggedright 0.033 & \raggedright 10 & \raggedright 0.019 \tabularnewline
\raggedright S5 composition & \raggedright 0.078 [0.004--0.366] & \raggedright 0.008 [0.008--0.008] & \raggedright 5/0/0 & \raggedright 0.446 & \raggedright 10 & \raggedright 0.010 \tabularnewline
\raggedright 4-digit addition & \raggedright 0.090 [0.090--0.090] & \raggedright 0.073 [0.073--0.073] & \raggedright 5/0/0 & \raggedright 0.887 & \raggedright 10 & \raggedright 0.001 \tabularnewline
\raggedright sort-8 & \raggedright 0.992 [0.991--0.993] & \raggedright 0.992 [0.991--0.993] & \raggedright 5/5/5 & \raggedright 0.993 & \raggedright 0 & \raggedright 0.000 \tabularnewline
\raggedright GCD & \raggedright 0.794 [0.661--0.843] & \raggedright 0.204 [0.166--0.235] & \raggedright 0/0/0 & \raggedright 0.944 & \raggedright 15 & \raggedright 0.603 \tabularnewline
\bottomrule
\end{tabular}
\par\smallskip\scriptsize t* = geometric mean over seeds of the first evaluation step with val acc $\geq$ threshold. (k/n) = seeds crossing / seeds with logs. 'never' = no seed crossed and every run finished its budget; $\geq$ = some seeds censored, so the value is a lower bound on the geometric mean. Ratios: geometric-mean ratio to the matched reference with a seed-bootstrap 95\% CI; $\geq$X$\times$ = lower bound because the cell has censored seeds. Chance accuracy (always giving the most common answer) is 0.60 on GCD, so t*(0.5) is trivially the first evaluation there; it is $\leq$ 0.02 on every other task. Last-logged acc = mean [min--max] over finished runs at their last evaluation. E0/E5 runs stop early after 8 consecutive evaluations $\geq$ 0.99, so for early-stopped runs this is the accuracy at the stop step, not at the budget, and a later loss of generalisation (seen at the budget in the original sort-8/GCD runs) cannot be observed.
\end{table}

%% file: tables/app_T3_matched_prefix_thr0p99.tex
\begin{table}[p]
\centering
\scriptsize
\setlength{\tabcolsep}{3pt}
\caption{As Table~\ref{tab:app_T3_matched_prefix_part1} at threshold 0.99. (part 1 of 2)}
\label{tab:app_T3_matched_prefix_thr0.99_part1}\label{tab:73}
\begin{tabular}{@{}p{2.2cm}p{\dimexpr(\linewidth-2.4cm)/5-2\tabcolsep\relax}p{\dimexpr(\linewidth-2.4cm)/5-2\tabcolsep\relax}p{\dimexpr(\linewidth-2.4cm)/5-2\tabcolsep\relax}p{\dimexpr(\linewidth-2.4cm)/5-2\tabcolsep\relax}p{\dimexpr(\linewidth-2.4cm)/5-2\tabcolsep\relax}@{}}
\toprule
\raggedright Task & \raggedright Epoch length (steps) & \raggedright Shuffled per epoch & \raggedright Easy$\to$hard per epoch & \raggedright $\times$ (easy) & \raggedright Hard$\to$easy per epoch \tabularnewline
\midrule
\raggedright mod-97 addition & \raggedright 9.2 & \raggedright 1,211 (5/5) & \raggedright 1,140 (5/5) & \raggedright 0.941$\times$ [0.79, 1.12] & \raggedright 1,131 (5/5) \tabularnewline
\raggedright mod-97 multiplication & \raggedright 9.2 & \raggedright 1,162 (5/5) & \raggedright 1,291 (5/5) & \raggedright 1.11$\times$ [0.926, 1.39] & \raggedright 1,219 (5/5) \tabularnewline
\raggedright S5 composition & \raggedright 14.1 & \raggedright 5,272 (5/5) & \raggedright 6,517 (5/5) & \raggedright 1.24$\times$ [0.793, 1.88] & \raggedright 4,521 (5/5) \tabularnewline
\raggedright 4-digit addition & \raggedright 156.2 & \raggedright 796 (5/5) & \raggedright 3,071 (5/5) & \raggedright 3.86$\times$ [2.95, 5.01] & \raggedright 2,710 (5/5) \tabularnewline
\raggedright sort-8 & \raggedright 156.2 & \raggedright 684 (5/5) & \raggedright 926 (5/5) & \raggedright 1.35$\times$ [1.01, 1.89] & \raggedright 855 (5/5) \tabularnewline
\raggedright GCD & \raggedright 156.2 & \raggedright never (0/5) & \raggedright never (0/5) & \raggedright (1$\times$; ref. censored) & \raggedright never (0/5) \tabularnewline
\bottomrule
\end{tabular}
\end{table}

\begin{table}[p]
\centering
\scriptsize
\setlength{\tabcolsep}{3pt}
\caption{As Table~\ref{tab:app_T3_matched_prefix_part1} at threshold 0.99. (part 2 of 2)}
\label{tab:app_T3_matched_prefix_thr0.99_part2}\label{tab:74}
\begin{tabular}{@{}p{2.2cm}p{\dimexpr(\linewidth-2.4cm)/4-2\tabcolsep\relax}p{\dimexpr(\linewidth-2.4cm)/4-2\tabcolsep\relax}p{\dimexpr(\linewidth-2.4cm)/4-2\tabcolsep\relax}p{\dimexpr(\linewidth-2.4cm)/4-2\tabcolsep\relax}@{}}
\toprule
\raggedright Task & \raggedright $\times$ (hard) & \raggedright Epoch / shuffled t* & \raggedright Median eval interval at t* & \raggedright Chance acc \tabularnewline
\midrule
\raggedright mod-97 addition & \raggedright 0.934$\times$ [0.788, 1.13] & \raggedright 0.008 & \raggedright 25 & \raggedright 0.013 \tabularnewline
\raggedright mod-97 multiplication & \raggedright 1.05$\times$ [0.932, 1.21] & \raggedright 0.008 & \raggedright 25 & \raggedright 0.019 \tabularnewline
\raggedright S5 composition & \raggedright 0.857$\times$ [0.573, 1.28] & \raggedright 0.003 & \raggedright 25 & \raggedright 0.010 \tabularnewline
\raggedright 4-digit addition & \raggedright 3.4$\times$ [2.53, 4.56] & \raggedright 0.196 & \raggedright 25 & \raggedright 0.001 \tabularnewline
\raggedright sort-8 & \raggedright 1.25$\times$ [1, 1.58] & \raggedright 0.228 & \raggedright 25 & \raggedright 0.000 \tabularnewline
\raggedright GCD & \raggedright (1$\times$; ref. censored) & \raggedright 0.003 & \raggedright nan & \raggedright 0.603 \tabularnewline
\bottomrule
\end{tabular}
\par\smallskip\scriptsize t* = geometric mean over seeds of the first evaluation step with val acc $\geq$ threshold. (k/n) = seeds crossing / seeds with logs. 'never' = no seed crossed and every run finished its budget; $\geq$ = some seeds censored, so the value is a lower bound on the geometric mean. Ratios: geometric-mean ratio to the matched reference with a seed-bootstrap 95\% CI; $\geq$X$\times$ = lower bound because the cell has censored seeds.
\end{table}

%% file: tables/app_T_wd.tex
\begin{table}[p]
\centering
\scriptsize
\setlength{\tabcolsep}{3pt}
\caption{Weight decay $\times$ block length on mod-97 addition (wd 0.3 and 3.0 from the weight-decay sweep, wd 1.0 from the block sweep). Cell: t* $\cdot$ ratio to block\_shuffled at the same K and wd. The 1.5$\times$ onset is relative to K = 1 of the same series (undefined when K = 1 itself is blocked); the 2$\times$ onset uses the same-$\lambda$ shuffled reference at each K. (part 1 of 2)}
\label{tab:app_T_wd_part1}\label{tab:75}
\begin{tabular}{@{}p{2.2cm}p{\dimexpr(\linewidth-2.4cm)/5-2\tabcolsep\relax}p{\dimexpr(\linewidth-2.4cm)/5-2\tabcolsep\relax}p{\dimexpr(\linewidth-2.4cm)/5-2\tabcolsep\relax}p{\dimexpr(\linewidth-2.4cm)/5-2\tabcolsep\relax}p{\dimexpr(\linewidth-2.4cm)/5-2\tabcolsep\relax}@{}}
\toprule
\raggedright weight decay & \raggedright $\tau$\_wd (steps) & \raggedright Scheme & \raggedright K=1 & \raggedright K=16 & \raggedright K=64 \tabularnewline
\midrule
\raggedright 0.3 & \raggedright 3,333 & \raggedright block\_easy & \raggedright 3,001 (3/3) $\cdot$ 0.993$\times$ & \raggedright never (0/3) $\cdot$ $\geq$34.7$\times$ & \raggedright never (0/3) $\cdot$ $\geq$33.6$\times$ \tabularnewline
\raggedright 0.3 & \raggedright 3,333 & \raggedright block\_shuffled & \raggedright 3,024 (3/3) & \raggedright 2,881 (3/3) & \raggedright 2,979 (3/3) \tabularnewline
\raggedright 1 & \raggedright 1,000 & \raggedright block\_easy & \raggedright 951 (5/5) $\cdot$ 0.863$\times$ & \raggedright never (0/5) $\cdot$ $\geq$94.6$\times$ & \raggedright never (0/5) $\cdot$ $\geq$88.9$\times$ \tabularnewline
\raggedright 1 & \raggedright 1,000 & \raggedright block\_shuffled & \raggedright 1,102 (3/3) & \raggedright 1,057 (3/3) & \raggedright 1,125 (3/3) \tabularnewline
\raggedright 3 & \raggedright 333 & \raggedright block\_easy & \raggedright $\geq$20,408 (1/3) $\cdot$ $\geq$26.4$\times$ & \raggedright never (0/3) $\cdot$ $\geq$131$\times$ & \raggedright never (0/3) $\cdot$ $\geq$144$\times$ \tabularnewline
\raggedright 3 & \raggedright 333 & \raggedright block\_shuffled & \raggedright 774 (3/3) & \raggedright 766 (3/3) & \raggedright 695 (3/3) \tabularnewline
\bottomrule
\end{tabular}
\end{table}

\begin{table}[p]
\centering
\scriptsize
\setlength{\tabcolsep}{3pt}
\caption{Weight decay $\times$ block length on mod-97 addition (wd 0.3 and 3.0 from the weight-decay sweep, wd 1.0 from the block sweep). Cell: t* $\cdot$ ratio to block\_shuffled at the same K and wd. The 1.5$\times$ onset is relative to K = 1 of the same series (undefined when K = 1 itself is blocked); the 2$\times$ onset uses the same-$\lambda$ shuffled reference at each K. (part 2 of 2)}
\label{tab:app_T_wd_part2}\label{tab:76}
\begin{tabular}{@{}p{2.2cm}p{\dimexpr(\linewidth-2.4cm)/5-2\tabcolsep\relax}p{\dimexpr(\linewidth-2.4cm)/5-2\tabcolsep\relax}p{\dimexpr(\linewidth-2.4cm)/5-2\tabcolsep\relax}p{\dimexpr(\linewidth-2.4cm)/5-2\tabcolsep\relax}p{\dimexpr(\linewidth-2.4cm)/5-2\tabcolsep\relax}@{}}
\toprule
\raggedright weight decay & \raggedright K=256 & \raggedright K=1024 & \raggedright onset K (1.5$\times$, vs K=1) & \raggedright onset K (2$\times$, vs same-K same-$\lambda$ shuffled) & \raggedright JT p \tabularnewline
\midrule
\raggedright 0.3 & \raggedright never (0/3) $\cdot$ $\geq$34.7$\times$ & \raggedright never (0/3) $\cdot$ $\geq$36.3$\times$ & \raggedright 16 & \raggedright K=16 & \raggedright 0.0018 \tabularnewline
\raggedright 0.3 & \raggedright 2,885 (3/3) & \raggedright 2,754 (3/3) & \raggedright none & \raggedright  & \raggedright 0.792 \tabularnewline
\raggedright 1 & \raggedright never (0/5) $\cdot$ $\geq$88.5$\times$ & \raggedright never (0/5) $\cdot$ $\geq$93.9$\times$ & \raggedright 16 & \raggedright K=16 & \raggedright 0.0025 \tabularnewline
\raggedright 1 & \raggedright 1,130 (3/3) & \raggedright 1,065 (3/3) & \raggedright none & \raggedright  & \raggedright 0.526 \tabularnewline
\raggedright 3 & \raggedright never (0/3) $\cdot$ $\geq$127$\times$ & \raggedright never (0/3) $\cdot$ $\geq$138$\times$ & \raggedright 16 & \raggedright K=1 & \raggedright 0.201 \tabularnewline
\raggedright 3 & \raggedright 785 (3/3) & \raggedright 724 (3/3) & \raggedright none & \raggedright  & \raggedright 0.551 \tabularnewline
\bottomrule
\end{tabular}
\par\smallskip\scriptsize t* = geometric mean over seeds of the first evaluation step with val acc $\geq$ threshold. (k/n) = seeds crossing / seeds with logs. 'never' = no seed crossed and every run finished its budget; $\geq$ = some seeds censored, so the value is a lower bound on the geometric mean. Ratios: geometric-mean ratio to the matched reference with a seed-bootstrap 95\% CI; $\geq$X$\times$ = lower bound because the cell has censored seeds.
\end{table}

%% file: tables/app_T_wd_merged.tex
\begin{table}[p]
\centering
\scriptsize
\setlength{\tabcolsep}{3pt}
\caption{Onset versus weight decay $\lambda$ (mod-97 addition), both weight-decay rounds (and the block and momentum sweeps at $\lambda$ = 1): t* of sorted streams with sorted stretches of increasing duration (chunks of s steps, blocks of K epochs = K $\times$ 9.19 steps), ratio to block\_shuffled at the same $\lambda$. 2$\times$ onset = shortest duration with t* $\geq$ 2$\times$ the reference (lower bounds count).}
\label{tab:app_T_wd_merged}\label{tab:77}
\begin{tabular}{@{}p{2.2cm}p{\dimexpr(\linewidth-2.4cm)/6-2\tabcolsep\relax}p{\dimexpr(\linewidth-2.4cm)/6-2\tabcolsep\relax}p{\dimexpr(\linewidth-2.4cm)/6-2\tabcolsep\relax}p{\dimexpr(\linewidth-2.4cm)/6-2\tabcolsep\relax}p{\dimexpr(\linewidth-2.4cm)/6-2\tabcolsep\relax}p{\dimexpr(\linewidth-2.4cm)/6-2\tabcolsep\relax}@{}}
\toprule
\raggedright $\lambda$ & \raggedright Sorted unit & \raggedright duration (steps) & \raggedright t* & \raggedright $\times$ same-$\lambda$ shuffled & \raggedright reference & \raggedright 2$\times$ onset at this $\lambda$ \tabularnewline
\midrule
\raggedright 0.3 & \raggedright block of K=1 epochs & \raggedright 9 & \raggedright 3,001 (3/3) & \raggedright 0.993$\times$ & \raggedright block\_shuffled K=1 & \raggedright K=4 (37 steps) \tabularnewline
\raggedright 0.3 & \raggedright block of K=2 epochs & \raggedright 18 & \raggedright 2,539 (3/3) & \raggedright 0.817$\times$ & \raggedright block\_shuffled K=4 & \raggedright  \tabularnewline
\raggedright 0.3 & \raggedright block of K=3 epochs & \raggedright 28 & \raggedright 3,387 (3/3) & \raggedright 1.09$\times$ & \raggedright block\_shuffled K=4 & \raggedright  \tabularnewline
\raggedright 0.3 & \raggedright block of K=4 epochs & \raggedright 37 & \raggedright 7,146 (3/3) & \raggedright 2.3$\times$ & \raggedright block\_shuffled K=4 & \raggedright  \tabularnewline
\raggedright 0.3 & \raggedright block of K=8 epochs & \raggedright 74 & \raggedright $\geq$75,185 (1/3) & \raggedright $\geq$24.2$\times$ & \raggedright block\_shuffled K=4 & \raggedright  \tabularnewline
\raggedright 0.3 & \raggedright block of K=16 epochs & \raggedright 147 & \raggedright never (0/3) & \raggedright $\geq$34.7$\times$ & \raggedright block\_shuffled K=16 & \raggedright  \tabularnewline
\raggedright 0.3 & \raggedright block of K=64 epochs & \raggedright 588 & \raggedright never (0/3) & \raggedright $\geq$33.6$\times$ & \raggedright block\_shuffled K=64 & \raggedright  \tabularnewline
\raggedright 0.3 & \raggedright block of K=256 epochs & \raggedright 2,352 & \raggedright never (0/3) & \raggedright $\geq$34.7$\times$ & \raggedright block\_shuffled K=256 & \raggedright  \tabularnewline
\raggedright 0.3 & \raggedright block of K=1024 epochs & \raggedright 9,408 & \raggedright never (0/3) & \raggedright $\geq$36.3$\times$ & \raggedright block\_shuffled K=1024 & \raggedright  \tabularnewline
\raggedright 1 & \raggedright chunk of 2 steps & \raggedright 2 & \raggedright 1,180 (3/3) & \raggedright 1.07$\times$ & \raggedright block\_shuffled K=1 & \raggedright K=3 (28 steps) \tabularnewline
\raggedright 1 & \raggedright chunk of 4 steps & \raggedright 4 & \raggedright 1,120 (3/3) & \raggedright 1.02$\times$ & \raggedright block\_shuffled K=1 & \raggedright  \tabularnewline
\raggedright 1 & \raggedright block of K=1 epochs & \raggedright 9 & \raggedright 951 (5/5) & \raggedright 0.863$\times$ & \raggedright block\_shuffled K=1 & \raggedright  \tabularnewline
\raggedright 1 & \raggedright block of K=2 epochs & \raggedright 18 & \raggedright 1,298 (3/3) & \raggedright 1.15$\times$ & \raggedright block\_shuffled K=4 & \raggedright  \tabularnewline
\raggedright 1 & \raggedright block of K=3 epochs & \raggedright 28 & \raggedright 2,618 (3/3) & \raggedright 2.32$\times$ & \raggedright block\_shuffled K=4 & \raggedright  \tabularnewline
\raggedright 1 & \raggedright block of K=4 epochs & \raggedright 37 & \raggedright $\geq$20,367 (3/5) & \raggedright $\geq$18.1$\times$ & \raggedright block\_shuffled K=4 & \raggedright  \tabularnewline
\raggedright 1 & \raggedright block of K=8 epochs & \raggedright 74 & \raggedright never (0/3) & \raggedright $\geq$88.8$\times$ & \raggedright block\_shuffled K=4 & \raggedright  \tabularnewline
\raggedright 1 & \raggedright block of K=16 epochs & \raggedright 147 & \raggedright never (0/5) & \raggedright $\geq$94.6$\times$ & \raggedright block\_shuffled K=16 & \raggedright  \tabularnewline
\raggedright 1 & \raggedright block of K=64 epochs & \raggedright 588 & \raggedright never (0/5) & \raggedright $\geq$88.9$\times$ & \raggedright block\_shuffled K=64 & \raggedright  \tabularnewline
\bottomrule
\end{tabular}
\end{table}

\begin{table}[p]
\centering
\scriptsize
\setlength{\tabcolsep}{3pt}
\caption{Onset versus weight decay $\lambda$ (mod-97 addition), both weight-decay rounds (and the block and momentum sweeps at $\lambda$ = 1): t* of sorted streams with sorted stretches of increasing duration (chunks of s steps, blocks of K epochs = K $\times$ 9.19 steps), ratio to block\_shuffled at the same $\lambda$. 2$\times$ onset = shortest duration with t* $\geq$ 2$\times$ the reference (lower bounds count). (continued)}
\label{tab:app_T_wd_merged_cont2}\label{tab:78}
\begin{tabular}{@{}p{2.2cm}p{\dimexpr(\linewidth-2.4cm)/6-2\tabcolsep\relax}p{\dimexpr(\linewidth-2.4cm)/6-2\tabcolsep\relax}p{\dimexpr(\linewidth-2.4cm)/6-2\tabcolsep\relax}p{\dimexpr(\linewidth-2.4cm)/6-2\tabcolsep\relax}p{\dimexpr(\linewidth-2.4cm)/6-2\tabcolsep\relax}p{\dimexpr(\linewidth-2.4cm)/6-2\tabcolsep\relax}@{}}
\toprule
\raggedright $\lambda$ & \raggedright Sorted unit & \raggedright duration (steps) & \raggedright t* & \raggedright $\times$ same-$\lambda$ shuffled & \raggedright reference & \raggedright 2$\times$ onset at this $\lambda$ \tabularnewline
\midrule
\raggedright 1 & \raggedright block of K=256 epochs & \raggedright 2,352 & \raggedright never (0/5) & \raggedright $\geq$88.5$\times$ & \raggedright block\_shuffled K=256 & \raggedright  \tabularnewline
\raggedright 1 & \raggedright block of K=1024 epochs & \raggedright 9,408 & \raggedright never (0/5) & \raggedright $\geq$93.9$\times$ & \raggedright block\_shuffled K=1024 & \raggedright  \tabularnewline
\raggedright 1 & \raggedright block of K=4096 epochs & \raggedright 37,632 & \raggedright never (0/5) & \raggedright $\geq$94.3$\times$ & \raggedright block\_shuffled K=4096 & \raggedright  \tabularnewline
\raggedright 1 & \raggedright block of K=10885 epochs & \raggedright 100,006 & \raggedright never (0/5) & \raggedright $\geq$91.5$\times$ & \raggedright block\_shuffled K=10885 & \raggedright  \tabularnewline
\raggedright 3 & \raggedright chunk of 1 steps & \raggedright 1 & \raggedright 791 (3/3) & \raggedright 1.02$\times$ & \raggedright block\_shuffled K=1 & \raggedright chunk s=6 (6 steps) \tabularnewline
\raggedright 3 & \raggedright chunk of 2 steps & \raggedright 2 & \raggedright 738 (3/3) & \raggedright 0.953$\times$ & \raggedright block\_shuffled K=1 & \raggedright  \tabularnewline
\raggedright 3 & \raggedright chunk of 4 steps & \raggedright 4 & \raggedright 748 (3/3) & \raggedright 0.966$\times$ & \raggedright block\_shuffled K=1 & \raggedright  \tabularnewline
\raggedright 3 & \raggedright chunk of 6 steps & \raggedright 6 & \raggedright 2,206 (3/3) & \raggedright 2.85$\times$ & \raggedright block\_shuffled K=1 & \raggedright  \tabularnewline
\raggedright 3 & \raggedright block of K=1 epochs & \raggedright 9 & \raggedright $\geq$20,408 (1/3) & \raggedright $\geq$26.4$\times$ & \raggedright block\_shuffled K=1 & \raggedright  \tabularnewline
\raggedright 3 & \raggedright block of K=16 epochs & \raggedright 147 & \raggedright never (0/3) & \raggedright $\geq$131$\times$ & \raggedright block\_shuffled K=16 & \raggedright  \tabularnewline
\raggedright 3 & \raggedright block of K=64 epochs & \raggedright 588 & \raggedright never (0/3) & \raggedright $\geq$144$\times$ & \raggedright block\_shuffled K=64 & \raggedright  \tabularnewline
\raggedright 3 & \raggedright block of K=256 epochs & \raggedright 2,352 & \raggedright never (0/3) & \raggedright $\geq$127$\times$ & \raggedright block\_shuffled K=256 & \raggedright  \tabularnewline
\raggedright 3 & \raggedright block of K=1024 epochs & \raggedright 9,408 & \raggedright never (0/3) & \raggedright $\geq$138$\times$ & \raggedright block\_shuffled K=1024 & \raggedright  \tabularnewline
\bottomrule
\end{tabular}
\par\smallskip\scriptsize t* = geometric mean over seeds of the first evaluation step with val acc $\geq$ threshold. (k/n) = seeds crossing / seeds with logs. 'never' = no seed crossed and every run finished its budget; $\geq$ = some seeds censored, so the value is a lower bound on the geometric mean. Ratios: geometric-mean ratio to the matched reference with a seed-bootstrap 95\% CI; $\geq$X$\times$ = lower bound because the cell has censored seeds. WD2 runs that repeat a P6 configuration and seed ($\lambda$ = 3, K = 1, sorted and shuffled; identical streams) are not pooled: the table uses P6. As a reproducibility check under GPU non-determinism, 6/6 resolved duplicate pairs have the same outcome (crossed or not); where both crossed, t* differs by at most 1.00$\times$ (median 1.00$\times$); streams identical (md5) in 6/6 pairs.
\end{table}

%% file: tables/app_T_wd_mult.tex
\begin{table}[p]
\centering
\scriptsize
\setlength{\tabcolsep}{3pt}
\caption{Weight decay $\times$ block length on mod-97 multiplication ($\lambda$ = 1 pooled with the block sweep): ratio to block\_shuffled at the same $\lambda$ (same K if run, else K = 4, else K = 1); 2$\times$ onset in steps.}
\label{tab:app_T_wd_mult}\label{tab:79}
\begin{tabular}{@{}p{2.2cm}p{\dimexpr(\linewidth-2.4cm)/6-2\tabcolsep\relax}p{\dimexpr(\linewidth-2.4cm)/6-2\tabcolsep\relax}p{\dimexpr(\linewidth-2.4cm)/6-2\tabcolsep\relax}p{\dimexpr(\linewidth-2.4cm)/6-2\tabcolsep\relax}p{\dimexpr(\linewidth-2.4cm)/6-2\tabcolsep\relax}p{\dimexpr(\linewidth-2.4cm)/6-2\tabcolsep\relax}@{}}
\toprule
\raggedright $\lambda$ & \raggedright block K (epochs) & \raggedright duration (steps) & \raggedright t* & \raggedright $\times$ same-setting shuffled & \raggedright reference & \raggedright 2$\times$ onset at this $\lambda$ \tabularnewline
\midrule
\raggedright 0.3 & \raggedright 1 & \raggedright 9 & \raggedright 2,873 (3/3) & \raggedright 0.961$\times$ & \raggedright block\_shuffled K=1 & \raggedright none up to 147 steps \tabularnewline
\raggedright 0.3 & \raggedright 2 & \raggedright 18 & \raggedright 2,761 (3/3) & \raggedright 0.904$\times$ & \raggedright block\_shuffled K=4 & \raggedright  \tabularnewline
\raggedright 0.3 & \raggedright 3 & \raggedright 28 & \raggedright 2,775 (3/3) & \raggedright 0.909$\times$ & \raggedright block\_shuffled K=4 & \raggedright  \tabularnewline
\raggedright 0.3 & \raggedright 4 & \raggedright 37 & \raggedright 2,726 (3/3) & \raggedright 0.893$\times$ & \raggedright block\_shuffled K=4 & \raggedright  \tabularnewline
\raggedright 0.3 & \raggedright 8 & \raggedright 74 & \raggedright 3,978 (3/3) & \raggedright 1.3$\times$ & \raggedright block\_shuffled K=4 & \raggedright  \tabularnewline
\raggedright 0.3 & \raggedright 16 & \raggedright 147 & \raggedright 6,020 (3/3) & \raggedright 1.97$\times$ & \raggedright block\_shuffled K=4 & \raggedright  \tabularnewline
\raggedright 1 & \raggedright 1 & \raggedright 9 & \raggedright 1,137 (3/3) & \raggedright 1.03$\times$ & \raggedright block\_shuffled K=1 & \raggedright K=8 (74 steps) \tabularnewline
\raggedright 1 & \raggedright 2 & \raggedright 18 & \raggedright 1,428 (3/3) & \raggedright 1.28$\times$ & \raggedright block\_shuffled K=4 & \raggedright  \tabularnewline
\raggedright 1 & \raggedright 3 & \raggedright 28 & \raggedright 1,657 (3/3) & \raggedright 1.48$\times$ & \raggedright block\_shuffled K=4 & \raggedright  \tabularnewline
\raggedright 1 & \raggedright 4 & \raggedright 37 & \raggedright 1,927 (3/3) & \raggedright 1.72$\times$ & \raggedright block\_shuffled K=4 & \raggedright  \tabularnewline
\raggedright 1 & \raggedright 8 & \raggedright 74 & \raggedright 3,003 (3/3) & \raggedright 2.68$\times$ & \raggedright block\_shuffled K=4 & \raggedright  \tabularnewline
\raggedright 1 & \raggedright 16 & \raggedright 147 & \raggedright never (0/3) & \raggedright $\geq$82.8$\times$ & \raggedright block\_shuffled K=16 & \raggedright  \tabularnewline
\raggedright 1 & \raggedright 256 & \raggedright 2,352 & \raggedright never (0/3) & \raggedright $\geq$85.2$\times$ & \raggedright block\_shuffled K=256 & \raggedright  \tabularnewline
\raggedright 1 & \raggedright 1024 & \raggedright 9,408 & \raggedright never (0/3) & \raggedright $\geq$90.7$\times$ & \raggedright block\_shuffled K=1024 & \raggedright  \tabularnewline
\raggedright 1 & \raggedright 4096 & \raggedright 37,632 & \raggedright never (0/3) & \raggedright $\geq$96.7$\times$ & \raggedright block\_shuffled K=4096 & \raggedright  \tabularnewline
\raggedright 1 & \raggedright 10885 & \raggedright 100,006 & \raggedright never (0/3) & \raggedright $\geq$91.2$\times$ & \raggedright block\_shuffled K=10885 & \raggedright  \tabularnewline
\raggedright 3 & \raggedright 1 & \raggedright 9 & \raggedright $\geq$20,606 (1/3) & \raggedright --- & \raggedright block\_shuffled K=1 & \raggedright undetermined (9-step arm open) \tabularnewline
\raggedright 3 & \raggedright 2 & \raggedright 18 & \raggedright $\geq$25,066 (1/3) & \raggedright --- & \raggedright block\_shuffled K=4 & \raggedright  \tabularnewline
\raggedright 3 & \raggedright 3 & \raggedright 28 & \raggedright never (0/3) & \raggedright --- & \raggedright block\_shuffled K=4 & \raggedright  \tabularnewline
\bottomrule
\end{tabular}
\end{table}

\begin{table}[p]
\centering
\scriptsize
\setlength{\tabcolsep}{3pt}
\caption{Weight decay $\times$ block length on mod-97 multiplication ($\lambda$ = 1 pooled with the block sweep): ratio to block\_shuffled at the same $\lambda$ (same K if run, else K = 4, else K = 1); 2$\times$ onset in steps. (continued)}
\label{tab:app_T_wd_mult_cont2}\label{tab:80}
\begin{tabular}{@{}p{2.2cm}p{\dimexpr(\linewidth-2.4cm)/6-2\tabcolsep\relax}p{\dimexpr(\linewidth-2.4cm)/6-2\tabcolsep\relax}p{\dimexpr(\linewidth-2.4cm)/6-2\tabcolsep\relax}p{\dimexpr(\linewidth-2.4cm)/6-2\tabcolsep\relax}p{\dimexpr(\linewidth-2.4cm)/6-2\tabcolsep\relax}p{\dimexpr(\linewidth-2.4cm)/6-2\tabcolsep\relax}@{}}
\toprule
\raggedright $\lambda$ & \raggedright block K (epochs) & \raggedright duration (steps) & \raggedright t* & \raggedright $\times$ same-setting shuffled & \raggedright reference & \raggedright 2$\times$ onset at this $\lambda$ \tabularnewline
\midrule
\raggedright 3 & \raggedright 4 & \raggedright 37 & \raggedright never (0/3) & \raggedright --- & \raggedright block\_shuffled K=4 & \raggedright  \tabularnewline
\raggedright 3 & \raggedright 8 & \raggedright 74 & \raggedright never (0/3) & \raggedright --- & \raggedright block\_shuffled K=4 & \raggedright  \tabularnewline
\raggedright 3 & \raggedright 16 & \raggedright 147 & \raggedright never (0/3) & \raggedright --- & \raggedright block\_shuffled K=4 & \raggedright  \tabularnewline
\bottomrule
\end{tabular}
\par\smallskip\scriptsize t* = geometric mean over seeds of the first evaluation step with val acc $\geq$ threshold. (k/n) = seeds crossing / seeds with logs. 'never' = no seed crossed and every run finished its budget; $\geq$ = some seeds censored, so the value is a lower bound on the geometric mean. Ratios: geometric-mean ratio to the matched reference with a seed-bootstrap 95\% CI; $\geq$X$\times$ = lower bound because the cell has censored seeds.
\end{table}

%% file: tables/app_T_wd_fixed_product.tex
\begin{table}[p]
\centering
\scriptsize
\setlength{\tabcolsep}{3pt}
\caption{Fixed $\eta$$\lambda$ = 10$^{-3}$ on mod-97 addition: lr $\eta$ = 3$\cdot$10$^{-4}$ with $\lambda$ = 3.33 and $\eta$ = 3$\cdot$10$^{-3}$ with $\lambda$ = 0.333. 2$\times$ onset in steps; compare the default ($\eta$ = 10$^{-3}$, $\lambda$ = 1) and the $\lambda$ = 0.3 / 3 points of the weight-decay table. (part 1 of 2)}
\label{tab:app_T_wd_fixed_product_part1}\label{tab:81}
\begin{tabular}{@{}p{2.2cm}p{\dimexpr(\linewidth-2.4cm)/4-2\tabcolsep\relax}p{\dimexpr(\linewidth-2.4cm)/4-2\tabcolsep\relax}p{\dimexpr(\linewidth-2.4cm)/4-2\tabcolsep\relax}p{\dimexpr(\linewidth-2.4cm)/4-2\tabcolsep\relax}@{}}
\toprule
\raggedright lr $\eta$ & \raggedright $\lambda$ & \raggedright block K (epochs) & \raggedright duration (steps) & \raggedright t* \tabularnewline
\midrule
\raggedright 0.0003 & \raggedright 3.3333 & \raggedright 1 & \raggedright 9 & \raggedright 3,239 (3/3) \tabularnewline
\raggedright 0.0003 & \raggedright 3.3333 & \raggedright 2 & \raggedright 18 & \raggedright $\geq$33,546 (1/3) \tabularnewline
\raggedright 0.0003 & \raggedright 3.3333 & \raggedright 3 & \raggedright 28 & \raggedright never (0/3) \tabularnewline
\raggedright 0.0003 & \raggedright 3.3333 & \raggedright 4 & \raggedright 37 & \raggedright never (0/3) \tabularnewline
\raggedright 0.0003 & \raggedright 3.3333 & \raggedright 8 & \raggedright 74 & \raggedright never (0/3) \tabularnewline
\raggedright 0.003 & \raggedright 0.33333 & \raggedright 1 & \raggedright 9 & \raggedright 1,991 (3/3) \tabularnewline
\raggedright 0.003 & \raggedright 0.33333 & \raggedright 2 & \raggedright 18 & \raggedright 3,678 (3/3) \tabularnewline
\raggedright 0.003 & \raggedright 0.33333 & \raggedright 3 & \raggedright 28 & \raggedright $\geq$30,857 (2/3) \tabularnewline
\raggedright 0.003 & \raggedright 0.33333 & \raggedright 4 & \raggedright 37 & \raggedright never (0/3) \tabularnewline
\raggedright 0.003 & \raggedright 0.33333 & \raggedright 8 & \raggedright 74 & \raggedright never (0/3) \tabularnewline
\bottomrule
\end{tabular}
\end{table}

\begin{table}[p]
\centering
\scriptsize
\setlength{\tabcolsep}{3pt}
\caption{Fixed $\eta$$\lambda$ = 10$^{-3}$ on mod-97 addition: lr $\eta$ = 3$\cdot$10$^{-4}$ with $\lambda$ = 3.33 and $\eta$ = 3$\cdot$10$^{-3}$ with $\lambda$ = 0.333. 2$\times$ onset in steps; compare the default ($\eta$ = 10$^{-3}$, $\lambda$ = 1) and the $\lambda$ = 0.3 / 3 points of the weight-decay table. (part 2 of 2)}
\label{tab:app_T_wd_fixed_product_part2}\label{tab:82}
\begin{tabular}{@{}p{2.2cm}p{\dimexpr(\linewidth-2.4cm)/3-2\tabcolsep\relax}p{\dimexpr(\linewidth-2.4cm)/3-2\tabcolsep\relax}p{\dimexpr(\linewidth-2.4cm)/3-2\tabcolsep\relax}@{}}
\toprule
\raggedright lr $\eta$ & \raggedright $\times$ same-setting shuffled & \raggedright reference & \raggedright 2$\times$ onset \tabularnewline
\midrule
\raggedright 0.0003 & \raggedright 2.34$\times$ & \raggedright block\_shuffled K=1 & \raggedright K=1 (9 steps) \tabularnewline
\raggedright 0.0003 & \raggedright $\geq$23.7$\times$ & \raggedright block\_shuffled K=4 & \raggedright  \tabularnewline
\raggedright 0.0003 & \raggedright $\geq$70.8$\times$ & \raggedright block\_shuffled K=4 & \raggedright  \tabularnewline
\raggedright 0.0003 & \raggedright $\geq$70.8$\times$ & \raggedright block\_shuffled K=4 & \raggedright  \tabularnewline
\raggedright 0.0003 & \raggedright $\geq$70.8$\times$ & \raggedright block\_shuffled K=4 & \raggedright  \tabularnewline
\raggedright 0.003 & \raggedright 1.53$\times$ & \raggedright block\_shuffled K=1 & \raggedright K=2 (18 steps) \tabularnewline
\raggedright 0.003 & \raggedright 2.5$\times$ & \raggedright block\_shuffled K=4 & \raggedright  \tabularnewline
\raggedright 0.003 & \raggedright $\geq$21$\times$ & \raggedright block\_shuffled K=4 & \raggedright  \tabularnewline
\raggedright 0.003 & \raggedright $\geq$68.1$\times$ & \raggedright block\_shuffled K=4 & \raggedright  \tabularnewline
\raggedright 0.003 & \raggedright $\geq$68.1$\times$ & \raggedright block\_shuffled K=4 & \raggedright  \tabularnewline
\bottomrule
\end{tabular}
\par\smallskip\scriptsize t* = geometric mean over seeds of the first evaluation step with val acc $\geq$ threshold. (k/n) = seeds crossing / seeds with logs. 'never' = no seed crossed and every run finished its budget; $\geq$ = some seeds censored, so the value is a lower bound on the geometric mean. Ratios: geometric-mean ratio to the matched reference with a seed-bootstrap 95\% CI; $\geq$X$\times$ = lower bound because the cell has censored seeds. Reading (nearest pattern in log-steps): mixed (per setting: $\eta$ = 3$\cdot$10$^{-4}$ $\to$ $\lambda$, $\eta$ = 3$\cdot$10$^{-3}$ $\to$ $\eta$$\lambda$; block-grid references $\lambda$ = 0.3 / 1 / 3: 37, 28, 9 steps).
\end{table}

%% file: tables/app_T_gap.tex
\begin{table}[p]
\centering
\scriptsize
\setlength{\tabcolsep}{3pt}
\caption{Memorisation vs generalisation on the shuffled arms: first step at which accuracy on the full training set reaches 0.99 (logged every 250 steps) vs t*(0.9). (part 1 of 2)}
\label{tab:app_T_gap_part1}\label{tab:83}
\begin{tabular}{@{}p{2.2cm}p{\dimexpr(\linewidth-2.4cm)/4-2\tabcolsep\relax}p{\dimexpr(\linewidth-2.4cm)/4-2\tabcolsep\relax}p{\dimexpr(\linewidth-2.4cm)/4-2\tabcolsep\relax}p{\dimexpr(\linewidth-2.4cm)/4-2\tabcolsep\relax}@{}}
\toprule
\raggedright Task & \raggedright Arm & \raggedright runs & \raggedright train acc $\geq$0.99 at (gm) & \raggedright t*(0.9) (gm) \tabularnewline
\midrule
\raggedright mod-97 addition & \raggedright epoch shuffle (P1, K=1) & \raggedright 3/3 & \raggedright 500 & \raggedright 1,102 \tabularnewline
\raggedright mod-97 addition & \raggedright uniform with replacement (P7) & \raggedright 5/5 & \raggedright 500 & \raggedright 1,033 \tabularnewline
\raggedright mod-97 addition & \raggedright matched shuffle (P0) & \raggedright 1/1 & \raggedright 500 & \raggedright 1,200 \tabularnewline
\raggedright mod-97 multiplication & \raggedright epoch shuffle (P1, K=1) & \raggedright 3/3 & \raggedright 500 & \raggedright 1,101 \tabularnewline
\raggedright mod-97 multiplication & \raggedright uniform with replacement (P7) & \raggedright 5/5 & \raggedright 500 & \raggedright 1,120 \tabularnewline
\raggedright mod-97 multiplication & \raggedright matched shuffle (P0) & \raggedright 1/1 & \raggedright 500 & \raggedright 1,175 \tabularnewline
\raggedright S5 composition & \raggedright epoch shuffle (P1, K=1) & \raggedright 3/3 & \raggedright 825 & \raggedright 5,601 \tabularnewline
\raggedright S5 composition & \raggedright uniform with replacement (P7) & \raggedright 5/5 & \raggedright 3,108 & \raggedright 4,371 \tabularnewline
\raggedright S5 composition & \raggedright matched shuffle (P0) & \raggedright 1/1 & \raggedright 6,250 & \raggedright 8,725 \tabularnewline
\raggedright 4-digit addition & \raggedright epoch shuffle (P1, K=1) & \raggedright 3/3 & \raggedright 1,040 & \raggedright 539 \tabularnewline
\raggedright 4-digit addition & \raggedright uniform with replacement (P7) & \raggedright 5/5 & \raggedright 987 & \raggedright 553 \tabularnewline
\raggedright 4-digit addition & \raggedright matched shuffle (P0) & \raggedright 1/1 & \raggedright 1,000 & \raggedright 550 \tabularnewline
\raggedright sort-8 & \raggedright epoch shuffle (P1, K=1) & \raggedright 3/3 & \raggedright 1,095 & \raggedright 557 \tabularnewline
\raggedright sort-8 & \raggedright uniform with replacement (P7) & \raggedright 5/5 & \raggedright 1,096 & \raggedright 570 \tabularnewline
\raggedright sort-8 & \raggedright matched shuffle (P0) & \raggedright 1/1 & \raggedright 2,000 & \raggedright 550 \tabularnewline
\raggedright GCD & \raggedright epoch shuffle (P1, K=1) & \raggedright 3/3 & \raggedright 1,662 & \raggedright 391 \tabularnewline
\raggedright GCD & \raggedright uniform with replacement (P7) & \raggedright 5/5 & \raggedright 1,941 & \raggedright 420 \tabularnewline
\raggedright GCD & \raggedright matched shuffle (P0) & \raggedright 1/1 & \raggedright 1,750 & \raggedright 425 \tabularnewline
\bottomrule
\end{tabular}
\end{table}

\begin{table}[p]
\centering
\scriptsize
\setlength{\tabcolsep}{3pt}
\caption{Memorisation vs generalisation on the shuffled arms: first step at which accuracy on the full training set reaches 0.99 (logged every 250 steps) vs t*(0.9). (part 2 of 2)}
\label{tab:app_T_gap_part2}\label{tab:84}
\begin{tabular}{@{}p{2.2cm}p{\dimexpr(\linewidth-2.4cm)/3-2\tabcolsep\relax}p{\dimexpr(\linewidth-2.4cm)/3-2\tabcolsep\relax}p{\dimexpr(\linewidth-2.4cm)/3-2\tabcolsep\relax}@{}}
\toprule
\raggedright Task & \raggedright gap t* $-$ t\_fit (median) & \raggedright t* / t\_fit (gm) & \raggedright seeds with t* $<$ t\_fit \tabularnewline
\midrule
\raggedright mod-97 addition & \raggedright 675 & \raggedright 2.20 & \raggedright 0/3 \tabularnewline
\raggedright mod-97 addition & \raggedright 600 & \raggedright 2.07 & \raggedright 0/5 \tabularnewline
\raggedright mod-97 addition & \raggedright 700 & \raggedright 2.40 & \raggedright 0/1 \tabularnewline
\raggedright mod-97 multiplication & \raggedright 575 & \raggedright 2.20 & \raggedright 0/3 \tabularnewline
\raggedright mod-97 multiplication & \raggedright 625 & \raggedright 2.24 & \raggedright 0/5 \tabularnewline
\raggedright mod-97 multiplication & \raggedright 675 & \raggedright 2.35 & \raggedright 0/1 \tabularnewline
\raggedright S5 composition & \raggedright 3,525 & \raggedright 6.79 & \raggedright 0/3 \tabularnewline
\raggedright S5 composition & \raggedright 1,350 & \raggedright 1.41 & \raggedright 0/5 \tabularnewline
\raggedright S5 composition & \raggedright 2,475 & \raggedright 1.40 & \raggedright 0/1 \tabularnewline
\raggedright 4-digit addition & \raggedright -450 & \raggedright 0.52 & \raggedright 3/3 \tabularnewline
\raggedright 4-digit addition & \raggedright -450 & \raggedright 0.56 & \raggedright 5/5 \tabularnewline
\raggedright 4-digit addition & \raggedright -450 & \raggedright 0.55 & \raggedright 1/1 \tabularnewline
\raggedright sort-8 & \raggedright -400 & \raggedright 0.51 & \raggedright 3/3 \tabularnewline
\raggedright sort-8 & \raggedright -675 & \raggedright 0.52 & \raggedright 5/5 \tabularnewline
\raggedright sort-8 & \raggedright -1,450 & \raggedright 0.28 & \raggedright 1/1 \tabularnewline
\raggedright GCD & \raggedright -1,350 & \raggedright 0.24 & \raggedright 3/3 \tabularnewline
\raggedright GCD & \raggedright -1,575 & \raggedright 0.22 & \raggedright 5/5 \tabularnewline
\raggedright GCD & \raggedright -1,325 & \raggedright 0.24 & \raggedright 1/1 \tabularnewline
\bottomrule
\end{tabular}
\par\smallskip\scriptsize A grokking gap needs t* well after t\_fit; t* $\approx$ t\_fit means the task is learned without a memorise-then-generalise phase.
\end{table}

%% file: sections/app_J.tex
\section{Spectral Dynamics}
\label{app:J}

\begin{figure}[h]
\centering
\includegraphics[width=0.8\textwidth]{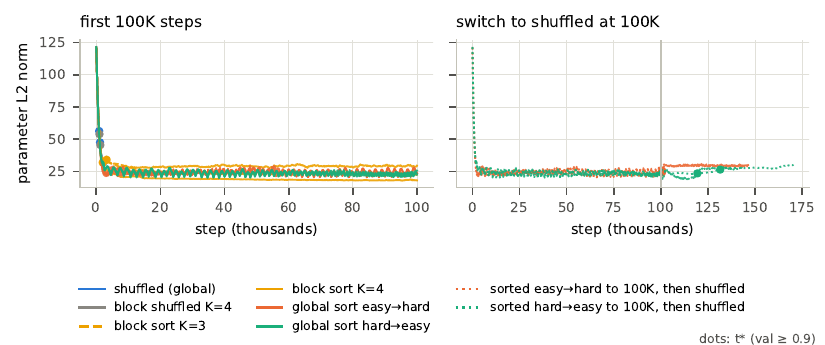}
\vspace{0pt}
\caption{Parameter L2 norm over training on mod-97 addition (two seeds per arm): shuffled training, block-shuffled and block-sorted streams and the global sort (left), and the global sort switched to shuffled data after 100K steps (right). Dots mark $t^*$.}
\label{fig:10}
\end{figure}

Across the 126 primary runs we compute the effective rank $\mathrm{er}(W) = \exp(-\sum_i \tilde{s}_i \log \tilde{s}_i)$, with $\tilde{s}$ the normalized singular values, for every weight matrix at every checkpoint. Runs under difficulty-restricted curricula show a sharp drop in effective rank at $t^*$, mirroring the jump in validation accuracy; runs under unrestricted sampling show a gradual decrease. This is consistent with the lazy-to-rich account of grokking \citep{kumar2024grokking}, in which generalization coincides with a collapse onto a compact feature representation. Restricted support delays the collapse. \textbf{Parameter norm.} Figure~\ref{fig:10} shows the total parameter L2 norm of the norm-logging runs (two seeds per arm). At the shuffled runs' $t^*$ it is 52.0 for shuffled training, against 47.1 and 48.0 under the global sort (easy$\to$hard, hard$\to$easy) and 48.0 with 4-epoch sorted blocks; we had predicted a larger norm under confinement. After the switch to shuffled data, more than half of the decline of the norm comes before the transition in the one switched run that crosses.

%% file: sections/app_K.tex
\section{Data-Scale Ablation}
\label{app:K}

The submitted version reported a GCD data-scale sweep ($N \in \{5\text{K}, 10\text{K}, 40\text{K}\}$) under the three primary curricula and concluded that the growing-pool delay shrinks as $N$ grows. Its transition times were computed at validation accuracy 0.7 rather than 0.9, and its runs have no per-step logs, so they cannot be recomputed at 0.9. We withdraw that sweep and rerun it at 0.9 with per-step logs ($N \in \{5\text{K}, 10\text{K}, 20\text{K}, 40\text{K}\}$, growing pools in both directions and uniform sampling, three seeds; Tables~\ref{tab:85}--\ref{tab:86}). At $N = 20\text{K}$ and $40\text{K}$, the only sizes at which every run crosses, the submitted conclusion holds: the delay of easy-first pools falls from 31$\times$ to 19$\times$ and that of hard-first pools from 47$\times$ to 36$\times$. Below that the budget decides: at $N = 10\text{K}$ uniform sampling crosses at 13,630 steps but only 1 of the 6 growing-pool runs crosses ($\geq$3.6$\times$ and $\geq$3.7$\times$, bounds set by the budget), and at $N = 5\text{K}$ no run reaches 0.9 within the budget, not even with uniform sampling.

\input{tables/app_T_datascale}

\clearpage

%% file: tables/app_T_datascale.tex
\begin{table}[p]
\centering
\scriptsize
\setlength{\tabcolsep}{3pt}
\caption{GCD data scale (3 seeds): growing-pool curricula at train-set size N, t* at val acc $\geq$ 0.9; ratios to uniform sampling at the same N. Replaces the submitted Appendix E (which used 0.7). (part 1 of 2)}
\label{tab:app_T_datascale_part1}\label{tab:85}
\begin{tabular}{@{}p{2.2cm}p{\dimexpr(\linewidth-2.4cm)/4-2\tabcolsep\relax}p{\dimexpr(\linewidth-2.4cm)/4-2\tabcolsep\relax}p{\dimexpr(\linewidth-2.4cm)/4-2\tabcolsep\relax}p{\dimexpr(\linewidth-2.4cm)/4-2\tabcolsep\relax}@{}}
\toprule
\raggedright train-set size N & \raggedright epoch (steps) & \raggedright uniform t* & \raggedright easy-first pool t* & \raggedright easy-first pool $\times$ uniform \tabularnewline
\midrule
\raggedright 5,000 & \raggedright 20 & \raggedright never (0/3) & \raggedright never (0/3) & \raggedright (1$\times$; ref. censored) \tabularnewline
\raggedright 10,000 & \raggedright 39 & \raggedright 13,630 (3/3) & \raggedright $\geq$49,495 (1/3) & \raggedright $\geq$3.63$\times$ \tabularnewline
\raggedright 20,000 & \raggedright 78 & \raggedright 583 (3/3) & \raggedright 18,232 (3/3) & \raggedright 31.3$\times$ [29.2, 33] \tabularnewline
\raggedright 40,000 & \raggedright 156 & \raggedright 425 (3/3) & \raggedright 7,892 (3/3) & \raggedright 18.6$\times$ [17.5, 19.7] \tabularnewline
\bottomrule
\end{tabular}
\end{table}

\begin{table}[p]
\centering
\scriptsize
\setlength{\tabcolsep}{3pt}
\caption{GCD data scale (3 seeds): growing-pool curricula at train-set size N, t* at val acc $\geq$ 0.9; ratios to uniform sampling at the same N. Replaces the submitted Appendix E (which used 0.7). (part 2 of 2)}
\label{tab:app_T_datascale_part2}\label{tab:86}
\begin{tabular}{@{}p{2.2cm}p{\dimexpr(\linewidth-2.4cm)/4-2\tabcolsep\relax}p{\dimexpr(\linewidth-2.4cm)/4-2\tabcolsep\relax}p{\dimexpr(\linewidth-2.4cm)/4-2\tabcolsep\relax}p{\dimexpr(\linewidth-2.4cm)/4-2\tabcolsep\relax}@{}}
\toprule
\raggedright train-set size N & \raggedright easy-first pool: pool at t* & \raggedright hard-first pool t* & \raggedright hard-first pool $\times$ uniform & \raggedright hard-first pool: pool at t* \tabularnewline
\midrule
\raggedright 5,000 & \raggedright --- & \raggedright never (0/3) & \raggedright (1$\times$; ref. censored) & \raggedright --- \tabularnewline
\raggedright 10,000 & \raggedright --- & \raggedright never (0/3) & \raggedright $\geq$3.67$\times$ & \raggedright --- \tabularnewline
\raggedright 20,000 & \raggedright 0.43 & \raggedright 27,425 (3/3) & \raggedright 47.1$\times$ [44, 50.1] & \raggedright 0.76 \tabularnewline
\raggedright 40,000 & \raggedright 0.43 & \raggedright 15,407 (3/3) & \raggedright 36.3$\times$ [34.4, 38.2] & \raggedright 0.57 \tabularnewline
\bottomrule
\end{tabular}
\par\smallskip\scriptsize t* = geometric mean over seeds of the first evaluation step with val acc $\geq$ threshold. (k/n) = seeds crossing / seeds with logs. 'never' = no seed crossed and every run finished its budget; $\geq$ = some seeds censored, so the value is a lower bound on the geometric mean. Ratios: geometric-mean ratio to the matched reference with a seed-bootstrap 95\% CI; $\geq$X$\times$ = lower bound because the cell has censored seeds. Chance accuracy (always giving the most common answer) is 0.60 on GCD, so t*(0.5) is trivially the first evaluation there; it is $\leq$ 0.02 on every other task.
\end{table}

%% file: sections/app_L.tex
\section{Split-Ratio Sweep}
\label{app:L}

We parametrize the anti-curriculum by a split ratio $s \in [0, 1]$: hard-first for the first fraction $s$ of training, then easy-first. On GCD (release group SR B) the relation is non-monotonic with a minimum at $s = 0.25$: mean $t^* = 5{,}250$, against 8,000 at $s = 0$ and 15,583 at $s = 1$. A brief hard phase followed by easy consolidation is fastest. On 2WikiMultiHopQA with pretrained GPT-2 (release group SR C) the relation is monotonic in $s$, and $s = 0$ is fastest by both transition time and terminal accuracy.

%% file: sections/app_M.tex
\section{Optimizer Baselines}
\label{app:M}

\textbf{SAM.} We compare with SAM \citep{foret2021sam} ($\rho = 0.05$, non-adaptive), implemented as a two-step wrapper around AdamW, on 2 tasks $\times$ 3 curricula $\times$ 3 seeds. SAM leaves the uniform-curriculum trajectory unchanged but suppresses the sharp hard-first transition: the largest single-interval jump falls 9.3$\times$ (0.391 to 0.042), while $t^*$ is unchanged or slightly later. SAM does not improve terminal accuracy. A sweep over $\rho \in \{0.01, 0.1, 0.2\}$ on mod-97 addition (9 runs) reaches terminal validation accuracy 1.000 but never restores the sharp transition; the largest jump stays $\leq 0.05$ at every $\rho$.

\textbf{GrokFast.} GrokFast \citep{lee2024grokfast} amplifies low-frequency gradient components. We ran it with default settings ($\alpha = 0.98$, $\lambda = 2.0$) on mod-97 addition and GCD across the three primary curricula (18 runs). On GCD it speeds up easy-first from 8,000 to 4,833 steps (1.7$\times$) and tightens the variance of the uniform curriculum, but hard-first stays at about 15,250 steps with or without it, so the ordering uniform $<$ easy-first $<$ hard-first is preserved. On mod-97 addition the effect is comparable: uniform and easy-first are within noise of the baseline, and hard-first is slightly faster on average. GrokFast shortens the smooth phase but does not move the ordering across curricula; the two interventions are composable.

%% file: sections/app_N.tex
\section{Spectral Forecaster: Details and Checks}
\label{app:N}

\textbf{Summary.} As a secondary result, a two-feature regression on weight singular values at the first checkpoint forecasts $\log t^*$ without validation signal from the run. We report it for the pretrained Group C only (fully nested leave-one-cell-out $R^2 = 0.81$, 18 runs). In the submitted version the Group A/B targets were $\log t^*$ at threshold 0.7 rather than 0.9, as was the transfer to mod-113 addition; we withdraw those rows rather than mix thresholds. Because curricula change the data seen from the first step, part of this signal may identify the curriculum rather than anticipate the transition, and we do not rely on it for any claim. \citet{notsawo2023predicting} predict \emph{whether} grokking occurs from early loss-landscape features; this diagnostic predicts \emph{when}, from weight singular values alone.

\textbf{Features and protocol.} The forecaster uses the first standard checkpoint (step 1,000 for Groups A/B, step 500 for Group C) and chooses 2 of 10 singular-value statistics: effective rank and its slope, Frobenius norm and its slope, the ratio of the top two singular values, and the largest singular value. Because choosing the best of 45 pairs with 18 runs inflates in-sample fit, we cross-validate at two levels. Leave-one-run-out gives in-sample / held-out $R^2$ of 0.922 / 0.890. We rely on the stricter fully nested leave-one-cell-out value, where the pair is chosen inside each fold and all seeds of a (task, curriculum) cell are held out together. Every run crossed its threshold, so no $t^*$ is censored or imputed.

\textbf{Pre-transition checkpoints.} In Group C the fastest curricula cross the threshold before the step-500 checkpoint. We therefore re-ran the 18 Group C configurations for 300 steps, saving spectral state (excluding embeddings) at steps 25, 50, 100, 150, 200 and 250, and repeated leave-one-run-out selection over pairs from four features. The signal is present from step 25 ($R^2 = 0.72$, against 0.89 at step 500), and the same pair (top-two ratio, largest singular value) wins at both. $R^2$ falls at steps 200--250 because by then the uniform curricula have reached the threshold, so their $\log t^*$ collapses to a boundary value and the target becomes bimodal; the ranking of runs is unchanged. A matched training-loss baseline reaches only $R^2 = 0.14$ (leave-one-run-out) and $-2.44$ (nested).

\begin{table}[t]
\centering
\caption{Spectral forecaster of $\log t^*$ in Group C (18 runs), $R^2$ under three evaluation protocols. ``Nested cell'' chooses the feature pair inside each fold and holds out all seeds of a (task, curriculum) cell together; it is the number we rely on. The label-only baseline predicts from curriculum identity and cannot predict a held-out curriculum.}
\label{tab:87}
\small
\begin{tabular}{llcccc}
\toprule
Regime & Modal feature pair & In-sample & Leave-one-run & Nested cell & Label only \\
\midrule
C (pretrained) & top-2 ratio, max SV & 0.92 & 0.89 & 0.81 & $-1.33$ \\
\bottomrule
\end{tabular}
\end{table}

%% file: sections/app_O.tex
\section{Heuristic Intuition for Support Restriction}
\label{app:O}

This appendix gives an informal argument for why a narrow support can delay the onset of a generalizing solution. It is an order-of-magnitude intuition, not a derivation, and no reported result depends on it.

\textbf{Setting.} Take inputs $x \in \{\pm 1\}^d$, a parity target $y(x) = \prod_{i \in S} x_i$ on a secret subset $S$ of size $k$, and a network $\hat{y} = \sigma(\beta\, v^\top W x)$ with a smooth logistic nonlinearity. Training runs under gradient flow on logistic loss with weight decay $\lambda$, under a time-varying data distribution $D_t$ with covariance $\Sigma_t = \mathbb{E}_{D_t}[x x^\top]$ and target-aligned covariance $\Sigma^*_t = \mathbb{E}_{D_t}[y(x)\, x x^\top]$ restricted to $S$. Define the alignment ratio $\kappa_t = \lambda_{\max}(\Sigma_t^{-1/2} \Sigma^*_t \Sigma_t^{-1/2})$.

\textbf{Argument.} Under $\dot{W} = -\nabla_W L(D_t) - \lambda W$, in the early small-margin regime the gradient linearizes to $\nabla_W L \approx -v\, \mathbb{E}_{D_t}[y(x) x^\top]$. Let $a(t)$ be the normalized alignment of $v^\top W(t)$ with the indicator of $S$. Informally, $\dot{a}(t) \leq \kappa_t - \lambda a(t)$, and Gr\"onwall's inequality gives $a(t) \leq \int_0^t e^{-\lambda(t-s)} \kappa_s\, ds$: alignment with the target cannot grow faster than an exponential average of $\kappa$. The time at which $a$ first reaches a small threshold $\epsilon$ is then, to leading order, at least $\epsilon$ divided by the time-averaged $\kappa_t$. A support restricted to one end of the difficulty range is poorly aligned with the target, keeps $\kappa_t$ small, and so delays onset for as long as the restriction lasts. Making this a rigorous lower bound on $t^*$ would need a two-sided control of the margin and of the nonlinearity; see \citet{barak2022hidden} for a rigorous treatment in a related setting.

%% file: sections/app_P.tex
\section{Multi-Hop QA Experiments with Pretrained Transformers}
\label{app:P}

\textbf{Summary.} On 2WikiMultiHopQA \citep{ho2020constructing}, uniform and easy-first schedules reach validation accuracy $\approx$0.85 at the first evaluation. Hard-first schedules instead sit near 0.33 and then jump to $\approx$0.84 within one 500-step window (steps 2,750--3,250 in all three seeds). Table~\ref{tab:88} summarizes what moves the jump. It lands in the same window at 125M, 355M and 1B parameters, across two model families. It depends on the difficulty signal: ordering by supporting-hop count alone reproduces it with zero across-seed variance, while ordering by GPT-2 perplexity or at random removes it. It needs pretraining: from-scratch models from 2 to 12 layers never leave chance. And it is specific to this dataset: HotpotQA \citep{yang2018hotpotqa} and GSM8K \citep{cobbe2021gsm8k} show no transition, and MuSiQue \citep{trivedi2022musique} shows the low-accuracy phase but recovers gradually. Breaking bridge-entity alignment between supporting paragraphs does not remove the jump, which leaves the explicit knowledge-graph evidence triples in the 2WikiMultiHopQA prompt as the most plausible dataset-specific trigger. Because hop count is integer-valued, a new hop stratum enters the growing pool at a fixed step, so the jump may coincide with a stratum becoming available; an exposure-controlled version of this experiment is the natural next step.

These experiments fine-tune pretrained language models on multi-hop question answering with growing-pool curricula. They are not exposure-controlled, and training loss is not near zero at the transition, so the jump is a curriculum-induced sharp validation transition rather than classical grokking. We report them as a map of where such a transition appears.

\begin{table}[t]
\centering
\caption{Hard-first curricula when fine-tuning pretrained models on multi-hop QA. Sharpness is the largest single-interval rise in validation accuracy (250-step evaluation).}
\label{tab:88}
\small
\begin{tabular}{llcc}
\toprule
Setting & Variation & Transition & Sharpness \\
\midrule
2WikiMultiHopQA & GPT-2 125M & steps 2,750--3,250 & 0.27 (median) \\
 & GPT-2 Medium 355M & steps 2,750--3,250 & 0.27--0.36 \\
 & Pythia-1B & same window & $\geq 0.28$ \\
 & hop-count order only & step 2,750, all seeds & step-like \\
 & perplexity-only or random order & none & -- \\
 & from scratch, 2--12 layers & none (acc.\ $\leq 0.06$) & $\leq 0.02$ \\
\midrule
HotpotQA (both settings) & GPT-2 125M & none & $\leq 0.06$ \\
MuSiQue (gold paragraphs) & GPT-2 125M & gradual recovery & -- \\
GSM8K & GPT-2 125M & none (acc.\ $\approx 6\%$) & -- \\
\bottomrule
\end{tabular}
\end{table}

\subsection{2WikiMultiHopQA: the sharp transition}
\label{app:P.1}

On 2WikiMultiHopQA \citep{ho2020constructing} with knowledge-graph evidence triples in the prompt (50,000 training examples, 80/20 split), uniform and easy-first schedules reach validation accuracy $\approx$0.85 at the first evaluation (step 250). Hard-first schedules instead hold validation accuracy near 0.33 (a floor reachable by reproducing training-answer statistics), then jump to $\approx$0.84 inside a 500-step window (steps 2,750--3,250; $t^* \in \{2{,}750, 3{,}000, 3{,}250\}$ across three seeds). The anti-curriculum at $s = 0.5$ transitions earlier, at 1,750 in all three seeds. Hard-first pays a terminal-accuracy cost of about 0.03--0.06 relative to easy-first.

\subsection{Pretraining versus depth}
\label{app:P.2}

Trained from scratch with the same tokenizer, width ($d_{\text{model}} = 768$, 12 heads), data and schedule (learning rate $3 \times 10^{-4}$, Xavier initialization) at depths of 2, 4 and 6 layers, no curriculum produces the transition: terminal validation accuracy stays below 0.06 and the largest single-interval jump is $\leq 0.02$ in all 9 configurations. A 12-layer from-scratch control, the same depth as the pretrained model, also fails. The pretrained 12-layer model produces the transition under hard-first with sharpness 0.266, four times the uniform curriculum's 0.066. Within our budget the missing ingredient is pretraining rather than depth. The from-scratch runs sit at the chance floor, so an optimization failure cannot be fully excluded.

\subsection{Replication across model size}
\label{app:P.3}

We replicated the three primary curricula with GPT-2 Medium (355M parameters, 24 layers, $d_{\text{model}} = 1024$) with identical data and hyperparameters, three seeds each (9 runs, 40,100 steps, about 70 GPU-hours). All three hard-first seeds show the floor phase and then a sharp transition at $t^* = 2{,}750$, 3,000 and 3,250, inside the same 500-step window as at 125M, with sharpness 0.27, 0.36 and 0.34 and terminal accuracy $0.91 \pm 0.03$. Uniform and easy-first reach $\geq 0.92$ at the first evaluation. The hard-first transition also lands in the same window with Pythia-1B \citep{biderman2023pythia}.

\textbf{Fine-grained replication.} To test the window at finer resolution, we re-trained hard-first at all three sizes (GPT-2 125M, GPT-2 Medium 355M, Pythia-1B), three seeds each, evaluating every 50 steps to step 8,000, with the curriculum schedule matched to the original 50-epoch growth law (torch 2.5.1, transformers 4.57.6; 9 runs, about 45 GPU-hours). All 9 runs cross 0.7 inside a single 450-step window: 125M at 5,600, 5,700 and 5,850; 355M at 5,400, 5,500 and 5,600; 1B at 5,450, 5,550 and 5,750. Sharpness stays $\geq 0.28$ at every size. Under this newer software stack the window sits about 2,500 steps later than in the original runs. Absolute timing is therefore implementation-dependent; what replicates is the narrow window shared across an 8$\times$ range of parameters and two model families within a fixed stack.

\subsection{Which difficulty signal matters}
\label{app:P.4}

The Group C curriculum combines supporting-hop count with GPT-2 log-perplexity. We ran hard-first under three alternative signals, three seeds each. \emph{Hops only} reproduces the floor-then-jump: $t^* = 2{,}750$ in all three seeds, a floor near 0.29 at steps 2,250--2,750, and terminal accuracy $0.819 \pm 0.004$. \emph{Perplexity only} and \emph{random difficulty} both cross 0.7 at the first evaluation and never show a floor (terminal $0.831 \pm 0.038$ and $0.847 \pm 0.025$). For reference, the combined metric gives mean $t^* = 3{,}083$ and terminal $0.840 \pm 0.004$. The pacing schedule is identical across these rows, so the transition depends on ordering by hop count, not on hard-first pacing as such. Because hop count is integer-valued, a new hop stratum enters the growing pool at a fixed step, which is consistent with the zero across-seed variance in $t^*$.

\subsection{Chain-alignment ablation}
\label{app:P.5}

One hypothesis for 2WikiMultiHopQA's distinctive transition is lexical alignment of the bridge entity across its two supporting paragraphs. For each training example with a bridge entity (present in about 99.8\% of rows), we replaced its mentions in the second supporting paragraph with a deterministic token-distinct paraphrase, leaving the first paragraph and the evidence triples unchanged, in 30\%, 50\% or 70\% of training examples (validation left clean), and trained hard-first with three seeds per fraction. All 9 runs reproduce the floor near 0.29 through step 5,000 and then a sharp jump (mean $\geq 0.25$ within one 250-step interval). Because terminal accuracy in these variants (0.714--0.765) sits close to the 0.7 threshold used elsewhere, we time the jump here at validation accuracy 0.5 ($t^* \approx 5{,}450$); this is the only place a different threshold is used, and it serves only to locate the jump. Terminal accuracy is $0.765 \pm 0.017$, $0.714 \pm 0.009$ and $0.741 \pm 0.012$ at 30\%, 50\% and 70\% broken. Breaking bridge alignment lowers terminal accuracy but does not remove the transition, so paragraph-level bridge alignment is not the trigger. The evidence triples, which we left untouched, remain the most plausible candidate.

\subsection{HotpotQA}
\label{app:P.6}

With the identical pipeline on HotpotQA \citep{yang2018hotpotqa} in the distractor setting (three curricula, two seeds), all six runs plateau at exact match 0.29--0.31 (hard-first $0.300 \pm 0.004$, uniform $0.306 \pm 0.000$, easy-first $0.296 \pm 0.004$), with no sharp transition over about 59,400 steps, while training loss falls to 0.2--0.6. In the gold-paragraph setting (supporting paragraphs only; three curricula, three seeds), all 9 runs reach 0.67--0.70, about 2.3$\times$ higher, and terminal accuracy does not differ across curricula. None shows the 2WikiMultiHopQA transition: the largest single-interval jump is $\leq 0.06$ in every run, against 0.27 for the median 2WikiMultiHopQA hard-first run. Removing distractors lifts HotpotQA off the floor but does not produce the transition.

\subsection{MuSiQue}
\label{app:P.7}

MuSiQue \citep{trivedi2022musique} composes single-hop questions so that every answer requires chaining all supporting facts. We used the gold-paragraph split (19,938 train, 2,417 validation) with three curricula and three seeds. Terminal accuracy is $0.450 \pm 0.021$ (hard-first), $0.452 \pm 0.032$ (uniform) and $0.463 \pm 0.021$ (easy-first). Hard-first shows a floor phase: training loss falls below 0.01 by about step 2,500 while validation accuracy drops to $0.329 \pm 0.006$, close to the 2WikiMultiHopQA floor. Recovery is gradual, over about 20,000 steps, with no step-like jump. So the floor phase under hard-first appears on MuSiQue too, but the sharp transition does not.

\textbf{Two-hop filtering.} To test whether MuSiQue's mix of 2-, 3- and 4-hop questions prevents a sharp jump, we filtered to 2-hop questions only (14,376 train, 1,252 validation) and ran three curricula with three seeds (about 19,450 steps each). All three curricula converge to the same terminal accuracy (0.43--0.46), no run shows a floor, and no single-interval jump exceeds 0.08. Removing hop heterogeneity removes the curriculum effect rather than sharpening it, which again points to properties of 2WikiMultiHopQA beyond hop count, such as its explicit evidence triples, its uniform two-hop bridge structure, or its answer distribution.

\subsection{GSM8K}
\label{app:P.8}

On GSM8K \citep{cobbe2021gsm8k}, with difficulty given by the number of arithmetic steps in the reference solution (1--9, median 3), three curricula and three seeds on the 7,473-example training set give test exact match of $6.3 \pm 1.8\%$ (uniform), $5.8 \pm 1.6\%$ (hard-first) and $5.3 \pm 2.6\%$ (easy-first), statistically indistinguishable. The task is out of reach for GPT-2 125M at this data scale, so there is no transition to schedule. A fair test needs a larger model or a math task within reach of this one.

\subsection{Seed expansion}
\label{app:P.9}

We expanded the primary 2WikiMultiHopQA curricula from three to five seeds. The terminal-accuracy ordering (uniform $\approx$ hard-first $<$ easy-first) holds across all five. By Welch's $t$-test, hard-first is lower than easy-first ($p = 6.8 \times 10^{-4}$) and indistinguishable from uniform ($p = 0.48$). Hard-first solutions are highly reproducible in terminal accuracy (standard deviation 0.007), while easy-first varies slightly more (0.016) but is consistently higher.

%% file: sections/app_Q.tex
\section{Formal Definitions, Propositions and Timescales}
\label{app:Q}

This appendix expands Box~\ref{box:1}. All statistics are functions of the sampler's index stream and of the difficulty partition; none uses a model. Where we cite run outcomes, they come from the logs of the submitted runs (three seeds, evaluation every 250 steps), except in Table~\ref{tab:90} and in the paragraph ``What the new runs say''.

\subsection{Definitions}
\label{app:Q.1}

\textbf{Setting.} $\mathcal{X}$ is the set of all task inputs, $S \subseteq \mathcal{X}$ the training set, $|S| = N$, and $\alpha = N/|\mathcal{X}|$ the training-data fraction ($\alpha = 0.5$ for the Group-A tasks; in Group B the training set is a small sample of a much larger input space, so we use the scale-free $\phi$ rather than $\alpha\phi$). The difficulty $d : S \to \mathbb{R}$ takes values $\delta_1 < \cdots < \delta_M$ on level sets $S_1, \dots, S_M$ with sizes $n_\ell = |S_\ell|$ and reference distribution $\bar{q} = (n_\ell/N)_\ell$. For statistics we coarsen the levels into 10 quantile bins with ties kept together, via a map $\pi : \{1, \dots, M\} \to \{1, \dots, 10\}$ (Remark~\ref{rem:2} explains why).

\begin{definition}[Schedule]\label{def:1}
A schedule is a (possibly random) slot stream $\sigma : \{1, \dots, TB\} \to \{1, \dots, N\}$. Batch $t$ is $\beta_t = (\sigma((t-1)B+1), \dots, \sigma(tB))$ and its count vector is $c_i(t) = |\{u \in ((t-1)B, tB] : \sigma(u) = i\}|$, so $\sum_i c_i(t) = B$. All statistics below are defined pathwise, for one realization of $\sigma$; for a random sampler we also use their expectation under the sampler's law.
\end{definition}

\begin{definition}[Exposure]\label{def:2}
$n_i(t) = \sum_{s=1}^{t} c_i(s)$ for $t \in \{0, \dots, T\}$. The total exposure is $n(T)$, the mean exposure is $\bar{n}(t) = tB/N$, and the prefix-exposure imbalance is $\varepsilon(t) = \max_i |n_i(t) - \bar{n}(t)|/\bar{n}(t)$. Schedules $\sigma, \sigma'$ are exposure-matched on $G \subseteq \{1, \dots, T\}$ if $n^{\sigma}_i(t) = n^{\sigma'}_i(t)$ for all $i$ and all $t \in G$. (Exposure can equally be indexed by slots instead of steps, which is the natural clock when $N/B$ is not an integer; epoch boundaries are then the slots $u \in N\mathbb{N}$.)
\end{definition}

\begin{remark}[Order is defined relative to a resolution]\label{rem:1}
The exposure trajectory $t \mapsto n(t)$ determines every count vector $c(t) = n(t) - n(t-1)$, hence every batch up to the arrangement of examples inside it, which a mean-reduced minibatch loss ignores. At full resolution, exposure and order are therefore the same object, and ``holding exposure fixed while varying order'' is meaningful only with respect to a coarser grid $G$: $G = \{T\}$ (global sort vs.\ shuffle), $G$ = epoch boundaries (epoch sort), $G$ = block boundaries (block sort).
\end{remark}

\begin{definition}[Order at resolution $G$]\label{def:3}
Let $G = \{g_1 < g_2 < \cdots\}$ and $g_0 = 0$. Exposure on $G$ fixes the cell multisets $\mathcal{M}_j = \{\!\{\sigma(u) : u \in (g_{j-1}B, g_jB]\}\!\}$. The order of $\sigma$ at resolution $G$ is the sequence of arrangements of the $\mathcal{M}_j$ inside their cells. Its scalar summary is the within-cell rank correlation $\varrho_j$ between the slot position $u$ and the difficulty $d(z_{\sigma(u)})$: a sort gives $\varrho_j = \pm 1$ up to ties, and a shuffle gives $\mathbb{E}\varrho_j = 0$.
\end{definition}

\begin{definition}[Windowed support]\label{def:4}
For a window length $W$ (boxcar) or a timescale $\tau > 1$ (exponential kernel, $\gamma = 1 - 1/\tau$),
\[
p^W_t(i) = \frac{n_i(t) - n_i(t-W)}{B\,\min(W, t)}, \qquad p^{(\tau)}_t(i) = \frac{\sum_{s \leq t} \gamma^{t-s} c_i(s)}{B \sum_{s \leq t} \gamma^{t-s}},
\]
with $n_i(s) = 0$ for $s \leq 0$. The support set is $\operatorname{supp} p_t$, and the difficulty marginal is $q_{t,\ell} = \sum_{i \in S_\ell} p_t(i)$.
\end{definition}

\begin{definition}[Confinement statistics]\label{def:5}
For either window type,
\begin{align*}
\text{support bias}\quad & \Gamma(t) = \operatorname{TV}\big(\pi_\# q_t, \pi_\# \bar{q}\big) = \tfrac{1}{2} \textstyle\sum_j \big|(\pi_\# q_t)_j - (\pi_\# \bar{q})_j\big|; \\
\text{relative effective support}\quad & \phi(t) = N_{\mathrm{eff}}(t)/N, \qquad N_{\mathrm{eff}}(t) = \exp H(p_t); \\
\text{effective training fraction}\quad & \alpha_{\mathrm{eff}}(t) = \alpha\, \phi(t); \\
\text{coverage}\quad & \operatorname{cov}^W(t) = |\operatorname{supp} p^W_t|/N; \\
\text{recurrence time}\quad & t_{\mathrm{rec}}(t) = \min\{w \geq 1 :\ S_\ell \cap \{\beta_{t-w+1}, \dots, \beta_t\} \neq \emptyset \text{ for every level } \ell\},
\end{align*}
where $H(p) = -\sum_i p_i \log p_i$ and $\{\beta_{t-w+1}, \dots, \beta_t\}$ denotes the examples in those batches. $\Gamma \in [0, 1)$ measures bias, how unrepresentative the recent difficulty mix is; $\phi \in (0, 1]$ and $\operatorname{cov}$ measure size. Coverage is compared with its value under shuffling, $\min(1, WB/N)$ for epoch shuffling and $1 - (1 - 1/N)^{WB}$ for i.i.d.\ sampling. Table~\ref{tab:5} reports $t_{\mathrm{rec}}$. $\mathrm{KL}(\pi_\# q_t \,\|\, \pi_\# \bar{q})$ is a bounded alternative to $\Gamma$; the reverse KL is infinite whenever a bin is absent and is not used.
\end{definition}

\begin{definition}[Duration, dwell, repetition]\label{def:6}
For a threshold $\theta$, the confinement duration is $T_\theta = |\{t \leq T : \Gamma(t) > \theta\}|$, and its running version is $T_\theta(t) = |\{s \leq t : \Gamma(s) > \theta\}|$. Because $\Gamma \in [0, 1)$, $\int_0^1 \mathbb{1}[\Gamma(t) > \theta]\, d\theta = \Gamma(t)$, so $\sum_{t \leq T} \Gamma(t) = \int_0^1 T_\theta\, d\theta$: the mean bias of a run is its confinement duration averaged over thresholds, as a fraction of $T$ (with $t$ ranging over the steps at which $\Gamma$ is evaluated). For a schedule that visits subsets $A \subseteq S$ in contiguous stretches, the dwell $D_A$ is the length in steps of a maximal stretch whose batches lie in $A$, and the repetition count is $r_A = D_A B/|A|$, the mean number of times each example of $A$ is seen per visit.
\end{definition}

\begin{definition}[Transition time and censoring]\label{def:7}
On an evaluation grid $\{\Delta_{\mathrm{ev}}, 2\Delta_{\mathrm{ev}}, \dots\}$, $t^*$ is the first grid point with $\mathrm{acc}_{\mathrm{val}} \geq 0.9$. A run is observed as $(\min(t^*, T), \mathbb{1}[t^* \leq T])$: ``never'' means right-censored at $T$, and a crossing is interval-censored in $(t^* - \Delta_{\mathrm{ev}}, t^*]$. A finite run cannot distinguish a late transition from an absent one, so we use survival methods and report the censoring point in units of the shuffled $t^*$, of epochs and of $\tau_{\mathrm{wd}}$.
\end{definition}

\begin{remark}[Finite-size floor of $\Gamma$; why deciles]\label{rem:2}
If $p_t$ is uniform on a uniformly random subset of $n_A$ examples, the normal approximation to the binomial gives $\mathbb{E}\,\Gamma \approx \frac{1}{2} \sum_j \sqrt{2\bar{q}_j(1 - \bar{q}_j)/(\pi n_A)}$. On mod-97 with all 97 difficulty levels and $n_A = 470$ ($m = 0.1$) this floor is about 0.17 (0.16 by simulation); on deciles it is about 0.055 (0.052 by simulation), whereas a contiguous difficulty slice of the same size has $\Gamma = 0.81$--$0.86$. Coarsening to deciles keeps size and bias separable.
\end{remark}

\begin{remark}[The schedules in these terms]\label{rem:3}
\emph{Growing pool}: batches are i.i.d.\ uniform with replacement from $A_t = \{i : d_i \leq Q_d(q_t)\}$ (easy-first; mirrored for hard-first), $q_t = 0.1 + 0.9\, t/T$, where $Q_d$ is the empirical quantile and every example tied at the threshold is included. With discrete difficulty $A_t$ is piecewise constant, so a growing pool is a staged schedule (Table~\ref{tab:89}). \emph{Global sort}: $\sigma$ is the multiset in which every example appears $\lceil TB/N \rceil$ times, sorted by $d$ with random tie-breaks and truncated to $TB$ slots; level $\ell$ occupies one contiguous stretch (21 to 2,254 steps on mod-97, median 978, mean 1,031). \emph{Epoch sort}: one fixed sorted permutation of $S$, with ties broken once, repeated every epoch; the shuffled arm draws a fresh permutation per epoch. Figure~\ref{fig:1} is drawn from these streams. \emph{Pool at the transition}: counting tied examples, the growing pool held 57\% (hard-first) and 43\% (easy-first) of $S$ at the geometric-mean $t^*$ on GCD, and 76\% and 90\% on mod-97 addition (Appendix~\ref{app:C}); the submitted text used the nominal $0.1 + 0.9\, t/T$, which ignores ties.
\end{remark}

\begin{table}[h]
\centering
\caption{Growing pools on the actual difficulty levels: number of levels, fraction of the training set in the pool at the first step, and number of distinct pools over the run. Ties at the quantile threshold enter the pool, so pools start above the nominal 10\% on tasks with few levels. (Mod-97 multiplication uses the same difficulty as addition.)}
\label{tab:89}
\small
\begin{tabular}{lccccc}
\toprule
Task & Levels & Start, easy-first & Start, hard-first & Pools, easy-first & Pools, hard-first \\
\midrule
mod-97 addition & 97 & 10.3\% & 10.3\% & 67 & 92 \\
$S_5$ composition & 5 & 25.5\% & 36.3\% & 3 & 5 \\
4-digit addition & 5 & 31.6\% & 34.4\% & 4 & 4 \\
sort-8 & 27 & 14.5\% & 13.1\% & 19 & 19 \\
GCD & 13 & 10.7\% & 19.7\% & 11 & 8 \\
\bottomrule
\end{tabular}
\end{table}

\subsection{Three propositions}
\label{app:Q.2}

Let $\ell_i(\theta)$ be the loss on example $i$, $L_p(\theta) = \sum_i p(i) \ell_i(\theta)$ the $p$-weighted empirical risk, and $g_s(\theta) = \frac{1}{B} \sum_i c_i(s) \nabla \ell_i(\theta)$ the minibatch gradient of step $s$.

\begin{proposition}[Window identity; order enters at second order]\label{prop:1}
(a) For every $\theta$ and every window $(t-W, t]$ with $t \geq W$: $\sum_{s=t-W+1}^{t} g_s(\theta) = W\, \nabla L_{p^W_t}(\theta)$.\\
(b) If every $\nabla \ell_i$ is $L$-Lipschitz and the iterates satisfy $\|\theta_s - \theta_{s-1}\| \leq \eta\Delta$, then
\[
\Big\| \sum_{s=t-W+1}^{t} g_s(\theta_{s-1}) - W\, \nabla L_{p^W_t}(\theta_{t-W}) \Big\| \leq L\, \eta\, \Delta\, \frac{W(W-1)}{2}.
\]
(c) Hence two schedules that are exposure-matched at $t - W$ and at $t$, and are at the same $\theta_{t-W}$, receive window-summed gradients that differ by at most $L\eta\Delta W(W-1)$. Under plain SGD with $\Delta = \sup \|g\|$, their parameters at step $t$ differ by at most $L\eta^2\Delta W(W-1)$.
\end{proposition}

\begin{proof}
(a) $\sum_s g_s(\theta) = \frac{1}{B} \sum_i \big(\sum_s c_i(s)\big) \nabla \ell_i(\theta) = \frac{1}{B} \sum_i [n_i(t) - n_i(t-W)] \nabla \ell_i(\theta) = W \sum_i p^W_t(i) \nabla \ell_i(\theta)$. (b) $g_s$ is a convex combination of $L$-Lipschitz maps, so $\|g_s(\theta_{s-1}) - g_s(\theta_{t-W})\| \leq L \|\theta_{s-1} - \theta_{t-W}\| \leq L\eta\Delta\, (s - 1 - t + W)$; summing over the $W$ steps gives $L\eta\Delta \sum_{j=0}^{W-1} j$, and (a) at $\theta = \theta_{t-W}$ finishes the proof. (c) Exposure matching at $t - W$ and $t$ gives both schedules the same $p^W_t$; apply the triangle inequality to (b) for both. For SGD the parameters at $t$ are $\theta_{t-W} - \eta \sum_s g_s(\theta_{s-1})$, so multiply by $\eta$.
\end{proof}

\emph{Reading.} Over a window short compared with $1/(L\eta\Delta)$, the gradient signal depends on the schedule only through the windowed support $p^W_t$; within-window order adds a correction of order $L\eta\Delta W^2$. For the epoch-sort control the dimensionless factor $\eta E$ is about 0.009 on mod-97 and 0.047 in Group B, the group in which the residual epoch-sort delays of Table~\ref{tab:2} appear. \emph{Limits.} $L$ and $\Delta$ are not known for our networks, so this is a scaling statement, not a numerical guarantee. It bounds no whole-trajectory difference, since errors can compound across windows. For Adam it bounds the gradient signal, which carries over to the update only while the preconditioner is roughly constant over the window, that is for $W \lesssim \tau_v$. In Group B an epoch ($E = 156$) is longer than $\tau_v = 50$, so an epoch-sorted stream is confined at the $\tau_v$ scale; in Group A ($E \approx 9$--14) it is not.

\begin{proposition}[Stage equivalence]\label{prop:2}
Let $Z_t = (\theta_t, m_t, v_t, t)$ be the full AdamW state. Suppose that on steps $(t_0, t_1]$ each batch is drawn i.i.d.\ uniformly with replacement from a fixed $A \subseteq S$, independently of the past. Then, conditional on $Z_{t_0}$, the law of $(Z_t)_{t_0 < t \leq t_1}$ equals the law obtained by training with the uniform sampler on the training set $A$ from state $Z_{t_0}$.
\end{proposition}

\begin{proof}
With dropout off and deterministic gradient clipping, as in our runs, $(Z_t)$ is a Markov chain whose transition kernel depends on the sampler only through the conditional law of the next batch given the past. Under both samplers that law is $\mathrm{Unif}(A)^{\otimes B}$, independent of the past. Equal initial states and equal kernels give equal laws of the path.
\end{proof}

\emph{What it gives and what it does not.} Every property of training on $A$ from state $Z_{t_0}$, including whether validation accuracy crosses 0.9 within $t_1 - t_0$ steps, carries over exactly to the stage. A growing pool on a task with discrete difficulty is a concatenation of such stages (Remark~\ref{rem:3}), so it is a sequence of stages on nested pools $A_1 \subset A_2 \subset \cdots$, each started from the state the previous one left, at effective training fractions $\alpha|A_k|/N$. This is the limited sense in which ``a curriculum lowers the effective training fraction for as long as it confines the support'' holds exactly. The proposition does not say that a stage behaves like a fresh run on $A$, since the entry state carries the history, nor that a difficulty slice behaves like a random subset of the same size. A slice can underdetermine the target: on mod-97 addition every easy-first pool with $\max(a, b) \leq 48$, which covers roughly the first 17\% of training, contains no pair with $a + b \geq 97$ and is therefore equally consistent with integer addition. Whether difficulty slices are worse than random subsets of equal size is hypothesis H$_{\mathrm{bias}}$ below, tested in \S\ref{sec:5.4}.

\begin{proposition}[Weight-decay memory]\label{prop:3}
For PyTorch AdamW with constant learning rate $\eta$ and decoupled weight decay $\lambda$, as in all our runs, $\theta_r = (1 - \eta\lambda)\theta_{r-1} - \eta u_r$ with $u_r = \hat{m}_r/(\sqrt{\hat{v}_r} + \epsilon)$ computed from the clipped gradient. Hence, exactly, for $s < t$,
\[
\theta_t = (1 - \eta\lambda)^{t-s} \theta_s - \eta \sum_{r=s+1}^{t} (1 - \eta\lambda)^{t-r} u_r, \qquad (1 - \eta\lambda)^W \leq e^{-W/\tau_{\mathrm{wd}}}, \quad \tau_{\mathrm{wd}} = \tfrac{1}{\eta\lambda}.
\]
(a) For any linear functional $\psi$ with $\psi(u_r) = 0$ for $r \in (s, t]$: $\psi(\theta_t) = (1 - \eta\lambda)^{t-s} \psi(\theta_s)$.\\
(b) If a coordinate receives zero gradient on $(s, t]$ and $s$ is past Adam's bias-correction transient, then $|u_{s+k}| \leq (1 + o(1))\, (\beta_1/\sqrt{\beta_2})^k\, |m_s|/\sqrt{v_s}$, so $|\theta_t| \leq e^{-(t-s)/\tau_{\mathrm{wd}}} |\theta_s| + \eta\, (1 + o(1))\, \frac{|m_s|/\sqrt{v_s}}{1 - \beta_1/\sqrt{\beta_2}}$, where $1/(1 - \beta_1/\sqrt{\beta_2}) \approx 11$ for $(\beta_1, \beta_2) = (0.9, 0.98)$.
\end{proposition}

\begin{proof}
The identity follows by induction from the one-step update, and $1 - x \leq e^{-x}$ gives the bound. (a) Apply $\psi$. (b) With zero gradient, $m_{s+k} = \beta_1^k m_s$ and $v_{s+k} = \beta_2^k v_s$; past the transient the bias corrections are $1 + o(1)$, and $\epsilon$ only shrinks $|u|$. Insert this into the identity and sum the geometric series.
\end{proof}

\emph{Concrete case.} Our models have an untied input embedding, so the embedding row of a token that occurs in no input of a window receives exactly zero gradient there. Under a global sort on mod-97 the stream at level $k$ contains only pairs with $\max(a, b) = k$, so the input tokens $k + 1, \dots, 96$ are absent. In the hard$\to$easy direction each such token's learned embedding therefore decays as $e^{-\Delta t/\tau_{\mathrm{wd}}}$, plus an $O(\eta)$ momentum tail, from the moment its last level ends: with $\tau_{\mathrm{wd}} = 1{,}000$ steps, 5,000 steps later (a few levels, at a median dwell of 978 steps per level) it keeps about $e^{-5} \approx 0.7\%$ of its norm. In Group B ($\tau_{\mathrm{wd}} = 33{,}333$) the same 5,000 steps multiply an unsupported direction by $e^{-0.15} \approx 0.86$, and the whole 50K-step budget by $e^{-1.5} \approx 0.22$. This is an exact consequence of the optimizer, not evidence for the support account; whether such erasure matters for the transition is what \S\ref{sec:5.8} tests.

\subsection{Which timescale}
\label{app:Q.3}

\begin{table}[h]
\centering
\caption{Timescales in steps. $E = N/B$ epoch length; $\tau_m = 1/(1 - \beta_1)$ and $\tau_v = 1/(1 - \beta_2)$ Adam's first- and second-moment memories; $\tau_{\mathrm{wd}} = 1/(\eta\lambda)$ weight-decay memory; $T$ budget; shuffled $t^*$ from Table~\ref{tab:1} (geometric mean of five seeds).}
\label{tab:90}
\small
\begin{tabular}{lrrrrrr}
\toprule
 & $E$ & $\tau_m$ & $\tau_v$ & $\tau_{\mathrm{wd}}$ & $T$ & shuffled $t^*$ \\
\midrule
mod-97 add.\ / mult.\ (A) & 9.2 & 10 & 50 & 1,000 & 100,000 & 1,123 / 1,088 \\
$S_5$ (A) & 14.1 & 10 & 50 & 1,000 & 100,000 & 5,108 \\
4-digit add.\ (B) & 156 & 10 & 50 & 33,333 & 50,000 & 568 \\
sort-8 (B) & 156 & 10 & 50 & 33,333 & 50,000 & 570 \\
GCD (B) & 156 & 10 & 50 & 33,333 & 50,000 & 434 \\
\bottomrule
\end{tabular}
\end{table}

In Group A, $E < \tau_v \ll \tau_{\mathrm{wd}} \ll T$; in Group B, $\tau_v < E \ll \tau_{\mathrm{wd}} < T$. Three physically distinct candidates for the window over which support acts:
\begin{itemize}[leftmargin=3pc,topsep=4pt plus 1pt minus 2pt,partopsep=1pt plus 0.5pt minus 0.5pt,itemsep=2pt plus 1pt minus 0.5pt,parsep=2pt plus 1pt minus 0.5pt]
\item[\textbf{H}$_{\mathrm{wd}}$] $\tau_{\mathrm{wd}}$: the horizon of the weights' exact memory (Proposition~\ref{prop:3}); support older than a few $\tau_{\mathrm{wd}}$ is erased unless the gradient keeps refreshing it. The heuristic of Appendix~\ref{app:O} uses the same kernel, $e^{-\lambda(t-s)}$ in gradient-flow time.
\item[\textbf{H}$_{v}$] $\tau_v$: Adam rescales each coordinate to the gradient statistics of the last $\approx 50$ steps, so a stretch of narrow support longer than $\tau_v$ is optimized as if it were the whole objective.
\item[\textbf{H}$_{\eta}$] a displacement timescale proportional to $1/\eta$ (Adam moves each coordinate by at most about $\eta$ per step), over which the gradient from the current support overwrites what other examples needed.
\end{itemize}

\textbf{What the submitted runs say.} Group-A results bound the operative window between $E \approx 9$ steps (the epoch sort is harmless) and the per-level dwell of about 1,000 steps (median 978; the global sort blocks the transition); all three candidates fit. Group-B logs point to a window much shorter than $\tau_{\mathrm{wd}}$. (i) On GCD easy$\to$hard, all three global-sort seeds cross 0.9 at step 12,250, about 190 steps after the first level-5 example enters the stream (step 12,059). (ii) After crossing, the sorted streams \emph{lose} accuracy when the recent support becomes narrow late in the run. Five of six global-sort sort-8 runs peak at $\geq 0.9999$ and end at 0.34--0.52, most of the drop in the last 250--500 steps, while the stream holds only the rarest levels. All three GCD hard$\to$easy runs peak at 0.94 and fall below 0.3 within one 250-step evaluation interval after the last level begins (step 49,629); that level is exactly the set on which $\gcd(a, b) = \min(a, b)$. By the end of the run exposure is exactly equal across arms (320 copies of every example), and the shuffled arm ends at 0.98--1.00. This collapse is consistent with generalization tracking the recent support rather than cumulative exposure. It does not separate support from gradient autocorrelation, which are both extreme there, and its speed, one evaluation interval or about $5\tau_v$, suggests that $\tau_{\mathrm{wd}} = 33{,}333$ is not the only operative window in Group B. We therefore report $\Gamma$ and $\phi$ as a family in $\tau$ and let the experiments decide.

\textbf{Support bias along the block-length sweep.} Table~\ref{tab:91} gives the mean of $\Gamma$ on deciles over the run for block sorts on mod-97 addition, computed from the exact index streams of the seed-42 runs. H$_v$ puts the onset of delay near $KE \approx 150$--600 steps at every $\lambda$; H$_{\mathrm{wd}}$ puts it near $KE \approx 1$--$3 \times 10^3$ steps at $\lambda = 1$, about $3\times$ earlier at $\lambda = 3$ and $3\times$ later at $\lambda = 0.3$. The two are separated by about an order of magnitude in block length, so the sweep at the default $\lambda$ already discriminates them if the onset is reasonably sharp.

\begin{table}[h]
\centering
\caption{Mean support bias $\Gamma$ (deciles) over the run for the easy$\to$hard block sorts on mod-97 addition (index streams of the seed-42 runs), at the Adam timescale, over one epoch, and at the weight-decay timescale for three weight decays ($\eta = 10^{-3}$); -- : $K$ not run at that weight decay.}
\label{tab:91}
\small
\begin{tabular}{lcccccccc}
\toprule
$K$ (epochs per sorted block) & 1 & 4 & 16 & 64 & 256 & 1,024 & 4,096 & whole run \\
block length $KE$ (steps) & 9 & 37 & 147 & 588 & 2,352 & 9,408 & 37,632 & $10^5$ \\
\midrule
$\Gamma^{(\tau_v=50)}$ & 0.02 & 0.08 & 0.30 & 0.66 & 0.83 & 0.88 & 0.89 & 0.90 \\
$\Gamma^{(E)}$, one epoch ($E = 9.2$) & 0.12 & 0.40 & 0.72 & 0.85 & 0.89 & 0.90 & 0.90 & 0.90 \\
$\Gamma^{(\tau_{\mathrm{wd}})}$, $\lambda = 3$ ($\tau_{\mathrm{wd}} = 333$) & 0.00 & -- & 0.05 & 0.19 & 0.54 & 0.78 & -- & -- \\
$\Gamma^{(\tau_{\mathrm{wd}})}$, $\lambda = 1$ ($\tau_{\mathrm{wd}} = 1{,}000$) & 0.00 & 0.00 & 0.02 & 0.07 & 0.25 & 0.61 & 0.81 & 0.87 \\
$\Gamma^{(\tau_{\mathrm{wd}})}$, $\lambda = 0.3$ ($\tau_{\mathrm{wd}} = 3{,}333$) & 0.00 & -- & 0.01 & 0.02 & 0.09 & 0.31 & -- & -- \\
\bottomrule
\end{tabular}
\end{table}

\textbf{Discriminating prediction.} Let $K_c$ be the critical block length at which within-block sorting starts to delay the transition, measured as $t^*(K)/t^*_{\mathrm{shuffled}}$ at the same optimizer setting (weight decay also moves the shuffled $t^*$). Under H$_{\mathrm{wd}}$, $K_cE \propto 1/(\eta\lambda)$: tripling $\lambda$ at fixed $\eta$ divides it by three, changing $\beta_2$ does nothing, and changing $\eta$ at fixed $\eta\lambda$ does nothing. Under H$_v$, $K_cE \propto 1/(1 - \beta_2)$, independent of $\lambda$. Under H$_\eta$, $K_cE \propto 1/\eta$ at fixed $\eta\lambda$. If H$_{\mathrm{wd}}$ holds, the delay curves for different $\lambda$ collapse onto one curve in $KE/\tau_{\mathrm{wd}}$, and the statistic that predicts $t^*$ across schedules and optimizer settings is $\Gamma^{(\tau_{\mathrm{wd}})}$ (\S\ref{sec:5.7}).

\textbf{What the new runs say.} On mod-97 addition the onset is $K = 3$ (28 steps; 22.3 steps on the finer chunk grid), below the window of H$_v$ and far below that of H$_{\mathrm{wd}}$; over one epoch the support bias of the block streams has risen from 0.12 at $K = 1$ to 0.40 at $K = 4$, while at $\tau_{\mathrm{wd}}$ it is still 0.00 (Table~\ref{tab:91}). Changing $\beta_1$ does not move the onset (\S\ref{sec:5.3}), so Adam's first-moment timescale does not set it; $\beta_2$ moves it to $K = 3$ ($\beta_2 = 0.9$) and $K = 4$ ($\beta_2 = 0.999$). Weight decay does move it in the direction H$_{\mathrm{wd}}$ predicts, but not by the amount: the shortest harmful stretch is 6 steps at $\lambda = 3$ and 28 at $\lambda = 1$, one to two orders of magnitude below $\tau_{\mathrm{wd}}$ (Appendix~\ref{app:I}). Over a stretch of 28 steps the factor of Proposition~\ref{prop:3} is $(1 - \eta\lambda)^{28} \approx 0.97$, so the erasure it describes cannot act within the harmful stretch. At fixed $\eta\lambda$, and so at fixed $\tau_{\mathrm{wd}}$, the onset still moves with $\eta$ (at most 9 steps at $\eta = 3 \times 10^{-4}$, 18 at $\eta = 3 \times 10^{-3}$; Appendix~\ref{app:I}), against H$_{\mathrm{wd}}$; H$_\eta$, under which it scales as $1/\eta$, predicts a longer onset at $\eta = 3 \times 10^{-4}$, and it is shorter. The statistic that predicts $t^*$ best across schemes is a short-window statistic, not $\Gamma^{(\tau_{\mathrm{wd}})}$ (\S\ref{sec:5.7}).

\subsection{Hypotheses and falsifiers}
\label{app:Q.4}

These are hypotheses that the experiments of \S\ref{sec:5.3}--\ref{sec:5.7} test, not theorems.
\begin{itemize}[leftmargin=3pc,topsep=4pt plus 1pt minus 2pt,partopsep=1pt plus 0.5pt minus 0.5pt,itemsep=2pt plus 1pt minus 0.5pt,parsep=2pt plus 1pt minus 0.5pt]
\item[\textbf{H}$_{\mathrm{suff}}$] (sufficiency) For a fixed task, model and optimizer, the law of $t^*$ depends on the schedule only through the trajectory $t \mapsto (\Gamma^{(\tau)}(t), \phi^{(\tau)}(t))$ for one $\tau$.
\item[\textbf{H}$_{\mathrm{size}}$] Only $\phi$ matters: a random subset and a difficulty slice of equal size, dwell and repetition delay the transition equally.
\item[\textbf{H}$_{\mathrm{bias}}$] $\Gamma$ matters beyond $\phi$: the difficulty slice delays the transition more.
\item[\textbf{H}$_{\mathrm{reuse}}$] \citep{dandi2024benefits,arnaboldi2024repetita} Repetition at fixed support changes $t^*$: with $\Gamma \approx 0$, schedules that repeat each example $r$ times per visit move $t^*$ monotonically in $r$.
\end{itemize}

Falsifiers of the support account: (a) block length has no effect on $t^*$ at fixed exposure; (b) exposure-preserving replay fails to restore the transition even at replay fractions where the recent support is representative; (c) two schedules with matched $(\Gamma, \phi)$ trajectories but different order differ in $t^*$ by more than seed noise. \emph{Outcomes:} (a) is not met, since $t^*$ rises with block length (\S\ref{sec:5.3}); (b) is not met, since replay from the whole training set restores the transition (\S\ref{sec:5.5}); (c) is not tested directly. H$_{\mathrm{size}}$ and H$_{\mathrm{bias}}$ each hold in part, since both size and bias delay the transition (\S\ref{sec:5.4}), and H$_{\mathrm{reuse}}$ is tested at full support by the batch-repetition runs (\S\ref{sec:5.4}): on GCD $t^*$ rises monotonically with $k$, from 1.3$\times$ to 6.8$\times$, so there repetition at full support does move $t^*$, by less than $k$-fold; on mod-97 addition and $S_5$ it does not (1.2$\times$ and 0.69$\times$ at $k = 16$). On mod-97 addition, at a fixed subset size, the dwell, not $r$, decides whether random subsets block the transition; on GCD every tested cell delays it, and $r$ orders the delays at least as well as the dwell (\S\ref{sec:5.4}).

\textbf{What the designs separate.} \emph{Random versus difficulty subsets} ($m = 0.1$, 470 examples, on mod-97, random visit order, dwell $D$): at every $D$ the two partitions have the same $\phi$, coverage, dwell and repetition $DB/470$, and differ only in $\Gamma^{(\tau_{\mathrm{wd}})}$ (about 0.005 vs.\ 0.135 at $D = 100$, and 0.028 vs.\ 0.587 at $D = 1{,}000$), which is the clean test of H$_{\mathrm{size}}$ against H$_{\mathrm{bias}}$; the random arm across $D$ tests H$_{\mathrm{reuse}}$ only jointly with dwell, and batch repetition tests it at full support. \emph{Replay} separates the support \emph{set} from the support \emph{distribution}: a small $\rho$ makes most of the training set appear within a $\tau_{\mathrm{wd}}$ window while $\Gamma^{(\tau_{\mathrm{wd}})}$ barely moves. ``A small replay fraction restores the transition'' supports the set version; a dose response roughly linear in $1 - \rho$ supports the distribution version. Figure~\ref{fig:3} shows the observed dose response. \emph{Pacing variants}: under H$_{\mathrm{suff}}$ the pool content at $t^*$ does not depend on the pacing law; on GCD easy-first this predicts $t^*$ within about one evaluation interval of the step at which level 5 enters the pool, whatever the pacing. \emph{Outcome:} this holds for the original pool, which admits all of level 5 at once: $t^*$ follows its entry by 46 steps. The five rank-based laws of Appendix~\ref{app:I} admit level 5 gradually; they cross 1,025--2,350 steps after its first examples enter, while the pool holds 25--34\% of the training set (level 5 is complete at 43\%). The pool content at $t^*$ thus depends on the pacing law, against H$_{\mathrm{suff}}$ in this simple form, as does $S_5$ hard-first pacing (Appendix~\ref{app:I}).

%% file: sections/app_R.tex
\section{Corrections Relative to the Submitted Version}
\label{app:R}

\begin{itemize}[leftmargin=3pc,topsep=4pt plus 1pt minus 2pt,partopsep=1pt plus 0.5pt minus 0.5pt,itemsep=2pt plus 1pt minus 0.5pt,parsep=2pt plus 1pt minus 0.5pt]
\item \textbf{Threshold.} Tables 1 and 5 of the submitted version (growing pools on mod-97 addition), the growing-pool delays derived from them (``51--59$\times$''), the pool fractions at the transition, the data-scale ablation and the Group A/B targets of the spectral forecaster were computed at validation accuracy 0.7, although the text stated 0.9. The growing pools are rerun at 0.9 on all six tasks (Appendix~\ref{app:C}), and so is the data-scale ablation (Appendix~\ref{app:K}); the forecaster rows A/B (Appendix~\ref{app:N}) are withdrawn.
\item \textbf{Submitted Table 2 (now Table~\ref{tab:1})} is rerun with five seeds, full budgets and per-step logs (the submitted sorted mod-97 multiplication logs ended at 6,250--6,750 steps) and reports geometric means (Appendix~\ref{app:D}).
\item \textbf{Submitted Table 3 (now Table~\ref{tab:2})} covers all six tasks with five seeds and evaluation every 25 steps, and lists epoch lengths.
\item \textbf{Censoring.} The submitted text said that validation accuracy stays at chance for the whole run under the global sort. This holds on mod-97 addition but not on 4-digit addition or $S_5$, whose peaks are now reported (Table~\ref{tab:44}); these runs never reach 0.9 within the budget.
\item \textbf{Hedges.} The submitted text stated that block length had not been varied at fixed exposure and that no experiment varied confinement alone; \S\ref{sec:5.3}--\ref{sec:5.5} now run these tests.
\item \textbf{Attention.} The models use bidirectional (unmasked) self-attention, not causal attention.
\item \textbf{Alternating schedule.} It switches halves in blocks of 100 steps (50 in Group B), not every batch.
\item \textbf{Entropy-sorted schedule.} On mod-97 it is uniform sampling.
\item \textbf{Growing-pool start.} Ties at the quantile threshold enter the pool; the real starting fractions are in Table~\ref{tab:89}, and the pool fractions at the transition now count ties.
\item \textbf{Gradient clipping} at norm 1.0 is used in both groups.
\item \textbf{Exposure} in the global sort is exactly equal in Group B and equal up to a truncated tail in Group A.
\item \textbf{Terminology.} Group B transitions occur before the training set is fit, so we say ``transition'' in general and ``grokking'' only where the training set is fit first.
\item \textbf{Figure~\ref{fig:1}} is now drawn from the sampler streams; in the implementation every epoch of the epoch sort is identical. The submitted Figure 2 (growing-pool bars at 0.7) is removed.
\item \textbf{Inventory.} The submitted release has 415 + 84 runs under 29 run-id prefixes, not 505 runs in 21 phases.
\item \textbf{Count.} The submitted Section 4.4 announced four pieces of evidence and gave six.
\end{itemize}